\documentclass[10pt,twocolumn,letterpaper]{article}
\usepackage[T1]{fontenc}
\usepackage[pagenumbers]{cvpr}
\usepackage{stfloats}
\usepackage{colortbl}
\usepackage{graphicx,capt-of}
\usepackage{amsmath,amssymb,booktabs,multirow,array,float,longtable,needspace}
\usepackage[pagebackref,breaklinks,colorlinks,allcolors=blue]{hyperref}
\usepackage[capitalize]{cleveref}
\newcommand{\method}{Nested-MoE}

\definecolor{SuppPrimary}{HTML}{1D56B5}
\definecolor{SuppDark}{HTML}{0F172A}
\definecolor{SuppMuted}{HTML}{475569}
\definecolor{SuppRule}{HTML}{CBD5E1}
\definecolor{SuppTint}{HTML}{F8FAFC}
\definecolor{SuppPill}{HTML}{EEF4FC}
\definecolor{SuppCodeBg}{HTML}{F1F5F9}
\definecolor{SuppCodeBorder}{HTML}{CBD5E1}
\DeclareRobustCommand{\tok}[1]{%
  \begingroup\setlength{\fboxsep}{0pt}\setlength{\fboxrule}{0.35pt}%
  \fcolorbox{SuppCodeBorder}{SuppCodeBg}{\raisebox{0pt}[0.72em][0.16em]{\hspace{1.8pt}\scalebox{0.88}{\texttt{\textcolor{SuppDark}{#1}}}\hspace{1.8pt}}}%
  \endgroup
}

\providecommand{\withsupplement}{1}
\newcommand{\NestedProject}{transl9.github.io/Nested-MoE/}
\newcommand{\NestedCode}{github.com/Transl9/Nested-MoE}
\newcommand{\NestedModels}{huggingface.co/collections/Transl/nested-moe}
\newcommand{\resourceurl}[1]{%
  \mbox{\upshape\fontfamily{lmss}\fontsize{8.1}{10}\selectfont\href{https://#1}{https://#1}}}
\title{Nested-MoE: Learning a Model Family\\Across Memory Budgets from One Pretrained MoE}
\author{
Chongjun Tu$^{1}$\and
Wei Cheng$^{2}$\and
Peng Ye$^{3}$\and
Yicheng Rong$^{}$\kern-\scriptspace\and
Gang Yu$^{2}$\and
Difan Zou$^{}$\kern-\scriptspace\and
Tao Chen$^{1,4,*}$\\[4pt]
{\normalsize $^{1}$Fudan University \quad
$^{2}$StepFun \quad
$^{3}$CUHK \quad
$^{4}$Shanghai Innovation Institute}\\[3pt]
\multicolumn{1}{@{}c@{}}{\small\bfseries%
\href{https://\NestedProject}{\raisebox{-.35em}[0pt][0pt]{\includegraphics[height=1.22em]{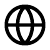}}\kern.23em Project Page}\hspace{2.5em}%
\href{https://\NestedCode}{\raisebox{-.24em}[0pt][0pt]{\includegraphics[height=1.0em]{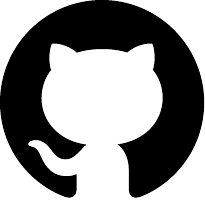}}\kern.35em Code}\hspace{2.5em}%
\href{https://\NestedModels}{\raisebox{-.46em}[0pt][0pt]{\includegraphics[height=1.44em]{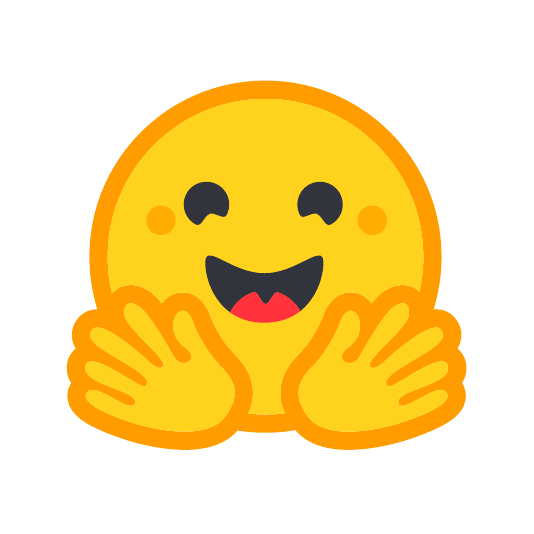}}\kern.20em Models}}%
}
\begin{document}
\ifnum\withsupplement=0\relax
\NewCommandCopy\MainRef\ref
\RenewDocumentCommand{\ref}{s m}{%
  \IfBooleanTF{#1}{\MainRef*{#2}}{%
    \ifcsname appendixonly@#2\endcsname\MainRef*{#2}\else\MainRef{#2}\fi}}
\fi
\raggedbottom
\twocolumn[{
\renewcommand\twocolumn[1][]{#1}
\renewcommand{\and}{\hspace{0.85em}}
\maketitle
\vspace{-4pt}
\begin{center}
\includegraphics[width=\textwidth]{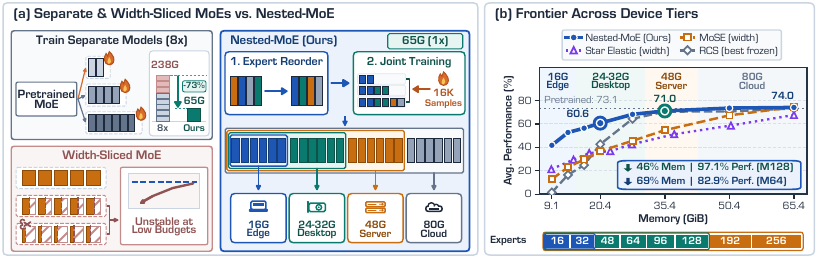}
\vspace{-13pt}
\captionsetup{hypcap=false}
\captionof{figure}{\small \textbf{Overview of \method\ and accuracy--memory frontier across hardware tiers.} Illustrated on Qwen3.5-35B-A3B. \textbf{(a)}~Compared with eight per-budget checkpoints ($238\,\mathrm{GiB}$ total) and width-sliced supernets (MoSE, Star Elastic), \method\ orders intact experts and recovers one $65.4\,\mathrm{GiB}$ checkpoint ($-73\%$ storage) on $16\mathrm{K}$ samples for prefix export across edge, desktop, server, and cloud tiers. \textbf{(b)}~Nine-benchmark accuracy versus resident BF16 weight memory against width-sliced supernets and the strongest training-free baseline (RCS). Exported sub-models $M_b$ ($b$ routed experts per layer, labeled \textsf{M}$b$) retain $97.1\%$ of teacher accuracy at half capacity ($M_{128}$, $35.4\,\mathrm{GiB}$, $-45.9\%$) and $82.9\%$ at quarter capacity ($M_{64}$, $20.4\,\mathrm{GiB}$, $-68.8\%$).}\label{fig:teaser}

\end{center}
\vspace{12pt}
}]
\begingroup\renewcommand\thefootnote{}\NoHyper\footnotetext{$^*$Corresponding author.}\endNoHyper\endgroup
\begin{abstract}
Mixture-of-experts (MoE) models activate few experts per token yet keep all routed experts in memory, so one fixed checkpoint cannot serve diverse memory budgets. Training separate checkpoints per tier multiplies storage, whereas width-sliced supernets distort pretrained projections, one-shot pruners break reasoning closure, and conventional joint distillation can disrupt correct predictions at smaller budgets. We present \method, a lightweight two-stage framework that adapts one pretrained MoE into a strictly nested family of intact-expert sub-models across memory budgets. First, recalibrated backward expert ordering removes intact experts across memory boundaries using signed cross-expert interactions, refreshed layer inputs, and ending-position retention to preserve reasoning closure. Second, verifier-protected joint distillation trains pairs of sub-models on the same offline teacher responses. When the smaller sub-model passes verification, we block the larger sub-model's direct weight gradients on their overlapping routed experts for that prompt. Across seven multimodal MoE backbones (Qwen, GLM, and DeepSeek) and nine benchmarks, \method\ achieves higher average accuracy than static expert pruning baselines before recovery, exceeds width-sliced supernets by 10 to 36 points after recovery, and surpasses Sandwich KD on six models. For example, at half capacity, Qwen3.5-35B-A3B retains 97.1\% of teacher accuracy with 45.9\% less BF16 weight memory, and DeepSeek-V4.1-Flash retains 98.4\% with 134.5\,GiB (28.8\%) less memory. Our code is publicly available at \resourceurl{\NestedCode} and our models at \resourceurl{\NestedModels}.
\end{abstract}

\setlength{\parskip}{2pt plus 1pt}
\section{Introduction}
\label{sec:intro}
Sparse mixture-of-experts (MoE) architectures expand model parameters while activating only a few experts per token, and have become a primary backbone for frontier multimodal large language models (MLLMs)~\cite{deepseekv3,deepseekvl2,kimivl,qwenvl}. However, sparse activation lowers per-token computation rather than memory footprint, as all routed experts reside in GPU memory. Qwen3.5-35B-A3B~\cite{qwen35}, for example, activates only eight of 256 experts per layer yet requires 65.4\,GiB of BF16 weights. In practice, one pretrained model must often serve heterogeneous hardware with distinct memory ceilings, spanning edge devices, desktop GPUs, single-GPU servers, and cloud GPUs (Fig.~\ref{fig:teaser}a). Pretraining a separate MoE per tier is prohibitively expensive, and compressing and storing an independent checkpoint per budget still multiplies adaptation and storage cost. A more practical goal is to adapt one pretrained MoE into a single weight-sharing model that exports standalone checkpoints matched to diverse memory budgets.

Constructing such sub-models from a pretrained MoE exposes two structural limitations in existing elastic supernets and expert pruners. First, width-sliced supernets share parameters by shrinking hidden or feed-forward channels~\cite{usnet,flextron,starelastic,mose}, which alters pretrained linear projections and can disrupt residual-stream scaling. Under lightweight post-training, heavily compressed sub-models frequently fail to close reasoning chains and emit empty answers, while learned width routers can map multiple tight budgets to the same oversized checkpoint.
Second, pruning whole routed experts preserves expert weight shapes~\cite{naee,mcsuite,gatingscore,reap,razor}, yet single-pass criteria score experts on full-model states~\cite{mcsuite,gatingscore,reap,razor}. Multi-pass rerouting methods~\cite{naee} evaluate candidate expert subsets in each layer without refreshing the inputs to deeper layers.
Because removing experts alters intra-layer routing and compensation while shifting inputs to deeper layers, rankings calibrated on the full model become less reliable under heavy compression.
Moreover, uniform token-level aggregation underweights the prediction of termination markers (\tok{</think>} and \tok{<|im\_end|>}), compromising reasoning closure and final-answer generation at tight budgets~\cite{cotpruning,razor}.

\begin{figure*}[t]
\centering
\includegraphics[width=\textwidth]{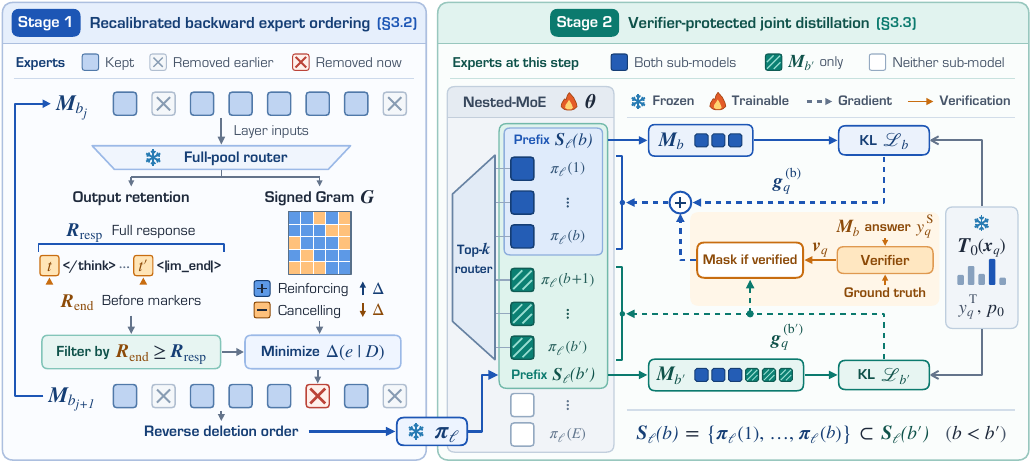}
\caption{\small \textbf{Overview of \method.}
\textbf{Stage~1~(Sec.~\ref{sec:nrslf}).}
Keeping the pretrained model frozen, we step from larger to smaller budgets ($M_{b_j}\!\to\!M_{b_{j+1}}$) and recompute layer inputs at each budget transition.
In each layer, we first filter candidate experts so output retention before ending markers ($R_{\mathrm{end}}$, predicting \tok{</think>} and \tok{<|im\_end|>}) stays at least as high as over the full response ($R_{\mathrm{resp}}$), then greedily delete the candidate with the lowest signed reconstruction cost $\Delta(e{\mid}D)$ from the Gram matrix $G$.
Reversing the deletion sequence yields one shared expert order $\pi_\ell$ per layer.
\textbf{Stage~2~(Sec.~\ref{sec:paired-distillation}).}
Fixing $\{\pi_\ell\}$, each step samples two budgets $b<b'$ with nested prefixes $S_\ell(b)\subset S_\ell(b')$ and distills both sub-models from the same frozen teacher distribution $p_0$.
When $M_b$'s independent probe $y_q^S$ passes verification ($v_q=1$), we mask only $M_{b'}$'s direct weight gradients on the overlapping experts $S_\ell(b)$ for that prompt.}
\label{fig:method-overview}
\vspace{-10pt}
\end{figure*}

To overcome these structural bottlenecks, we propose \method, a lightweight two-stage post-training framework that adapts one pretrained MoE into a strictly nested family of sub-models across memory budgets (Fig.~\ref{fig:method-overview}).
Every sub-model preserves full expert widths and activates $k$ experts per token from a prefix of each layer's ordered expert pool. Resident weight memory scales linearly with the prefix length. We export each sub-model by selecting the corresponding expert weights and router rows.
In the first stage, \emph{recalibrated backward expert ordering} produces a single ranking per layer for all memory budgets without updating or merging expert weights.
Starting from the full model, we progressively remove experts to minimize reconstruction error within each layer, accounting for signed interactions with previously removed experts. At each budget boundary, we recompute layer inputs on the current sub-model to track cross-layer activation drift.
We further introduce an ending-position retention constraint to limit reconstruction error at reasoning and answer boundaries.

Joint training across budgets can introduce an asymmetric gradient conflict.
The experts in a short prefix form the entire routed pool of a smaller sub-model. In a larger sub-model, the same experts work alongside additional experts.
Under conventional multi-budget distillation~\cite{kd,usnet}, an update that improves the larger sub-model can therefore disrupt a correct prediction by the smaller one.
In the second stage, \emph{verifier-protected joint distillation} separates teacher supervision from gradient protection.
The frozen teacher generates one response per training prompt offline. At each step, we sample two distinct budgets uniformly and supervise both sub-models on these responses with one teacher forward pass per batch.
The smaller sub-model also answers each prompt independently without gradient tracking.
A deterministic verifier checks the response format and compares the final answer with the ground truth.
When the response passes, we mask only the larger sub-model's direct weight gradients on the overlapping routed experts for that prompt.
The smaller sub-model can still update these experts, and both sub-models can update the routers.
The mask leaves the forward KL objective unchanged and requires no second full-model gradient buffer.
By preserving the boundary between reasoning and the final answer, the first stage helps the verifier recognize correct answers early in recovery.

We evaluate \method\ on nine benchmarks using seven multimodal MoE backbones from the Qwen, GLM, and DeepSeek families.
Before recovery, our Stage-1 ordering outperforms all single-pass pruning baselines on six of the seven backbones. It also surpasses the multi-pass baseline NAEE~\cite{naee} on six backbones and ranks first on all nine benchmarks for DeepSeek-V4.1-Flash (Appendix~\ref{app:six-backbone-tf}).
After one epoch of recovery, our mean score across eight memory budgets exceeds those of width-sliced Star Elastic and MoSE by 10 to 36 points on all seven backbones. We also outperform Sandwich KD on six of the seven backbones (Tables~\ref{tab:main-primary} and~\ref{tab:extended-recovery}).
Across the seven backbones, sub-models with half of the routed experts retain $93.0\%$ to $98.4\%$ of their respective teachers' mean scores.
For example, the half-capacity Qwen3.5-35B-A3B sub-model retains $97.1\%$ of the frozen teacher's mean score while using $45.9\%$ less BF16 weight memory (Fig.~\ref{fig:teaser}b).

\Needspace{22\baselineskip}
We summarize our main contributions as follows:
\begin{itemize}\setlength\itemsep{2pt}
\item \textbf{Recalibrated backward expert ordering (Sec.~\ref{sec:nrslf}).}
We propose a training-free method that constructs a single expert order per layer for all memory budgets. It minimizes reconstruction error via signed cross-expert interactions, recalibrates layer inputs at each budget boundary, and applies an ending-position retention constraint.
\item \textbf{Verifier-protected joint distillation (Sec.~\ref{sec:paired-distillation}).}
We use the smaller sub-model's verified responses to decide which gradients to mask during joint distillation. This limits interference from larger sub-models while keeping the teacher targets fixed.
\item
\textbf{Cross-architecture generalization (Sec.~\ref{sec:experiments}).} Extensive experiments on seven multimodal MoE backbones and nine benchmarks demonstrate that \method\ generalizes across the Qwen, GLM, and DeepSeek model families. On every backbone, \method\ outperforms both width-sliced baselines in mean accuracy across eight memory budgets.
\end{itemize}

\section{Related Work}

\paragraph{MoE compression and reasoning closure.}
Dynamic expert skipping and adaptive top-$k$ routing~\cite{dynmoe,modes} reduce FLOPs per token but keep all routed experts in GPU memory.
Expert merging~\cite{mcsmoe,hcsmoe,slimqwen} combines the weights of similar experts, while differentiable pruning~\cite{diep} selects experts based on learned importance scores. To support multiple memory budgets, these methods require a separate compression step for each budget.
Training-free expert pruning removes whole routed experts without altering the remaining expert weights~\cite{reap,shapleymoe}.
Single-pass pruning methods rank experts by selection frequency~\cite{mcsuite}, routing mass~\cite{gatingscore}, expert activation norms~\cite{mcsuite}, or router-weighted activation norms~\cite{reap}.
RCS, RCS-LOO, and RAZOR~\cite{razor} assess expert replaceability using the difference between each expert's output and the router-weighted mixture.
Beyond single-pass scoring, NAEE~\cite{naee} reroutes cached inputs through candidate expert subsets at each layer and selects the one with the lowest reconstruction error.
However, averaging reconstruction error across tokens can mask large errors at reasoning and answer boundaries.
In contrast, our backward expert ordering minimizes layer-wise reconstruction error with a separate constraint on output retention at these positions. We account for signed interactions between experts and recalibrate layer inputs at each budget boundary. In each layer, a single ordering defines strictly nested expert subsets across budgets.

\Needspace{14\baselineskip}
\paragraph{Elastic and nested model families.}
To support multiple budgets with a single checkpoint, weight-sharing supernets vary network width or depth~\cite{slimmable,usnet,ofa}.
Transformer sub-models can share weights through nested feed-forward blocks~\cite{matformer,mose} or low-rank subspaces~\cite{nsn}. Post-training methods derive sub-models of different sizes from a single pretrained language model~\cite{flextron,amoeballm,starelastic}.
\mbox{Star Elastic}~\cite{starelastic} varies the embedding dimension and expert FFN width while keeping the number of experts per layer fixed. MoSE~\cite{mose} jointly trains expert FFNs at full and \mbox{sampled widths}.
Under lightweight post-training, however, slicing internal expert widths disrupts pretrained projections and residual-stream alignment, which causes substantial performance degradation, while learned width routers can collapse tight budgets onto oversized checkpoints. In contrast, \method\ nests the resident expert pool per layer while keeping the active expert count $k$ and per-expert widths intact, so resident memory scales linearly with the number of retained experts without altering pretrained projection shapes.

\paragraph{Knowledge distillation and shared-parameter gradients.}
In language model distillation~\cite{kd}, teachers provide token-level feedback on fixed responses or student rollouts~\cite{gkd,minillm,opdvr}. Some methods contrast teacher and student responses~\cite{distillm2} or interleave sampling from both models~\cite{skd}.
Weight-sharing methods adjust budget sampling probabilities~\cite{starelastic}, average losses across widths~\cite{mose}, or reweight sub-model losses~\cite{amoeballm,nsn}. Following US-Net~\cite{usnet}, Sandwich KD uses the full model as an in-place teacher for smaller sub-models. As the full model learns from hard labels, its soft targets can change even for the same prefix. In contrast, \method\ supervises both sampled sub-models using the same frozen teacher on its offline trajectories.
Even with fixed targets, the larger sub-model's updates to overlapping routed experts can disrupt the smaller sub-model's correct predictions. Model-wide gradient surgery~\cite{pcgrad,cagrad,nasvit,metagf} can mitigate this conflict but may require extra gradient buffers and alter dense-layer updates. \method\ decouples teacher supervision from gradient protection through gradient-free answer verification. For prompts where the smaller sub-model's response passes verification, we mask only the larger sub-model's direct weight gradients on overlapping routed experts during backpropagation, without allocating a second full-model gradient buffer.

\setlength{\parskip}{0pt plus 1pt}
\clearpage

\section{Learning a Nested Family of MoEs}
\label{sec:method}
In this section, we present \method, a two-stage post-training framework that adapts a pretrained MoE to different memory budgets (Fig.~\ref{fig:method-overview}).
The first stage orders the experts in each layer of the frozen model to determine which experts to retain at each budget.
The second stage jointly distills the resulting sub-models from the frozen teacher while protecting correct predictions at smaller budgets.

\subsection{Preliminaries and nested formulation}
\label{sec:nested-family}
\paragraph{Standard MoE.}
Consider a pretrained MoE $T_0$ with $L$ MoE layers.
Each layer $\ell$ stores $E$ routed experts.
During a forward pass, the router uses a token's hidden state $h$ to score all $E$ experts and select the top $k$.
Each selected expert $e$ processes $h$ independently to produce $o_{\ell,e}(h)$.
The layer sums these outputs using the weights assigned by the router.

\paragraph{\method.}
To adapt $T_0$ to different memory budgets, we vary the number $b$ of routed experts retained in each MoE layer.
The resulting sub-model $M_b$ still activates $k$ of these $b$ experts per token.
All sub-models share the vision encoder, attention layers, and any always-active shared experts.
Selecting whole experts preserves the shapes of the pretrained projections, which change under width slicing~\cite{usnet,starelastic,mose}.

Let $\mathcal B=\{b_0,\ldots,b_J\}$ denote the target budgets, with $E=b_0>\cdots>b_J\ge k$.
In each layer $\ell$, all sub-models share one expert order $\pi_\ell$.
The first $b$ experts form the pool $S_\ell(b)=\{\pi_\ell(1),\ldots,\pi_\ell(b)\}$, so $S_\ell(b)\subset S_\ell(b')$ for $b<b'$.
For example, the Qwen3.5-35B-A3B sub-models $M_{64}$ and $M_{128}$ retain 64 and 128 of the original 256 routed experts per layer, respectively.
We export $M_b$ with the first $b$ experts and their router rows in each layer.
The memory occupied by shared weights remains constant, while that of the retained experts and their router rows grows linearly with $b$.

The router in $M_b$ selects the top-$k$ experts $\mathcal T_\ell^b(h)$ from the $b$ experts in $S_\ell(b)$.
Although the expert pools are nested, the same token may activate different experts across budgets.
The routed output is
\begin{equation}
 y_\ell^b(h)=\sum_{e\in\mathcal T_\ell^b(h)}w_{\ell,e}^b(h)\,o_{\ell,e}(h),
 \label{eq:subnet-routing}
\end{equation}
where $w_{\ell,e}^b(h)$ is the weight assigned to expert $e$ by the backbone's native routing rule within $S_\ell(b)$.
At $b=E$, Eq.~\eqref{eq:subnet-routing} recovers full-pool routing.

\subsection{Recalibrated backward expert ordering}
\label{sec:nrslf}
Removing experts in one layer changes the inputs to later layers. An order computed on the full model can therefore become less reliable as the budget decreases.
In Stage~1, we keep $T_0$ frozen and proceed from $b_0=E$ to $b_J$.
At budget $b_j$, the $b_j$ experts remaining in each layer define $M_{b_j}$.
Each transition from $b_j$ to $b_{j+1}$ involves two steps.
(1)~\textbf{Recalibration.} In one pass over a fixed set of multimodal reasoning traces, we collect the inputs to all MoE layers of $M_{b_j}$.
(2)~\textbf{Deletion.} We form $M_{b_{j+1}}$ by greedily removing $b_j-b_{j+1}$ experts per layer.
We minimize reconstruction error independently in each layer, subject to a constraint on positions that predict the end of reasoning or the response.
Experts removed earlier appear later in the final order.

\paragraph{Signed deletion margin.}
The cost of deleting an expert depends on which experts have already been removed.
For example, two experts may produce large outputs that nearly cancel.
If we have already removed one, deleting the other can reduce the reconstruction error.

Let $\mathcal C$ denote the sampled token positions across the calibration traces, and let $h=h_{\ell,t}^{(j)}$ be the input to layer $\ell$ of $M_{b_j}$ at position $t\in\mathcal C$.
Since the preceding layers route tokens within their current expert pools (Eq.~\eqref{eq:subnet-routing}), $h$ reflects earlier deletions.
To compute the reconstruction target $y_\ell^E(h)$, we apply the frozen parent router to the same input over all $E$ experts.
This preserves interactions with previously removed experts, which would receive zero weight in $M_{b_j}$.
We fix the resulting top-$k$ gates until the next recalibration to compare candidates without rerouting after each deletion.
The weighted output of expert $e$ is $u_{\ell,e,t}^{(j)}=w_{\ell,e}^E(h)\,o_{\ell,e}(h)$ if $e\in\mathcal T_\ell^E(h)$ and zero otherwise.
We form the $E\times E$ Gram matrix
\begin{equation}
 G_{\ell,ee'}^{(j)}=\sum_{t\in\mathcal C}
 \left\langle u_{\ell,e,t}^{(j)},\,u_{\ell,e',t}^{(j)}\right\rangle,
 \label{eq:gram}
\end{equation}
where $\langle\cdot,\cdot\rangle$ denotes the inner product.
Each position contributes only a $k\times k$ block for the selected experts.
Let $D$ denote the experts already removed from layer $\ell$.
With the gates fixed, the missing output at $t$ is $\sum_{e\in D}u_{\ell,e,t}^{(j)}$.
Its squared norm summed over $\mathcal C$ gives the reconstruction error $\sum_{e,e'\in D}G_{\ell,ee'}^{(j)}$.
Removing $e\notin D$ changes this error by
\begin{equation}
 \Delta_\ell^{(j)}(e\mid D)=G_{\ell,ee}^{(j)}+2\sum_{e'\in D}G_{\ell,ee'}^{(j)}.
 \label{eq:deletion-margin}
\end{equation}
The first term in Eq.~\eqref{eq:deletion-margin} measures the output energy of $e$ alone.
The second captures signed interactions with experts in $D$ that unsigned norm bounds~\cite{hope} omit.
Negative interactions lower the deletion cost.
Removing $e$ reduces the reconstruction error when the second term in Eq.~\eqref{eq:deletion-margin} is negative and exceeds the first in magnitude.
Backward deletion starts with zero error at $D=\varnothing$, avoiding the large initial residual of greedy forward selection~\cite{ompmoe}.

\paragraph{Ending-position retention constraint.}
At \emph{ending positions}, the next token signals the transition from reasoning to the final answer (\tok{</think>}) or the end of the response (\tok{<|im\_end|>}).
A prediction error at either boundary can leave an entire reasoning trace without a final answer, \eg, when the model repeats itself until it reaches the token limit.
The deletion cost in Eq.~\eqref{eq:deletion-margin} sums changes in reconstruction error over all calibration positions.
Since ending positions account for less than $1\%$ of calibration tokens, a low deletion cost can mask a large increase in reconstruction error at these positions.

We therefore constrain output retention at ending positions relative to that over the full response.
Let $\mathcal C_{\mathrm{end}}$ and $\mathcal C_{\mathrm{resp}}$ denote the corresponding subsets of $\mathcal C$.
Appendix~\ref{app:ordering-details} describes how we sample calibration positions and identify the two subsets.
Omitting $\ell$ and $j$, we write $G^m$ for the Gram matrix on $\mathcal C_m$ and define output retention as
\begin{equation}
 R_m(D)=1-\frac{\sum_{e,e'\in D}G^m_{ee'}}{\sum_{e,e'=1}^{E}G^m_{ee'}},
 \quad m\in\{\mathrm{resp},\mathrm{end}\}.
 \label{eq:output-retention}
\end{equation}
Thus, $R_m(D)$ is one minus the squared reconstruction error normalized by the full-pool output energy on $\mathcal C_m$.
A candidate $e$ is admissible if, after its removal, the relative squared reconstruction error at ending positions does not exceed that over the full response,
\begin{equation}
 R_{\ell,\mathrm{end}}^{(j)}(D\cup\{e\})\geq
 R_{\ell,\mathrm{resp}}^{(j)}(D\cup\{e\}).
 \label{eq:closure-rule}
\end{equation}
The response retention after the same deletion sets the threshold for each candidate, layer, and budget without manual tuning.
We remove the admissible expert with the lowest cost in Eq.~\eqref{eq:deletion-margin}.
If none satisfies Eq.~\eqref{eq:closure-rule}, we remove the expert $e\notin D$ that maximizes $R_{\ell,\mathrm{end}}^{(j)}(D\cup\{e\})$.

\paragraph{Order construction.}
At each recalibration, we update the Gram matrices in Eqs.~\eqref{eq:deletion-margin} and~\eqref{eq:closure-rule} but keep all earlier deletions in $D$.
For example, reducing a layer from 256 to 192 experts leaves 64 experts in $D$.
To reach 128 experts, we use the inputs from $M_{192}$ to evaluate each candidate's interactions with those 64 removed experts.
At $b_J$, we apply the same rule to the remaining experts using the cached matrices, without another forward pass.
Reversing the deletion sequence gives the complete order $\pi_\ell$.

\subsection{Verifier-protected joint distillation}
\label{sec:paired-distillation}
In Stage~2, we fix $\{\pi_\ell\}$ and initialize the shared weights $\theta$ from $T_0$.
We jointly train all sub-models, including $M_E$, while keeping the vision encoder and the teacher $T_0$ frozen.
At each update, we sample two distinct budgets uniformly from $\mathcal B$ and denote them by $b<b'$.
The experts in $S_\ell(b)$ form the entire routed pool of $M_b$, while $M_{b'}$ can also use those in $S_\ell(b')\setminus S_\ell(b)$.

Both sub-models train on the same offline teacher response, yet may select different experts or assign them different weights for a given token.
Their gradients on overlapping experts can thus conflict, so an update benefiting $M_{b'}$ may disrupt a correct prediction by $M_b$.
To limit this interference, we use an independent probe from $M_b$ for each prompt solely to decide whether to mask gradients.
If the probe passes verification, we mask only $M_{b'}$'s direct weight gradients on the overlapping experts for that prompt.

\paragraph{Shared teacher supervision.}
For each training prompt $x_q$, $T_0$ generates one offline response $y_q^T$.
Let $c^T_{q,t}=(x_q,y^T_{q,<t})$ be the prefix before token $t$.
A single teacher forward pass per batch supplies the full-vocabulary distributions $p_0(\cdot\mid c^T_{q,t})$ for both budgets.
For $s\in\{b,b'\}$, we average the forward KL divergence at unit temperature over all response tokens,
\begin{equation}
 \mathcal L_s=\frac1N\sum_q\sum_{t=1}^{|y_q^T|}
 D_{\mathrm{KL}}\!\left(p_0(\cdot\mid c^T_{q,t})\,\|\,p_\theta^{(s)}(\cdot\mid c^T_{q,t})\right),
 \label{eq:paired-loss}
\end{equation}
where $p_\theta^{(s)}$ denotes the next-token distribution of $M_s$ and $N=\sum_q |y_q^T|$ counts the teacher response tokens in the batch.
We give $\mathcal L_b$ and $\mathcal L_{b'}$ equal weight.

\paragraph{Verification and selective masking.}
\label{sec:protection}
Before each update, $M_b$ generates one probe $y_q^S$ per prompt $x_q$ without gradient tracking.
The probe does not enter the loss in Eq.~\eqref{eq:paired-loss}.
A deterministic verifier checks that the probe ends normally and contains exactly one \tok{</think>} delimiter.
It sets $v_q=1$ if both checks pass and the final answer after \tok{</think>} is nonempty and matches the dataset's ground-truth answer exactly after normalization.
Otherwise, $v_q=0$, including for prompts without a verifiable reference.
A malformed delimiter can prevent the verifier from recognizing a correct answer.
The Stage~1 ending-position constraint helps preserve this delimiter early in recovery.
We examine this effect in Sec.~\ref{sec:ablations} and present paired examples in Appendix~\ref{app:closure-diagnostics}.

To illustrate the mask, suppose $M_{64}$ passes verification on a prompt when paired with $M_{128}$.
For this prompt, we block the direct weight gradients from $M_{128}$ on the first 64 routed experts in each layer.
$M_{64}$ can still update these experts, and $M_{128}$ can update the other 64.

Let $\mathcal W_b$ contain the gate, up, and down projection weights of the routed experts in $S_\ell(b)$ across all layers.
For a parameter block $W$, let $g_q^{(s)}$ denote the sum of the per-token KL gradients with respect to $W$ for prompt $x_q$ at budget $s$.
The resulting batch gradient is
\begin{equation}
 \widetilde g=\frac1{2N}\sum_q
 \begin{cases}
  g_q^{(b)}+(1-v_q)g_q^{(b')}, & W\in\mathcal W_b,\\
  g_q^{(b)}+g_q^{(b')}, & \text{otherwise}.
 \end{cases}
 \label{eq:protected-gradient}
\end{equation}
If $W$ belongs to an expert outside $S_\ell(s)$, then $g_q^{(s)}=0$.
During the backward pass of $M_{b'}$, we zero the output gradient rows for verified prompts only when computing gradients for $\mathcal W_b$.
We use the original rows to compute input gradients, leaving gradients for routers and other trainable components unchanged.
This implements Eq.~\eqref{eq:protected-gradient} without changing forward activations or allocating a second full-model gradient buffer.
Keeping the denominator at $2N$ avoids amplifying the remaining gradient contributions when we mask a prompt.
Appendix~\ref{app:gradient-masking} derives an equivalent stop-gradient formulation and details how we compute the weight and input gradients.

\setlength{\parskip}{2pt plus 1pt}
\section{Experiments}
\label{sec:experiments}
In this section, we evaluate \method\ on seven multimodal MoE backbones across nine benchmarks.
We first examine the effectiveness of training-free expert ordering across architectures and memory budgets (Sec.~\ref{sec:exp-ordering}).
We then compare our recovery approach with existing elastic training and distillation methods (Sec.~\ref{sec:exp-recovery}) and analyze the contributions of individual components through ablation studies (Sec.~\ref{sec:ablations}).

\subsection{Experimental setup}
\paragraph{Backbones and budgets.}
The seven backbones span the Qwen, GLM, and DeepSeek families and have 128 to 512 routed experts per layer~\cite{deepseekv3,qwenvl,qwen35,qwen36}.
Five backbones activate eight experts per token, including Qwen3-VL-30B-A3B-Thinking~($E{=}128$) and GLM-5.3-Flash~($E{=}288$).
The other three with $k{=}8$ are Qwen3.5-35B-A3B, Qwen3.6-35B-A3B, and Qwen3.5-122B-A10B, each with $E{=}256$.
DeepSeek-V4.1-Flash~($E{=}384$) and Qwen3.8-Flash-Next~($E{=}512$) activate six and ten experts per token, respectively.
In our experiments, we consider eight budgets for each backbone, corresponding to retained expert fractions of $b/E\in\{1/16,1/8,3/16,1/4,3/8,1/2,3/4,1\}$.

\begin{figure*}[t]\centering
\includegraphics[width=\linewidth]{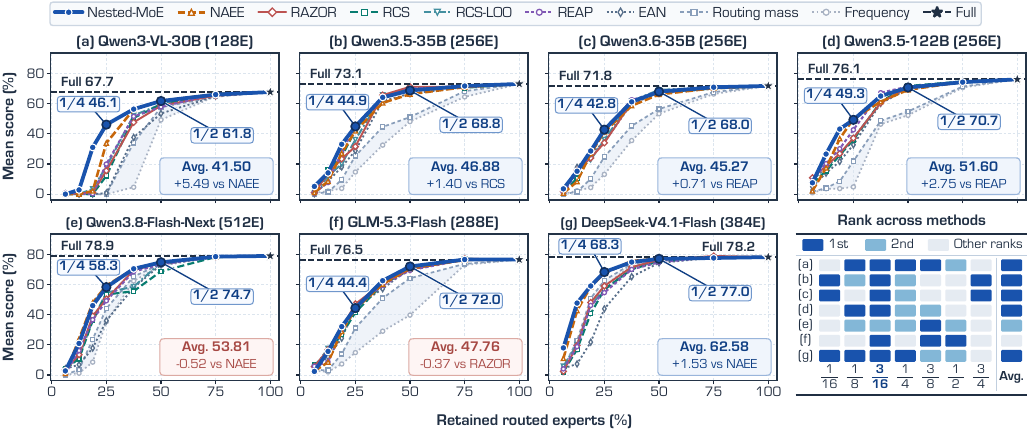}
\vspace{-6mm}
\caption{\small \textbf{Training-free expert ordering on seven multimodal MoE backbones.} Each point averages nine benchmark scores. Insets compare the eight-budget means of \method\ and the strongest baseline on each backbone. The lower-right panel shows the rank of \method\ against eight pruning baselines at each reduced budget. Rows correspond to panels (a)--(g). \textit{Avg.} ranks methods by their eight-budget means, which include the shared teacher score at full capacity.}\label{fig:frozen-six-pareto}
\end{figure*}

\paragraph{Benchmarks.}
We evaluate each sub-model on seven multimodal benchmarks.
MMBench-EN~\cite{mmbench} and MMStar~\cite{mmstar} assess general visual perception and reasoning, while MathVista-mini~\cite{mathvista} and MathVision-mini~\cite{mathvision} focus on visual mathematical reasoning.
OmniSpatial~\cite{omnispatial}, ChartX QA~\cite{chartx}, and MMMU~\cite{mmmu} assess spatial reasoning, chart understanding, and multidisciplinary knowledge, respectively.
We also evaluate the compressed models on GPQA-Diamond~\cite{gpqa} and FrontierScience~\cite{frontierscience} to assess how well they preserve text-only scientific reasoning capabilities.

\paragraph{Baselines.}
We compare our Stage~1 expert ordering with seven single-pass pruning criteria and NAEE, which reroutes tokens when evaluating candidate expert subsets within each layer~\cite{mcsuite,gatingscore,naee,reap,razor}.
For Stage~2, we compare \method\ with two width-sliced supernets, Star Elastic~\cite{starelastic} and MoSE~\cite{mose}, and with Sandwich KD~\cite{usnet} on all seven backbones.
All recovery methods use 125 updates and target the same eight BF16 weight budgets.
All intact-expert distillation baselines start from our Stage~1 ordering for each backbone.
Appendix~\ref{app:baseline-protocols} describes the training objectives and budget sampling strategies of the recovery baselines.

\paragraph{Implementation details.}
For Stage~1, we use the same 300 multimodal reasoning traces for calibration at each budget transition.
For Stage~2, all seven backbones share the same 15,965 prompts from Vision-SR1-47K, ViRL39K, and MMFineReason-123K~\cite{visionsr1data,virl39k,mmfinereason}.
Appendix~\ref{app:d16-curation} describes how we construct this set through deduplication, benchmark decontamination, format filtering, and domain-stratified sampling.
Each backbone's frozen teacher generates its own responses to these prompts.
We do not filter the responses for answer correctness.
We freeze the vision encoder of each backbone and run 125 AdamW updates with a batch size of 128 and a peak learning rate of $2\times10^{-5}$.

\begin{table*}[t]\centering
\caption{\small \textbf{Training-free ordering and recovery on Qwen3-VL-30B and Qwen3.5-35B.} The teacher row reports the full model. Other rows average eight memory budgets ($1/16$ to $100\%$ of routed experts) equally, and \textit{Mean} averages nine benchmarks. \textit{Frozen} uses original weights; \textit{Recovered} follows 125 updates. $\Delta$ is \method's unrounded gain over frozen. $\dagger$ marks width-sliced supernets. Best frozen \textit{Mean} and recovered scores per column are \textbf{bolded}.}\label{tab:main-primary}\label{tab:training-free}\label{tab:recovery-summary}
\vspace{-3pt}
\footnotesize\setlength{\tabcolsep}{1.55pt}\renewcommand{\arraystretch}{1.0}
\begin{tabular*}{\linewidth}{@{\extracolsep{\fill}}ccl*{10}{c}@{}}\toprule
\raisebox{4.2pt}{\textbf{Model}} & \raisebox{4.2pt}{\textbf{Stage}} & \raisebox{4.2pt}{\textbf{Method}} & \raisebox{4.2pt}{\textbf{MMStar}} & \textbf{\shortstack{MathVision\\mini}} & \raisebox{4.2pt}{\textbf{MMMU}} & \textbf{\shortstack{MMBench\\EN}} & \textbf{\shortstack{MathVista\\mini}} & \textbf{\shortstack{ChartX\\QA}} & \textbf{\shortstack{Omni\\Spatial}} & \textbf{\shortstack{Frontier\\Sci.}} & \textbf{\shortstack{GPQA\\Diamond}} & \raisebox{4.2pt}{\textbf{Mean}} \\
\midrule
 &  & \textit{\textcolor[HTML]{64748B}{Full frozen teacher (100\%)}} & \textcolor[HTML]{64748B}{74.83} & \textcolor[HTML]{64748B}{61.84} & \textcolor[HTML]{64748B}{75.89} & \textcolor[HTML]{64748B}{92.48} & \textcolor[HTML]{64748B}{81.31} & \textcolor[HTML]{64748B}{67.71} & \textcolor[HTML]{64748B}{50.36} & \textcolor[HTML]{64748B}{31.25} & \textcolor[HTML]{64748B}{73.74} & \textcolor[HTML]{64748B}{67.71} \\
\cmidrule(lr){2-13}
 &  & Frequency~\cite{mcsuite} & 27.81 & 21.38 & 25.19 & 34.73 & 29.40 & 24.41 & 19.44 & 6.88 & 20.58 & 23.31 \\
 &  & Routing mass~\cite{gatingscore} & 33.26 & 25.74 & 30.79 & 42.24 & 35.77 & 29.16 & 23.56 & 7.58 & 23.86 & 28.00 \\
 &  & EAN~\cite{mcsuite} & 33.84 & 25.29 & 28.67 & 42.33 & 37.59 & 32.43 & 21.94 & 8.75 & 22.35 & 28.13 \\
 &  & NAEE~\cite{naee} & 43.83 & 34.09 & 38.83 & 53.27 & 46.38 & 37.07 & 29.48 & 10.47 & 30.68 & 36.01 \\
 &  & REAP~\cite{reap} & 39.27 & 29.69 & 34.11 & 48.49 & 44.80 & 37.58 & 26.31 & 9.77 & 27.97 & 33.11 \\
 &  & RCS~\cite{razor} & 38.74 & 28.82 & 32.99 & 48.82 & 41.45 & 35.22 & 25.67 & 10.55 & 26.64 & 32.10 \\
 &  & RCS-LOO~\cite{razor} & 39.88 & 29.15 & 34.38 & 51.10 & 44.22 & 37.79 & 26.08 & 10.16 & 28.66 & 33.49 \\
 &  & RAZOR~\cite{razor} & 38.37 & 27.47 & 33.19 & 49.59 & 42.75 & 36.41 & 25.74 & 9.06 & 26.07 & 32.07 \\
 & \multirow{-9}{*}{\rotatebox[origin=c]{90}{\raisebox{-0.9pt}{\includegraphics[height=6.0pt]{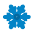}}\hspace{2pt}\scriptsize\textbf{\textcolor[HTML]{0369A1}{Frozen}}}} & \cellcolor[HTML]{EEF4FC}\textbf{\method} & \cellcolor[HTML]{EEF4FC}50.51 & \cellcolor[HTML]{EEF4FC}40.25 & \cellcolor[HTML]{EEF4FC}42.81 & \cellcolor[HTML]{EEF4FC}61.63 & \cellcolor[HTML]{EEF4FC}55.93 & \cellcolor[HTML]{EEF4FC}46.08 & \cellcolor[HTML]{EEF4FC}33.48 & \cellcolor[HTML]{EEF4FC}9.77 & \cellcolor[HTML]{EEF4FC}33.02 & \cellcolor[HTML]{EEF4FC}\textbf{41.50} \\
\multicolumn{1}{@{}c@{}}{} & \multicolumn{12}{@{}l@{}}{\rule[-1.6pt]{0pt}{6.6pt}\kern\cmidrulekern\leaders\hbox to 5.0pt{\hss\textcolor[HTML]{334155}{\rule[1.9pt]{3.0pt}{0.75pt}}\hss}\hskip 0pt plus 1filll\kern\cmidrulekern} \\
 &  & Sandwich KD~\cite{usnet} & 63.89 & 45.39 & 48.47 & 81.23 & 70.46 & 59.77 & 42.84 & 8.52 & 35.35 & 50.66 \\
 &  & Star Elastic~\cite{starelastic}$^\dagger$ & 56.49 & 28.21 & 43.12 & 77.99 & 59.95 & 50.79 & 40.32 & 3.28 & 26.39 & 42.95 \\
 &  & MoSE~\cite{mose}$^\dagger$ & 43.99 & 21.26 & 36.04 & 63.87 & 43.44 & 37.97 & 32.75 & 5.47 & 23.61 & 34.27 \\
 &  & \cellcolor[HTML]{DCEBFA}\textbf{\method} & \cellcolor[HTML]{DCEBFA}\textbf{64.93} & \cellcolor[HTML]{DCEBFA}\textbf{50.70} & \cellcolor[HTML]{DCEBFA}\textbf{54.22} & \cellcolor[HTML]{DCEBFA}\textbf{81.75} & \cellcolor[HTML]{DCEBFA}\textbf{70.62} & \cellcolor[HTML]{DCEBFA}\textbf{59.90} & \cellcolor[HTML]{DCEBFA}\textbf{44.30} & \cellcolor[HTML]{DCEBFA}\textbf{10.55} & \cellcolor[HTML]{DCEBFA}\textbf{44.57} & \cellcolor[HTML]{DCEBFA}\textbf{53.50} \\
\multirow{-16}{*}{\rotatebox[origin=c]{90}{\textbf{Qwen3-VL-30B-A3B-Thinking}}} & \multirow{-5}{*}[2.5pt]{\rotatebox[origin=c]{90}{\raisebox{-0.9pt}{\includegraphics[height=6.2pt]{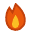}}\hspace{2pt}\scriptsize\textbf{\textcolor[HTML]{C2410C}{Recovered}}}} & \textcolor[HTML]{1D56B5}{\textit{$\Delta$ recovered \vs frozen}} & \textcolor[HTML]{1D56B5}{\textit{+14.42}} & \textcolor[HTML]{1D56B5}{\textit{+10.44}} & \textcolor[HTML]{1D56B5}{\textit{+11.42}} & \textcolor[HTML]{1D56B5}{\textit{+20.12}} & \textcolor[HTML]{1D56B5}{\textit{+14.69}} & \textcolor[HTML]{1D56B5}{\textit{+13.81}} & \textcolor[HTML]{1D56B5}{\textit{+10.82}} & \textcolor[HTML]{1D56B5}{\textit{+0.78}} & \textcolor[HTML]{1D56B5}{\textit{+11.55}} & \textcolor[HTML]{1D56B5}{\textbf{\textit{+12.01}}} \\
\specialrule{0.95pt}{3pt}{1.3pt}\specialrule{0.35pt}{0pt}{3pt}
 &  & \textit{\textcolor[HTML]{64748B}{Full frozen teacher (100\%)}} & \textcolor[HTML]{64748B}{78.71} & \textcolor[HTML]{64748B}{71.05} & \textcolor[HTML]{64748B}{80.56} & \textcolor[HTML]{64748B}{93.33} & \textcolor[HTML]{64748B}{86.40} & \textcolor[HTML]{64748B}{80.56} & \textcolor[HTML]{64748B}{59.03} & \textcolor[HTML]{64748B}{33.12} & \textcolor[HTML]{64748B}{75.25} & \textcolor[HTML]{64748B}{73.11} \\
\cmidrule(lr){2-13}
 &  & Frequency~\cite{mcsuite} & 38.43 & 26.93 & 27.15 & 47.33 & 41.12 & 38.25 & 29.43 & 5.70 & 15.40 & 29.97 \\
 &  & Routing mass~\cite{gatingscore} & 43.48 & 31.54 & 30.29 & 52.14 & 47.27 & 45.70 & 33.47 & 6.88 & 17.23 & 34.22 \\
 &  & EAN~\cite{mcsuite} & 46.91 & 38.77 & 39.92 & 53.22 & 55.13 & 51.09 & 32.84 & 14.84 & 36.68 & 41.04 \\
 &  & NAEE~\cite{naee} & 52.30 & 45.23 & 40.01 & 60.99 & 60.05 & 54.44 & 38.30 & 11.72 & 30.43 & 43.72 \\
 &  & REAP~\cite{reap} & 49.63 & 45.93 & 42.61 & 55.97 & 60.19 & 53.68 & 35.90 & 17.27 & 43.69 & 44.99 \\
 &  & RCS~\cite{razor} & 52.76 & 42.27 & 43.22 & 62.99 & 60.65 & 54.67 & 37.27 & 16.88 & 38.57 & 45.47 \\
 &  & RCS-LOO~\cite{razor} & 49.47 & 41.16 & 41.40 & 59.41 & 58.07 & 53.46 & 34.50 & 16.17 & 38.89 & 43.61 \\
 &  & RAZOR~\cite{razor} & 50.44 & 39.72 & 41.54 & 61.12 & 58.69 & 53.35 & 34.65 & 17.27 & 38.07 & 43.87 \\
 & \multirow{-9}{*}{\rotatebox[origin=c]{90}{\raisebox{-0.9pt}{\includegraphics[height=6.0pt]{figures/icon_snowflake.pdf}}\hspace{2pt}\scriptsize\textbf{\textcolor[HTML]{0369A1}{Frozen}}}} & \cellcolor[HTML]{EEF4FC}\textbf{\method} & \cellcolor[HTML]{EEF4FC}54.42 & \cellcolor[HTML]{EEF4FC}49.22 & \cellcolor[HTML]{EEF4FC}43.01 & \cellcolor[HTML]{EEF4FC}62.58 & \cellcolor[HTML]{EEF4FC}64.81 & \cellcolor[HTML]{EEF4FC}57.40 & \cellcolor[HTML]{EEF4FC}40.64 & \cellcolor[HTML]{EEF4FC}13.67 & \cellcolor[HTML]{EEF4FC}36.17 & \cellcolor[HTML]{EEF4FC}\textbf{46.88} \\
\multicolumn{1}{@{}c@{}}{} & \multicolumn{12}{@{}l@{}}{\rule[-1.6pt]{0pt}{6.6pt}\kern\cmidrulekern\leaders\hbox to 5.0pt{\hss\textcolor[HTML]{334155}{\rule[1.9pt]{3.0pt}{0.75pt}}\hss}\hskip 0pt plus 1filll\kern\cmidrulekern} \\
 &  & Sandwich KD~\cite{usnet} & 72.14 & 58.72 & 58.71 & 86.44 & \textbf{79.94} & 70.75 & 53.78 & \textbf{19.84} & 48.86 & 61.02 \\
 &  & Star Elastic~\cite{starelastic}$^\dagger$ & 56.34 & 25.12 & 39.61 & 77.24 & 61.71 & 58.58 & 39.25 & 5.55 & 21.72 & 42.79 \\
 &  & MoSE~\cite{mose}$^\dagger$ & 54.86 & 27.63 & 42.31 & 72.88 & 56.67 & 54.18 & 38.51 & 10.16 & 30.05 & 43.03 \\
 &  & \cellcolor[HTML]{DCEBFA}\textbf{\method} & \cellcolor[HTML]{DCEBFA}\textbf{73.03} & \cellcolor[HTML]{DCEBFA}\textbf{64.14} & \cellcolor[HTML]{DCEBFA}\textbf{60.14} & \cellcolor[HTML]{DCEBFA}\textbf{86.84} & \cellcolor[HTML]{DCEBFA}79.78 & \cellcolor[HTML]{DCEBFA}\textbf{70.95} & \cellcolor[HTML]{DCEBFA}\textbf{54.31} & \cellcolor[HTML]{DCEBFA}19.61 & \cellcolor[HTML]{DCEBFA}\textbf{51.14} & \cellcolor[HTML]{DCEBFA}\textbf{62.22} \\
\multirow{-16}{*}{\rotatebox[origin=c]{90}{\textbf{Qwen3.5-35B-A3B}}} & \multirow{-5}{*}[2.5pt]{\rotatebox[origin=c]{90}{\raisebox{-0.9pt}{\includegraphics[height=6.2pt]{figures/icon_flame.pdf}}\hspace{2pt}\scriptsize\textbf{\textcolor[HTML]{C2410C}{Recovered}}}} & \textcolor[HTML]{1D56B5}{\textit{$\Delta$ recovered \vs frozen}} & \textcolor[HTML]{1D56B5}{\textit{+18.62}} & \textcolor[HTML]{1D56B5}{\textit{+14.93}} & \textcolor[HTML]{1D56B5}{\textit{+17.12}} & \textcolor[HTML]{1D56B5}{\textit{+24.27}} & \textcolor[HTML]{1D56B5}{\textit{+14.97}} & \textcolor[HTML]{1D56B5}{\textit{+13.55}} & \textcolor[HTML]{1D56B5}{\textit{+13.67}} & \textcolor[HTML]{1D56B5}{\textit{+5.94}} & \textcolor[HTML]{1D56B5}{\textit{+14.96}} & \textcolor[HTML]{1D56B5}{\textbf{\textit{+15.34}}} \\
\bottomrule\end{tabular*}

\end{table*}

\subsection{Training-free expert ordering}
\label{sec:exp-ordering}
Before recovery, \method\ achieves the highest eight-budget mean on five of the seven backbones (Fig.~\ref{fig:frozen-six-pareto}).
On all five, its margin over the strongest baseline increases when we consider only the four lowest budgets, which retain at most $25\%$ of the routed experts.
We compare against the highest baseline mean for each backbone and budget range.
On Qwen3-VL-30B-A3B-Thinking, for example, the margin over NAEE~\cite{naee} grows from $5.49$ points across all eight budgets to $11.01$ across the four lowest.
Table~\ref{tab:training-free-benchmark-summary} in Appendix~\ref{app:six-backbone-tf} reports the full benchmark scores across all seven backbones.

With 48 experts per layer, \method\ and NAEE achieve similar scores on Qwen3-VL-30B-A3B-Thinking ($56.38$ \vs $56.22$).
At 32 experts per layer, the gap widens to $12.23$ points ($46.13$ \vs $33.90$, Table~\ref{tab:tf-all-vl}).
On DeepSeek-V4.1-Flash, \method\ ranks first at each of the four lowest budgets, which retain 24 to 96 experts per layer.
It also achieves the highest eight-budget mean on each of the nine benchmarks (Table~\ref{tab:ds41-tf-summary}).

\begin{table*}[t]\centering
\caption{\small \textbf{Recovery results on five multimodal MoE backbones.} Benchmark scores average eight memory budgets ($1/16$--$100\%$ routed experts); \textit{Mean} averages nine benchmarks. \textit{Frozen} is Stage~1; others follow 125 updates. $\dagger$ marks width-sliced supernets. Amber rows ($\ast$) mark Star Elastic 96-expert checkpoints exceeding the 64-expert budget by $12.5\%$ (Qwen3.8-Flash-Next) and 24-expert budget by $26.5\%$ (DeepSeek-V4.1-Flash; Appendix~\ref{app:extended-recovery}). Per backbone, best recovered scores are \textbf{bolded} and second best \underline{underlined}.}\label{tab:extended-recovery}
\vspace{-3pt}
\footnotesize\setlength{\tabcolsep}{1.8pt}\renewcommand{\arraystretch}{1.0}\setlength{\aboverulesep}{1.1pt}\setlength{\belowrulesep}{1.2pt}
\begin{tabular*}{\linewidth}{@{\extracolsep{\fill}}cl*{10}{c}@{}}\toprule
\raisebox{4.2pt}{\textbf{Model}} & \raisebox{4.2pt}{\textbf{Method}} & \raisebox{4.2pt}{\textbf{MMStar}} & \textbf{\shortstack{MathVision\\mini}} & \raisebox{4.2pt}{\textbf{MMMU}} & \textbf{\shortstack{MMBench\\EN}} & \textbf{\shortstack{MathVista\\mini}} & \textbf{\shortstack{ChartX\\QA}} & \textbf{\shortstack{Omni\\Spatial}} & \textbf{\shortstack{Frontier\\Sci.}} & \textbf{\shortstack{GPQA\\Diamond}} & \raisebox{4.2pt}{\textbf{Mean}} \\
\midrule
 & \textit{Frozen (Stage 1)} & 53.65 & 47.53 & 42.01 & 61.62 & 62.02 & 57.02 & 40.08 & 11.02 & 32.45 & 45.27 \\
\multicolumn{1}{@{}c@{}}{} & \multicolumn{11}{@{}l@{}}{\rule[-1.6pt]{0pt}{6.6pt}\kern\cmidrulekern\leaders\hbox to 5.0pt{\hss\textcolor[HTML]{334155}{\rule[1.9pt]{3.0pt}{0.75pt}}\hss}\hskip 0pt plus 1filll\kern\cmidrulekern} \\
 & Star Elastic~\cite{starelastic}$^\dagger$ & 57.08 & 23.19 & 38.97 & 78.02 & 60.89 & 56.43 & 36.86 & 5.08 & 18.69 & 41.69 \\
 & MoSE~\cite{mose}$^\dagger$ & 53.59 & 24.59 & 41.79 & 74.35 & 55.13 & 53.27 & 35.98 & 8.44 & 26.07 & 41.47 \\
 & Sandwich KD~\cite{usnet} & \textbf{72.47} & \underline{57.32} & \textbf{58.53} & \textbf{87.17} & \textbf{79.57} & \textbf{70.94} & \textbf{53.78} & \underline{18.05} & \underline{45.96} & \underline{60.42} \\
\multirow{-6}{*}[2.0pt]{\rotatebox[origin=c]{90}{\fontsize{5.6pt}{6.3pt}\selectfont\shortstack{\textbf{Qwen3.6-}\\[-0.8pt]\textbf{35B-A3B}}}} & \cellcolor[HTML]{DCEBFA}\textbf{\method} & \cellcolor[HTML]{DCEBFA}\underline{71.51} & \cellcolor[HTML]{DCEBFA}\textbf{60.65} & \cellcolor[HTML]{DCEBFA}\underline{57.99} & \cellcolor[HTML]{DCEBFA}\underline{86.72} & \cellcolor[HTML]{DCEBFA}\underline{79.19} & \cellcolor[HTML]{DCEBFA}\underline{70.61} & \cellcolor[HTML]{DCEBFA}\underline{52.37} & \cellcolor[HTML]{DCEBFA}\textbf{18.98} & \cellcolor[HTML]{DCEBFA}\textbf{47.85} & \cellcolor[HTML]{DCEBFA}\textbf{60.65} \\
\specialrule{0.95pt}{1.4pt}{0.7pt}\specialrule{0.35pt}{0pt}{1.4pt}
 & \textit{Frozen (Stage 1)} & 62.22 & 54.81 & 46.93 & 72.41 & 68.98 & 63.03 & 44.77 & 15.39 & 35.86 & 51.60 \\
\multicolumn{1}{@{}c@{}}{} & \multicolumn{11}{@{}l@{}}{\rule[-1.6pt]{0pt}{6.6pt}\kern\cmidrulekern\leaders\hbox to 5.0pt{\hss\textcolor[HTML]{334155}{\rule[1.9pt]{3.0pt}{0.75pt}}\hss}\hskip 0pt plus 1filll\kern\cmidrulekern} \\
 & Star Elastic~\cite{starelastic}$^\dagger$ & 61.81 & 32.94 & 45.71 & 81.42 & 67.77 & 60.76 & 41.39 & 8.12 & 29.29 & 47.69 \\
 & MoSE~\cite{mose}$^\dagger$ & 65.16 & 39.64 & 54.25 & 85.11 & 64.33 & 61.15 & 45.03 & 12.66 & 38.76 & 51.79 \\
 & Sandwich KD~\cite{usnet} & \underline{73.73} & \underline{64.56} & \underline{63.49} & \underline{88.94} & \underline{81.29} & \textbf{72.66} & \underline{55.06} & \underline{21.64} & \textbf{55.37} & \underline{64.08} \\
\multirow{-6}{*}[2.0pt]{\rotatebox[origin=c]{90}{\fontsize{5.6pt}{6.3pt}\selectfont\shortstack{\textbf{Qwen3.5-}\\[-0.8pt]\textbf{122B-A10B}}}} & \cellcolor[HTML]{DCEBFA}\textbf{\method} & \cellcolor[HTML]{DCEBFA}\textbf{75.18} & \cellcolor[HTML]{DCEBFA}\textbf{67.39} & \cellcolor[HTML]{DCEBFA}\textbf{65.33} & \cellcolor[HTML]{DCEBFA}\textbf{89.12} & \cellcolor[HTML]{DCEBFA}\textbf{81.66} & \cellcolor[HTML]{DCEBFA}\underline{72.36} & \cellcolor[HTML]{DCEBFA}\textbf{55.59} & \cellcolor[HTML]{DCEBFA}\textbf{21.72} & \cellcolor[HTML]{DCEBFA}\underline{54.99} & \cellcolor[HTML]{DCEBFA}\textbf{64.82} \\
\specialrule{0.95pt}{1.4pt}{0.7pt}\specialrule{0.35pt}{0pt}{1.4pt}
 & \textit{Frozen (Stage 1)} & 62.64 & 62.01 & 50.22 & 69.64 & 69.63 & 63.21 & 52.10 & 15.62 & 39.20 & 53.81 \\
\multicolumn{1}{@{}c@{}}{} & \multicolumn{11}{@{}l@{}}{\rule[-1.6pt]{0pt}{6.6pt}\kern\cmidrulekern\leaders\hbox to 5.0pt{\hss\textcolor[HTML]{334155}{\rule[1.9pt]{3.0pt}{0.75pt}}\hss}\hskip 0pt plus 1filll\kern\cmidrulekern} \\
 & \cellcolor[HTML]{FEF6EA}Star Elastic~\cite{starelastic}$^{\dagger\ast}$ & \cellcolor[HTML]{FEF6EA}\textcolor[HTML]{78350F}{\textit{70.65}} & \cellcolor[HTML]{FEF6EA}\textcolor[HTML]{78350F}{\textit{47.99}} & \cellcolor[HTML]{FEF6EA}\textcolor[HTML]{78350F}{\textit{55.15}} & \cellcolor[HTML]{FEF6EA}\textcolor[HTML]{78350F}{\textit{86.34}} & \cellcolor[HTML]{FEF6EA}\textcolor[HTML]{78350F}{\textit{74.32}} & \cellcolor[HTML]{FEF6EA}\textcolor[HTML]{78350F}{\textit{68.65}} & \cellcolor[HTML]{FEF6EA}\textcolor[HTML]{78350F}{\textit{54.05}} & \cellcolor[HTML]{FEF6EA}\textcolor[HTML]{78350F}{\textit{11.88}} & \cellcolor[HTML]{FEF6EA}\textcolor[HTML]{78350F}{\textit{34.91}} & \cellcolor[HTML]{FEF6EA}\textcolor[HTML]{78350F}{\textit{55.99}} \\
 & MoSE~\cite{mose}$^\dagger$ & 62.99 & 37.21 & 53.43 & 82.82 & 63.22 & 62.48 & 49.67 & 13.20 & 42.93 & 51.99 \\
 & Sandwich KD~\cite{usnet} & \textbf{77.91} & \underline{74.47} & \textbf{68.14} & \underline{89.69} & \underline{83.25} & \underline{77.29} & \underline{64.42} & \underline{23.44} & \underline{54.29} & \underline{68.10} \\
\multirow{-6}{*}[2.0pt]{\rotatebox[origin=c]{90}{\fontsize{5.6pt}{6.3pt}\selectfont\shortstack{\textbf{Qwen3.8-}\\[-0.8pt]\textbf{Flash-Next}}}} & \cellcolor[HTML]{DCEBFA}\textbf{\method} & \cellcolor[HTML]{DCEBFA}\underline{77.18} & \cellcolor[HTML]{DCEBFA}\textbf{76.03} & \cellcolor[HTML]{DCEBFA}\underline{67.43} & \cellcolor[HTML]{DCEBFA}\textbf{90.06} & \cellcolor[HTML]{DCEBFA}\textbf{83.52} & \cellcolor[HTML]{DCEBFA}\textbf{78.56} & \cellcolor[HTML]{DCEBFA}\textbf{65.90} & \cellcolor[HTML]{DCEBFA}\textbf{24.45} & \cellcolor[HTML]{DCEBFA}\textbf{54.73} & \cellcolor[HTML]{DCEBFA}\textbf{68.65} \\
\specialrule{0.95pt}{1.4pt}{0.7pt}\specialrule{0.35pt}{0pt}{1.4pt}
 & \textit{Frozen (Stage 1)} & 55.41 & 50.25 & 40.86 & 62.69 & 65.04 & 64.01 & 40.55 & 15.78 & 35.29 & 47.76 \\
\multicolumn{1}{@{}c@{}}{} & \multicolumn{11}{@{}l@{}}{\rule[-1.6pt]{0pt}{6.6pt}\kern\cmidrulekern\leaders\hbox to 5.0pt{\hss\textcolor[HTML]{334155}{\rule[1.9pt]{3.0pt}{0.75pt}}\hss}\hskip 0pt plus 1filll\kern\cmidrulekern} \\
 & Star Elastic~\cite{starelastic}$^\dagger$ & 64.69 & 21.79 & 48.21 & 85.68 & 67.83 & 65.49 & 44.85 & 3.91 & 24.87 & 47.48 \\
 & MoSE~\cite{mose}$^\dagger$ & 59.48 & 26.03 & 48.90 & 80.43 & 59.84 & 60.50 & 43.36 & 7.97 & 32.13 & 46.52 \\
 & Sandwich KD~\cite{usnet} & \underline{73.27} & \underline{44.37} & \underline{63.40} & \underline{89.05} & \underline{80.40} & \textbf{77.57} & \underline{54.97} & \textbf{18.05} & \textbf{52.46} & \underline{61.50} \\
\multirow{-6}{*}[2.0pt]{\rotatebox[origin=c]{90}{\fontsize{5.6pt}{6.3pt}\selectfont\shortstack{\textbf{GLM-5.3-}\\[-0.8pt]\textbf{Flash}}}} & \cellcolor[HTML]{DCEBFA}\textbf{\method} & \cellcolor[HTML]{DCEBFA}\textbf{75.03} & \cellcolor[HTML]{DCEBFA}\textbf{57.77} & \cellcolor[HTML]{DCEBFA}\textbf{64.26} & \cellcolor[HTML]{DCEBFA}\textbf{89.94} & \cellcolor[HTML]{DCEBFA}\textbf{80.52} & \cellcolor[HTML]{DCEBFA}\underline{76.93} & \cellcolor[HTML]{DCEBFA}\textbf{56.16} & \cellcolor[HTML]{DCEBFA}\underline{16.80} & \cellcolor[HTML]{DCEBFA}\underline{48.04} & \cellcolor[HTML]{DCEBFA}\textbf{62.83} \\
\specialrule{0.95pt}{1.4pt}{0.7pt}\specialrule{0.35pt}{0pt}{1.4pt}
 & \textit{Frozen (Stage 1)} & 70.62 & 64.19 & 63.42 & 83.00 & 73.25 & 69.56 & 55.94 & 28.98 & 54.23 & 62.58 \\
\multicolumn{1}{@{}c@{}}{} & \multicolumn{11}{@{}l@{}}{\rule[-1.6pt]{0pt}{6.6pt}\kern\cmidrulekern\leaders\hbox to 5.0pt{\hss\textcolor[HTML]{334155}{\rule[1.9pt]{3.0pt}{0.75pt}}\hss}\hskip 0pt plus 1filll\kern\cmidrulekern} \\
 & \cellcolor[HTML]{FEF6EA}Star Elastic~\cite{starelastic}$^{\dagger\ast}$ & \cellcolor[HTML]{FEF6EA}\textcolor[HTML]{78350F}{\textit{70.50}} & \cellcolor[HTML]{FEF6EA}\textcolor[HTML]{78350F}{\textit{47.16}} & \cellcolor[HTML]{FEF6EA}\textcolor[HTML]{78350F}{\textit{58.08}} & \cellcolor[HTML]{FEF6EA}\textcolor[HTML]{78350F}{\textit{87.91}} & \cellcolor[HTML]{FEF6EA}\textcolor[HTML]{78350F}{\textit{74.75}} & \cellcolor[HTML]{FEF6EA}\textcolor[HTML]{78350F}{\textit{66.62}} & \cellcolor[HTML]{FEF6EA}\textcolor[HTML]{78350F}{\textit{52.07}} & \cellcolor[HTML]{FEF6EA}\textcolor[HTML]{78350F}{\textit{14.69}} & \cellcolor[HTML]{FEF6EA}\textcolor[HTML]{78350F}{\textit{40.97}} & \cellcolor[HTML]{FEF6EA}\textcolor[HTML]{78350F}{\textit{56.97}} \\
 & MoSE~\cite{mose}$^\dagger$ & 36.41 & 24.59 & 30.90 & 53.39 & 37.34 & 36.62 & 23.83 & 13.28 & 25.44 & 31.31 \\
 & Sandwich KD~\cite{usnet} & \textbf{75.85} & \textbf{69.65} & \textbf{69.69} & \textbf{88.62} & \underline{78.12} & \underline{73.59} & \underline{61.19} & \textbf{31.41} & \underline{57.89} & \textbf{67.33} \\
\multirow{-6}{*}[2.0pt]{\rotatebox[origin=c]{90}{\fontsize{5.6pt}{6.3pt}\selectfont\shortstack{\textbf{DeepSeek-}\\[-0.8pt]\textbf{V4.1-Flash}}}} & \cellcolor[HTML]{DCEBFA}\textbf{\method} & \cellcolor[HTML]{DCEBFA}\underline{75.32} & \cellcolor[HTML]{DCEBFA}\underline{68.96} & \cellcolor[HTML]{DCEBFA}\underline{69.01} & \cellcolor[HTML]{DCEBFA}\underline{88.13} & \cellcolor[HTML]{DCEBFA}\textbf{78.21} & \cellcolor[HTML]{DCEBFA}\textbf{73.65} & \cellcolor[HTML]{DCEBFA}\textbf{61.55} & \cellcolor[HTML]{DCEBFA}\underline{30.00} & \cellcolor[HTML]{DCEBFA}\textbf{58.65} & \cellcolor[HTML]{DCEBFA}\underline{67.05} \\
\bottomrule\end{tabular*}
\end{table*}

\subsection{Joint distillation across memory budgets}
\label{sec:exp-recovery}
After 125 updates, we export eight sub-models from a single checkpoint for each backbone.
Joint distillation improves the eight-budget mean over Stage~1 on all seven backbones (Tables~\ref{tab:main-primary} and~\ref{tab:extended-recovery}).
Averaging the gains equally across backbones gives an improvement of $12.9$ points, with each backbone's largest gain occurring at $1/16$ or $1/8$ capacity.
On DeepSeek-V4.1-Flash, for example, the eight-budget mean improves by $4.48$ points, while the score at 24 experts rises from $18.00$ to $38.61$.
With half the routed experts per layer, the recovered sub-models retain $93.0\%$ to $98.4\%$ of their frozen teachers' mean scores on the nine benchmarks (Appendix~\ref{app:extended-recovery}).
For example, \mbox{Qwen3.5-35B-A3B} scores $70.97$ at half capacity compared with $73.11$ for the frozen teacher, retaining $97.1\%$ of the teacher's score while reducing resident BF16 weight memory by $45.9\%$, from $65.4$ to $35.4$\,GiB (Fig.~\ref{fig:teaser}b).

Starting from the same Stage~1 expert ordering, \method\ also achieves a higher eight-budget mean than Sandwich KD on six of the seven backbones (Tables~\ref{tab:main-primary} and~\ref{tab:extended-recovery}).
The largest gain occurs on Qwen3-VL-30B-A3B-Thinking, where \method\ improves the mean by $2.85$ points and scores higher at all eight budgets (Table~\ref{tab:supp-baseline-vl}).
On DeepSeek-V4.1-Flash, the two methods achieve similar mean scores ($67.05$ \vs $67.33$).
The comparison also depends on the target budget: at half capacity, \method\ outperforms Sandwich KD on six of the seven backbones, whereas Sandwich KD scores higher at $1/16$ capacity on six backbones.
We examine the effects of two-budget distillation and selective masking in Sec.~\ref{sec:ablations}.

\paragraph{Comparison with width-sliced supernets.}
\method\ achieves higher eight-budget means than both Star Elastic and MoSE on all seven backbones, with gains of $10.08$ to $35.74$ points (Tables~\ref{tab:main-primary} and~\ref{tab:extended-recovery}).
Against the stronger of the two baselines on each backbone, the gains range from $10.08$ to $19.19$ points.

On Qwen3.5-35B-A3B, MoSE and \method\ achieve similar scores at full capacity ($74.31$ \vs $73.97$).
At approximately $35.4$\,GiB of resident BF16 weight memory, however, their scores fall to $54.61$ and $70.97$, respectively (Table~\ref{tab:supp-baseline-q35}).
Width slicing removes channels within pretrained expert FFNs and disrupts pretrained projections that 125 updates cannot restore.
By keeping each retained expert's projection dimensions unchanged, \method\ preserves much higher accuracy under compression.
It also avoids the high empty-answer rates of width slicing at low budgets: at $1/16$ capacity on Qwen3.5-35B-A3B, \method\ emits $12.0\%$ empty answers compared with $29.6\%$ for Star Elastic and $52.8\%$ on multimodal benchmarks for MoSE (Appendix~\ref{app:baseline-closure}).

In addition, width-sliced supernets with learned budget routers can fail to shrink to tight memory targets.
On Qwen3.8-Flash-Next and DeepSeek-V4.1-Flash, Star Elastic collapses multiple low budgets onto a single 96-expert checkpoint that exceeds the 64-expert budget ($12.5\%$) and 24-expert budget ($26.5\%$), respectively (Table~\ref{tab:extended-recovery}).
By selecting an exact prefix of intact experts, \method\ strictly meets every target memory budget.

\subsection{Ablations}
\label{sec:ablations}
We use Qwen3.5-35B-A3B as a representative backbone to ablate the Stage~1 ordering components and analyze their effect on answer formation.
We then evaluate Stage~2 joint distillation and selective masking on Qwen3-VL-30B-A3B-Thinking ($E{=}128$) and Qwen3.5-35B-A3B ($E{=}256$) as two representative backbones with different expert counts.

\begingroup
\setlength{\dbltextfloatsep}{9pt plus 2pt minus 2pt}
\begin{table*}[t]\centering
\caption{\small \textbf{Effect of the ending-position retention constraint and input recalibration on Qwen3.5-35B-A3B.} Each variant removes one component before training (\textit{Frozen}) and after 125 verified-masking updates (\textit{Recovered}). Benchmark scores average eight budgets; \textit{Mean} averages nine benchmarks, and $\Delta$ is the unrounded difference from \method\ per stage. Best scores per stage are \textbf{bolded} (ties included).}\label{tab:focused-ordering}
\vspace{-3pt}
\footnotesize\setlength{\tabcolsep}{0.65pt}\renewcommand{\arraystretch}{1.02}
\begin{tabular*}{\linewidth}{@{\extracolsep{\fill}}cccl*{10}{c}c@{}}\toprule
\raisebox{4.2pt}{\textbf{Stage}} & \textbf{\shortstack{Ending\\Constr.}} & \textbf{\shortstack{Input\\Recalib.}} & \raisebox{4.2pt}{\textbf{Variant}} & \raisebox{4.2pt}{\textbf{MMStar}} & \textbf{\shortstack{MathVision\\mini}} & \raisebox{4.2pt}{\textbf{MMMU}} & \textbf{\shortstack{MMBench\\EN}} & \textbf{\shortstack{MathVista\\mini}} & \textbf{\shortstack{ChartX\\QA}} & \textbf{\shortstack{Omni\\Spatial}} & \textbf{\shortstack{Frontier\\Sci.}} & \textbf{\shortstack{GPQA\\Diamond}} & \raisebox{4.2pt}{\textbf{Mean}} & \raisebox{4.2pt}{\textbf{$\Delta$}} \\
\midrule
 & \textcolor[HTML]{94A3B8}{$\times$} & $\checkmark$ & w/o ending & 54.27 & \textbf{49.22} & 42.81 & 61.70 & 63.71 & 56.28 & 40.25 & 13.75 & 34.53 & 46.28 & \textcolor[HTML]{C93B3B}{-0.60} \\
 & $\checkmark$ & \textcolor[HTML]{94A3B8}{$\times$} & w/o recalib. & 54.10 & 48.52 & 41.85 & 61.71 & 62.71 & 57.14 & 40.18 & \textbf{14.77} & 34.53 & 46.17 & \textcolor[HTML]{C93B3B}{-0.71} \\
\multirow{-3}{*}{\raisebox{-0.8pt}{\includegraphics[height=5.6pt]{figures/icon_snowflake.pdf}}\hspace{1.2pt}{\scriptsize\textbf{\textcolor[HTML]{0369A1}{Frozen}}}} & \cellcolor[HTML]{EEF4FC}$\checkmark$ & \cellcolor[HTML]{EEF4FC}$\checkmark$ & \cellcolor[HTML]{EEF4FC}\textbf{\method} & \cellcolor[HTML]{EEF4FC}\textbf{54.42} & \cellcolor[HTML]{EEF4FC}\textbf{49.22} & \cellcolor[HTML]{EEF4FC}\textbf{43.01} & \cellcolor[HTML]{EEF4FC}\textbf{62.58} & \cellcolor[HTML]{EEF4FC}\textbf{64.81} & \cellcolor[HTML]{EEF4FC}\textbf{57.40} & \cellcolor[HTML]{EEF4FC}\textbf{40.64} & \cellcolor[HTML]{EEF4FC}13.67 & \cellcolor[HTML]{EEF4FC}\textbf{36.17} & \cellcolor[HTML]{EEF4FC}\textbf{46.88} & \cellcolor[HTML]{EEF4FC}\textcolor[HTML]{1D56B5}{\scriptsize\textbf{Ref.}} \\
\multicolumn{15}{@{}l@{}}{\rule[-1.6pt]{0pt}{6.6pt}\kern\cmidrulekern\leaders\hbox to 5.0pt{\hss\textcolor[HTML]{334155}{\rule[1.9pt]{3.0pt}{0.75pt}}\hss}\hskip 0pt plus 1filll\kern\cmidrulekern} \\
 & \textcolor[HTML]{94A3B8}{$\times$} & $\checkmark$ & w/o ending & 72.13 & 62.17 & 58.65 & 85.97 & \textbf{80.16} & \textbf{71.71} & 54.00 & 18.44 & 46.40 & 61.07 & \textcolor[HTML]{C93B3B}{-1.15} \\
 & $\checkmark$ & \textcolor[HTML]{94A3B8}{$\times$} & w/o recalib. & 72.83 & 62.13 & 58.79 & 86.24 & 79.30 & 70.78 & \textbf{54.33} & \textbf{20.08} & 49.37 & 61.54 & \textcolor[HTML]{C93B3B}{-0.68} \\
\multirow{-3}{*}{\raisebox{-0.8pt}{\includegraphics[height=5.8pt]{figures/icon_flame.pdf}}\hspace{1.2pt}{\scriptsize\textbf{\textcolor[HTML]{C2410C}{Recovered}}}} & \cellcolor[HTML]{DCEBFA}$\checkmark$ & \cellcolor[HTML]{DCEBFA}$\checkmark$ & \cellcolor[HTML]{DCEBFA}\textbf{\method} & \cellcolor[HTML]{DCEBFA}\textbf{73.03} & \cellcolor[HTML]{DCEBFA}\textbf{64.14} & \cellcolor[HTML]{DCEBFA}\textbf{60.14} & \cellcolor[HTML]{DCEBFA}\textbf{86.84} & \cellcolor[HTML]{DCEBFA}79.78 & \cellcolor[HTML]{DCEBFA}70.95 & \cellcolor[HTML]{DCEBFA}54.31 & \cellcolor[HTML]{DCEBFA}19.61 & \cellcolor[HTML]{DCEBFA}\textbf{51.14} & \cellcolor[HTML]{DCEBFA}\textbf{62.22} & \cellcolor[HTML]{DCEBFA}\textcolor[HTML]{1D56B5}{\scriptsize\textbf{Ref.}} \\
\bottomrule\end{tabular*}

\end{table*}

\begin{figure*}[b]
\centering
\includegraphics[width=\linewidth]{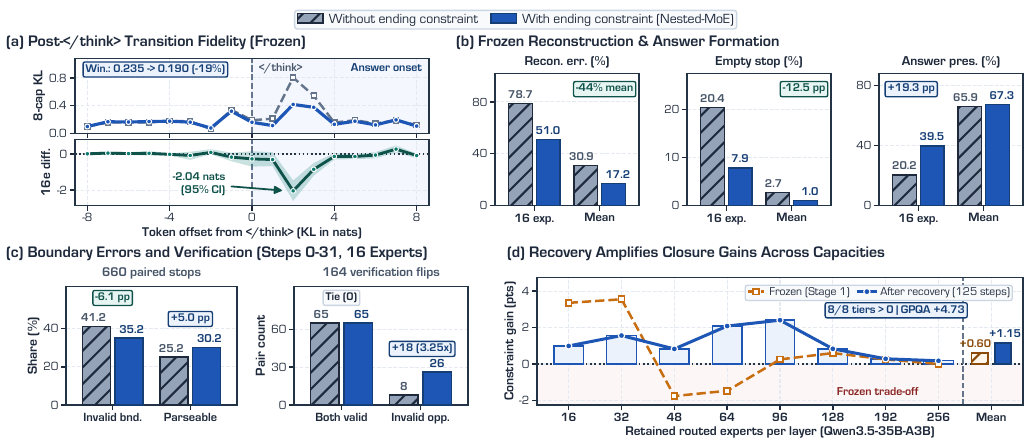}
\vspace{-8pt}
\caption{\small \textbf{Effect of the ending-position retention constraint before and after Stage-2 recovery on Qwen3.5-35B-A3B.} Comparison without (gray) and with (blue) the constraint: \textbf{(a)}~frozen KL within eight tokens of \tok{</think>} across eight budgets and 16-expert paired differences, \textbf{(b)}~frozen ending reconstruction error, empty stops, and answer presence, \textbf{(c)}~early 16-expert probe invalid-boundary rates and verification-outcome flips, and \textbf{(d)}~per-budget accuracy gains before and after 125 updates.}\label{fig:closure-ablation}
\end{figure*}

\Needspace{5\baselineskip}
\paragraph{Stage-1 ordering components.}
Starting from the signed deletion margin in Eq.~\eqref{eq:deletion-margin}, we ablate input recalibration and the ending-position retention constraint (Eq.~\eqref{eq:closure-rule}) on Qwen3.5-35B-A3B (Table~\ref{tab:focused-ordering}).
Recalibrating layer inputs at each budget transition improves the eight-budget mean by $0.71$ points before recovery and $0.68$ points after recovery.
The ending-position retention constraint has an even larger effect after recovery.
Before training, it already raises the mean by $0.60$ points, with a $3.55$-point gain at 32 experts.
After 125 updates, it improves all eight budgets and raises the mean by $1.15$ points ($61.07$ to $62.22$), with a $2.41$-point gain at 96 experts (Fig.~\ref{fig:closure-ablation}d).
Appendix~\ref{app:stage1-ablation} further ablates all combinations of the three Stage~1 components before recovery; removing the signed deletion margin lowers the mean by $0.52$ points.

\Needspace{6\baselineskip}
\paragraph{Answer formation and verification.}
To examine where the ending-position constraint helps, we compare the two frozen orderings on identical prefixes from 38 held-out sequences.
The mean reconstruction error across eight budgets falls from $0.309$ to $0.172$ at ending positions but changes little over the entire response ($0.193$ to $0.185$).
The mean KL divergence within eight tokens of \tok{</think>} decreases by $19.0\%$ (Fig.~\ref{fig:closure-ablation}a--b).
At 16 experts, the fraction of responses containing a candidate answer rises from $20.2\%$ to $39.5\%$ across the nine benchmarks.
Many of these responses contain an answer before generation reaches the length limit.
When we pool all requests at this budget, the fraction that reaches the limit with a candidate answer rises from $13.31\%$ to $28.89\%$, while the fraction that ends normally with an answer rises from $5.90\%$ to $8.25\%$ (Appendix~\ref{app:closure-diagnostics}).

The verifier reads the final answer after \tok{</think>}.
A malformed boundary can therefore prevent a correct answer from triggering selective masking.
We examine this effect on 1,408 matched pairs of 16-expert probes from the first 32 recovery updates.
These diagnostic probes use a 32,768-token limit, compared with 16,384 for standard recovery (Appendix~\ref{app:offline}).
Among the 660 pairs in which both responses stop normally and the reference is verifiable, the constraint reduces the invalid boundary rate from $41.2\%$ to $35.2\%$ (Fig.~\ref{fig:closure-ablation}c).
Of the 1,408 pairs, 164 differ in verification outcome.
Among the 130 such pairs with two valid boundaries, each ordering accounts for 65 passes.
In the remaining 34 pairs, the constrained ordering accounts for 26 passes and the unconstrained ordering for eight.
These pairs account for the entire net increase of 18 verification passes that trigger selective masking in Eq.~\eqref{eq:protected-gradient}.
In five cases, the unconstrained sub-model already produced the correct answer, but a malformed delimiter prevented verification (Appendix~\ref{app:closure-diagnostics}).

\begin{table*}[t]\centering
\caption{\small \textbf{Ablation of Stage-2 joint distillation and selective masking.} We vary the budgets per update (Eq.~\eqref{eq:paired-loss}) and the masking rule (Eq.~\eqref{eq:protected-gradient}) from the same Stage~1 ordering over 125 updates. Benchmark scores average eight budgets; \textit{Mean} averages nine benchmarks, and $\Delta$ is the unrounded difference from \textit{None} (Plain KD). Best scores per backbone are \textbf{bolded}.}\label{tab:focused-decoupling}
\vspace{-3pt}
\footnotesize\setlength{\tabcolsep}{0.65pt}\renewcommand{\arraystretch}{1.02}
\begin{tabular*}{\linewidth}{@{\extracolsep{\fill}}cccl*{10}{c}c@{}}\toprule
\raisebox{4.2pt}{\textbf{Model}} & \textbf{\shortstack{Two\\Budgets}} & \textbf{\shortstack{Grad.\\Mask}} & \raisebox{4.2pt}{\textbf{Masking Rule}} & \raisebox{4.2pt}{\textbf{MMStar}} & \textbf{\shortstack{MathVision\\mini}} & \raisebox{4.2pt}{\textbf{MMMU}} & \textbf{\shortstack{MMBench\\EN}} & \textbf{\shortstack{MathVista\\mini}} & \textbf{\shortstack{ChartX\\QA}} & \textbf{\shortstack{Omni\\Spatial}} & \textbf{\shortstack{Frontier\\Sci.}} & \textbf{\shortstack{GPQA\\Diamond}} & \raisebox{4.2pt}{\textbf{Mean}} & \raisebox{4.2pt}{\textbf{$\Delta$}} \\
\midrule
 & \textcolor[HTML]{94A3B8}{$\times$} & \textcolor[HTML]{94A3B8}{$\times$} & \textcolor[HTML]{64748B}{Single-budget KD} & 64.87 & 50.16 & 52.64 & 81.30 & 70.32 & 58.92 & 43.86 & 10.94 & 42.55 & 52.84 & \textcolor[HTML]{64748B}{-0.50} \\
 & $\checkmark$ & \textcolor[HTML]{94A3B8}{$\times$} & None {\scriptsize\textcolor[HTML]{64748B}{(Plain KD)}} & \textbf{65.17} & 50.16 & 53.17 & 81.66 & 70.82 & 59.90 & 43.99 & \textbf{11.25} & 43.94 & 53.34 & \textcolor[HTML]{64748B}{\scriptsize Ref.} \\
\multicolumn{1}{@{}c@{}}{} & \multicolumn{14}{@{}l@{}}{\rule[-1.6pt]{0pt}{6.6pt}\kern\cmidrulekern\leaders\hbox to 5.0pt{\hss\textcolor[HTML]{334155}{\rule[1.9pt]{3.0pt}{0.75pt}}\hss}\hskip 0pt plus 1filll\kern\cmidrulekern} \\
 & $\checkmark$ & $\checkmark$ & All {\scriptsize\textcolor[HTML]{64748B}{(unconditional)}} & 65.09 & \textbf{51.07} & 53.58 & 81.81 & \textbf{70.98} & \textbf{59.93} & 44.43 & 10.94 & 42.55 & 53.37 & \textcolor[HTML]{0369A1}{+0.03} \\
 & $\checkmark$ & $\checkmark$ & Random {\scriptsize\textcolor[HTML]{64748B}{(count-matched)}} & 65.13 & 50.29 & 53.53 & \textbf{81.96} & 70.91 & 59.58 & \textbf{44.48} & 11.02 & 42.30 & 53.24 & \textcolor[HTML]{C93B3B}{-0.10} \\
\multirow{-6}{*}{\rotatebox[origin=c]{90}{\scriptsize\shortstack{\textbf{Qwen3-VL-30B-}\\[-1.2pt]\textbf{A3B-Thinking}}}} & \cellcolor[HTML]{DCEBFA}$\checkmark$ & \cellcolor[HTML]{DCEBFA}$\checkmark$ & \cellcolor[HTML]{DCEBFA}\textbf{Verified {\scriptsize\textcolor[HTML]{1E3A8A}{(\method)}}} & \cellcolor[HTML]{DCEBFA}64.93 & \cellcolor[HTML]{DCEBFA}50.70 & \cellcolor[HTML]{DCEBFA}\textbf{54.22} & \cellcolor[HTML]{DCEBFA}81.75 & \cellcolor[HTML]{DCEBFA}70.62 & \cellcolor[HTML]{DCEBFA}59.90 & \cellcolor[HTML]{DCEBFA}44.30 & \cellcolor[HTML]{DCEBFA}10.55 & \cellcolor[HTML]{DCEBFA}\textbf{44.57} & \cellcolor[HTML]{DCEBFA}\textbf{53.50} & \cellcolor[HTML]{DCEBFA}\textcolor[HTML]{1D56B5}{\textbf{+0.16}} \\
\specialrule{0.95pt}{3pt}{1.3pt}\specialrule{0.35pt}{0pt}{3pt}
 & \textcolor[HTML]{94A3B8}{$\times$} & \textcolor[HTML]{94A3B8}{$\times$} & \textcolor[HTML]{64748B}{Single-budget KD} & 72.43 & 62.01 & 59.93 & 86.31 & 79.64 & \textbf{71.30} & \textbf{54.61} & 18.52 & 49.87 & 61.62 & \textcolor[HTML]{0369A1}{+0.26} \\
 & $\checkmark$ & \textcolor[HTML]{94A3B8}{$\times$} & None {\scriptsize\textcolor[HTML]{64748B}{(Plain KD)}} & 72.58 & 62.46 & 59.21 & 86.39 & 79.49 & 70.70 & 54.09 & 18.98 & 48.36 & 61.36 & \textcolor[HTML]{64748B}{\scriptsize Ref.} \\
\multicolumn{1}{@{}c@{}}{} & \multicolumn{14}{@{}l@{}}{\rule[-1.6pt]{0pt}{6.6pt}\kern\cmidrulekern\leaders\hbox to 5.0pt{\hss\textcolor[HTML]{334155}{\rule[1.9pt]{3.0pt}{0.75pt}}\hss}\hskip 0pt plus 1filll\kern\cmidrulekern} \\
 & $\checkmark$ & $\checkmark$ & All {\scriptsize\textcolor[HTML]{64748B}{(unconditional)}} & 72.46 & 63.16 & \textbf{60.33} & 86.63 & 79.64 & 70.84 & 53.64 & 19.30 & \textbf{51.45} & 61.94 & \textcolor[HTML]{0369A1}{+0.58} \\
 & $\checkmark$ & $\checkmark$ & Random {\scriptsize\textcolor[HTML]{64748B}{(count-matched)}} & \textbf{73.37} & 62.91 & \textbf{60.33} & 86.57 & 79.60 & 71.19 & 54.09 & 19.53 & 50.51 & 62.01 & \textcolor[HTML]{0369A1}{+0.65} \\
\multirow{-6}{*}{\rotatebox[origin=c]{90}{\scriptsize\shortstack{\textbf{Qwen3.5-35B-}\\[-1.2pt]\textbf{A3B}}}} & \cellcolor[HTML]{DCEBFA}$\checkmark$ & \cellcolor[HTML]{DCEBFA}$\checkmark$ & \cellcolor[HTML]{DCEBFA}\textbf{Verified {\scriptsize\textcolor[HTML]{1E3A8A}{(\method)}}} & \cellcolor[HTML]{DCEBFA}73.03 & \cellcolor[HTML]{DCEBFA}\textbf{64.14} & \cellcolor[HTML]{DCEBFA}60.14 & \cellcolor[HTML]{DCEBFA}\textbf{86.84} & \cellcolor[HTML]{DCEBFA}\textbf{79.78} & \cellcolor[HTML]{DCEBFA}70.95 & \cellcolor[HTML]{DCEBFA}54.31 & \cellcolor[HTML]{DCEBFA}\textbf{19.61} & \cellcolor[HTML]{DCEBFA}51.14 & \cellcolor[HTML]{DCEBFA}\textbf{62.22} & \cellcolor[HTML]{DCEBFA}\textcolor[HTML]{1D56B5}{\textbf{+0.85}} \\
\bottomrule\end{tabular*}

\end{table*}

\paragraph{Joint distillation and selective masking.}
We further evaluate the Stage~2 training components in Table~\ref{tab:focused-decoupling}.
Without gradient masking on overlapping experts, sampling two budgets per update does not guarantee gains over single-budget KD.
Compared with single-budget KD, unprotected two-budget distillation (\textit{None}, Plain KD~\cite{kd}) raises the eight-budget mean from $52.84$ to $53.34$ on Qwen3-VL-30B-A3B-Thinking, but lowers it from $61.62$ to $61.36$ on Qwen3.5-35B-A3B.
Across all two-budget variants, we fix the initial weights, teacher responses, budget pairs, and $2N$ normalization to isolate Eq.~\eqref{eq:protected-gradient}.
Masking $M_{b'}$'s direct weight gradients on overlapping experts only on verified $M_b$ probes (\textit{Verified}) achieves the highest mean on both backbones.
It improves over \textit{None} by $0.16$ points on Qwen3-VL-30B-A3B-Thinking and $0.85$ on Qwen3.5-35B-A3B, and exceeds unconditional masking (\textit{All}) by $0.13$ and $0.28$ points.
On Qwen3.5-35B-A3B, \textit{Verified} outperforms \textit{None} at all eight budgets and lifts all seven compressed sub-models above single-budget KD.
At 32 experts, accuracy drops from $51.47$ to $50.62$ without masking and rises by $2.04$ points to $52.66$ with \textit{Verified} (Fig.~\ref{fig:mechanism-diagnostics}c).

To test whether prompt selection matters, we randomly permute the verification indicators within each update (\textit{Random}).
\textit{Verified} outperforms \textit{Random} by $0.26$ points on Qwen3-VL-30B-A3B-Thinking and $0.21$ on Qwen3.5-35B-A3B.
Although both rules mask the same number of prompts, they cover different fractions of teacher tokens because prompts verified by the smaller sub-model tend to have shorter teacher responses.
On Qwen3.5-35B-A3B, for example, both rules select $25.2\%$ of prompts, yet those prompts account for $15.3\%$ of teacher tokens under \textit{Verified} versus $25.6\%$ under \textit{Random} (Fig.~\ref{fig:mechanism-diagnostics}a).
Under the same verification rule across budgets, the pass rate on Qwen3.5-35B-A3B rises from $17.2\%$ at 16 experts to around $30\%$ at 96 and 128 experts (Fig.~\ref{fig:mechanism-diagnostics}b).

\endgroup
\begin{figure}[H]\centering
\includegraphics[width=\linewidth]{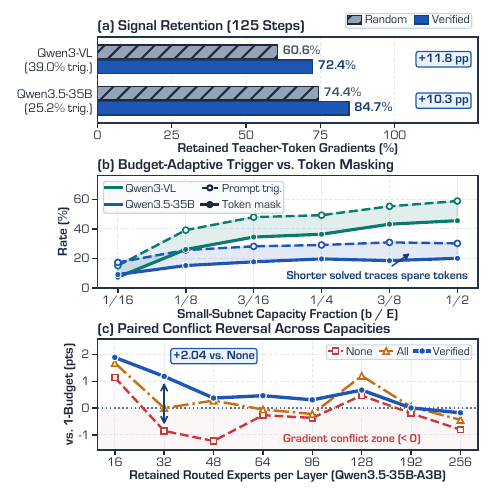}
\caption{\small \textbf{Masking statistics and per-capacity gains of verified selective masking.}
\textbf{(a)}~Retained teacher-token gradients on overlapping experts over 125 updates for \textit{Verified} \vs count-matched \textit{Random}.
\textbf{(b)}~Prompt trigger (dashed) and token-masking (solid) rates across budgets sampled as $M_b$ ($\ge\!10$ updates).
\textbf{(c)}~Per-budget accuracy differences of \textit{None}, \textit{All}, and \textit{Verified} relative to single-budget KD on Qwen3.5-35B-A3B.}\label{fig:mechanism-diagnostics}
\end{figure}

\Needspace{13\baselineskip}
\paragraph{Limitations and future work.}
Stage~2 relies on a deterministic verifier, so open-ended prompts fall back to standard joint distillation and probe generation adds training overhead.
Lightweight learned verifiers or cheaper proxy signals could extend selective masking to broader instruction data at lower cost.
In addition, every layer currently retains the same expert count at each budget. Allowing non-uniform per-layer budgets may further improve tight-budget accuracy.
Finally, \method\ targets BF16 expert weights and is orthogonal to quantization and KV-cache compression methods, and combining them can further reduce deployment memory.

\section{Conclusion}
We presented \method, a lightweight two-stage post-training framework that adapts one pretrained MoE checkpoint into a strictly nested family of intact-expert sub-models across memory budgets.
In Stage~1, recalibrated backward expert ordering removes intact experts without weight updates.
It combines a signed deletion margin, input recalibration at each budget transition, and an ending-position retention constraint to preserve reasoning closure.
In Stage~2, verifier-protected joint distillation trains two sampled sub-models per update on the same offline teacher responses.
When the smaller sub-model's probe passes verification, we mask only the larger sub-model's direct weight gradients on overlapping routed experts.
Across seven multimodal MoE backbones from the Qwen, GLM, and DeepSeek families (128 to 512 routed experts per layer) on nine benchmarks, \method\ achieves the highest eight-budget mean on five backbones before recovery.
After one recovery epoch, it exceeds width-sliced supernets by 10 to 36 points across all seven backbones and surpasses Sandwich KD on six.
At half capacity, the exported sub-models retain $93.0\%$ to $98.4\%$ of their frozen teachers' accuracy, and one shared checkpoint supports all eight memory budgets per backbone.

\label{endmainboundary}\par
\setlength{\parskip}{0pt plus 1pt}
{\small\bibliographystyle{ieeenat_fullname}\bibliography{references}}
\ifnum\withsupplement=1
\clearpage\onecolumn\appendix
\setcounter{table}{0}\renewcommand{\thetable}{S\arabic{table}}\renewcommand{\theHtable}{S\arabic{table}}
\setcounter{figure}{0}\renewcommand{\thefigure}{S\arabic{figure}}\renewcommand{\theHfigure}{S\arabic{figure}}
\setcounter{equation}{0}\renewcommand{\theequation}{S\arabic{equation}}\renewcommand{\theHequation}{S\arabic{equation}}
\section*{Appendix}
\label{supplementboundary}
\input{arxiv/supplement/supplement_guide}

\section{Implementation Details}
\label{app:offline}
This appendix details the two stages of \method\ (Sec.~\ref{sec:method}). We first describe the calibration positions used for expert ordering (Sec.~\ref{sec:nrslf}) and how we match resident weight memory across methods (Sec.~\ref{sec:nested-family}). We then give the training settings, budget sampling probabilities, verification rules, and implementation of Eq.~\eqref{eq:protected-gradient} (Sec.~\ref{sec:paired-distillation}). Finally, we compare training costs across masking rules, including the probe-free \textit{All} variant.

\subsection{Stage-1 Recalibrated Backward Expert Ordering}
\label{app:ordering-details}

\paragraph{Calibration position subsets.}
We use the same 300 multimodal traces at every budget transition for a given backbone. We sample positions at stride 4 to form $\mathcal C$ in Eq.~\eqref{eq:gram}.
Within $\mathcal C$, $\mathcal C_{\mathrm{resp}}$ covers the assistant's final reasoning and answer span from \tok{<think>} through \tok{<|im\_end|>}, excluding visual placeholders.
We select $\mathcal C_{\mathrm{end}}$ by checking whether the next token is \tok{</think>}, \tok{<|im\_end|>}, or \tok{<|endoftext|>}.
For each subset, the denominator of the retention in Eq.~\eqref{eq:output-retention} sums all entries of its Gram matrix. It includes interactions among routed experts and excludes any always-active shared experts.

\paragraph{Recalibration and export routing.}
For eight budgets, we make seven passes over the calibration set, one per transition (Sec.~\ref{sec:nrslf}).
Each pass collects inputs for all MoE layers. On these inputs, the parent router selects $k$ of the $E$ experts for each position.
For routed outputs of dimension $d$, computing the corresponding Gram block takes $O(k^2d)$ operations per position. Each accumulated matrix has $E\times E$ entries.
At each recalibration, we recompute the contributions of earlier deletions on the new inputs. We finish the order below $b_J$ using the last cached matrices.
During Stage~2 and inference, $M_b$ selects and weights experts within $S_\ell(b)$ using the backbone's native routing rule (Eq.~\eqref{eq:subnet-routing}).
For example, GLM-5.3-Flash scores experts with a sigmoid, while DeepSeek-V4.1-Flash takes the square root of the softplus score. Both routers add a bias for selection and use the original scores of the selected experts to compute their weights.

\subsection{Resident Weight Memory}
\label{app:resident-weight-memory}
To clarify how the memory budgets in the main paper are computed and how width-sliced baselines are aligned to the same tiers, all reported GiB values measure resident BF16 model weights (excluding runtime KV cache, activation buffers, and auxiliary multi-token-prediction tensors). Because \method\ keeps the active expert count $k$, hidden dimension $d_{\mathrm{model}}$, and per-expert intermediate width $d_{\mathrm{ff}}$ invariant while slicing only prefix routed-expert tensors and router rows (Sec.~\ref{sec:nested-family}), exported memory scales linearly with the retained expert budget $b$. For example, on Qwen3.5-35B-A3B ($E=256$ routed experts in total), the resident BF16 weight footprint follows
\begin{equation}
 \mathrm{Mem}(b) \approx 5.35 + 0.2345\,b \quad\text{GiB},
\end{equation}
where the constant term covers shared backbone weights (vision encoders, embeddings, sequence-mixing blocks, and shared experts) and the linear term covers retained routed experts and router rows. Evaluating $b\in\{16,32,48,64,96,128,192,256\}$ yields $9.1, 12.9, 16.6, 20.4, 27.9, 35.4, 50.4,$ and $65.4\,\mathrm{GiB}$, so the 128-expert export uses $54.1\%$ of the full model's weight memory ($45.9\%$ reduction). Width-sliced baselines (Star Elastic and MoSE) are aligned to the same eight BF16 weight budgets per backbone under this accounting.

\subsection{Stage-2 Training Setup}

\paragraph{Targets and optimization setup.}
For each of the two backbones in Table~\ref{tab:focused-decoupling}, we use the same teacher responses and training schedule across all four masking rules. The frozen teacher $T_0$ generates $y_q^T$ once per prompt. Both sub-models use the same distributions $p_0(\cdot\mid c^T_{q,t})$ on the teacher prefixes $c^T_{q,t}=(x_q,y^T_{q,<t})$.
We use forward KL at unit temperature with equal weights and denominator $2N$, without a cross-entropy or reinforcement learning term.
Each run uses 125 updates with a global batch size of 128 (seed 42), giving 16,000 prompt visits over 15,965 distinct prompts (Sec.~\ref{app:d16-curation}).
We freeze the vision encoders and use AdamW with FP32 master weights, $(\beta_1,\beta_2)=(0.9,0.999)$, $\epsilon=10^{-8}$, weight decay $0.1$, and global gradient clipping at $1.0$. The learning rate rises linearly to $2\times10^{-5}$ over the first $10\%$ of training and follows a cosine schedule to $4\times10^{-6}$.

\Needspace{6\baselineskip}
\paragraph{Role sampling and asymmetric exposure.}
In two-budget training, we sample two distinct budgets uniformly from the $J+1$ tiers $b_0=E>b_1>\cdots>b_J$ and assign the smaller budget to $M_b$ (Sec.~\ref{sec:paired-distillation}).
Each tier appears with probability $\Pr(b=b_j)+\Pr(b'=b_j)=2/(J+1)$. Its role depends on how many other budgets are larger or smaller. For $j\in\{0,\ldots,J\}$, the probabilities are
\begin{equation}
 \Pr(b=b_j)=\frac{2j}{J(J+1)},\qquad
 \Pr(b'=b_j)=\frac{2(J-j)}{J(J+1)}.
\end{equation}
For instance, $b_J$ always takes the smaller role when sampled, whereas $b_0$ always takes the larger role. Intermediate budgets can take either role.
When $v_q=1$, Eq.~\eqref{eq:protected-gradient} blocks the contribution from $M_{b'}$ to the overlapping expert weights for that prompt. The contribution from $M_b$ remains intact. Both sub-models can still update these weights on unverified prompts and contribute to the router and other trainable parameters (Table~\ref{tab:recovery-step}).

\paragraph{Probe rollout and verifier specification.}
Under \textit{Verified}, $M_b$ generates one probe response $y_q^S\sim M_b(\cdot\mid x_q)$ per prompt without gradient tracking.
We sample all 128 responses at temperature $1.0$ and top-$p$ $1.0$, without top-$k$ truncation.
The generation limit is 16,384 tokens for standard recovery and 32,768 for the early diagnostics in Appendix~\ref{app:closure-diagnostics}. Following Sec.~\ref{sec:paired-distillation}, the deterministic verifier sets $v_q=1$ only when $y_q^S$ ends with normal EOS, contains a single \tok{</think>} delimiter with a non-empty final answer, and matches the normalized dataset reference exactly. Among the 15,965 training prompts, 89.2\% have verifiable multiple-choice or numerical references. Multiple-choice labels (A--D) are verified only when the prompt provides explicit options containing the reference, and numerical answers require exact match after format normalization. Prompts with missing references, ambiguous formatting, or open-ended targets abstain ($v_q=0$) and receive standard joint distillation.

\begin{table}[!htbp]
\centering
\caption{\small \textbf{Step-by-step procedure for one Stage-2 verifier-protected joint distillation update.} Each update samples two budgets $b<b'$ from the shared weights $\theta$ and trains $M_b$ and $M_{b'}$ on the same offline teacher responses. The independent probe $y_q^S$ from $M_b$ sets only the binary mask indicator $v_q\in\{0,1\}$ and does not enter the KL loss.}\label{tab:recovery-step}
\begingroup
\footnotesize
\setlength{\aboverulesep}{0pt}
\setlength{\belowrulesep}{0pt}
\renewcommand{\arraystretch}{1.22}
\arrayrulecolor{SuppPrimary}
\begin{tabular}{@{\hspace{6pt}}>{\raggedleft\arraybackslash}p{1.4em}@{\hspace{7pt}}p{\dimexpr\linewidth-19pt-1.4em\relax}@{\hspace{6pt}}}
\toprule[1.2pt]
\rowcolor{SuppPill}
\multicolumn{2}{@{\hspace{6pt}}p{\dimexpr\linewidth-12pt\relax}@{\hspace{6pt}}}{\rule{0pt}{11pt}\textbf{\sffamily\color{SuppPrimary} Stage-2 Verifier-Protected Joint Distillation}\hfill{\scriptsize\sffamily\color{SuppMuted} One optimizer step (Eqs.~\eqref{eq:paired-loss}, \eqref{eq:protected-gradient}, and~\eqref{eq:stop-gradient-implementation})}\rule[-4.5pt]{0pt}{0pt}}\\
\arrayrulecolor{SuppRule}\midrule[0.45pt]
\rowcolor{SuppTint}
\multicolumn{2}{@{\hspace{6pt}}p{\dimexpr\linewidth-12pt\relax}@{\hspace{6pt}}}{\rule{0pt}{10pt}\textbf{Inputs:} prompt batch $\{x_q\}$, frozen teacher $T_0$ with pre-generated $\{y_q^T\}$, fixed orders $\{\pi_\ell\}$, budgets $\mathcal{B}=\{b_0,\ldots,b_J\}$, weights $\theta$.\rule[-4pt]{0pt}{0pt}}\\
\midrule[0.5pt]
\rule{0pt}{10pt}\textcolor{SuppMuted}{\scriptsize 1:} & \textbf{Sample budgets:} draw two distinct tiers uniformly from $\mathcal{B}$ and order $b < b'$. \\[2pt]
\textcolor{SuppMuted}{\scriptsize 2:} & \textbf{Independent probe:} sample $y_q^S \sim M_b(\cdot \mid x_q)$ without gradients for each $x_q$. \\[2pt]
\textcolor{SuppMuted}{\scriptsize 3:} & \textbf{Verification gate:} verify $y_q^S$ against ground-truth reference to set $v_q \in \{0,1\}$. \\[3pt]
\midrule[0.35pt]
\rule{0pt}{10pt}\textcolor{SuppMuted}{\scriptsize 4:} & \textbf{Shared teacher pass:} compute the teacher distributions $p_0(\cdot \mid c_{q,t}^T)$ on $c_{q,t}^T=(x_q,y_{q,<t}^T)$. \\[2pt]
\textcolor{SuppMuted}{\scriptsize 5:} & \textbf{Smaller sub-model pass ($M_b$):} compute $\mathcal L_b$ (Eq.~\eqref{eq:paired-loss}) and accumulate the per-prompt gradient sums $g_q^{(b)}$. \\[2pt]
\textcolor{SuppMuted}{\scriptsize 6:} & \textbf{Larger sub-model pass ($M_{b'}$):} compute $\mathcal L_{b'}$ and, during backpropagation, scale $g_q^{(b')}$ by $1-v_q$ only for $W\in\mathcal W_b$ (Eq.~\eqref{eq:stop-gradient-implementation}). \\[3pt]
\midrule[0.35pt]
\rule{0pt}{10pt}\textcolor{SuppMuted}{\scriptsize 7:} & \textbf{Optimizer step:} scale accumulated gradients by $1/(2N)$ (Eq.~\eqref{eq:protected-gradient}), clip global norm at $1.0$, and apply one AdamW update to $\theta$. \\[3.5pt]
\arrayrulecolor{SuppPrimary}\bottomrule[1.0pt]
\end{tabular}
\arrayrulecolor{black}
\endgroup
\end{table}

\subsection{Masking Expert Weight Gradients}
\label{app:gradient-masking}
We implement Eq.~\eqref{eq:protected-gradient} without storing separate full-model gradients for the two budgets, as gradient surgery methods may require~\cite{pcgrad,nasvit}.
For a prompt $x_q$ and an expert weight block $W\in\mathcal W_b$, the gradient from $M_{b'}$ is the same as if we had used
\begin{equation}
 \overline W_q=\operatorname{sg}(W)+(1-v_q)\,[W-\operatorname{sg}(W)],
 \label{eq:stop-gradient-implementation}
\end{equation}
where $\operatorname{sg}$ denotes stop-gradient. For either value of $v_q$, the forward pass uses $\overline W_q=W$. Differentiating Eq.~\eqref{eq:stop-gradient-implementation} with respect to $W$ multiplies the direct weight gradient by $1-v_q$.

In practice, all prompts use the same weights. We dispatch each prompt's verification flag with its tokens during the forward pass of $M_{b'}$.
For each overlapping expert, we record which rows come from verified prompts.
For a projection $Y=XW^\top$, let $X$ contain the input rows and let $H$ be the incoming gradient with respect to $Y$.
We form $\widehat H$ by zeroing the marked rows of $H$ and compute the weight gradient as $\widehat H^\top X$.
We use the original $H$ to compute the input gradient $HW$.
Thus, even when two prompts in the same batch use the same expert, we can mask one prompt's direct contribution to $W$ and retain the other's.
The mask leaves all gradient contributions from $M_b$ intact. It also preserves the gradients from $M_{b'}$ for routers, shared dense layers, and experts in $S_\ell(b')\setminus S_\ell(b)$.

\clearpage
\subsection{Training Compute Cost}
\label{app:training-cost}
One Stage~2 run trains all eight budgets of a model family (Table~\ref{tab:offline-cost}).
On both Qwen3-VL-30B and Qwen3.5-35B, generating probes accounts for slightly more than half of the training time under \textit{Verified}. The total cost is about $2.2\times$ that of \textit{None}.
The probe-free \textit{All} variant costs $0.42\text{--}0.46\times$ as much as \textit{Verified}, close to the cost of \textit{None}.
On Qwen3.5-35B-A3B, \textit{All} outperforms \textit{None} at all eight budgets and retains $67.4\%$ of the mean gain of \textit{Verified} over \textit{None}.
We use \textit{Verified} by default because it allows both sub-models to update the overlapping experts on unverified prompts. At 32 experts on Qwen3.5-35B-A3B, \textit{Verified} exceeds \textit{All} by $1.18$ points before rounding (Table~\ref{tab:supp-gate-telemetry}).

\begin{table}[!htbp]\centering
\caption{\small \textbf{Eight-capacity accuracy and single-family training compute across Stage-2 masking rules.} \textit{Mean} averages nine benchmarks across all eight memory budgets, and $\Delta$ is the unrounded gain over \textit{None} (Plain KD, \textit{Ref.}). GPU-hours sum training time across devices for one 125-update run per family, and \textit{Rel.\ Work} normalizes cost by \textit{Verified} (\method). Both compute metrics exclude offline teacher generation, initialization, export, and evaluation. Best results per backbone are \textbf{bolded}.}\label{tab:offline-cost}
\footnotesize\setlength{\tabcolsep}{9.5pt}\renewcommand{\arraystretch}{1.12}
\begin{tabular}{ccclcccc}\toprule
\raisebox{4.2pt}{\textbf{Model}} & \textbf{\shortstack{Grad.\\Mask}} & \textbf{\shortstack{Probe\\Rollout}} & \raisebox{4.2pt}{\textbf{Masking Rule}} & \raisebox{4.2pt}{\textbf{Mean} $\uparrow$} & \raisebox{4.2pt}{\textbf{$\Delta$}} & \raisebox{4.2pt}{\textbf{GPU-hours} $\downarrow$} & \raisebox{4.2pt}{\textbf{Rel.\ Work} $\downarrow$} \\
\midrule
 & \textcolor[HTML]{94A3B8}{$\times$} & \textcolor[HTML]{94A3B8}{$\times$} & None {\scriptsize\textcolor[HTML]{64748B}{(Plain KD)}} & 53.34 & \textcolor[HTML]{64748B}{\scriptsize Ref.} & 204.8 & $0.45\times$ \\
\multicolumn{1}{c}{} & \multicolumn{7}{@{}l@{}}{\rule[-1.6pt]{0pt}{6.6pt}\kern\cmidrulekern\leaders\hbox to 5.0pt{\hss\textcolor[HTML]{334155}{\rule[1.9pt]{3.0pt}{0.75pt}}\hss}\hskip 0pt plus 1filll\kern\cmidrulekern} \\
 & $\checkmark$ & \textcolor[HTML]{94A3B8}{$\times$} & All {\scriptsize\textcolor[HTML]{64748B}{(unconditional)}} & 53.37 & \textcolor[HTML]{0369A1}{+0.03} & \textbf{192.8} & \textbf{0.42$\times$} \\
 & $\checkmark$ & $\checkmark$ & Random {\scriptsize\textcolor[HTML]{64748B}{(count-matched)}} & 53.24 & \textcolor[HTML]{C93B3B}{-0.10} & 451.9 & $0.99\times$ \\
\multirow{-5}{*}[2.5pt]{\rotatebox[origin=c]{90}{\fontsize{5.8pt}{6.6pt}\selectfont\shortstack{\textbf{Qwen3-VL-30B-}\\[-0.8pt]\textbf{A3B-Thinking}}}} & \cellcolor[HTML]{DCEBFA}$\checkmark$ & \cellcolor[HTML]{DCEBFA}$\checkmark$ & \cellcolor[HTML]{DCEBFA}\textbf{Verified {\scriptsize\textcolor[HTML]{1E3A8A}{(\method)}}} & \cellcolor[HTML]{DCEBFA}\textbf{53.50} & \cellcolor[HTML]{DCEBFA}\textcolor[HTML]{1D56B5}{\textbf{+0.16}} & \cellcolor[HTML]{DCEBFA}457.4 & \cellcolor[HTML]{DCEBFA}$1.00\times$ \\
\specialrule{0.95pt}{3pt}{1.3pt}\specialrule{0.35pt}{0pt}{3pt}
 & \textcolor[HTML]{94A3B8}{$\times$} & \textcolor[HTML]{94A3B8}{$\times$} & None {\scriptsize\textcolor[HTML]{64748B}{(Plain KD)}} & 61.36 & \textcolor[HTML]{64748B}{\scriptsize Ref.} & \textbf{339.9} & \textbf{0.45$\times$} \\
\multicolumn{1}{c}{} & \multicolumn{7}{@{}l@{}}{\rule[-1.6pt]{0pt}{6.6pt}\kern\cmidrulekern\leaders\hbox to 5.0pt{\hss\textcolor[HTML]{334155}{\rule[1.9pt]{3.0pt}{0.75pt}}\hss}\hskip 0pt plus 1filll\kern\cmidrulekern} \\
 & $\checkmark$ & \textcolor[HTML]{94A3B8}{$\times$} & All {\scriptsize\textcolor[HTML]{64748B}{(unconditional)}} & 61.94 & \textcolor[HTML]{0369A1}{+0.58} & 342.2 & $0.46\times$ \\
 & $\checkmark$ & $\checkmark$ & Random {\scriptsize\textcolor[HTML]{64748B}{(count-matched)}} & 62.01 & \textcolor[HTML]{0369A1}{+0.65} & 754.2 & $1.00\times$ \\
\multirow{-5}{*}[2.0pt]{\rotatebox[origin=c]{90}{\fontsize{5.8pt}{6.6pt}\selectfont\shortstack{\textbf{Qwen3.5-35B-}\\[-0.8pt]\textbf{A3B}}}} & \cellcolor[HTML]{DCEBFA}$\checkmark$ & \cellcolor[HTML]{DCEBFA}$\checkmark$ & \cellcolor[HTML]{DCEBFA}\textbf{Verified {\scriptsize\textcolor[HTML]{1E3A8A}{(\method)}}} & \cellcolor[HTML]{DCEBFA}\textbf{62.22} & \cellcolor[HTML]{DCEBFA}\textcolor[HTML]{1D56B5}{\textbf{+0.85}} & \cellcolor[HTML]{DCEBFA}752.0 & \cellcolor[HTML]{DCEBFA}$1.00\times$ \\
\bottomrule\end{tabular}
\end{table}

\FloatBarrier
\section{Experimental Setup and Baselines}
\label{app:training-data}
This appendix provides the details of the training corpus, evaluation protocol, and Stage-2 recovery baselines used in our experiments. Stage-2 recovery runs for a single epoch of only 125 updates over a curated set of 15,965 prompts. We first describe how this 15,965-prompt training set is constructed, decontaminated, and paired with each backbone's own teacher responses (Sec.~\ref{app:d16-curation}). We then present the nine-benchmark evaluation suite and fixed scoring rules applied to all models and baselines (Sec.~\ref{app:eval}), followed by the implementation details of all Stage-2 recovery baselines (Sec.~\ref{app:baseline-protocols}).

\subsection{Curated Training Corpus}
\label{app:d16-curation}

\paragraph{Corpus construction and filtering.}
Starting from five public multimodal reasoning pools totaling 491,876 candidate records (including 209,101 from Vision-SR1-47K~\cite{visionsr1data}, ViRL39K~\cite{virl39k}, and MMFineReason-123K~\cite{mmfinereason}), we construct a clean 15,965-prompt set through four steps. First, image and text deduplication collapses 139,188 duplicate edges into 353,274 unique question clusters. Second, benchmark decontamination removes 17,744 evaluation-linked clusters, excludes 234,530 records without domain labels, and removes 12,730 in-domain near-duplicates to retain 88,270 clean domain-annotated candidates. Third, format filtering retains only candidates with valid image decoding, normal EOS termination, and a single \tok{</think>} delimiter on Qwen3-VL-30B-A3B-Thinking, without filtering by answer correctness. Fourth, domain-stratified sampling across eight reasoning domains selects the final 15,965 prompts from Vision-SR1-47K, ViRL39K, and MMFineReason-123K (Table~\ref{tab:recovery-sources}). A post-construction check confirms that the resulting training set has no question overlap with our evaluation benchmarks.

\paragraph{Cross-backbone transfer.}
Although format filtering is performed once using Qwen3-VL-30B-A3B-Thinking, Stage-2 recovery does not involve cross-model distillation. Instead, each backbone independently generates its own frozen-teacher responses $y_q^T$ on the 15,965 prompts without answer-correctness resampling. While format filtering enforces 100\% normal EOS termination on Qwen3-VL-30B-A3B-Thinking, native frozen teachers on the remaining six backbones still achieve 99.24\% to 99.94\% normal EOS termination (lowest on DeepSeek-V4.1-Flash and highest on Qwen3.8-Flash-Next). Furthermore, Qwen3.5-35B-A3B obtains a larger 125-step recovery gain ($+15.34$ points across eight capacities) than Qwen3-VL-30B-A3B-Thinking ($+12.01$ points). These results confirm that one prompt set transfers reliably across model families without per-backbone re-curation.

\begin{table}[!htbp]\centering
\caption{\small \textbf{Source and Domain Composition of the 15,965-Prompt Training Set.} Breakdown of the curated single-epoch training set by upstream source dataset and reasoning domain annotation. Both partitions sum to the same 15,965 prompts.}\label{tab:recovery-sources}\label{tab:recovery-domains}
\footnotesize\setlength{\tabcolsep}{6pt}\renewcommand{\arraystretch}{1.08}
\begin{tabular}{@{}p{0.20\linewidth}p{\dimexpr0.52\linewidth-36pt\relax}>{\raggedleft\arraybackslash}p{0.14\linewidth}>{\raggedleft\arraybackslash}p{0.14\linewidth}@{}}
\toprule
\textbf{Partition} & \textbf{Category} & \textbf{Prompts} & \textbf{Share (\%)} \\
\midrule
\multirow{3}{*}{\textbf{Source pool}}
  & Vision-SR1-47K~\cite{visionsr1data} & 9,237 & 57.86 \\
  & ViRL39K~\cite{virl39k} & 5,586 & 34.99 \\
  & MMFineReason-123K~\cite{mmfinereason} & 1,142 & 7.15 \\
\midrule
\multirow{8}{*}{\textbf{Reasoning domain}}
  & Non-geometric mathematics & 4,034 & 25.27 \\
  & Geometry & 3,247 & 20.34 \\
  & Tables and charts & 2,929 & 18.35 \\
  & Science & 1,969 & 12.33 \\
  & Spatial reasoning & 1,649 & 10.33 \\
  & General VQA & 1,173 & 7.35 \\
  & STEM & 751 & 4.70 \\
  & Social science & 213 & 1.33 \\
\multicolumn{4}{@{}l@{}}{\rule[-1.6pt]{0pt}{6.6pt}\kern\cmidrulekern\leaders\hbox to 5.0pt{\hss\textcolor[HTML]{334155}{\rule[1.9pt]{3.0pt}{0.75pt}}\hss}\hskip 0pt plus 1filll\kern\cmidrulekern} \\
\rowcolor[HTML]{EEF4FC}\textbf{Total} & \textbf{Curated single-epoch training set} & \textbf{15,965} & \textbf{100.00} \\
\bottomrule
\end{tabular}
\end{table}

\clearpage
\subsection{Evaluation Protocol}
\label{app:eval}
All exported models and baselines are evaluated on the complete official splits of nine public benchmarks, including seven multimodal benchmarks and two text-only science benchmarks~\cite{mmstar,mathvision,mmmu,mmbench,mathvista,chartx,omnispatial,frontierscience,gpqa}. Together, these nine official splits total 12,034 evaluation samples per capacity without subsampling (Fig.~\ref{fig:supp-eval-suite} and Table~\ref{tab:eval-suite}). Each benchmark uses its official evaluation metric, and incomplete, empty, or failed outputs receive a score of zero without retry so that the denominator remains fixed. Reported \textit{Mean} scores average the nine benchmarks equally ($1/9$), and family averages weight all eight exported capacities equally.

\begin{figure}[!htbp]
\centering
\includegraphics[width=0.94\linewidth]{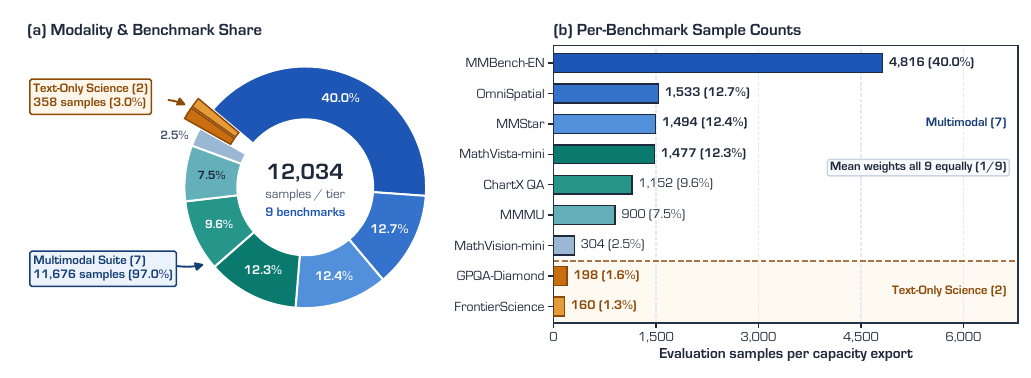}
\caption{\small \textbf{Benchmark Composition and Sample Counts of the Nine-Benchmark Evaluation Suite.} \textbf{(a)}~Distribution of the 12,034 per-capacity evaluation samples across seven multimodal benchmarks (11,676 samples, $97.0\%$) and two text-only science benchmarks (358 samples, $3.0\%$). \textbf{(b)}~Per-benchmark sample counts and shares across official evaluation splits (detailed in Table~\ref{tab:eval-suite}); reported \textit{Mean} scores weight all nine benchmarks equally ($1/9$ each).}\label{fig:supp-eval-suite}
\end{figure}

\begin{table}[!htbp]\centering
\caption{\small \textbf{Evaluation Protocol and Per-Benchmark Breakdown of the Nine-Benchmark Suite.} Each exported capacity checkpoint is evaluated on the complete official splits of all nine public benchmarks (12,034 samples in total) under their official metrics without retry.}\label{tab:eval-suite}
\scriptsize\setlength{\tabcolsep}{4.5pt}\renewcommand{\arraystretch}{1.08}
\begin{tabular}{@{}p{0.105\linewidth}p{0.175\linewidth}p{0.130\linewidth}p{\dimexpr0.375\linewidth-54pt\relax}>{\raggedleft\arraybackslash}p{0.075\linewidth}>{\raggedleft\arraybackslash}p{0.080\linewidth}>{\raggedleft\arraybackslash}p{0.060\linewidth}@{}}
\toprule
\textbf{Modality} & \textbf{Benchmark} & \textbf{Evaluation Split} & \textbf{Focus} & \textbf{Samples} & \textbf{Share (\%)} & \textbf{Weight} \\
\midrule
\multirow{7}{*}{\textbf{Multimodal}}
  & MMBench-EN~\cite{mmbench} & EN split & General perception \& reasoning & 4,816 & 40.02 & $1/9$ \\
  & OmniSpatial~\cite{omnispatial} & Full & Spatial reasoning & 1,533 & 12.74 & $1/9$ \\
  & MMStar~\cite{mmstar} & Full & Vision-indispensable reasoning & 1,494 & 12.41 & $1/9$ \\
  & MathVista-mini~\cite{mathvista} & mini (weighted) & Visual mathematical reasoning & 1,477 & 12.27 & $1/9$ \\
  & ChartX QA~\cite{chartx} & Full & Chart understanding \& QA & 1,152 & 9.57 & $1/9$ \\
  & MMMU~\cite{mmmu} & Full & College-level knowledge & 900 & 7.48 & $1/9$ \\
  & MathVision-mini~\cite{mathvision} & mini & Competition visual math & 304 & 2.53 & $1/9$ \\
\midrule
\multirow{2}{*}{\textbf{Text-only}}
  & GPQA-Diamond~\cite{gpqa} & Diamond & Graduate science reasoning & 198 & 1.65 & $1/9$ \\
  & FrontierScience~\cite{frontierscience} & gold & Research-level science & 160 & 1.33 & $1/9$ \\
\multicolumn{7}{@{}l@{}}{\rule[-1.6pt]{0pt}{6.6pt}\kern\cmidrulekern\leaders\hbox to 5.0pt{\hss\textcolor[HTML]{334155}{\rule[1.9pt]{3.0pt}{0.75pt}}\hss}\hskip 0pt plus 1filll\kern\cmidrulekern} \\
\rowcolor[HTML]{EEF4FC}\textbf{Total} & \textbf{Nine-benchmark suite} & \textbf{Fixed splits} & \textbf{Official per-benchmark metrics} & \textbf{12,034} & \textbf{100.00} & \textbf{1} \\
\bottomrule
\end{tabular}
\end{table}

\clearpage
\subsection{Baseline Implementations}
\label{app:baseline-protocols}
All recovery baselines use the same 15,965 prompts and 125 updates. We evaluate them at the same eight target budgets for resident BF16 weights.
\begin{itemize}\setlength\itemsep{2.5pt}
\item \textbf{Plain KD~\cite{kd}:} Initializes from our Stage-1 intact-expert nested pool and trains both sampled subnets $M_b$ and $M_{b'}$ ($b<b'$) using unit-temperature offline forward KL on shared frozen-teacher prefixes with selective masking disabled ($v_q\equiv 0$, \textit{None}).
\item \textbf{Sandwich KD~\cite{usnet}:} Initializes from our Stage-1 intact-expert nested pool and follows US-Net's in-place distillation scheme per batch. Specifically, the full model minimizes token cross-entropy against offline teacher responses, while the smallest subnet and two sampled intermediate subnets minimize KL divergence against the detached logits of the full model.
\item \textbf{Star Elastic~\cite{starelastic}:} Reproduces the Appendix~A homogeneous-width recipe of~\cite{starelastic} and the public Flextron budget-loss implementation~\cite{flextron} on our multimodal MoE backbones. Keeping depth, attention heads, and expert counts fixed, it ranks embedding and expert FFN channels by activation norms and learns a Gumbel-softmax budget router for the eight target BF16 budgets. Training optimizes frozen-teacher full-vocabulary KL with the relative budget penalty under its two-stage curriculum, followed by deterministic argmax channel slicing.
\item \textbf{MoSE~\cite{mose}:} Reproduces the published formulation and official open-source codebase of~\cite{mose} on our gated MoE expert layers. Retaining all routed experts and the full embedding dimension, it jointly trains full width ($w=1.0$) and a uniformly sampled expert FFN prefix width using offline-teacher cross-entropy plus load-balancing and z-loss terms. For resident BF16 memory budgets down to $1/16$, we use MoSE's uniform-width mode, extend widths from $[0.25, 1.00]$ to $0.0625$, and adapt the recovery peak learning rate to $2\times 10^{-5}$.
\end{itemize}

\FloatBarrier
\section{Mechanistic Analysis and Diagnostics}
\label{app:dynamics-cases}
This appendix analyzes the mechanisms of both stages in \method, following the Stage~1 to Stage~2 order in Sec.~\ref{sec:method} and Sec.~\ref{sec:ablations}.
For Stage~1, Sec.~\ref{app:stage1-ablation} evaluates all combinations of the three ordering components before recovery, and Sec.~\ref{app:closure-diagnostics} analyzes how the ending-position retention constraint preserves local boundary transitions and prevents repetition loops during frozen decoding and early Stage-2 probing.
For Stage~2, Sec.~\ref{app:baseline-closure} analyzes answer completion across recovery baselines to separate width-slicing degradation from distillation objectives, and Sec.~\ref{app:gate-telemetry} examines how verifier-protected selective masking adapts to sub-model competence while updating overlapping experts on unverified prompts.

\subsection{Stage-1 Complete Component Ablation}
\label{app:stage1-ablation}
To examine the contribution of each Stage-1 component, Table~\ref{tab:ordering-factorial} evaluates all eight combinations of the signed deletion margin, ending-position retention constraint, and input recalibration on frozen Qwen3.5-35B-A3B, expanding the frozen ablation in Table~\ref{tab:focused-ordering}. The three components work best in combination rather than in isolation. Enabling any single component alone scores slightly below the unconstrained diagonal baseline (\textit{no components}, $46.01$ to $46.38$ \vs $46.41$), because diagonal surrogates ignore signed cross-expert cancellation while ending constraints evaluated without input recalibration rely on drifted parent activations. Likewise, omitting any single component from the full design lowers the eight-capacity mean by $0.52$ to $0.71$ points ($46.17$ to $46.36$). Combining all three components resolves both limitations, achieving the highest eight-capacity frozen mean ($46.88$) and leading five of the nine benchmarks before Stage-2 recovery.

\begin{table}[H]\centering
\caption{\small \textbf{Complete component ablation of Stage-1 expert ordering on frozen Qwen3.5-35B-A3B.} Rows evaluate all eight combinations of the signed deletion margin (\textit{Signed Gram}), ending-position retention constraint (\textit{Ending Constr.}), and input recalibration (\textit{Input Recalib.}). Entries report eight-budget means across $16$ to $256$ experts on nine benchmarks; $\Delta$ is the unrounded \textit{Mean} difference from \method\ (\textit{Ref.}). Best column values are \textbf{bolded}.}\label{tab:ordering-factorial}
\footnotesize\setlength{\tabcolsep}{1.75pt}\renewcommand{\arraystretch}{1.08}
\begin{tabular}{@{}cccl*{10}{c}c@{}}\toprule
\textbf{\shortstack{Signed\\Gram}} & \textbf{\shortstack{Ending\\Constr.}} & \textbf{\shortstack{Input\\Recalib.}} & \raisebox{4.2pt}{\textbf{Variant}} & \raisebox{4.2pt}{\textbf{MMStar}} & \textbf{\shortstack{MathVision\\mini}} & \raisebox{4.2pt}{\textbf{MMMU}} & \textbf{\shortstack{MMBench\\EN}} & \textbf{\shortstack{MathVista\\mini}} & \textbf{\shortstack{ChartX\\QA}} & \textbf{\shortstack{Omni\\Spatial}} & \textbf{\shortstack{Frontier\\Sci.}} & \textbf{\shortstack{GPQA\\Diamond}} & \raisebox{4.2pt}{\textbf{Mean}} & \raisebox{4.2pt}{\textbf{$\Delta$}} \\
\midrule
\textcolor[HTML]{94A3B8}{$\times$} & \textcolor[HTML]{94A3B8}{$\times$} & \textcolor[HTML]{94A3B8}{$\times$} & no components & 54.29 & 47.94 & 43.00 & \textbf{62.69} & 63.47 & 56.53 & \textbf{40.74} & 13.52 & 35.54 & 46.41 & \textcolor[HTML]{C93B3B}{$-0.47$} \\
\textcolor[HTML]{94A3B8}{$\times$} & \textcolor[HTML]{94A3B8}{$\times$} & $\checkmark$ & recalib. only & 53.44 & 48.73 & 42.62 & 61.90 & 63.06 & 55.45 & 40.41 & 14.84 & 35.61 & 46.23 & \textcolor[HTML]{C93B3B}{$-0.65$} \\
\textcolor[HTML]{94A3B8}{$\times$} & $\checkmark$ & \textcolor[HTML]{94A3B8}{$\times$} & ending only & 53.59 & 47.90 & 41.99 & 61.43 & 61.99 & 57.11 & 39.72 & 15.00 & 35.42 & 46.01 & \textcolor[HTML]{C93B3B}{$-0.86$} \\
\textcolor[HTML]{94A3B8}{$\times$} & $\checkmark$ & $\checkmark$ & w/o Gram & 53.71 & 47.94 & 42.47 & 61.99 & 63.26 & 56.88 & 39.46 & \textbf{15.39} & 36.11 & 46.36 & \textcolor[HTML]{C93B3B}{$-0.52$} \\
$\checkmark$ & \textcolor[HTML]{94A3B8}{$\times$} & \textcolor[HTML]{94A3B8}{$\times$} & Gram only & 54.38 & \textbf{50.04} & 42.31 & 62.03 & 63.11 & 56.79 & 39.83 & 14.30 & 34.66 & 46.38 & \textcolor[HTML]{C93B3B}{$-0.50$} \\
$\checkmark$ & \textcolor[HTML]{94A3B8}{$\times$} & $\checkmark$ & w/o ending & 54.27 & 49.22 & 42.81 & 61.70 & 63.71 & 56.28 & 40.25 & 13.75 & 34.53 & 46.28 & \textcolor[HTML]{C93B3B}{$-0.60$} \\
$\checkmark$ & $\checkmark$ & \textcolor[HTML]{94A3B8}{$\times$} & w/o recalib. & 54.10 & 48.52 & 41.85 & 61.71 & 62.71 & 57.14 & 40.18 & 14.77 & 34.53 & 46.17 & \textcolor[HTML]{C93B3B}{$-0.71$} \\
\rowcolor[HTML]{EEF4FC}$\checkmark$ & $\checkmark$ & $\checkmark$ & \textbf{\method} & \textbf{54.42} & 49.22 & \textbf{43.01} & 62.58 & \textbf{64.81} & \textbf{57.40} & 40.64 & 13.67 & \textbf{36.17} & \textbf{46.88} & \textcolor[HTML]{1D56B5}{\scriptsize\textbf{Ref.}} \\
\bottomrule\end{tabular}
\end{table}

\Needspace{6\baselineskip}
\subsection{Ending-Constraint Diagnostics}
\label{app:closure-diagnostics}

Stage-1 ending constraints (Eq.~\eqref{eq:closure-rule}) preserve reasoning-to-answer boundary transitions under tight expert budgets so compressed sub-models produce complete, verifiable outputs at initialization and during early Stage-2 recovery. To isolate this mechanism, we compare sparse $256$-expert Qwen3.5-35B-A3B orderings constructed with and without the constraint across all eight capacities ($16$ to $256$ experts per layer) while holding all other Stage-1 and Stage-2 settings fixed. For local token diagnostics, both frozen orderings and the full $256$-expert teacher are scored on identical prefixes from $38$ held-out multimodal reference sequences disjoint from the Stage-1 calibration set over a token-offset window $[-8,+8]$ centered at \tok{</think>} (offset~$0$). Error bars and shaded bands in Fig.~\ref{fig:closure-controls} report paired $95\%$ sequence bootstrap confidence intervals ($5,000$ resamples).

\paragraph{Boundary fidelity and locality controls.}
We first test whether enforcing Eq.~\eqref{eq:closure-rule} preserves local token distributions around \tok{</think>} under full 40-layer routing. As shown in Table~\ref{tab:closure-local}, ending constraints reduce the eight-capacity mean ending reconstruction error across all 40 layers by $44.3\%$ ($0.3086$ to $0.1718$), lower $[-8,+8]$ window forward KL by $19.0\%$ ($0.2346$ to $0.1899$), and reduce mean boundary NLL from $0.193$ to $0.163$~nats. Meanwhile, 40-layer response-span reconstruction error remains nearly unchanged ($0.193$ without \vs $0.185$ with). Post-boundary target-token NLL differences ($\Delta\text{NLL}$, with minus without) remain negative across answer onset and reach $-0.17$~nats at offset~$+3$ (Fig.~\ref{fig:closure-controls}b). At $16$ experts, boundary probability $P(\tok{</think>})$ rises from $35.75\%$ to $43.56\%$ and boundary NLL drops from $1.508$ to $1.234$~nats, while capacities from $64$ to $256$ experts remain above $99.3\%$.

\begin{table}[!htbp]\centering
\caption{\small \textbf{Effect of Ending Constraints on Pre-Training Boundary Metrics.} Evaluations span all eight capacities of frozen pretrained Qwen3.5-35B-A3B on $n=38$ held-out reference sequences ($256$ experts equals the full teacher with zero compression error). Each block compares orderings without (\textit{W/o}) and with (\textit{With}) ending constraints on 40-layer ending reconstruction error, forward KL over the $[-8,+8]$ window around \tok{</think>}, boundary probability $P(\tok{</think>})$, and boundary NLL. Confidence intervals ($95\%$) for $16$-expert $P(\tok{</think>})$ appear in Fig.~\ref{fig:closure-controls}a, and better summary values are \textbf{bolded}.}\label{tab:closure-local}
\footnotesize\setlength{\tabcolsep}{4.8pt}\renewcommand{\arraystretch}{1.08}
\begin{tabular}{l cc cc cc cc}
\toprule
 & \multicolumn{2}{c}{\textbf{Ending error} $\downarrow$} & \multicolumn{2}{c}{\textbf{Window KL} $\downarrow$} & \multicolumn{2}{c}{\textbf{$P(\tok{</think>})$ (\%)} $\uparrow$} & \multicolumn{2}{c}{\textbf{Boundary NLL} $\downarrow$} \\
\cmidrule(lr){2-3}\cmidrule(lr){4-5}\cmidrule(lr){6-7}\cmidrule(lr){8-9}
\textbf{Experts} & W/o & With & W/o & With & W/o & With & W/o & With \\
\midrule
16 & 0.7871 & 0.5096 & 1.0724 & 0.8518 & 35.75 & 43.56 & 1.508 & 1.234 \\
32 & 0.6259 & 0.3413 & 0.4756 & 0.3547 & 98.51 & 94.97 & 0.018 & 0.055 \\
48 & 0.4091 & 0.2401 & 0.1769 & 0.1771 & 99.86 & 99.01 & 0.001 & 0.010 \\
64 & 0.3235 & 0.1580 & 0.0918 & 0.0867 & 99.35 & 99.70 & 0.007 & 0.003 \\
96 & 0.1851 & 0.0770 & 0.0414 & 0.0298 & 99.78 & 99.82 & 0.002 & 0.002 \\
128 & 0.1058 & 0.0394 & 0.0156 & 0.0161 & 99.87 & 99.83 & 0.001 & 0.002 \\
192 & 0.0318 & 0.0090 & 0.0031 & 0.0029 & 99.89 & 99.89 & 0.001 & 0.001 \\
256 (Teacher) & 0.0000 & 0.0000 & 0.0000 & 0.0000 & 99.87 & 99.87 & 0.001 & 0.001 \\
\multicolumn{9}{@{}l@{}}{\rule[-1.6pt]{0pt}{6.6pt}\kern\cmidrulekern\leaders\hbox to 5.0pt{\hss\textcolor[HTML]{334155}{\rule[1.9pt]{3.0pt}{0.75pt}}\hss}\hskip 0pt plus 1filll\kern\cmidrulekern} \\
\rowcolor[HTML]{EEF4FC}\textbf{Mean of eight} & 0.3086 & \textbf{0.1718} & 0.2346 & \textbf{0.1899} & 91.61 & \textbf{92.08} & 0.193 & \textbf{0.163} \\
\bottomrule
\end{tabular}
\end{table}

A natural question is whether preserving boundary transitions also elevates \tok{</think>} probabilities inside reasoning chains and causes premature termination. Three position-wise controls in Fig.~\ref{fig:closure-controls} confirm that the effect remains localized to the boundary transition. First, at interior reasoning positions far from closure, $P(\tok{</think>})$ stays below $0.1\%$ at $16$ experts and below $0.001\%$ across $32$ to $256$ experts (Fig.~\ref{fig:closure-controls}d); consistently, empty-thinking outputs (\tok{<think></think>}) across the seven multimodal benchmarks remain nearly identical at $16$ experts ($9.6\%$ \vs $9.7\%$). Second, ending-window forward KL decreases relative to interior reasoning KL across compressed tiers, averaging $-0.062$~nats across capacities (Fig.~\ref{fig:closure-controls}e). Third, splitting complete $[-8,+8]$ windows at \tok{</think>} shows negligible pre-marker change ($0.121$ to $0.118$~nats, $\Delta=-0.004$) alongside a clear post-marker KL reduction ($0.318$ to $0.213$~nats, $\Delta=-0.105$; Fig.~\ref{fig:closure-controls}f), reaching $-2.04$~nats at offset~$+2$ for $16$ experts (Fig.~\ref{fig:closure-controls}c). Ending constraints therefore stabilize post-\tok{</think>} answer onset without triggering premature exits inside reasoning traces.

\begin{figure}[!htbp]
\centering
\includegraphics[width=\linewidth]{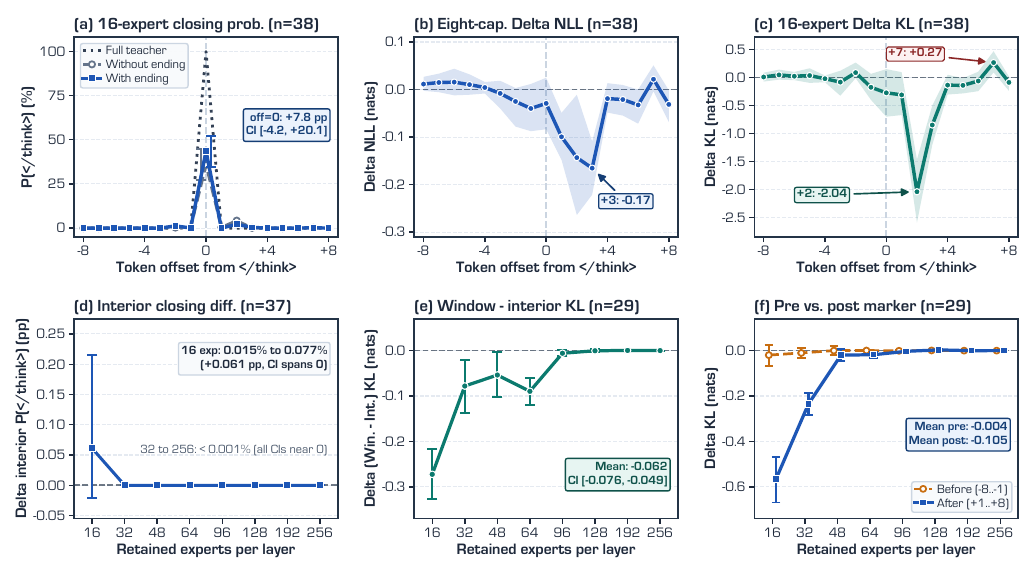}
\caption{\small \textbf{Local Prediction Analysis Around the \tok{</think>} Boundary on Frozen Qwen3.5-35B-A3B.} Differences plot \textit{With} minus \textit{Without} ending constraints, and intervals show paired $95\%$ sequence bootstrap CIs. Top panels compare local boundary behavior ($n=38$): \textbf{(a)}~$16$-expert closing probability across offsets $-8$ to $+8$ with offset-$0$ $95\%$ CIs, \textbf{(b)}~eight-capacity target-token NLL difference, and \textbf{(c)}~$16$-expert forward KL difference. Bottom panels report locality controls: \textbf{(d)}~interior $P(\tok{</think>})$ difference across up to $32$ reasoning tokens $\ge\!17$ positions before \tok{</think>} ($n=37$ eligible sequences). Panels \textbf{(e)}~and~\textbf{(f)}~report ending-window minus interior KL and pre- versus post-marker KL differences on the $n=29$ sequences with $\ge\!8$ tokens on both sides of \tok{</think>}.}\label{fig:closure-controls}
\end{figure}

\paragraph{Frozen decoding outcomes.}
We next examine how boundary preservation alters decoding termination across the nine-benchmark suite under a $32,768$-token limit (Table~\ref{tab:closure-frozen}). At $16$ experts, ending constraints reduce empty normal stops from $20.11\%$ to $7.61\%$ and empty length-cap truncations from $58.06\%$ to $51.56\%$. Meanwhile, clean normal-stop answers increase from $5.90\%$ to $8.25\%$, and length-capped runs that already emit a post-\tok{</think>} candidate double from $13.31\%$ to $28.89\%$. Because fewer runs terminate prematurely as empty stops, total length-cap truncations among completed $16$-expert requests increase from $73.3\%$ to $83.5\%$ ($71.37\%$ to $80.45\%$ of all requests). At $32$ experts, clean normal-stop answers more than triple ($5.44\%$ to $16.66\%$) while partial length-limit runs drop from $23.12\%$ to $7.38\%$. Across $96$ to $256$ experts, both variants converge above $87\%$ clean normal stops with zero empty stops.

\begin{table}[!htbp]\centering
\caption{\small \textbf{Frozen Decoding Outcomes With and Without Ending Constraints.} Percentages pool all $12,034$ requests per capacity on frozen Qwen3.5-35B-A3B under a $32,768$-token limit (benchmark-weighted completed rates appear in Fig.~\ref{fig:closure-ablation}b). Outcomes partition into normal stops with or without a final answer and length-cap truncations with a post-\tok{</think>} candidate or an empty response; the remaining $2.61\%$ / $3.69\%$ at $16$ experts ($\le 0.11\%$ elsewhere) are failed requests. Better summary values are \textbf{bolded}.}\label{tab:closure-frozen}
\footnotesize\setlength{\tabcolsep}{4.2pt}\renewcommand{\arraystretch}{1.08}
\begin{tabular}{l cc cc cc cc}
\toprule
 & \multicolumn{2}{c}{\textbf{\shortstack{Normal stop\\w/ ans. (\%) $\uparrow$}}} & \multicolumn{2}{c}{\textbf{\shortstack{Empty\\stop (\%) $\downarrow$}}} & \multicolumn{2}{c}{\textbf{\shortstack{Length cap\\w/ final (\%)}}} & \multicolumn{2}{c}{\textbf{\shortstack{Length cap\\empty (\%) $\downarrow$}}} \\
\cmidrule(lr){2-3}\cmidrule(lr){4-5}\cmidrule(lr){6-7}\cmidrule(lr){8-9}
\textbf{Experts} & W/o & With & W/o & With & W/o & With & W/o & With \\
\midrule
16 & 5.90 & 8.25 & 20.11 & 7.61 & 13.31 & 28.89 & 58.06 & 51.56 \\
32 & 5.44 & 16.66 & 0.84 & 0.43 & 23.12 & 7.38 & 70.54 & 75.51 \\
48 & 44.88 & 42.25 & 0.13 & 0.01 & 2.49 & 2.26 & 52.39 & 55.48 \\
64 & 60.45 & 59.15 & 0.01 & 0.00 & 1.06 & 0.64 & 38.48 & 40.21 \\
96 & 88.93 & 87.65 & 0.00 & 0.00 & 0.41 & 0.74 & 10.66 & 11.61 \\
128 & 89.93 & 90.46 & 0.00 & 0.00 & 0.58 & 0.70 & 9.48 & 8.84 \\
192 & 92.29 & 92.80 & 0.00 & 0.00 & 0.35 & 0.54 & 7.36 & 6.67 \\
256 & 93.92 & 93.92 & 0.00 & 0.00 & 0.31 & 0.31 & 5.77 & 5.77 \\
\multicolumn{9}{@{}l@{}}{\rule[-1.6pt]{0pt}{6.6pt}\kern\cmidrulekern\leaders\hbox to 5.0pt{\hss\textcolor[HTML]{334155}{\rule[1.9pt]{3.0pt}{0.75pt}}\hss}\hskip 0pt plus 1filll\kern\cmidrulekern} \\
\rowcolor[HTML]{EEF4FC}\textbf{Mean of eight} & 60.22 & \textbf{61.39} & 2.64 & \textbf{1.01} & 5.20 & 5.18 & \textbf{31.59} & 31.96 \\
\bottomrule
\end{tabular}
\end{table}

\paragraph{Early Stage-2 probe rollouts and failure cases.}
Pre-training closure differences carry directly into early Stage-2 probe rollouts (updates~0--31), before boundary formatting stabilizes after update~32 (Table~\ref{tab:closure-phases}). Across $660$ paired normal stops on verifiable prompts during updates~0--31, ending constraints lower invalid boundaries from $41.21\%$ to $35.15\%$ and increase strict parseability from $25.15\%$ to $30.15\%$. Across all $1,408$ matched early probe prompts, stratifying the $164$ discordant verification pairs by counterpart boundary validity explains how this formatting stability activates selective masking. Discordant pairs tie at $65$ versus $65$ when both counterpart boundaries are valid, whereas when the counterpart response exhibits an invalid boundary, the constrained run passes verification on $26$ pairs compared to $8$ ($p = 0.0029$). Inspecting the full responses confirms that five unconstrained traces already produced the correct answer behind malformed delimiters before boundaries converged. Figure~\ref{fig:supp-closure-card} visualizes two paired failure modes from early Stage-2 probe rollouts. In visual perception at update~10 ($16$ experts; Fig.~\ref{fig:supp-closure-card}a), the unconstrained sub-model never emits \tok{</think>} and enters a prompt-repetition loop up to $32,768$ tokens ($v_q=0$), whereas the constrained sub-model closes \tok{</think>} cleanly in $416$ tokens and outputs verified answer~\tok{B}. In physics diagram reasoning at update~13 ($32$ experts; Fig.~\ref{fig:supp-closure-card}b), the unconstrained sub-model enters a repeated hesitation loop (\tok{* Wait.}) until truncation, while ending constraints preserve a $702$-token law-of-reflection trace ending cleanly in verified answer~\tok{A}.

After update~32, invalid-boundary rates drop below $0.8\%$ in both runs while strict parseability retains a $+1.64$ to $+2.38$\,pp margin across updates~32--124 (Table~\ref{tab:closure-phases}). Full-run token-weighted distillation KL over all $125$ updates does not decrease under ending constraints ($0.0956$ with \vs $0.0938$ without). These results suggest that preserving \tok{</think>} early in recovery helps the verifier recognize correct answers and trigger selective masking in Eq.~\eqref{eq:protected-gradient}.

\begin{figure}[!htbp]
\centering
\includegraphics[width=\linewidth]{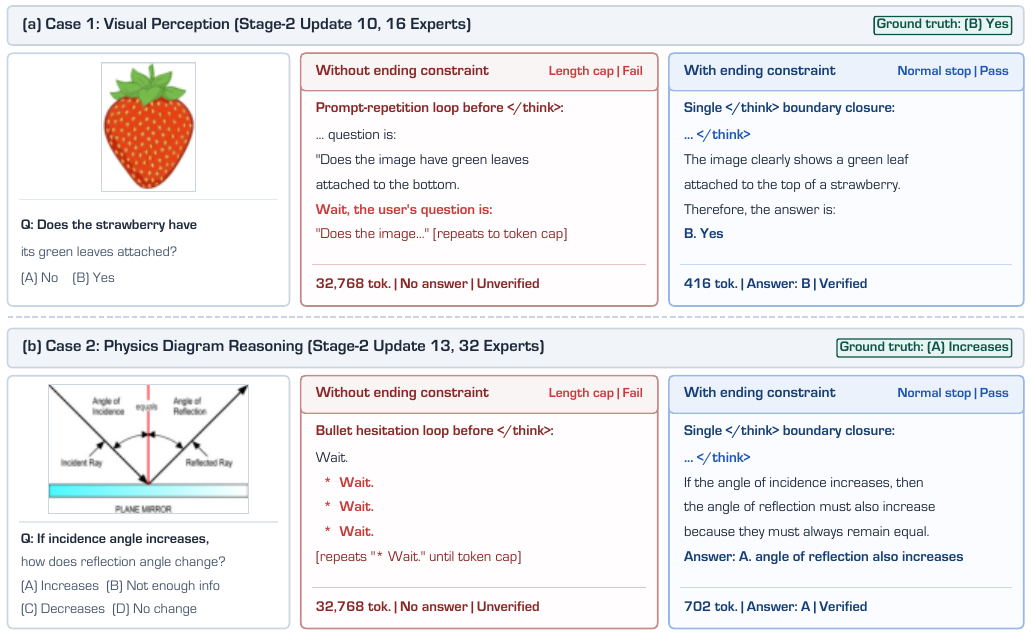}
\caption{\small \textbf{Paired Early Stage-2 Failure-Mode Cases With and Without Ending Constraints.} We recorded the probe responses without gradient tracking at matched updates on Qwen3.5-35B-A3B, with a limit of $32,768$ tokens. \textbf{(a)}~Case~1 (update~10, $16$ experts, visual perception) compares a $32,768$-token prompt-repetition loop with zero \tok{</think>} markers against a $416$-token trace that closes \tok{</think>} and outputs option~\tok{B}. \textbf{(b)}~Case~2 (update~13, $32$ experts, physics diagram reasoning) compares a repeated hesitation loop (\tok{* Wait.}) truncated at the token cap against a $702$-token derivation that outputs option~\tok{A}. Both constrained traces pass strict verification ($v_q=1$).}\label{fig:supp-closure-card}
\end{figure}

\begin{table}[!htbp]\centering
\caption{\small \textbf{Invalid-Boundary Rates and Strict Parseability of 16-Expert Probes Across Stage-2 Phases.} \textit{Probes} counts all Stage-2 probe rollouts where $16$ experts serve as $M_b$ on Qwen3.5-35B-A3B, whereas \textit{Pairs} counts paired probes where both runs stop normally on verifiable references ($46.9\%$ to $60.6\%$ of all probes across phases, corresponding to $52.8\%$ to $65.8\%$ of prompts with verifiable references). Exact differences $\Delta$ (\textit{With} minus \textit{W/o}) are computed from unrounded rates, and better non-tied percentages per phase are \textbf{bolded}.}\label{tab:closure-phases}
\footnotesize\setlength{\tabcolsep}{6.0pt}\renewcommand{\arraystretch}{1.06}
\begin{tabular}{lcc ccc ccc}
\toprule
 & & & \multicolumn{3}{c}{\textbf{Invalid boundary (\%)} $\downarrow$} & \multicolumn{3}{c}{\textbf{Strict parseability (\%)} $\uparrow$} \\
\cmidrule(lr){4-6}\cmidrule(lr){7-9}
\textbf{Updates} & \textbf{Probes} & \textbf{Pairs} & W/o & With & $\Delta$ & W/o & With & $\Delta$ \\
\midrule
\rowcolor[HTML]{EEF4FC}\textbf{0--31} & 1,408 & 660 & 41.21 & \textbf{35.15} & \textcolor[HTML]{1D56B5}{\textbf{$-6.06$}} & 25.15 & \textbf{30.15} & \textcolor[HTML]{1D56B5}{\textbf{$+5.00$}} \\
\multicolumn{9}{@{}l@{}}{\rule[-1.6pt]{0pt}{6.6pt}\kern\cmidrulekern\leaders\hbox to 5.0pt{\hss\textcolor[HTML]{334155}{\rule[1.9pt]{3.0pt}{0.75pt}}\hss}\hskip 0pt plus 1filll\kern\cmidrulekern} \\
32--63 & 640 & 378 & 0.53 & 0.53 & \textcolor[HTML]{64748B}{$0.00$} & 43.39 & \textbf{45.77} & \textcolor[HTML]{1D56B5}{$+2.38$} \\
64--95 & 1,664 & 973 & 0.72 & 0.72 & \textcolor[HTML]{64748B}{$0.00$} & 44.19 & \textbf{45.84} & \textcolor[HTML]{1D56B5}{$+1.64$} \\
96--124 & 640 & 388 & \textbf{0.00} & 0.26 & \textcolor[HTML]{C93B3B}{$+0.26$} & 45.62 & \textbf{47.68} & \textcolor[HTML]{1D56B5}{$+2.06$} \\
\bottomrule
\end{tabular}
\end{table}

\subsection{Stage-2 Answer-Completion Analysis}
\label{app:baseline-closure}
Table~\ref{tab:supp-baseline-fidelity} reports the empty-answer rates across all recovery methods. Eight-capacity benchmark means appear in Tables~\ref{tab:main-primary} and~\ref{tab:focused-decoupling}, and per-capacity scores appear in Appendix~\ref{app:offline-matrices}. Four main observations emerge from these results:
\begin{itemize}\setlength\itemsep{2.5pt}
\item \textbf{Full-capacity adaptation.} Both width-sliced baselines generate complete answers at $100\%$ capacity, with MoSE producing only 0.2\% and 1.4\% empty answers on Qwen3-VL-30B and Qwen3.5-35B, respectively. This confirms that their large average performance drop (10.55 to 19.42 points on these two models) comes from compressed capacities rather than training failure at full capacity.
\item \textbf{Degradation of width slicing under tight budgets.} Slicing internal FFN channels ($d_{\mathrm{ff}}$) disrupts pretrained residual-stream scaling that width-elastic methods typically recover over billions of pretraining tokens. Under 125-step recovery, empty-answer rates increase to 29.6\% (Star Elastic) and 52.8\% (MoSE) at $1/16$ capacity on Qwen3.5-35B-A3B, and to 22.3\% at $1/8$ capacity (100\% at $1/16$) for MoSE on Qwen3-VL-30B-A3B-Thinking. Even when Star Elastic maintains a lower empty-answer rate at $1/16$ capacity (9.9\% on Qwen3-VL-30B-A3B-Thinking), sliced FFN projections still reduce its eight-capacity mean by 10.55 points compared to \method.
\item \textbf{Recovery advantage of intact-expert nesting.} In contrast to width slicing, pruning intact experts preserves per-expert FFN widths and projection geometry, which supports much more effective recovery under lightweight 125-step adaptation. Specifically, our Stage-1 recalibrated backward expert ordering already achieves frozen eight-capacity means of 41.50 on Qwen3-VL-30B-A3B-Thinking and 46.88 on Qwen3.5-35B-A3B (Table~\ref{tab:main-primary}). These training-free starting points already surpass 125-step recovered MoSE on both backbones (34.27 and 43.03) and exceed recovered Star Elastic on Qwen3.5-35B-A3B (42.79). Because Plain KD and Sandwich KD are also initialized from our Stage-1 nested pool, they inherit this stronger starting point and avoid channel-slicing collapse, so all three intact-expert methods substantially outperform width-sliced supernets in Tables~\ref{tab:main-primary} and~\ref{tab:focused-decoupling}.
\item \textbf{Comparison with Sandwich KD.} Starting from this shared Stage-1 nested pool isolates the effect of the Stage-2 distillation objective. Offline forward KL on intact experts (\method\ and Plain KD) keeps $1/16$-capacity empty-answer rates low on both backbones (5.1\%--5.7\% and 12.0\%--13.8\%). In contrast, supervising the full model with hard one-hot labels and distilling smaller subnets from a shifting in-place teacher provides a weaker training signal than frozen full-vocabulary logits. On Qwen3-VL-30B-A3B-Thinking, the empty-answer rate at $1/16$ capacity increases to 19.7\% for Sandwich KD. Even on Qwen3.5-35B-A3B, where Sandwich KD achieves a low empty-answer rate (10.3\%), accuracy decreases on harder reasoning benchmarks. As a result, its eight-capacity means are 2.85 and 1.20 points lower than \method\ on the two backbones.
\end{itemize}

\begin{table}[!htbp]\centering
\caption{\small \textbf{Empty-answer rates across Stage-2 recovery methods.} Columns report the percentage of responses without a parseable final answer ($\downarrow$) at full capacity ($100\%$) and $1/16$ capacity on Qwen3-VL-30B-A3B-Thinking and Qwen3.5-35B-A3B ($\dagger$: at $1/16$ capacity, all $12{,}034$ MoSE responses on Qwen3-VL-30B-A3B-Thinking lack a final answer, compared with $22.3\%$ at $1/8$ capacity; $\ast$: evaluated on the seven multimodal benchmarks). Eight-capacity benchmark means appear in Tables~\ref{tab:main-primary} and~\ref{tab:focused-decoupling}, and per-capacity scores appear in Appendix~\ref{app:offline-matrices}. Best results per column are \textbf{bolded} and second-best results are \underline{underlined}.}\label{tab:supp-baseline-fidelity}
\footnotesize\setlength{\tabcolsep}{7.5pt}\renewcommand{\arraystretch}{1.12}
\begin{tabular}{l*{4}{c}}\toprule
\multirow{2}{*}{\textbf{Method}} & \multicolumn{2}{c}{\textbf{Qwen3-VL-30B-A3B-Thinking}} & \multicolumn{2}{c}{\textbf{Qwen3.5-35B-A3B}} \\
\cmidrule(lr){2-3}\cmidrule(lr){4-5}
 & \textbf{Full (\%)} $\downarrow$ & \textbf{1/16 (\%)} $\downarrow$ & \textbf{Full (\%)} $\downarrow$ & \textbf{1/16 (\%)} $\downarrow$ \\
\midrule
Star Elastic~\cite{starelastic} & 0.9 & 9.9 & 3.4$^\ast$ & 29.6 \\
MoSE~\cite{mose} & \underline{0.2} & 100.0$^\dagger$ & \textbf{1.4} & 52.8$^\ast$ \\
\multicolumn{5}{@{}l@{}}{\rule[-1.6pt]{0pt}{6.6pt}\kern\cmidrulekern\leaders\hbox to 5.0pt{\hss\textcolor[HTML]{334155}{\rule[1.9pt]{3.0pt}{0.75pt}}\hss}\hskip 0pt plus 1filll\kern\cmidrulekern} \\
Sandwich KD~\cite{usnet} & 0.7 & 19.7 & 2.1 & \textbf{10.3} \\
Plain KD~\cite{kd} & \underline{0.2} & \underline{5.7} & 1.9 & 13.8 \\
\rowcolor[HTML]{DCEBFA}\textbf{\method} & \textbf{0.1} & \textbf{5.1} & \underline{1.7} & \underline{12.0} \\
\bottomrule\end{tabular}
\end{table}

\subsection{Verifier-Protected Gradient Masking Analysis}
\label{app:gate-telemetry}
Table~\ref{tab:focused-decoupling} shows that \textit{Verified} achieves the highest mean accuracy across the eight budgets on both Qwen3-VL-30B and Qwen3.5-35B.
A prompt can contribute many teacher tokens, and each token is routed to $k$ experts per layer. We therefore measure the effect of Eq.~\eqref{eq:protected-gradient} at three levels. We count the prompts that pass verification, the teacher response tokens associated with masked prompts, and the token dispatches whose direct weight gradients are masked.
Table~\ref{tab:supp-gate-telemetry} reports these statistics over 125 updates alongside the accuracy gains over \textit{None}, \textit{Random}, and \textit{All} (Fig.~\ref{fig:mechanism-diagnostics}).

\paragraph{Capacity-adaptive gating and verifier behavior.}
In Eq.~\eqref{eq:protected-gradient}, the same verification rule applies at every budget. The fraction of prompts that trigger the mask varies with the smaller sub-model's responses. As summarized in Table~\ref{tab:supp-gate-telemetry}, across tiers with at least 10 $M_b$ updates, prompt pass rates increase monotonically from $15.0\%$ to $58.8\%$ ($8$ to $64$ experts) on Qwen3-VL-30B-A3B-Thinking. On Qwen3.5-35B-A3B, pass rates increase from $17.2\%$ ($16$ experts) and plateau near $30\%$ across $96$ and $128$ experts ($30.8\%$ and $30.1\%$). Because the $3/4$-capacity tiers ($96$ experts on Qwen3-VL-30B-A3B-Thinking and $192$ experts on Qwen3.5-35B-A3B) serve as $M_b$ only when paired with full capacity and otherwise train as $M_{b'}$, they are sampled as $M_b$ much less frequently and therefore exhibit higher finite-sample variance. Probe statistics across the training run on the 15,965 prompts explain why this pass-rate ceiling differs between backbones under our precision-first verifier. Because \method\ sets $v_q=1$ only on unambiguous, cleanly parsed answers, Qwen3.5-35B-A3B's higher rates of unparseable final answers ($37.88\%$ \vs $12.15\%$) and probe length truncations under the 16,384-token limit ($14.43\%$ \vs $6.32\%$) trigger fallback to $v_q=0$ more often than on Qwen3-VL-30B-A3B-Thinking. Consistently, in a post-recovery 128-prompt diagnostic on the 96-expert Qwen3.5-35B-A3B sub-model, $36.7\%$ pass verification ($v_q=1$), $16.4\%$ fail due to wrong answers or truncation, and $46.9\%$ abstain to standard joint updates. When the verifier abstains, both sub-models still contribute to the overlapping expert weights.

\paragraph{Why Verified outperforms None, All, and Random.}
Table~\ref{tab:supp-gate-telemetry} compares the three alternatives to \textit{Verified} on both models. The mask affects only direct weight gradients from $M_{b'}$ on overlapping routed experts. All tokens still pass through their selected experts.
\begin{enumerate}\setlength\itemsep{2pt}
\item \textbf{Comparison with \textit{None}:} Masking the larger sub-model's contribution on verified prompts reduces interference on the overlapping routed experts in $S_\ell(b)$ (Fig.~\ref{fig:mechanism-diagnostics}c). On sparser $256$-expert Qwen3.5-35B-A3B, \textit{Verified} improves all eight capacities ($+0.85$ overall, peaking at $+2.04$ points at $32$ experts and $+1.60$ at $48$ experts); on $128$-expert Qwen3-VL-30B-A3B-Thinking, it adds $+0.16$ points overall (with $+1.28$ at $64$ experts).
\item \textbf{Comparison with unconditional \textit{All}:} Under \textit{All} ($v_q\equiv 1$), we mask the weight-gradient contributions of $45.0\%$ and $48.9\%$ of the larger sub-model's token dispatches on the two backbones. These fractions reach $87.3\%$ and $90.0\%$ at the highest probed budgets. By restricting protection to verified prompts, \textit{Verified} lowers dispatch masking to $15.0\%$ and $8.3\%$ overall ($\le 10.0\%$ at tight compressed tiers) and allows both sub-models to update the overlapping experts on unverified prompts. \textit{Verified} outperforms \textit{All} across $6/8$ capacities on both backbones ($+0.13$ on Qwen3-VL-30B-A3B-Thinking; $+0.28$ on Qwen3.5-35B-A3B, with a $+1.18$-point gain at $32$ experts).
\item \textbf{Comparison with count-matched \textit{Random}:} At each step, \textit{Random} selects as many prompts as \textit{Verified} ($39.0\%$ and $25.2\%$ overall). Teacher responses to unverified prompts are $1.68\times$ and $1.87\times$ as long as those to verified prompts (Fig.~\ref{fig:mechanism-diagnostics}a). Thus, \textit{Verified} selects fewer teacher tokens for masking ($27.6\%$ \vs $39.4\%$ on Qwen3-VL-30B-A3B-Thinking and $15.3\%$ \vs $25.6\%$ on Qwen3.5-35B-A3B). The corresponding fractions of masked dispatches are $15.0\%$ \vs $20.3\%$ and $8.3\%$ \vs $13.2\%$. \textit{Verified} outperforms \textit{Random} on $5/8$ capacities for Qwen3-VL ($+0.26$ overall) and $6/8$ capacities for Qwen3.5-35B ($+0.21$ overall).
\end{enumerate}
These comparisons suggest that which prompts trigger masking matters even when the number of masked prompts is fixed.

\begin{table}[H]\centering
\caption{\small \textbf{Verification rates, masked gradient contributions, and accuracy gains by budget.} The seven rows per backbone cover budgets sampled as the smaller sub-model $M_b$ during 125 updates. \textit{$M_b$ Updates} counts steps in which that budget serves as $M_b$. \textit{Pass} is the fraction of probes passing verification ($v_q=1$). \textit{Masked Tokens} is the fraction of teacher response tokens from prompts selected for masking. \textit{Masked Dispatches} is the fraction of $M_{b'}$ token dispatches whose direct weight-gradient contributions are masked on overlapping routed experts. The last three columns give accuracy gains of \textit{Verified} over \textit{None}, \textit{Random}, and \textit{All}. The final row aggregates masking statistics over all updates and reports eight-budget mean gains in \textbf{bold}.}\label{tab:supp-gate-telemetry}
\scriptsize\setlength{\tabcolsep}{4.0pt}\renewcommand{\arraystretch}{0.96}
\begin{tabular}{ccc*{9}{c}}\toprule
 & & & & \multicolumn{2}{c}{\textbf{Masked Tokens (\%)}} & \multicolumn{3}{c}{\textbf{Masked Dispatches (\%)}} & \multicolumn{3}{c}{\textbf{Verified $\Delta$ Mean \vs}} \\
\cmidrule(lr){5-6}\cmidrule(lr){7-9}\cmidrule(lr){10-12}
\textbf{Model} & \textbf{Experts} & \textbf{$M_b$ Updates} & \textbf{Pass (\%)} & \textbf{Verified} & \textbf{Random} & \textbf{Verified} & \textbf{Random} & \textbf{All} & \textbf{None} & \textbf{Random} & \textbf{All} \\
\midrule
 & 8 & 34 & 15.0 & 7.2 & 15.0 & 2.1 & 3.8 & 25.0 & \textcolor[HTML]{C93B3B}{$-0.16$} & \textcolor[HTML]{1D56B5}{$+0.82$} & \textcolor[HTML]{1D56B5}{$+0.04$} \\
 & 16 & 27 & 39.1 & 26.0 & 37.3 & 10.0 & 13.7 & 38.0 & \textcolor[HTML]{1D56B5}{$+0.11$} & \textcolor[HTML]{1D56B5}{$+0.84$} & \textcolor[HTML]{1D56B5}{$+0.26$} \\
 & 24 & 20 & 47.9 & 34.4 & 50.9 & 17.6 & 24.9 & 49.3 & \textcolor[HTML]{1D56B5}{$+0.42$} & \textcolor[HTML]{1D56B5}{$+0.46$} & \textcolor[HTML]{1D56B5}{$+0.09$} \\
 & 32 & 18 & 49.2 & 36.3 & 46.9 & 20.4 & 25.5 & 53.4 & \textcolor[HTML]{C93B3B}{$-0.30$} & \textcolor[HTML]{C93B3B}{$-1.03$} & \textcolor[HTML]{1D56B5}{$+0.50$} \\
 & 48 & 15 & 55.2 & 43.1 & 58.1 & 29.3 & 38.7 & 66.4 & \textcolor[HTML]{1D56B5}{$+0.16$} & \textcolor[HTML]{C93B3B}{$-0.32$} & \textcolor[HTML]{C93B3B}{$-0.59$} \\
 & 64 & 10 & 58.8 & 45.5 & 62.4 & 33.0 & 44.0 & 71.3 & \textcolor[HTML]{1D56B5}{$+1.28$} & \textcolor[HTML]{1D56B5}{$+0.86$} & \textcolor[HTML]{1D56B5}{$+1.42$} \\
 & 96 & 1 & 55.5 & 54.3 & 52.6 & 45.3 & 46.6 & 87.3 & \textcolor[HTML]{C93B3B}{$-0.32$} & \textcolor[HTML]{1D56B5}{$+0.84$} & \textcolor[HTML]{1D56B5}{$+0.15$} \\
\multicolumn{1}{c}{} & \multicolumn{11}{@{}l@{}}{\rule[-1.6pt]{0pt}{6.6pt}\kern\cmidrulekern\leaders\hbox to 5.0pt{\hss\textcolor[HTML]{334155}{\rule[1.9pt]{3.0pt}{0.75pt}}\hss}\hskip 0pt plus 1filll\kern\cmidrulekern} \\
\multirow{-9}{*}[2.0pt]{\rotatebox[origin=c]{90}{\scriptsize\shortstack{\textbf{Qwen3-VL-30B-}\\[-0.6pt]\textbf{A3B-Thinking}}}} & \cellcolor[HTML]{DCEBFA}\textbf{All / 8-cap.} & \cellcolor[HTML]{DCEBFA}125 & \cellcolor[HTML]{DCEBFA}39.0 & \cellcolor[HTML]{DCEBFA}27.6 & \cellcolor[HTML]{DCEBFA}39.4 & \cellcolor[HTML]{DCEBFA}15.0 & \cellcolor[HTML]{DCEBFA}20.3 & \cellcolor[HTML]{DCEBFA}45.0 & \cellcolor[HTML]{DCEBFA}\textcolor[HTML]{1D56B5}{\textbf{+0.16}} & \cellcolor[HTML]{DCEBFA}\textcolor[HTML]{1D56B5}{\textbf{+0.26}} & \cellcolor[HTML]{DCEBFA}\textcolor[HTML]{1D56B5}{\textbf{+0.13}} \\
\specialrule{0.95pt}{3pt}{1.3pt}\specialrule{0.35pt}{0pt}{3pt}
 & 16 & 34 & 17.2 & 9.0 & 17.6 & 2.7 & 5.0 & 28.4 & \textcolor[HTML]{1D56B5}{$+0.75$} & \textcolor[HTML]{1D56B5}{$+0.33$} & \textcolor[HTML]{1D56B5}{$+0.21$} \\
 & 32 & 27 & 25.6 & 15.1 & 24.8 & 6.6 & 10.4 & 42.2 & \textcolor[HTML]{1D56B5}{$+2.04$} & \textcolor[HTML]{1D56B5}{$+0.73$} & \textcolor[HTML]{1D56B5}{$+1.18$} \\
 & 48 & 20 & 28.1 & 17.6 & 28.6 & 9.4 & 15.4 & 53.6 & \textcolor[HTML]{1D56B5}{$+1.60$} & \textcolor[HTML]{1D56B5}{$+0.02$} & \textcolor[HTML]{1D56B5}{$+0.09$} \\
 & 64 & 18 & 29.0 & 19.6 & 31.3 & 11.6 & 17.9 & 57.5 & \textcolor[HTML]{1D56B5}{$+0.73$} & \textcolor[HTML]{C93B3B}{$-0.14$} & \textcolor[HTML]{1D56B5}{$+0.52$} \\
 & 96 & 15 & 30.8 & 18.4 & 32.0 & 13.2 & 22.1 & 69.1 & \textcolor[HTML]{1D56B5}{$+0.67$} & \textcolor[HTML]{1D56B5}{$+0.16$} & \textcolor[HTML]{1D56B5}{$+0.53$} \\
 & 128 & 10 & 30.1 & 20.0 & 29.1 & 15.3 & 21.7 & 74.2 & \textcolor[HTML]{1D56B5}{$+0.20$} & \textcolor[HTML]{C93B3B}{$-0.19$} & \textcolor[HTML]{C93B3B}{$-0.53$} \\
 & 192 & 1 & 23.4 & 16.2 & 19.4 & 14.4 & 17.7 & 90.0 & \textcolor[HTML]{1D56B5}{$+0.20$} & \textcolor[HTML]{1D56B5}{$+0.62$} & \textcolor[HTML]{C93B3B}{$-0.04$} \\
\multicolumn{1}{c}{} & \multicolumn{11}{@{}l@{}}{\rule[-1.6pt]{0pt}{6.6pt}\kern\cmidrulekern\leaders\hbox to 5.0pt{\hss\textcolor[HTML]{334155}{\rule[1.9pt]{3.0pt}{0.75pt}}\hss}\hskip 0pt plus 1filll\kern\cmidrulekern} \\
\multirow{-9}{*}[2.0pt]{\rotatebox[origin=c]{90}{\scriptsize\shortstack{\textbf{Qwen3.5-35B-}\\[-0.6pt]\textbf{A3B}}}} & \cellcolor[HTML]{DCEBFA}\textbf{All / 8-cap.} & \cellcolor[HTML]{DCEBFA}125 & \cellcolor[HTML]{DCEBFA}25.2 & \cellcolor[HTML]{DCEBFA}15.3 & \cellcolor[HTML]{DCEBFA}25.6 & \cellcolor[HTML]{DCEBFA}8.3 & \cellcolor[HTML]{DCEBFA}13.2 & \cellcolor[HTML]{DCEBFA}48.9 & \cellcolor[HTML]{DCEBFA}\textcolor[HTML]{1D56B5}{\textbf{+0.85}} & \cellcolor[HTML]{DCEBFA}\textcolor[HTML]{1D56B5}{\textbf{+0.21}} & \cellcolor[HTML]{DCEBFA}\textcolor[HTML]{1D56B5}{\textbf{+0.28}} \\
\bottomrule\end{tabular}
\end{table}

\FloatBarrier
\section{Complete Stage-1 Ordering Results}
\label{app:six-backbone-tf}
To evaluate whether Stage-1 recalibrated backward expert ordering generalizes across model scales and MoE architectures, this appendix presents complete training-free results on all seven multimodal MoE backbones (128 to 512 routed experts per layer): Qwen3-VL-30B-A3B-Thinking, Qwen3.5-35B-A3B, Qwen3.6-35B-A3B, Qwen3.5-122B-A10B, Qwen3.8-Flash-Next, GLM-5.3-Flash, and DeepSeek-V4.1-Flash.

\subsection{Seven-Backbone Summary}
Table~\ref{tab:training-free-benchmark-summary} extends the training-free comparison in Table~\ref{tab:main-primary} to all seven backbones in Fig.~\ref{fig:frozen-six-pareto}. It reports eight-capacity means for \method, seven single-pass baselines, and the multi-pass rerouting method NAEE~\cite{naee}. \method\ outperforms all single-pass baselines on six of the seven backbones, including all five Qwen backbones (with a $2.87$-point gain over RAZOR on Qwen3.8-Flash-Next) and DeepSeek-V4.1-Flash. It achieves the highest eight-capacity mean on all four $128$- to $256$-expert Qwen backbones and on $384$-expert DeepSeek-V4.1-Flash, outperforming NAEE on six of the seven models. Highlight gains over NAEE include $+5.49$ points on Qwen3-VL-30B-A3B-Thinking, $+3.18$ points on Qwen3.5-122B-A10B, and $+1.53$ points on DeepSeek-V4.1-Flash (where \method\ ranks first on all nine benchmarks with a mean of $62.58$, outperforming Routing mass at $55.89$ by $+6.69$ points and RAZOR at $54.25$ by $+8.33$ points). On $512$-expert Qwen3.8-Flash-Next, NAEE achieves a slightly higher eight-capacity mean than \method\ ($54.32$ \vs $53.81$). On GLM-5.3-Flash, \method\ ranks first on four of the seven multimodal benchmarks (MMStar, MathVision-mini, MMBench-EN, and OmniSpatial) and obtains the highest seven-benchmark multimodal mean ($54.12$ \vs $53.80$ for RAZOR and $53.60$ for RCS-LOO). A lower score on text-only GPQA-Diamond ($35.29$ \vs $40.40$) accounts for the small difference in overall mean ($47.76$ \vs $48.13$).

\par\begingroup\setlength{\LTpre}{2pt}\setlength{\LTpost}{2pt}\scriptsize\setlength{\tabcolsep}{4.2pt}\renewcommand{\arraystretch}{0.92}
\begin{longtable}{cl*{10}{c}}
\caption{\small \textbf{Comparison of training-free ordering methods across seven multimodal MoE backbones.} Results are measured before recovery; each entry averages all eight memory budgets ($1/16$ to $100\%$ of routed experts) on that benchmark, and all methods share the same frozen full-capacity teacher. Best results are \textbf{bolded} and second-best results are \underline{underlined} within each backbone.}\label{tab:training-free-benchmark-summary}\label{tab:ds41-tf-summary} \\\toprule
\raisebox{4.2pt}{\textbf{Model}} & \raisebox{4.2pt}{\textbf{Ordering Method}} & \raisebox{4.2pt}{\textbf{MMStar}} & \textbf{\shortstack{MathVision\\mini}} & \raisebox{4.2pt}{\textbf{MMMU}} & \textbf{\shortstack{MMBench\\EN}} & \textbf{\shortstack{MathVista\\mini}} & \textbf{\shortstack{ChartX\\QA}} & \textbf{\shortstack{Omni\\Spatial}} & \textbf{\shortstack{Frontier\\Sci.}} & \textbf{\shortstack{GPQA\\Diamond}} & \raisebox{4.2pt}{\textbf{Mean}} \\
\midrule\endfirsthead\toprule
\raisebox{4.2pt}{\textbf{Model}} & \raisebox{4.2pt}{\textbf{Ordering Method}} & \raisebox{4.2pt}{\textbf{MMStar}} & \textbf{\shortstack{MathVision\\mini}} & \raisebox{4.2pt}{\textbf{MMMU}} & \textbf{\shortstack{MMBench\\EN}} & \textbf{\shortstack{MathVista\\mini}} & \textbf{\shortstack{ChartX\\QA}} & \textbf{\shortstack{Omni\\Spatial}} & \textbf{\shortstack{Frontier\\Sci.}} & \textbf{\shortstack{GPQA\\Diamond}} & \raisebox{4.2pt}{\textbf{Mean}} \\
\midrule\endhead\bottomrule\endfoot
 & \textit{\textcolor[HTML]{64748B}{Full frozen teacher (100\%)}} & \textcolor[HTML]{64748B}{74.83} & \textcolor[HTML]{64748B}{61.84} & \textcolor[HTML]{64748B}{75.89} & \textcolor[HTML]{64748B}{92.48} & \textcolor[HTML]{64748B}{81.31} & \textcolor[HTML]{64748B}{67.71} & \textcolor[HTML]{64748B}{50.36} & \textcolor[HTML]{64748B}{31.25} & \textcolor[HTML]{64748B}{73.74} & \textcolor[HTML]{64748B}{67.71} \\*
\multicolumn{1}{c}{} & \multicolumn{11}{@{}l@{}}{\rule[-1.6pt]{0pt}{6.6pt}\kern\cmidrulekern\leaders\hbox to 5.0pt{\hss\textcolor[HTML]{334155}{\rule[1.9pt]{3.0pt}{0.75pt}}\hss}\hskip 0pt plus 1filll\kern\cmidrulekern} \\*
 & Frequency~\cite{mcsuite} & 27.81 & 21.38 & 25.19 & 34.73 & 29.40 & 24.41 & 19.44 & 6.88 & 20.58 & 23.31 \\*
 & Routing mass~\cite{gatingscore} & 33.26 & 25.74 & 30.79 & 42.24 & 35.77 & 29.16 & 23.56 & 7.58 & 23.86 & 28.00 \\*
 & EAN~\cite{mcsuite} & 33.84 & 25.29 & 28.67 & 42.33 & 37.59 & 32.43 & 21.94 & 8.75 & 22.35 & 28.13 \\*
 & NAEE~\cite{naee} & \underline{43.83} & \underline{34.09} & \underline{38.83} & \underline{53.27} & \underline{46.38} & 37.07 & \underline{29.48} & \underline{10.47} & \underline{30.68} & \underline{36.01} \\*
 & REAP~\cite{reap} & 39.27 & 29.69 & 34.11 & 48.49 & 44.80 & 37.58 & 26.31 & 9.77 & 27.97 & 33.11 \\*
 & RCS~\cite{razor} & 38.74 & 28.82 & 32.99 & 48.82 & 41.45 & 35.22 & 25.67 & \textbf{10.55} & 26.64 & 32.10 \\*
 & RCS-LOO~\cite{razor} & 39.88 & 29.15 & 34.38 & 51.10 & 44.22 & \underline{37.79} & 26.08 & 10.16 & 28.66 & 33.49 \\*
 & RAZOR~\cite{razor} & 38.37 & 27.47 & 33.19 & 49.59 & 42.75 & 36.41 & 25.74 & 9.06 & 26.07 & 32.07 \\*
\multirow{-11}{*}[2.0pt]{\rotatebox[origin=c]{90}{\fontsize{5.8pt}{6.5pt}\selectfont\shortstack{\textbf{Qwen3-VL-30B-}\\[-0.8pt]\textbf{A3B-Thinking}}}} & \cellcolor[HTML]{EEF4FC}\textbf{\method} & \cellcolor[HTML]{EEF4FC}\textbf{50.51} & \cellcolor[HTML]{EEF4FC}\textbf{40.25} & \cellcolor[HTML]{EEF4FC}\textbf{42.81} & \cellcolor[HTML]{EEF4FC}\textbf{61.63} & \cellcolor[HTML]{EEF4FC}\textbf{55.93} & \cellcolor[HTML]{EEF4FC}\textbf{46.08} & \cellcolor[HTML]{EEF4FC}\textbf{33.48} & \cellcolor[HTML]{EEF4FC}9.77 & \cellcolor[HTML]{EEF4FC}\textbf{33.02} & \cellcolor[HTML]{EEF4FC}\textbf{41.50} \\
\specialrule{0.95pt}{1.5pt}{0.8pt}\specialrule{0.35pt}{0pt}{1.5pt}
 & \textit{\textcolor[HTML]{64748B}{Full frozen teacher (100\%)}} & \textcolor[HTML]{64748B}{78.71} & \textcolor[HTML]{64748B}{71.05} & \textcolor[HTML]{64748B}{80.56} & \textcolor[HTML]{64748B}{93.33} & \textcolor[HTML]{64748B}{86.40} & \textcolor[HTML]{64748B}{80.56} & \textcolor[HTML]{64748B}{59.03} & \textcolor[HTML]{64748B}{33.12} & \textcolor[HTML]{64748B}{75.25} & \textcolor[HTML]{64748B}{73.11} \\*
\multicolumn{1}{c}{} & \multicolumn{11}{@{}l@{}}{\rule[-1.6pt]{0pt}{6.6pt}\kern\cmidrulekern\leaders\hbox to 5.0pt{\hss\textcolor[HTML]{334155}{\rule[1.9pt]{3.0pt}{0.75pt}}\hss}\hskip 0pt plus 1filll\kern\cmidrulekern} \\*
 & Frequency~\cite{mcsuite} & 38.43 & 26.93 & 27.15 & 47.33 & 41.12 & 38.25 & 29.43 & 5.70 & 15.40 & 29.97 \\*
 & Routing mass~\cite{gatingscore} & 43.48 & 31.54 & 30.29 & 52.14 & 47.27 & 45.70 & 33.47 & 6.88 & 17.23 & 34.22 \\*
 & EAN~\cite{mcsuite} & 46.91 & 38.77 & 39.92 & 53.22 & 55.13 & 51.09 & 32.84 & 14.84 & 36.68 & 41.04 \\*
 & NAEE~\cite{naee} & 52.30 & 45.23 & 40.01 & 60.99 & 60.05 & 54.44 & \underline{38.30} & 11.72 & 30.43 & 43.72 \\*
 & REAP~\cite{reap} & 49.63 & \underline{45.93} & 42.61 & 55.97 & 60.19 & 53.68 & 35.90 & \textbf{17.27} & \textbf{43.69} & 44.99 \\*
 & RCS~\cite{razor} & \underline{52.76} & 42.27 & \textbf{43.22} & \textbf{62.99} & \underline{60.65} & \underline{54.67} & 37.27 & \underline{16.88} & 38.57 & \underline{45.47} \\*
 & RCS-LOO~\cite{razor} & 49.47 & 41.16 & 41.40 & 59.41 & 58.07 & 53.46 & 34.50 & 16.17 & \underline{38.89} & 43.61 \\*
 & RAZOR~\cite{razor} & 50.44 & 39.72 & 41.54 & 61.12 & 58.69 & 53.35 & 34.65 & \textbf{17.27} & 38.07 & 43.87 \\*
\multirow{-11}{*}[2.0pt]{\rotatebox[origin=c]{90}{\fontsize{5.8pt}{6.5pt}\selectfont\shortstack{\textbf{Qwen3.5-}\\[-0.8pt]\textbf{35B-A3B}}}} & \cellcolor[HTML]{EEF4FC}\textbf{\method} & \cellcolor[HTML]{EEF4FC}\textbf{54.42} & \cellcolor[HTML]{EEF4FC}\textbf{49.22} & \cellcolor[HTML]{EEF4FC}\underline{43.01} & \cellcolor[HTML]{EEF4FC}\underline{62.58} & \cellcolor[HTML]{EEF4FC}\textbf{64.81} & \cellcolor[HTML]{EEF4FC}\textbf{57.40} & \cellcolor[HTML]{EEF4FC}\textbf{40.64} & \cellcolor[HTML]{EEF4FC}13.67 & \cellcolor[HTML]{EEF4FC}36.17 & \cellcolor[HTML]{EEF4FC}\textbf{46.88} \\
\specialrule{0.95pt}{1.5pt}{0.8pt}\specialrule{0.35pt}{0pt}{1.5pt}
 & \textit{\textcolor[HTML]{64748B}{Full frozen teacher (100\%)}} & \textcolor[HTML]{64748B}{78.11} & \textcolor[HTML]{64748B}{74.34} & \textcolor[HTML]{64748B}{80.44} & \textcolor[HTML]{64748B}{93.27} & \textcolor[HTML]{64748B}{85.89} & \textcolor[HTML]{64748B}{78.99} & \textcolor[HTML]{64748B}{58.51} & \textcolor[HTML]{64748B}{23.75} & \textcolor[HTML]{64748B}{72.73} & \textcolor[HTML]{64748B}{71.78} \\*
\multicolumn{1}{c}{} & \multicolumn{11}{@{}l@{}}{\rule[-1.6pt]{0pt}{6.6pt}\kern\cmidrulekern\leaders\hbox to 5.0pt{\hss\textcolor[HTML]{334155}{\rule[1.9pt]{3.0pt}{0.75pt}}\hss}\hskip 0pt plus 1filll\kern\cmidrulekern} \\*
 & Frequency~\cite{mcsuite} & 38.41 & 30.30 & 28.92 & 46.25 & 42.67 & 40.21 & 29.23 & 5.39 & 16.60 & 30.89 \\*
 & Routing mass~\cite{gatingscore} & 42.85 & 34.21 & 32.69 & 51.69 & 47.32 & 46.30 & 32.86 & 6.09 & 18.37 & 34.71 \\*
 & EAN~\cite{mcsuite} & 49.87 & 43.01 & 42.14 & 57.59 & 59.07 & \underline{55.31} & 36.26 & \underline{12.58} & \textbf{37.75} & 43.73 \\*
 & NAEE~\cite{naee} & 51.30 & 44.70 & 40.46 & 59.76 & 60.24 & 54.24 & \underline{38.54} & 8.83 & 29.10 & 43.02 \\*
 & REAP~\cite{reap} & 51.36 & \underline{45.23} & \textbf{42.79} & 59.95 & \underline{60.55} & 54.71 & 37.04 & 12.50 & 36.87 & \underline{44.56} \\*
 & RCS~\cite{razor} & 51.79 & 43.05 & \underline{42.72} & 60.92 & 59.45 & 53.62 & 35.45 & \textbf{12.81} & \underline{37.18} & 44.11 \\*
 & RCS-LOO~\cite{razor} & \underline{52.33} & 41.00 & 41.28 & \textbf{62.11} & 59.52 & 54.00 & 34.99 & 12.34 & 36.74 & 43.81 \\*
 & RAZOR~\cite{razor} & 51.36 & 40.67 & 41.86 & \underline{62.10} & 59.73 & 53.79 & 34.75 & 11.17 & 35.86 & 43.48 \\*
\multirow{-11}{*}[2.0pt]{\rotatebox[origin=c]{90}{\fontsize{5.8pt}{6.5pt}\selectfont\shortstack{\textbf{Qwen3.6-}\\[-0.8pt]\textbf{35B-A3B}}}} & \cellcolor[HTML]{EEF4FC}\textbf{\method} & \cellcolor[HTML]{EEF4FC}\textbf{53.65} & \cellcolor[HTML]{EEF4FC}\textbf{47.53} & \cellcolor[HTML]{EEF4FC}42.01 & \cellcolor[HTML]{EEF4FC}61.62 & \cellcolor[HTML]{EEF4FC}\textbf{62.02} & \cellcolor[HTML]{EEF4FC}\textbf{57.02} & \cellcolor[HTML]{EEF4FC}\textbf{40.08} & \cellcolor[HTML]{EEF4FC}11.02 & \cellcolor[HTML]{EEF4FC}32.45 & \cellcolor[HTML]{EEF4FC}\textbf{45.27} \\
\newpage
 & \textit{\textcolor[HTML]{64748B}{Full frozen teacher (100\%)}} & \textcolor[HTML]{64748B}{79.92} & \textcolor[HTML]{64748B}{78.62} & \textcolor[HTML]{64748B}{82.67} & \textcolor[HTML]{64748B}{93.96} & \textcolor[HTML]{64748B}{87.43} & \textcolor[HTML]{64748B}{77.60} & \textcolor[HTML]{64748B}{60.93} & \textcolor[HTML]{64748B}{43.12} & \textcolor[HTML]{64748B}{80.81} & \textcolor[HTML]{64748B}{76.12} \\*
\multicolumn{1}{c}{} & \multicolumn{11}{@{}l@{}}{\rule[-1.6pt]{0pt}{6.6pt}\kern\cmidrulekern\leaders\hbox to 5.0pt{\hss\textcolor[HTML]{334155}{\rule[1.9pt]{3.0pt}{0.75pt}}\hss}\hskip 0pt plus 1filll\kern\cmidrulekern} \\*
 & Frequency~\cite{mcsuite} & 39.78 & 30.96 & 31.40 & 47.29 & 43.38 & 39.34 & 30.77 & 8.75 & 19.26 & 32.33 \\*
 & Routing mass~\cite{gatingscore} & 44.08 & 34.54 & 33.60 & 55.03 & 48.07 & 45.40 & 32.84 & 9.38 & 20.14 & 35.90 \\*
 & EAN~\cite{mcsuite} & 51.42 & 41.74 & 43.01 & 62.39 & 57.65 & 54.52 & 34.45 & 15.62 & 37.12 & 44.21 \\*
 & NAEE~\cite{naee} & \underline{59.86} & \underline{50.49} & 45.14 & 69.60 & \underline{63.53} & 57.52 & \underline{43.06} & 14.30 & 32.26 & 48.42 \\*
 & REAP~\cite{reap} & 57.25 & 47.57 & \underline{46.00} & 70.08 & 62.93 & \underline{58.39} & 38.12 & \textbf{17.19} & \textbf{42.11} & \underline{48.85} \\*
 & RCS~\cite{razor} & 54.08 & 43.09 & 43.82 & 68.54 & 59.05 & 55.75 & 34.98 & \underline{16.17} & \underline{39.08} & 46.06 \\*
 & RCS-LOO~\cite{razor} & 56.53 & 42.27 & 44.86 & 70.73 & 59.86 & 56.39 & 35.85 & 15.47 & 36.81 & 46.53 \\*
 & RAZOR~\cite{razor} & 57.25 & 42.52 & 44.68 & \underline{71.63} & 60.52 & 56.66 & 36.38 & 15.70 & 36.81 & 46.91 \\*
\multirow{-11}{*}[2.0pt]{\rotatebox[origin=c]{90}{\fontsize{5.8pt}{6.5pt}\selectfont\shortstack{\textbf{Qwen3.5-}\\[-0.8pt]\textbf{122B-A10B}}}} & \cellcolor[HTML]{EEF4FC}\textbf{\method} & \cellcolor[HTML]{EEF4FC}\textbf{62.22} & \cellcolor[HTML]{EEF4FC}\textbf{54.81} & \cellcolor[HTML]{EEF4FC}\textbf{46.93} & \cellcolor[HTML]{EEF4FC}\textbf{72.41} & \cellcolor[HTML]{EEF4FC}\textbf{68.98} & \cellcolor[HTML]{EEF4FC}\textbf{63.03} & \cellcolor[HTML]{EEF4FC}\textbf{44.77} & \cellcolor[HTML]{EEF4FC}15.39 & \cellcolor[HTML]{EEF4FC}35.86 & \cellcolor[HTML]{EEF4FC}\textbf{51.60} \\
\specialrule{0.95pt}{1.5pt}{0.8pt}\specialrule{0.35pt}{0pt}{1.5pt}
 & \textit{\textcolor[HTML]{64748B}{Full frozen teacher (100\%)}} & \textcolor[HTML]{64748B}{81.59} & \textcolor[HTML]{64748B}{82.57} & \textcolor[HTML]{64748B}{84.33} & \textcolor[HTML]{64748B}{95.10} & \textcolor[HTML]{64748B}{87.77} & \textcolor[HTML]{64748B}{83.42} & \textcolor[HTML]{64748B}{69.02} & \textcolor[HTML]{64748B}{43.75} & \textcolor[HTML]{64748B}{82.83} & \textcolor[HTML]{64748B}{78.93} \\*
\multicolumn{1}{c}{} & \multicolumn{11}{@{}l@{}}{\rule[-1.6pt]{0pt}{6.6pt}\kern\cmidrulekern\leaders\hbox to 5.0pt{\hss\textcolor[HTML]{334155}{\rule[1.9pt]{3.0pt}{0.75pt}}\hss}\hskip 0pt plus 1filll\kern\cmidrulekern} \\*
 & Frequency~\cite{mcsuite} & 48.11 & 44.12 & 41.18 & 56.11 & 54.18 & 49.27 & 40.30 & 13.75 & 32.39 & 42.16 \\*
 & Routing mass~\cite{gatingscore} & 53.83 & 49.59 & 44.58 & 62.11 & 58.54 & 53.17 & 44.75 & 14.06 & 33.46 & 46.01 \\*
 & EAN~\cite{mcsuite} & 49.69 & 46.59 & 40.25 & 59.14 & 57.76 & 53.73 & 36.51 & 16.72 & 37.12 & 44.17 \\*
 & NAEE~\cite{naee} & \textbf{63.32} & \underline{61.18} & \textbf{51.99} & \textbf{71.23} & \textbf{70.24} & \textbf{63.29} & \textbf{52.24} & 15.39 & \underline{40.03} & \textbf{54.32} \\*
 & REAP~\cite{reap} & 58.04 & 54.32 & 46.71 & 67.22 & 65.70 & 61.89 & 44.74 & 16.25 & 37.69 & 50.28 \\*
 & RCS~\cite{razor} & 55.72 & 50.41 & 43.08 & 65.99 & 63.21 & 59.05 & 39.70 & \textbf{18.05} & 39.02 & 48.25 \\*
 & RCS-LOO~\cite{razor} & 57.77 & 51.36 & 45.12 & 67.56 & 64.64 & 60.15 & 42.87 & 16.95 & 39.77 & 49.58 \\*
 & RAZOR~\cite{razor} & 57.97 & 55.02 & 47.94 & 67.21 & 65.05 & 61.87 & 45.13 & \underline{17.58} & \textbf{40.66} & 50.94 \\*
\multirow{-11}{*}[2.0pt]{\rotatebox[origin=c]{90}{\fontsize{5.8pt}{6.5pt}\selectfont\shortstack{\textbf{Qwen3.8-}\\[-0.8pt]\textbf{Flash-Next}}}} & \cellcolor[HTML]{EEF4FC}\textbf{\method} & \cellcolor[HTML]{EEF4FC}\underline{62.64} & \cellcolor[HTML]{EEF4FC}\textbf{62.01} & \cellcolor[HTML]{EEF4FC}\underline{50.22} & \cellcolor[HTML]{EEF4FC}\underline{69.64} & \cellcolor[HTML]{EEF4FC}\underline{69.63} & \cellcolor[HTML]{EEF4FC}\underline{63.21} & \cellcolor[HTML]{EEF4FC}\underline{52.10} & \cellcolor[HTML]{EEF4FC}15.62 & \cellcolor[HTML]{EEF4FC}39.20 & \cellcolor[HTML]{EEF4FC}\underline{53.81} \\
\specialrule{0.95pt}{1.5pt}{0.8pt}\specialrule{0.35pt}{0pt}{1.5pt}
 & \textit{\textcolor[HTML]{64748B}{Full frozen teacher (100\%)}} & \textcolor[HTML]{64748B}{81.59} & \textcolor[HTML]{64748B}{76.32} & \textcolor[HTML]{64748B}{79.89} & \textcolor[HTML]{64748B}{94.31} & \textcolor[HTML]{64748B}{89.45} & \textcolor[HTML]{64748B}{82.81} & \textcolor[HTML]{64748B}{63.14} & \textcolor[HTML]{64748B}{38.75} & \textcolor[HTML]{64748B}{82.32} & \textcolor[HTML]{64748B}{76.51} \\*
\multicolumn{1}{c}{} & \multicolumn{11}{@{}l@{}}{\rule[-1.6pt]{0pt}{6.6pt}\kern\cmidrulekern\leaders\hbox to 5.0pt{\hss\textcolor[HTML]{334155}{\rule[1.9pt]{3.0pt}{0.75pt}}\hss}\hskip 0pt plus 1filll\kern\cmidrulekern} \\*
 & Frequency~\cite{mcsuite} & 40.80 & 23.97 & 29.36 & 53.94 & 38.41 & 30.53 & 30.08 & 8.20 & 20.64 & 30.66 \\*
 & Routing mass~\cite{gatingscore} & 49.00 & 39.64 & 35.51 & 58.52 & 52.91 & 47.74 & 35.94 & 10.00 & 27.27 & 39.62 \\*
 & EAN~\cite{mcsuite} & 50.63 & 46.46 & 41.36 & 58.05 & 60.91 & 64.74 & 36.60 & 15.55 & 39.02 & 45.92 \\*
 & NAEE~\cite{naee} & 53.04 & 47.66 & 41.25 & 61.49 & 62.03 & 60.25 & 38.66 & 14.30 & 34.60 & 45.92 \\*
 & REAP~\cite{reap} & 52.06 & \underline{48.27} & 41.19 & 59.02 & 63.13 & 61.37 & 37.96 & 15.86 & 39.14 & 46.44 \\*
 & RCS~\cite{razor} & 51.70 & 46.50 & 41.11 & 59.33 & 64.37 & 64.69 & 36.55 & 15.86 & \underline{39.90} & 46.67 \\*
 & RCS-LOO~\cite{razor} & \underline{54.17} & 47.82 & \textbf{43.46} & 61.34 & 64.56 & \textbf{65.83} & 38.05 & \underline{16.02} & \textbf{40.40} & \underline{47.96} \\*
 & RAZOR~\cite{razor} & 53.20 & 48.19 & \underline{43.44} & \underline{61.78} & \textbf{66.04} & \underline{64.97} & \underline{38.99} & \textbf{16.17} & \textbf{40.40} & \textbf{48.13} \\*
\multirow{-11}{*}[2.0pt]{\rotatebox[origin=c]{90}{\fontsize{5.8pt}{6.5pt}\selectfont\shortstack{\textbf{GLM-5.3-}\\[-0.8pt]\textbf{Flash}}}} & \cellcolor[HTML]{EEF4FC}\textbf{\method} & \cellcolor[HTML]{EEF4FC}\textbf{55.41} & \cellcolor[HTML]{EEF4FC}\textbf{50.25} & \cellcolor[HTML]{EEF4FC}40.86 & \cellcolor[HTML]{EEF4FC}\textbf{62.69} & \cellcolor[HTML]{EEF4FC}\underline{65.04} & \cellcolor[HTML]{EEF4FC}64.01 & \cellcolor[HTML]{EEF4FC}\textbf{40.55} & \cellcolor[HTML]{EEF4FC}15.78 & \cellcolor[HTML]{EEF4FC}35.29 & \cellcolor[HTML]{EEF4FC}47.76 \\
\specialrule{0.95pt}{1.5pt}{0.8pt}\specialrule{0.35pt}{0pt}{1.5pt}
 & \textit{\textcolor[HTML]{64748B}{Full frozen teacher (100\%)}} & \textcolor[HTML]{64748B}{79.99} & \textcolor[HTML]{64748B}{77.63} & \textcolor[HTML]{64748B}{85.67} & \textcolor[HTML]{64748B}{93.04} & \textcolor[HTML]{64748B}{84.79} & \textcolor[HTML]{64748B}{78.73} & \textcolor[HTML]{64748B}{64.38} & \textcolor[HTML]{64748B}{51.88} & \textcolor[HTML]{64748B}{87.37} & \textcolor[HTML]{64748B}{78.16} \\*
\multicolumn{1}{c}{} & \multicolumn{11}{@{}l@{}}{\rule[-1.6pt]{0pt}{6.6pt}\kern\cmidrulekern\leaders\hbox to 5.0pt{\hss\textcolor[HTML]{334155}{\rule[1.9pt]{3.0pt}{0.75pt}}\hss}\hskip 0pt plus 1filll\kern\cmidrulekern} \\*
 & Frequency~\cite{mcsuite} & 61.59 & 53.08 & 54.08 & 74.57 & 61.95 & 56.14 & 50.24 & 26.17 & 47.92 & 53.97 \\*
 & Routing mass~\cite{gatingscore} & 63.81 & 55.76 & 55.54 & 76.04 & 64.52 & 59.27 & 51.35 & 27.03 & 49.68 & 55.89 \\*
 & EAN~\cite{mcsuite} & 52.54 & 45.02 & 45.93 & 64.29 & 56.41 & 55.50 & 40.17 & 20.23 & 39.39 & 46.61 \\*
 & NAEE~\cite{naee} & \underline{68.57} & \underline{61.68} & \underline{62.28} & \underline{80.15} & \underline{72.51} & \underline{67.86} & \underline{54.51} & \underline{28.91} & \underline{52.90} & \underline{61.04} \\*
 & REAP~\cite{reap} & 59.62 & 53.50 & 52.57 & 72.44 & 65.75 & 60.44 & 45.04 & 24.77 & 43.62 & 53.08 \\*
 & RCS~\cite{razor} & 57.76 & 52.47 & 51.40 & 70.58 & 64.37 & 60.59 & 45.05 & 24.30 & 44.44 & 52.33 \\*
 & RCS-LOO~\cite{razor} & 60.48 & 54.03 & 52.40 & 74.46 & 66.33 & 62.68 & 45.77 & 24.84 & 44.44 & 53.94 \\*
 & RAZOR~\cite{razor} & 60.85 & 54.52 & 54.43 & 74.22 & 65.22 & 61.50 & 46.25 & 25.55 & 45.71 & 54.25 \\*
\multirow{-11}{*}[2.0pt]{\rotatebox[origin=c]{90}{\fontsize{5.8pt}{6.5pt}\selectfont\shortstack{\textbf{DeepSeek-}\\[-0.8pt]\textbf{V4.1-Flash}}}} & \cellcolor[HTML]{EEF4FC}\textbf{\method} & \cellcolor[HTML]{EEF4FC}\textbf{70.62} & \cellcolor[HTML]{EEF4FC}\textbf{64.19} & \cellcolor[HTML]{EEF4FC}\textbf{63.42} & \cellcolor[HTML]{EEF4FC}\textbf{83.00} & \cellcolor[HTML]{EEF4FC}\textbf{73.25} & \cellcolor[HTML]{EEF4FC}\textbf{69.56} & \cellcolor[HTML]{EEF4FC}\textbf{55.94} & \cellcolor[HTML]{EEF4FC}\textbf{28.98} & \cellcolor[HTML]{EEF4FC}\textbf{54.23} & \cellcolor[HTML]{EEF4FC}\textbf{62.58} \\
\end{longtable}\endgroup

\subsection{Per-Capacity Ordering Tables}
Tables~\ref{tab:tf-all-vl} to~\ref{tab:tf-all-ds41} provide the complete per-capacity results for all seven backbones. Single-pass heuristics remain close to \method\ near full capacity ($\ge 50\%$ experts). Across the four tightest capacities ($\le 25\%$ experts), however, \method\ outperforms the strongest baseline on all four $128$- to $256$-expert Qwen backbones and on $384$-expert DeepSeek-V4.1-Flash. Specifically, it reaches $20.02$ \vs $9.02$ (NAEE) on Qwen3-VL-30B-A3B-Thinking, $24.32$ \vs $21.38$ (RCS) on Qwen3.5-35B-A3B, $22.56$ \vs $21.08$ (REAP) on Qwen3.6-35B-A3B, $31.66$ \vs $26.56$ (NAEE) and $25.48$ (REAP) on Qwen3.5-122B-A10B, and $48.24$ \vs $44.92$ (NAEE, $+3.33$) and $35.38$ (Routing mass, $+12.86$) on DeepSeek-V4.1-Flash. On 512-expert Qwen3.8-Flash-Next, \method\ outperforms every single-pass baseline without rerouting by $+5.37$ points at $\le 25\%$ experts (31.99 \vs 26.62 for RAZOR), while routing-aware NAEE scores slightly higher (33.06). On GLM-5.3-Flash, RAZOR scores slightly higher than \method\ across the tightest four tiers (25.15 \vs 23.64). At the tightest $1/16$ to $1/8$ budgets (up to $93.75\%$ of routed experts removed without weight updates), all training-free methods incur sharp drops and near-zero scores as activation drift causes incomplete outputs scored zero under Appendix~\ref{app:eval}. Stage-2 joint recovery resolves this collapse, lifting $1/16$-capacity accuracy from $0.05$ to $29.92$ on Qwen3-VL-30B-A3B-Thinking and from $5.15$ to $41.72$ on Qwen3.5-35B-A3B (Appendix~\ref{app:extended-recovery}).
\clearpage

\begin{table}[p]\centering
\caption{\small \textbf{Per-Capacity Training-Free Ordering Results on Qwen3-VL-30B-A3B-Thinking.} Each block compares all ordering methods before recovery at target expert count (\textit{Exp.}) and resident BF16 weight memory (\textit{GiB}), alongside the shared full-capacity teacher. Columns report all nine benchmarks and their unrounded \textit{Mean}, with best compressed-tier scores \textbf{bolded}.}\label{tab:tf-all-vl}
\scriptsize\setlength{\tabcolsep}{5.05pt}\renewcommand{\arraystretch}{0.95}\setlength{\aboverulesep}{1.8pt}\setlength{\belowrulesep}{2.0pt}
\begin{tabular}{@{}ccl*{10}{c}@{}}\toprule
\raisebox{4.2pt}{\textbf{Exp.}} & \raisebox{4.2pt}{\textbf{GiB}} & \raisebox{4.2pt}{\textbf{Ordering Method}} & \raisebox{4.2pt}{\textbf{MMStar}} & \textbf{\shortstack{MathVision\\mini}} & \raisebox{4.2pt}{\textbf{MMMU}} & \textbf{\shortstack{MMBench\\EN}} & \textbf{\shortstack{MathVista\\mini}} & \textbf{\shortstack{ChartX\\QA}} & \textbf{\shortstack{Omni\\Spatial}} & \textbf{\shortstack{Frontier\\Sci.}} & \textbf{\shortstack{GPQA\\Diamond}} & \raisebox{4.2pt}{\textbf{Mean}} \\
\midrule
 &  & Frequency & 0.00 & 0.00 & 0.00 & 0.00 & 0.00 & 0.00 & 0.00 & 0.00 & 0.00 & 0.00 \\
 &  & Routing mass & 0.00 & 0.00 & 0.00 & 0.00 & 0.00 & 0.00 & 0.00 & 0.00 & 0.00 & 0.00 \\
 &  & EAN & 0.40 & 0.00 & 0.00 & 0.06 & 2.86 & 0.00 & 0.07 & 0.00 & 0.00 & 0.38 \\
 &  & NAEE & 0.00 & 0.00 & 0.00 & 0.00 & 0.00 & 0.00 & 0.00 & 0.00 & 0.00 & 0.00 \\
 &  & REAP & \textbf{0.54} & 0.00 & \textbf{0.11} & \textbf{0.19} & \textbf{4.71} & 0.00 & \textbf{0.33} & 0.00 & \textbf{2.53} & \textbf{0.93} \\
 &  & RCS & 0.00 & 0.00 & 0.00 & 0.00 & 0.10 & 0.00 & 0.07 & 0.00 & 0.00 & 0.02 \\
 &  & RCS-LOO & 0.00 & 0.00 & 0.00 & 0.00 & 0.05 & 0.00 & 0.00 & 0.00 & 0.00 & 0.01 \\
 &  & RAZOR & 0.00 & 0.00 & 0.00 & 0.00 & 0.13 & 0.00 & 0.00 & 0.00 & 0.00 & 0.01 \\
\multirow{-9}{*}{8} & \multirow{-9}{*}{7.23} & \cellcolor[HTML]{EEF4FC}\textbf{\method} & \cellcolor[HTML]{EEF4FC}0.00 & \cellcolor[HTML]{EEF4FC}0.00 & \cellcolor[HTML]{EEF4FC}0.00 & \cellcolor[HTML]{EEF4FC}0.04 & \cellcolor[HTML]{EEF4FC}0.45 & \cellcolor[HTML]{EEF4FC}0.00 & \cellcolor[HTML]{EEF4FC}0.00 & \cellcolor[HTML]{EEF4FC}0.00 & \cellcolor[HTML]{EEF4FC}0.00 & \cellcolor[HTML]{EEF4FC}0.05 \\
\midrule
 &  & Frequency & 0.00 & 0.00 & 0.00 & 0.00 & 0.00 & 0.00 & 0.00 & 0.00 & 0.00 & 0.00 \\
 &  & Routing mass & 0.00 & 0.00 & 0.00 & 0.00 & 0.00 & 0.00 & 0.00 & 0.00 & 0.00 & 0.00 \\
 &  & EAN & 0.00 & 0.00 & 0.00 & 0.00 & 0.00 & 0.00 & 0.00 & 0.00 & 0.00 & 0.00 \\
 &  & NAEE & 0.00 & 0.00 & 0.00 & 0.00 & 0.00 & 0.00 & 0.00 & 0.00 & 0.00 & 0.00 \\
 &  & REAP & 0.00 & 0.00 & 0.22 & 0.04 & 0.00 & 0.00 & 0.07 & 0.00 & 1.01 & 0.15 \\
 &  & RCS & 0.07 & 0.00 & 0.00 & 0.00 & 0.19 & 0.00 & 0.00 & 0.00 & 0.00 & 0.03 \\
 &  & RCS-LOO & 0.00 & 0.00 & 0.00 & 0.04 & 0.05 & 0.00 & 0.07 & 0.00 & 1.52 & 0.19 \\
 &  & RAZOR & 0.20 & 0.00 & \textbf{1.00} & 0.15 & 0.94 & 0.00 & 0.20 & 0.00 & \textbf{3.03} & 0.61 \\
\multirow{-9}{*}{16} & \multirow{-9}{*}{10.60} & \cellcolor[HTML]{EEF4FC}\textbf{\method} & \cellcolor[HTML]{EEF4FC}\textbf{7.03} & \cellcolor[HTML]{EEF4FC}\textbf{0.33} & \cellcolor[HTML]{EEF4FC}0.33 & \cellcolor[HTML]{EEF4FC}\textbf{7.21} & \cellcolor[HTML]{EEF4FC}\textbf{5.59} & \cellcolor[HTML]{EEF4FC}\textbf{2.08} & \cellcolor[HTML]{EEF4FC}\textbf{3.20} & \cellcolor[HTML]{EEF4FC}0.00 & \cellcolor[HTML]{EEF4FC}0.00 & \cellcolor[HTML]{EEF4FC}\textbf{2.86} \\
\midrule
 &  & Frequency & 0.00 & 0.00 & 0.00 & 0.00 & 0.00 & 0.00 & 0.00 & 0.00 & 0.00 & 0.00 \\
 &  & Routing mass & 0.00 & 0.00 & 0.00 & 0.00 & 0.00 & 0.00 & 0.00 & 0.00 & 0.00 & 0.00 \\
 &  & EAN & 0.00 & 0.00 & 0.00 & 0.02 & 0.10 & 0.00 & 0.00 & 0.00 & 0.51 & 0.07 \\
 &  & NAEE & 5.76 & 0.33 & 0.44 & 5.21 & 5.15 & 0.00 & 2.61 & 0.00 & 0.00 & 2.17 \\
 &  & REAP & 0.13 & 0.00 & 0.00 & 0.39 & 0.87 & 0.26 & 0.33 & 0.00 & 0.51 & 0.28 \\
 &  & RCS & 0.00 & 0.00 & 0.00 & 0.00 & 0.50 & 0.09 & 0.00 & 0.00 & 0.51 & 0.12 \\
 &  & RCS-LOO & 3.35 & 0.00 & 1.44 & 5.63 & 8.62 & 6.25 & 3.39 & 0.00 & 2.53 & 3.47 \\
 &  & RAZOR & 0.67 & 0.00 & 0.11 & 1.25 & 4.08 & 1.74 & 0.26 & 0.00 & 1.52 & 1.07 \\
\multirow{-9}{*}{24} & \multirow{-9}{*}{13.98} & \cellcolor[HTML]{EEF4FC}\textbf{\method} & \cellcolor[HTML]{EEF4FC}\textbf{42.77} & \cellcolor[HTML]{EEF4FC}\textbf{27.96} & \cellcolor[HTML]{EEF4FC}\textbf{25.56} & \cellcolor[HTML]{EEF4FC}\textbf{52.57} & \cellcolor[HTML]{EEF4FC}\textbf{54.75} & \cellcolor[HTML]{EEF4FC}\textbf{39.15} & \cellcolor[HTML]{EEF4FC}\textbf{31.51} & \cellcolor[HTML]{EEF4FC}0.00 & \cellcolor[HTML]{EEF4FC}\textbf{5.05} & \cellcolor[HTML]{EEF4FC}\textbf{31.04} \\
\midrule
 &  & Frequency & 0.00 & 0.00 & 0.00 & 0.00 & 0.00 & 0.00 & 0.00 & 0.00 & 0.00 & 0.00 \\
 &  & Routing mass & 0.00 & 0.00 & 0.00 & 0.00 & 0.00 & 0.00 & 0.00 & 0.00 & 0.00 & 0.00 \\
 &  & EAN & 0.67 & 0.00 & 0.00 & 1.16 & 1.11 & 2.95 & 0.85 & 0.00 & 0.00 & 0.75 \\
 &  & NAEE & 51.81 & 34.54 & 33.44 & 60.03 & 48.60 & 28.73 & 37.57 & \textbf{1.25} & 9.09 & 33.90 \\
 &  & REAP & 27.71 & 6.91 & 14.33 & 34.68 & 39.58 & 34.38 & 20.35 & 0.00 & 2.02 & 20.00 \\
 &  & RCS & 24.30 & 0.33 & 5.33 & 33.04 & 16.26 & 16.58 & 13.44 & 0.00 & 0.00 & 12.14 \\
 &  & RCS-LOO & 29.32 & 2.63 & 9.33 & 44.12 & 30.94 & 30.30 & 13.57 & 0.00 & 5.05 & 18.36 \\
 &  & RAZOR & 23.09 & 1.64 & 6.33 & 38.50 & 26.52 & 25.78 & 18.40 & 0.00 & 0.00 & 15.58 \\
\multirow{-9}{*}{32} & \multirow{-9}{*}{17.36} & \cellcolor[HTML]{EEF4FC}\textbf{\method} & \cellcolor[HTML]{EEF4FC}\textbf{61.31} & \cellcolor[HTML]{EEF4FC}\textbf{49.01} & \cellcolor[HTML]{EEF4FC}\textbf{41.33} & \cellcolor[HTML]{EEF4FC}\textbf{74.25} & \cellcolor[HTML]{EEF4FC}\textbf{68.05} & \cellcolor[HTML]{EEF4FC}\textbf{59.11} & \cellcolor[HTML]{EEF4FC}\textbf{41.16} & \cellcolor[HTML]{EEF4FC}\textbf{1.25} & \cellcolor[HTML]{EEF4FC}\textbf{19.70} & \cellcolor[HTML]{EEF4FC}\textbf{46.13} \\
\midrule
 &  & Frequency & 6.63 & 2.96 & 4.56 & 7.06 & 8.80 & 3.04 & 6.39 & 0.62 & 1.52 & 4.62 \\
 &  & Routing mass & 45.58 & 28.95 & 34.67 & 65.41 & 47.22 & 31.77 & 39.14 & 1.88 & 11.62 & 34.03 \\
 &  & EAN & 54.22 & 26.64 & 28.44 & 70.97 & 62.13 & 58.68 & 30.85 & 1.25 & 5.56 & 37.64 \\
 &  & NAEE & 70.95 & \textbf{57.57} & 57.78 & \textbf{86.50} & 77.19 & 64.41 & \textbf{47.75} & \textbf{7.50} & 36.36 & 56.22 \\
 &  & REAP & 67.34 & 51.97 & 49.89 & 82.43 & 73.84 & 64.06 & 43.90 & 3.12 & 27.78 & 51.59 \\
 &  & RCS & 65.33 & 48.68 & 47.78 & 84.57 & 74.44 & 62.76 & 45.99 & 6.25 & 19.70 & 50.61 \\
 &  & RCS-LOO & 67.07 & 51.32 & 51.00 & 85.76 & 75.27 & 63.37 & 45.34 & 4.38 & 26.77 & 52.25 \\
 &  & RAZOR & 63.45 & 37.83 & 46.11 & 84.36 & 70.16 & 61.98 & 42.40 & 2.50 & 19.70 & 47.61 \\
\multirow{-9}{*}{48} & \multirow{-9}{*}{24.11} & \cellcolor[HTML]{EEF4FC}\textbf{\method} & \cellcolor[HTML]{EEF4FC}\textbf{71.35} & \cellcolor[HTML]{EEF4FC}\textbf{57.57} & \cellcolor[HTML]{EEF4FC}\textbf{58.67} & \cellcolor[HTML]{EEF4FC}85.20 & \cellcolor[HTML]{EEF4FC}\textbf{77.48} & \cellcolor[HTML]{EEF4FC}\textbf{64.76} & \cellcolor[HTML]{EEF4FC}45.40 & \cellcolor[HTML]{EEF4FC}5.62 & \cellcolor[HTML]{EEF4FC}\textbf{41.41} & \cellcolor[HTML]{EEF4FC}\textbf{56.38} \\
\midrule
 &  & Frequency & 66.53 & 40.79 & 48.11 & 86.54 & 65.69 & 57.20 & 48.01 & 6.25 & 24.24 & 49.26 \\
 &  & Routing mass & 70.75 & 52.30 & 62.56 & 88.35 & 77.66 & 65.02 & \textbf{49.58} & 10.00 & 42.42 & 57.63 \\
 &  & EAN & 67.60 & 52.96 & 52.78 & 83.43 & 73.50 & 64.06 & 44.81 & 7.50 & 34.85 & 53.50 \\
 &  & NAEE & \textbf{73.43} & 58.88 & \textbf{68.56} & \textbf{90.12} & 78.33 & 67.71 & 47.49 & \textbf{16.88} & \textbf{55.05} & \textbf{61.83} \\
 &  & REAP & 70.48 & 55.59 & 60.67 & 86.57 & 77.57 & 65.28 & 45.21 & 12.50 & 46.97 & 57.87 \\
 &  & RCS & 71.42 & 56.91 & 62.78 & 89.16 & 78.52 & 67.27 & 46.44 & 16.25 & 46.46 & 59.47 \\
 &  & RCS-LOO & 71.42 & 56.25 & 65.11 & 89.41 & 77.89 & 67.71 & 46.71 & 14.37 & 46.46 & 59.48 \\
 &  & RAZOR & 71.22 & 56.58 & 65.11 & 88.75 & 78.57 & 65.89 & 45.79 & 14.37 & 41.92 & 58.69 \\
\multirow{-9}{*}{64} & \multirow{-9}{*}{30.86} & \cellcolor[HTML]{EEF4FC}\textbf{\method} & \cellcolor[HTML]{EEF4FC}72.42 & \cellcolor[HTML]{EEF4FC}\textbf{61.84} & \cellcolor[HTML]{EEF4FC}67.33 & \cellcolor[HTML]{EEF4FC}89.49 & \cellcolor[HTML]{EEF4FC}\textbf{79.75} & \cellcolor[HTML]{EEF4FC}\textbf{67.80} & \cellcolor[HTML]{EEF4FC}47.75 & \cellcolor[HTML]{EEF4FC}15.00 & \cellcolor[HTML]{EEF4FC}54.55 & \cellcolor[HTML]{EEF4FC}61.77 \\
\midrule
 &  & Frequency & 74.50 & \textbf{65.46} & 73.00 & 91.78 & 79.39 & 67.36 & \textbf{50.75} & 16.88 & 65.15 & 64.92 \\
 &  & Routing mass & \textbf{74.90} & 62.83 & 73.22 & 91.69 & 79.94 & 68.75 & 49.45 & 17.50 & 63.13 & 64.60 \\
 &  & EAN & 73.03 & 60.86 & 72.22 & 90.47 & 79.72 & 66.06 & 48.60 & 30.00 & 64.14 & 65.01 \\
 &  & NAEE & 73.83 & 59.54 & \textbf{74.56} & \textbf{91.84} & \textbf{80.48} & 67.97 & 50.03 & 26.88 & 71.21 & 66.26 \\
 &  & REAP & 73.09 & 61.18 & 71.78 & 91.13 & \textbf{80.48} & \textbf{68.92} & 49.97 & \textbf{31.25} & 69.19 & 66.33 \\
 &  & RCS & 73.96 & 62.83 & 72.11 & 91.30 & 80.24 & 67.36 & 49.05 & 30.63 & 72.73 & \textbf{66.69} \\
 &  & RCS-LOO & 73.09 & 61.18 & 72.22 & 91.38 & 79.63 & 67.01 & 49.18 & \textbf{31.25} & \textbf{73.23} & 66.47 \\
 &  & RAZOR & 73.49 & 61.84 & 71.00 & 91.24 & 80.30 & 68.23 & 48.53 & 24.38 & 68.69 & 65.30 \\
\multirow{-9}{*}{96} & \multirow{-9}{*}{44.37} & \cellcolor[HTML]{EEF4FC}\textbf{\method} & \cellcolor[HTML]{EEF4FC}74.36 & \cellcolor[HTML]{EEF4FC}63.49 & \cellcolor[HTML]{EEF4FC}73.33 & \cellcolor[HTML]{EEF4FC}91.80 & \cellcolor[HTML]{EEF4FC}80.07 & \cellcolor[HTML]{EEF4FC}68.06 & \cellcolor[HTML]{EEF4FC}48.47 & \cellcolor[HTML]{EEF4FC}25.00 & \cellcolor[HTML]{EEF4FC}69.70 & \cellcolor[HTML]{EEF4FC}66.03 \\
\specialrule{0.95pt}{2.0pt}{1.0pt}\specialrule{0.35pt}{0pt}{2.0pt}
\textcolor[HTML]{64748B}{128} & \textcolor[HTML]{64748B}{57.87} & \textit{\textcolor[HTML]{64748B}{Full frozen teacher (100\%)}} & \textcolor[HTML]{64748B}{74.83} & \textcolor[HTML]{64748B}{61.84} & \textcolor[HTML]{64748B}{75.89} & \textcolor[HTML]{64748B}{92.48} & \textcolor[HTML]{64748B}{81.31} & \textcolor[HTML]{64748B}{67.71} & \textcolor[HTML]{64748B}{50.36} & \textcolor[HTML]{64748B}{31.25} & \textcolor[HTML]{64748B}{73.74} & \textcolor[HTML]{64748B}{67.71} \\
\bottomrule\end{tabular}
\end{table}

\clearpage
\begin{table}[p]\centering
\caption{\small \textbf{Per-Capacity Training-Free Ordering Results on Qwen3.5-35B-A3B.} Each block compares all ordering methods before recovery at target expert count (\textit{Exp.}) and resident BF16 weight memory (\textit{GiB}), alongside the shared full-capacity teacher. Columns report all nine benchmarks and their unrounded \textit{Mean}, with best compressed-tier scores \textbf{bolded}.}\label{tab:tf-all-q35}
\scriptsize\setlength{\tabcolsep}{5.05pt}\renewcommand{\arraystretch}{0.95}\setlength{\aboverulesep}{1.8pt}\setlength{\belowrulesep}{2.0pt}
\begin{tabular}{@{}ccl*{10}{c}@{}}\toprule
\raisebox{4.2pt}{\textbf{Exp.}} & \raisebox{4.2pt}{\textbf{GiB}} & \raisebox{4.2pt}{\textbf{Ordering Method}} & \raisebox{4.2pt}{\textbf{MMStar}} & \textbf{\shortstack{MathVision\\mini}} & \raisebox{4.2pt}{\textbf{MMMU}} & \textbf{\shortstack{MMBench\\EN}} & \textbf{\shortstack{MathVista\\mini}} & \textbf{\shortstack{ChartX\\QA}} & \textbf{\shortstack{Omni\\Spatial}} & \textbf{\shortstack{Frontier\\Sci.}} & \textbf{\shortstack{GPQA\\Diamond}} & \raisebox{4.2pt}{\textbf{Mean}} \\
\midrule
 &  & Frequency & 0.74 & 0.33 & 0.56 & 1.14 & 1.75 & 0.17 & 0.78 & 0.00 & 2.02 & 0.83 \\
 &  & Routing mass & 0.47 & 0.00 & 0.00 & 0.35 & 1.19 & 0.26 & 0.33 & 0.00 & 0.00 & 0.29 \\
 &  & EAN & 0.27 & 0.00 & 0.11 & 0.12 & 1.85 & 0.17 & 0.46 & 0.00 & 0.00 & 0.33 \\
 &  & NAEE & 1.34 & 0.00 & 1.11 & 3.45 & 1.86 & 0.52 & 1.17 & 0.00 & 1.01 & 1.16 \\
 &  & REAP & 0.54 & 0.00 & 0.78 & 1.27 & 3.48 & 0.26 & 0.65 & 0.00 & 1.52 & 0.94 \\
 &  & RCS & 1.00 & 0.66 & 0.67 & 1.10 & 6.20 & 1.13 & 0.39 & 0.00 & \textbf{3.03} & 1.58 \\
 &  & RCS-LOO & 0.20 & 0.00 & 0.00 & 0.29 & 2.07 & 0.95 & 0.13 & 0.00 & 1.01 & 0.52 \\
 &  & RAZOR & 0.47 & 0.33 & 0.22 & 0.52 & 5.74 & 0.78 & 0.46 & 0.00 & 0.51 & 1.00 \\
\multirow{-9}{*}{16} & \multirow{-9}{*}{9.11} & \cellcolor[HTML]{EEF4FC}\textbf{\method} & \cellcolor[HTML]{EEF4FC}\textbf{4.62} & \cellcolor[HTML]{EEF4FC}\textbf{1.32} & \cellcolor[HTML]{EEF4FC}\textbf{4.11} & \cellcolor[HTML]{EEF4FC}\textbf{7.66} & \cellcolor[HTML]{EEF4FC}\textbf{13.30} & \cellcolor[HTML]{EEF4FC}\textbf{5.12} & \cellcolor[HTML]{EEF4FC}\textbf{7.05} & \cellcolor[HTML]{EEF4FC}\textbf{0.62} & \cellcolor[HTML]{EEF4FC}2.53 & \cellcolor[HTML]{EEF4FC}\textbf{5.15} \\
\midrule
 &  & Frequency & 3.41 & 0.00 & 1.33 & 4.94 & 3.97 & 1.30 & 3.39 & 0.00 & 0.51 & 2.10 \\
 &  & Routing mass & 2.01 & 0.00 & 0.89 & 2.80 & 4.32 & 1.48 & 1.44 & 0.00 & 0.00 & 1.44 \\
 &  & EAN & 8.77 & 2.96 & 5.33 & 12.92 & 20.47 & 17.80 & 5.81 & 0.00 & \textbf{3.54} & 8.62 \\
 &  & NAEE & 13.19 & 0.66 & 4.00 & 18.00 & 18.18 & 14.58 & 8.41 & 0.00 & 0.00 & 8.56 \\
 &  & REAP & 6.43 & 2.30 & 4.11 & 9.14 & 24.62 & 15.45 & 5.48 & 0.00 & 2.02 & 7.73 \\
 &  & RCS & \textbf{21.82} & 4.61 & \textbf{9.78} & \textbf{28.53} & \textbf{34.91} & \textbf{33.25} & \textbf{14.16} & \textbf{0.62} & 1.01 & \textbf{16.52} \\
 &  & RCS-LOO & 14.86 & 5.92 & 6.89 & 21.24 & 23.84 & 23.26 & 10.11 & 0.00 & 2.02 & 12.02 \\
 &  & RAZOR & 16.06 & 4.93 & 6.11 & 26.58 & 27.97 & 27.86 & 10.96 & \textbf{0.62} & 2.53 & 13.74 \\
\multirow{-9}{*}{32} & \multirow{-9}{*}{12.86} & \cellcolor[HTML]{EEF4FC}\textbf{\method} & \cellcolor[HTML]{EEF4FC}19.41 & \cellcolor[HTML]{EEF4FC}\textbf{10.20} & \cellcolor[HTML]{EEF4FC}4.89 & \cellcolor[HTML]{EEF4FC}22.57 & \cellcolor[HTML]{EEF4FC}33.26 & \cellcolor[HTML]{EEF4FC}27.86 & \cellcolor[HTML]{EEF4FC}8.68 & \cellcolor[HTML]{EEF4FC}0.00 & \cellcolor[HTML]{EEF4FC}0.51 & \cellcolor[HTML]{EEF4FC}14.15 \\
\midrule
 &  & Frequency & 4.48 & 0.00 & 1.78 & 8.10 & 8.24 & 5.90 & 4.50 & 0.00 & 1.52 & 3.84 \\
 &  & Routing mass & 14.39 & 0.66 & 3.78 & 18.09 & 19.81 & 17.80 & 11.55 & 0.00 & 0.00 & 9.56 \\
 &  & EAN & 24.30 & 6.91 & 13.56 & 29.78 & 34.23 & 37.24 & 12.13 & 0.00 & 4.55 & 18.08 \\
 &  & NAEE & 36.61 & 25.33 & 12.11 & 42.36 & 52.98 & 50.17 & 25.05 & 0.00 & 0.00 & 27.18 \\
 &  & REAP & 34.14 & 22.70 & \textbf{18.56} & 40.30 & 49.22 & 46.18 & 23.94 & \textbf{1.88} & \textbf{15.15} & 28.01 \\
 &  & RCS & 36.61 & 11.51 & 17.67 & 48.46 & 43.64 & 42.19 & 23.42 & 0.00 & 0.00 & 24.83 \\
 &  & RCS-LOO & 27.04 & 5.26 & 10.22 & 42.32 & 36.07 & 44.10 & 14.22 & 0.00 & 1.01 & 20.03 \\
 &  & RAZOR & 34.27 & 5.26 & 15.89 & \textbf{52.45} & 39.51 & 44.27 & 17.94 & 0.00 & 1.01 & 23.40 \\
\multirow{-9}{*}{48} & \multirow{-9}{*}{16.61} & \cellcolor[HTML]{EEF4FC}\textbf{\method} & \cellcolor[HTML]{EEF4FC}\textbf{43.84} & \cellcolor[HTML]{EEF4FC}\textbf{38.82} & \cellcolor[HTML]{EEF4FC}17.78 & \cellcolor[HTML]{EEF4FC}48.46 & \cellcolor[HTML]{EEF4FC}\textbf{61.62} & \cellcolor[HTML]{EEF4FC}\textbf{54.95} & \cellcolor[HTML]{EEF4FC}\textbf{29.81} & \cellcolor[HTML]{EEF4FC}0.00 & \cellcolor[HTML]{EEF4FC}2.53 & \cellcolor[HTML]{EEF4FC}\textbf{33.09} \\
\midrule
 &  & Frequency & 24.30 & 2.63 & 9.89 & 31.23 & 25.38 & 22.57 & 15.92 & 0.00 & 0.51 & 14.71 \\
 &  & Routing mass & 41.10 & 11.18 & 11.11 & 50.66 & 42.54 & 41.84 & 28.96 & 0.00 & 1.01 & 25.38 \\
 &  & EAN & 39.76 & 23.36 & 20.22 & 38.62 & 53.68 & 50.43 & 18.13 & 3.12 & 12.12 & 28.83 \\
 &  & NAEE & \textbf{58.97} & 48.36 & 24.78 & 64.35 & 71.46 & 65.54 & 40.12 & 0.62 & 3.54 & 41.97 \\
 &  & REAP & 51.07 & \textbf{57.24} & \textbf{34.89} & 45.89 & 70.14 & 62.67 & 30.46 & \textbf{12.50} & \textbf{40.40} & \textbf{45.03} \\
 &  & RCS & 55.29 & 42.76 & 33.67 & \textbf{69.12} & 68.23 & 58.77 & 30.14 & 6.25 & 19.19 & 42.60 \\
 &  & RCS-LOO & 47.59 & 34.54 & 26.11 & 54.63 & 67.72 & 53.65 & 20.48 & 4.38 & 16.16 & 36.14 \\
 &  & RAZOR & 44.24 & 26.97 & 21.22 & 53.38 & 62.07 & 50.52 & 18.53 & 0.00 & 7.58 & 31.61 \\
\multirow{-9}{*}{64} & \multirow{-9}{*}{20.36} & \cellcolor[HTML]{EEF4FC}\textbf{\method} & \cellcolor[HTML]{EEF4FC}57.56 & \cellcolor[HTML]{EEF4FC}56.91 & \cellcolor[HTML]{EEF4FC}29.56 & \cellcolor[HTML]{EEF4FC}61.13 & \cellcolor[HTML]{EEF4FC}\textbf{74.23} & \cellcolor[HTML]{EEF4FC}\textbf{65.97} & \cellcolor[HTML]{EEF4FC}\textbf{44.68} & \cellcolor[HTML]{EEF4FC}2.50 & \cellcolor[HTML]{EEF4FC}11.62 & \cellcolor[HTML]{EEF4FC}44.91 \\
\midrule
 &  & Frequency & 51.20 & 21.05 & 15.11 & 66.65 & 48.74 & 49.31 & 39.79 & 0.00 & 1.01 & 32.54 \\
 &  & Routing mass & 64.12 & 40.79 & 28.56 & 76.16 & 66.75 & 70.83 & 49.90 & 0.00 & 4.04 & 44.57 \\
 &  & EAN & 70.48 & 66.12 & 57.33 & 74.77 & 79.54 & 71.88 & 50.75 & 25.00 & 60.10 & 61.77 \\
 &  & NAEE & 75.17 & \textbf{70.72} & 53.33 & 84.12 & 81.26 & 73.18 & 55.97 & 13.75 & 37.37 & 60.54 \\
 &  & REAP & 71.62 & 69.74 & 56.00 & 79.78 & 81.00 & 72.57 & 51.92 & 27.50 & 65.66 & 63.98 \\
 &  & RCS & 73.83 & 65.46 & 59.44 & 82.89 & 81.07 & 71.44 & 54.92 & 28.12 & 61.11 & 64.26 \\
 &  & RCS-LOO & 73.43 & 67.76 & \textbf{60.56} & 83.12 & 81.74 & 73.35 & 55.64 & 31.25 & 65.15 & \textbf{65.78} \\
 &  & RAZOR & 73.76 & 66.78 & 60.11 & 82.54 & 81.03 & 72.40 & 52.64 & \textbf{33.12} & \textbf{68.69} & 65.67 \\
\multirow{-9}{*}{96} & \multirow{-9}{*}{27.87} & \cellcolor[HTML]{EEF4FC}\textbf{\method} & \cellcolor[HTML]{EEF4FC}\textbf{75.30} & \cellcolor[HTML]{EEF4FC}69.41 & \cellcolor[HTML]{EEF4FC}58.56 & \cellcolor[HTML]{EEF4FC}\textbf{85.15} & \cellcolor[HTML]{EEF4FC}\textbf{82.76} & \cellcolor[HTML]{EEF4FC}\textbf{73.96} & \cellcolor[HTML]{EEF4FC}\textbf{57.66} & \cellcolor[HTML]{EEF4FC}18.75 & \cellcolor[HTML]{EEF4FC}56.06 & \cellcolor[HTML]{EEF4FC}64.18 \\
\midrule
 &  & Frequency & 66.40 & 48.68 & 34.89 & 81.06 & 70.03 & 71.27 & 52.71 & 1.25 & 7.07 & 48.15 \\
 &  & Routing mass & 69.61 & 52.63 & 42.11 & 83.24 & 73.12 & 73.18 & 56.56 & 1.25 & 8.59 & 51.14 \\
 &  & EAN & 74.63 & 66.78 & 65.00 & 85.36 & 81.93 & 74.31 & 55.45 & 26.88 & 69.19 & 66.61 \\
 &  & NAEE & 76.24 & \textbf{75.00} & 65.89 & 89.51 & \textbf{83.22} & 74.39 & 58.06 & 19.38 & 54.55 & 66.25 \\
 &  & REAP & 76.10 & 71.05 & 69.22 & 87.19 & 83.01 & 74.83 & 56.95 & 36.88 & 75.25 & 70.05 \\
 &  & RCS & 76.31 & 73.03 & 68.89 & 88.85 & 81.73 & 74.57 & 56.95 & 36.88 & 76.26 & 70.38 \\
 &  & RCS-LOO & 76.51 & 72.04 & 69.78 & 88.79 & 83.12 & \textbf{75.35} & 57.40 & 33.75 & 75.25 & 70.22 \\
 &  & RAZOR & 77.31 & 71.05 & \textbf{70.89} & 88.73 & 83.20 & 75.26 & 58.71 & \textbf{38.75} & \textbf{76.77} & \textbf{71.19} \\
\multirow{-9}{*}{128} & \multirow{-9}{*}{35.37} & \cellcolor[HTML]{EEF4FC}\textbf{\method} & \cellcolor[HTML]{EEF4FC}\textbf{77.38} & \cellcolor[HTML]{EEF4FC}73.68 & \cellcolor[HTML]{EEF4FC}70.11 & \cellcolor[HTML]{EEF4FC}\textbf{89.78} & \cellcolor[HTML]{EEF4FC}83.15 & \cellcolor[HTML]{EEF4FC}75.00 & \cellcolor[HTML]{EEF4FC}\textbf{59.30} & \cellcolor[HTML]{EEF4FC}23.75 & \cellcolor[HTML]{EEF4FC}66.67 & \cellcolor[HTML]{EEF4FC}68.76 \\
\midrule
 &  & Frequency & 78.18 & 71.71 & 73.11 & 92.15 & 84.43 & 74.91 & 59.30 & 11.25 & 35.35 & 64.49 \\
 &  & Routing mass & 77.44 & \textbf{75.99} & 75.33 & 92.46 & 84.07 & \textbf{79.69} & 60.01 & 20.62 & 48.99 & 68.29 \\
 &  & EAN & 78.38 & 73.03 & 77.22 & 90.84 & 82.91 & 76.30 & \textbf{60.93} & 30.63 & 68.69 & 70.99 \\
 &  & NAEE & 78.18 & 70.72 & 78.33 & \textbf{92.79} & \textbf{85.06} & 76.56 & 58.58 & 26.88 & 71.72 & 70.98 \\
 &  & REAP & 78.45 & 73.36 & 76.78 & 90.91 & 83.62 & 76.91 & 58.77 & 26.25 & 74.24 & 71.03 \\
 &  & RCS & 78.51 & 69.08 & 75.11 & 91.61 & 82.99 & 75.43 & 59.17 & 30.00 & 72.73 & 70.51 \\
 &  & RCS-LOO & 77.44 & 72.70 & 77.11 & 91.55 & 83.57 & 76.48 & 58.97 & 26.88 & \textbf{75.25} & 71.11 \\
 &  & RAZOR & \textbf{78.71} & 71.38 & 77.33 & 91.40 & 83.60 & 75.17 & 58.97 & \textbf{32.50} & 72.22 & 71.26 \\
\multirow{-9}{*}{192} & \multirow{-9}{*}{50.38} & \cellcolor[HTML]{EEF4FC}\textbf{\method} & \cellcolor[HTML]{EEF4FC}78.51 & \cellcolor[HTML]{EEF4FC}72.37 & \cellcolor[HTML]{EEF4FC}\textbf{78.56} & \cellcolor[HTML]{EEF4FC}92.50 & \cellcolor[HTML]{EEF4FC}83.72 & \cellcolor[HTML]{EEF4FC}75.78 & \cellcolor[HTML]{EEF4FC}58.90 & \cellcolor[HTML]{EEF4FC}30.63 & \cellcolor[HTML]{EEF4FC}74.24 & \cellcolor[HTML]{EEF4FC}\textbf{71.69} \\
\specialrule{0.95pt}{2.0pt}{1.0pt}\specialrule{0.35pt}{0pt}{2.0pt}
\textcolor[HTML]{64748B}{256} & \textcolor[HTML]{64748B}{65.39} & \textit{\textcolor[HTML]{64748B}{Full frozen teacher (100\%)}} & \textcolor[HTML]{64748B}{78.71} & \textcolor[HTML]{64748B}{71.05} & \textcolor[HTML]{64748B}{80.56} & \textcolor[HTML]{64748B}{93.33} & \textcolor[HTML]{64748B}{86.40} & \textcolor[HTML]{64748B}{80.56} & \textcolor[HTML]{64748B}{59.03} & \textcolor[HTML]{64748B}{33.12} & \textcolor[HTML]{64748B}{75.25} & \textcolor[HTML]{64748B}{73.11} \\
\bottomrule\end{tabular}
\end{table}

\clearpage
\begin{table}[p]\centering
\caption{\small \textbf{Per-Capacity Training-Free Ordering Results on Qwen3.6-35B-A3B.} Each block compares all ordering methods before recovery at target expert count (\textit{Exp.}) and resident BF16 weight memory (\textit{GiB}), alongside the shared full-capacity teacher. Columns report all nine benchmarks and their unrounded \textit{Mean}, with best compressed-tier scores \textbf{bolded}.}\label{tab:tf-all-q36}
\scriptsize\setlength{\tabcolsep}{5.05pt}\renewcommand{\arraystretch}{0.95}\setlength{\aboverulesep}{1.8pt}\setlength{\belowrulesep}{2.0pt}
\begin{tabular}{@{}ccl*{10}{c}@{}}\toprule
\raisebox{4.2pt}{\textbf{Exp.}} & \raisebox{4.2pt}{\textbf{GiB}} & \raisebox{4.2pt}{\textbf{Ordering Method}} & \raisebox{4.2pt}{\textbf{MMStar}} & \textbf{\shortstack{MathVision\\mini}} & \raisebox{4.2pt}{\textbf{MMMU}} & \textbf{\shortstack{MMBench\\EN}} & \textbf{\shortstack{MathVista\\mini}} & \textbf{\shortstack{ChartX\\QA}} & \textbf{\shortstack{Omni\\Spatial}} & \textbf{\shortstack{Frontier\\Sci.}} & \textbf{\shortstack{GPQA\\Diamond}} & \raisebox{4.2pt}{\textbf{Mean}} \\
\midrule
 &  & Frequency & 0.13 & 0.00 & 0.11 & 0.06 & 0.32 & 0.09 & 0.20 & 0.00 & 0.51 & 0.16 \\
 &  & Routing mass & 0.07 & 0.00 & 0.00 & 0.04 & 0.31 & 0.09 & 0.07 & 0.00 & 0.00 & 0.06 \\
 &  & EAN & 1.41 & \textbf{0.33} & 1.56 & 1.60 & 4.06 & 0.52 & 1.37 & 0.00 & \textbf{5.56} & 1.82 \\
 &  & NAEE & 0.47 & 0.00 & 0.44 & 0.37 & 4.07 & 0.17 & 0.65 & 0.00 & 0.51 & 0.74 \\
 &  & REAP & 0.67 & \textbf{0.33} & 0.78 & 1.33 & 4.21 & 0.26 & 0.78 & 0.00 & 1.52 & 1.10 \\
 &  & RCS & 0.60 & \textbf{0.33} & 0.56 & 2.39 & 5.83 & 0.35 & 1.37 & 0.00 & 1.01 & 1.38 \\
 &  & RCS-LOO & 2.14 & 0.00 & 1.00 & 3.43 & \textbf{7.41} & 0.35 & 2.02 & 0.00 & 3.54 & 2.21 \\
 &  & RAZOR & 1.27 & 0.00 & 0.67 & 2.45 & 7.15 & 0.09 & 1.50 & 0.00 & 4.04 & 1.91 \\
\multirow{-9}{*}{16} & \multirow{-9}{*}{9.11} & \cellcolor[HTML]{EEF4FC}\textbf{\method} & \cellcolor[HTML]{EEF4FC}\textbf{4.55} & \cellcolor[HTML]{EEF4FC}\textbf{0.33} & \cellcolor[HTML]{EEF4FC}\textbf{2.33} & \cellcolor[HTML]{EEF4FC}\textbf{7.41} & \cellcolor[HTML]{EEF4FC}7.14 & \cellcolor[HTML]{EEF4FC}\textbf{2.95} & \cellcolor[HTML]{EEF4FC}\textbf{4.83} & \cellcolor[HTML]{EEF4FC}0.00 & \cellcolor[HTML]{EEF4FC}2.53 & \cellcolor[HTML]{EEF4FC}\textbf{3.56} \\
\midrule
 &  & Frequency & 3.55 & 0.66 & 1.22 & 5.46 & 3.88 & 2.60 & 3.20 & 0.00 & 0.00 & 2.29 \\
 &  & Routing mass & 1.54 & 0.33 & 0.67 & 1.64 & 5.24 & 1.82 & 1.83 & 0.00 & 1.01 & 1.56 \\
 &  & EAN & 22.56 & 6.58 & \textbf{11.33} & 28.24 & \textbf{34.09} & \textbf{32.73} & \textbf{18.13} & \textbf{0.62} & \textbf{6.06} & \textbf{17.82} \\
 &  & NAEE & 8.90 & 2.96 & 4.44 & 10.84 & 20.83 & 14.50 & 10.44 & 0.00 & 2.02 & 8.33 \\
 &  & REAP & 18.88 & 6.58 & 7.44 & 24.04 & 30.53 & 28.82 & 12.85 & 0.00 & 2.53 & 14.63 \\
 &  & RCS & 12.58 & 6.58 & 7.89 & 14.97 & 24.66 & 15.19 & 8.94 & 0.00 & 5.05 & 10.65 \\
 &  & RCS-LOO & \textbf{23.36} & 4.28 & 8.00 & \textbf{32.14} & 29.88 & 23.70 & 15.79 & \textbf{0.62} & 3.03 & 15.64 \\
 &  & RAZOR & 21.42 & 4.93 & 10.56 & 30.11 & 31.81 & 23.18 & 15.72 & 0.00 & 5.05 & 15.86 \\
\multirow{-9}{*}{32} & \multirow{-9}{*}{12.86} & \cellcolor[HTML]{EEF4FC}\textbf{\method} & \cellcolor[HTML]{EEF4FC}22.82 & \cellcolor[HTML]{EEF4FC}\textbf{9.21} & \cellcolor[HTML]{EEF4FC}5.22 & \cellcolor[HTML]{EEF4FC}25.58 & \cellcolor[HTML]{EEF4FC}30.19 & \cellcolor[HTML]{EEF4FC}29.60 & \cellcolor[HTML]{EEF4FC}12.92 & \cellcolor[HTML]{EEF4FC}0.00 & \cellcolor[HTML]{EEF4FC}1.52 & \cellcolor[HTML]{EEF4FC}15.23 \\
\midrule
 &  & Frequency & 7.16 & 0.33 & 1.78 & 9.34 & 9.50 & 7.03 & 4.04 & 0.00 & 0.51 & 4.41 \\
 &  & Routing mass & 11.58 & 0.99 & 4.22 & 15.16 & 20.18 & 28.47 & 8.81 & 0.00 & 2.02 & 10.16 \\
 &  & EAN & 32.60 & 21.38 & \textbf{19.44} & 38.93 & 46.16 & 48.44 & 23.09 & \textbf{0.62} & \textbf{12.12} & 26.98 \\
 &  & NAEE & 35.34 & 23.03 & 9.67 & 42.40 & 52.66 & 52.17 & 24.40 & 0.00 & 3.03 & 26.97 \\
 &  & REAP & 34.20 & 19.41 & 16.89 & 46.76 & 46.15 & 44.79 & 25.77 & 0.00 & 1.01 & 26.11 \\
 &  & RCS & \textbf{39.69} & 18.42 & 16.78 & \textbf{47.92} & 45.51 & 47.40 & 18.13 & 0.00 & 6.06 & 26.66 \\
 &  & RCS-LOO & 33.20 & 12.83 & 10.67 & 40.88 & 42.84 & 47.31 & 14.48 & 0.00 & 3.54 & 22.86 \\
 &  & RAZOR & 36.75 & 9.87 & 12.00 & 46.68 & 45.32 & 49.48 & 13.83 & 0.00 & 2.53 & 24.05 \\
\multirow{-9}{*}{48} & \multirow{-9}{*}{16.61} & \cellcolor[HTML]{EEF4FC}\textbf{\method} & \cellcolor[HTML]{EEF4FC}34.94 & \cellcolor[HTML]{EEF4FC}\textbf{35.53} & \cellcolor[HTML]{EEF4FC}12.22 & \cellcolor[HTML]{EEF4FC}37.17 & \cellcolor[HTML]{EEF4FC}\textbf{55.13} & \cellcolor[HTML]{EEF4FC}\textbf{55.99} & \cellcolor[HTML]{EEF4FC}\textbf{26.88} & \cellcolor[HTML]{EEF4FC}0.00 & \cellcolor[HTML]{EEF4FC}0.00 & \cellcolor[HTML]{EEF4FC}\textbf{28.65} \\
\midrule
 &  & Frequency & 19.08 & 3.62 & 4.67 & 22.09 & 29.15 & 27.60 & 11.61 & 0.00 & 0.51 & 13.15 \\
 &  & Routing mass & 39.16 & 6.91 & 13.33 & 52.93 & 35.48 & 41.84 & 31.18 & 0.00 & 1.52 & 24.70 \\
 &  & EAN & 41.97 & 33.88 & 25.56 & 44.79 & 58.18 & 60.42 & 24.72 & 3.75 & 18.18 & 34.61 \\
 &  & NAEE & 58.17 & 47.04 & 23.44 & 64.00 & 70.25 & 63.54 & 42.40 & 0.62 & 2.02 & 41.28 \\
 &  & REAP & 52.81 & \textbf{51.97} & 32.44 & 53.74 & \textbf{71.06} & 61.02 & 32.03 & \textbf{7.50} & 19.70 & 42.47 \\
 &  & RCS & \textbf{59.04} & 38.16 & \textbf{32.78} & \textbf{64.72} & 69.59 & 62.93 & 31.25 & 6.88 & \textbf{21.21} & \textbf{42.95} \\
 &  & RCS-LOO & 53.95 & 29.93 & 25.33 & 60.20 & 64.24 & 58.77 & 23.09 & 1.25 & 9.09 & 36.21 \\
 &  & RAZOR & 49.40 & 28.95 & 23.00 & 58.16 & 61.32 & 55.03 & 20.16 & 1.88 & 8.59 & 34.05 \\
\multirow{-9}{*}{64} & \multirow{-9}{*}{20.36} & \cellcolor[HTML]{EEF4FC}\textbf{\method} & \cellcolor[HTML]{EEF4FC}57.97 & \cellcolor[HTML]{EEF4FC}51.64 & \cellcolor[HTML]{EEF4FC}26.67 & \cellcolor[HTML]{EEF4FC}61.84 & \cellcolor[HTML]{EEF4FC}70.86 & \cellcolor[HTML]{EEF4FC}\textbf{64.06} & \cellcolor[HTML]{EEF4FC}\textbf{44.36} & \cellcolor[HTML]{EEF4FC}1.25 & \cellcolor[HTML]{EEF4FC}6.57 & \cellcolor[HTML]{EEF4FC}42.80 \\
\midrule
 &  & Frequency & 52.14 & 28.95 & 19.89 & 65.05 & 53.57 & 56.51 & 42.01 & 0.00 & 2.02 & 35.57 \\
 &  & Routing mass & 61.91 & 50.33 & 31.11 & 74.07 & 68.34 & 69.62 & 48.66 & 1.25 & 2.02 & 45.26 \\
 &  & EAN & 68.67 & 64.47 & 54.22 & 75.75 & 79.59 & 71.44 & 49.97 & \textbf{26.25} & 51.01 & 60.15 \\
 &  & NAEE & 73.43 & \textbf{70.07} & 55.78 & 84.24 & \textbf{81.38} & 72.66 & 54.86 & 5.62 & 29.80 & 58.65 \\
 &  & REAP & 71.75 & 66.78 & 58.44 & 80.61 & 80.25 & 72.57 & 51.79 & 23.75 & 57.58 & \textbf{62.61} \\
 &  & RCS & 71.49 & 63.82 & 56.11 & 82.56 & 79.92 & 73.00 & 51.73 & 21.88 & 58.08 & 62.06 \\
 &  & RCS-LOO & 73.03 & 61.51 & 56.89 & 84.09 & 79.18 & 71.53 & 49.18 & 22.50 & \textbf{58.59} & 61.83 \\
 &  & RAZOR & 69.68 & 63.49 & 58.44 & 83.64 & 79.71 & 72.40 & 51.99 & 16.88 & 52.53 & 60.97 \\
\multirow{-9}{*}{96} & \multirow{-9}{*}{27.87} & \cellcolor[HTML]{EEF4FC}\textbf{\method} & \cellcolor[HTML]{EEF4FC}\textbf{74.03} & \cellcolor[HTML]{EEF4FC}65.46 & \cellcolor[HTML]{EEF4FC}\textbf{59.00} & \cellcolor[HTML]{EEF4FC}\textbf{84.26} & \cellcolor[HTML]{EEF4FC}80.68 & \cellcolor[HTML]{EEF4FC}\textbf{73.52} & \cellcolor[HTML]{EEF4FC}\textbf{55.45} & \cellcolor[HTML]{EEF4FC}13.12 & \cellcolor[HTML]{EEF4FC}45.45 & \cellcolor[HTML]{EEF4FC}61.22 \\
\midrule
 &  & Frequency & 69.68 & 62.50 & 47.78 & 83.06 & 75.83 & 73.61 & 55.12 & 0.00 & 12.63 & 53.36 \\
 &  & Routing mass & 72.02 & 69.08 & 54.89 & 84.36 & 80.10 & 73.61 & 55.51 & 4.38 & 14.14 & 56.45 \\
 &  & EAN & 75.30 & 69.74 & 67.11 & 86.19 & 81.65 & 74.39 & 56.23 & 21.88 & 68.18 & 66.74 \\
 &  & NAEE & 77.04 & 69.41 & 69.44 & \textbf{90.37} & 82.63 & 75.69 & \textbf{58.90} & 15.00 & 56.57 & 66.12 \\
 &  & REAP & 76.31 & 68.42 & 69.00 & 87.48 & 83.32 & 74.65 & 55.90 & 19.38 & 68.69 & 67.02 \\
 &  & RCS & 76.10 & \textbf{74.67} & 69.67 & 89.20 & 81.98 & 73.52 & 55.51 & 23.75 & 61.62 & 67.34 \\
 &  & RCS-LOO & 77.44 & 71.05 & 70.11 & 90.10 & 82.89 & 75.43 & 58.32 & \textbf{25.62} & 71.21 & \textbf{69.13} \\
 &  & RAZOR & 77.18 & 66.78 & 70.11 & 89.64 & \textbf{83.38} & \textbf{75.78} & 56.88 & 25.00 & \textbf{72.22} & 68.55 \\
\multirow{-9}{*}{128} & \multirow{-9}{*}{35.37} & \cellcolor[HTML]{EEF4FC}\textbf{\method} & \cellcolor[HTML]{EEF4FC}\textbf{77.78} & \cellcolor[HTML]{EEF4FC}73.36 & \cellcolor[HTML]{EEF4FC}\textbf{71.78} & \cellcolor[HTML]{EEF4FC}90.32 & \cellcolor[HTML]{EEF4FC}82.02 & \cellcolor[HTML]{EEF4FC}75.43 & \cellcolor[HTML]{EEF4FC}58.64 & \cellcolor[HTML]{EEF4FC}21.88 & \cellcolor[HTML]{EEF4FC}60.61 & \cellcolor[HTML]{EEF4FC}67.98 \\
\midrule
 &  & Frequency & 77.44 & 72.04 & 75.44 & 91.69 & 83.19 & 75.26 & 59.17 & 19.38 & 43.94 & 66.39 \\
 &  & Routing mass & 78.38 & 71.71 & 76.89 & 92.05 & 82.99 & 75.95 & 58.32 & 19.38 & 53.54 & 67.69 \\
 &  & EAN & 78.38 & 73.36 & 77.44 & 91.99 & 82.96 & 75.52 & 58.06 & 23.75 & 68.18 & 69.96 \\
 &  & NAEE & 78.92 & 70.72 & \textbf{80.00} & 92.63 & 84.19 & 76.22 & 58.19 & 25.63 & 66.16 & 70.29 \\
 &  & REAP & 78.18 & 74.01 & 76.89 & 92.40 & 82.98 & 76.56 & 58.71 & 25.62 & 71.21 & 70.73 \\
 &  & RCS & 76.71 & 68.09 & 77.56 & 92.32 & 82.26 & \textbf{77.60} & 58.12 & 26.25 & 71.72 & 70.07 \\
 &  & RCS-LOO & 77.38 & 74.01 & 77.78 & 92.75 & 83.82 & 75.95 & 58.51 & 25.00 & \textbf{72.22} & 70.83 \\
 &  & RAZOR & 77.11 & \textbf{76.97} & 79.67 & 92.82 & 83.27 & 75.35 & \textbf{59.43} & 21.88 & 69.19 & 70.63 \\
\multirow{-9}{*}{192} & \multirow{-9}{*}{50.38} & \cellcolor[HTML]{EEF4FC}\textbf{\method} & \cellcolor[HTML]{EEF4FC}\textbf{78.98} & \cellcolor[HTML]{EEF4FC}70.39 & \cellcolor[HTML]{EEF4FC}78.44 & \cellcolor[HTML]{EEF4FC}\textbf{93.13} & \cellcolor[HTML]{EEF4FC}\textbf{84.21} & \cellcolor[HTML]{EEF4FC}75.61 & \cellcolor[HTML]{EEF4FC}59.03 & \cellcolor[HTML]{EEF4FC}\textbf{28.12} & \cellcolor[HTML]{EEF4FC}70.20 & \cellcolor[HTML]{EEF4FC}\textbf{70.90} \\
\specialrule{0.95pt}{2.0pt}{1.0pt}\specialrule{0.35pt}{0pt}{2.0pt}
\textcolor[HTML]{64748B}{256} & \textcolor[HTML]{64748B}{65.39} & \textit{\textcolor[HTML]{64748B}{Full frozen teacher (100\%)}} & \textcolor[HTML]{64748B}{78.11} & \textcolor[HTML]{64748B}{74.34} & \textcolor[HTML]{64748B}{80.44} & \textcolor[HTML]{64748B}{93.27} & \textcolor[HTML]{64748B}{85.89} & \textcolor[HTML]{64748B}{78.99} & \textcolor[HTML]{64748B}{58.51} & \textcolor[HTML]{64748B}{23.75} & \textcolor[HTML]{64748B}{72.73} & \textcolor[HTML]{64748B}{71.78} \\
\bottomrule\end{tabular}
\end{table}

\clearpage
\begin{table}[p]\centering
\caption{\small \textbf{Per-Capacity Training-Free Ordering Results on Qwen3.5-122B-A10B.} Each block compares all ordering methods before recovery at target expert count (\textit{Exp.}) and resident BF16 weight memory (\textit{GiB}), alongside the shared full-capacity teacher. Columns report all nine benchmarks and their unrounded \textit{Mean}, with best compressed-tier scores \textbf{bolded}.}\label{tab:tf-all-q122}
\scriptsize\setlength{\tabcolsep}{5.05pt}\renewcommand{\arraystretch}{0.95}\setlength{\aboverulesep}{1.8pt}\setlength{\belowrulesep}{2.0pt}
\begin{tabular}{@{}ccl*{10}{c}@{}}\toprule
\raisebox{4.2pt}{\textbf{Exp.}} & \raisebox{4.2pt}{\textbf{GiB}} & \raisebox{4.2pt}{\textbf{Ordering Method}} & \raisebox{4.2pt}{\textbf{MMStar}} & \textbf{\shortstack{MathVision\\mini}} & \raisebox{4.2pt}{\textbf{MMMU}} & \textbf{\shortstack{MMBench\\EN}} & \textbf{\shortstack{MathVista\\mini}} & \textbf{\shortstack{ChartX\\QA}} & \textbf{\shortstack{Omni\\Spatial}} & \textbf{\shortstack{Frontier\\Sci.}} & \textbf{\shortstack{GPQA\\Diamond}} & \raisebox{4.2pt}{\textbf{Mean}} \\
\midrule
 &  & Frequency & 1.81 & 0.00 & 0.44 & 2.37 & 2.42 & 0.87 & 0.52 & 0.00 & 0.00 & 0.94 \\
 &  & Routing mass & 2.01 & 0.33 & 1.11 & 4.44 & 2.31 & 1.65 & 2.80 & 0.00 & 0.51 & 1.68 \\
 &  & EAN & 4.95 & 0.99 & 4.22 & 8.60 & 12.76 & 3.91 & 4.24 & 0.00 & 5.56 & 5.02 \\
 &  & NAEE & 3.88 & 0.00 & 0.44 & 7.64 & 3.09 & 2.17 & 2.41 & 0.00 & 0.00 & 2.18 \\
 &  & REAP & 10.44 & 1.97 & 6.56 & 18.50 & 15.86 & 8.25 & 8.35 & 0.00 & \textbf{9.60} & 8.84 \\
 &  & RCS & 8.43 & 1.64 & 5.67 & 15.32 & 11.63 & 7.20 & 8.35 & 0.00 & 7.58 & 7.31 \\
 &  & RCS-LOO & 13.25 & 1.97 & 8.44 & 22.03 & 13.69 & 7.20 & \textbf{11.61} & 0.00 & 6.57 & 9.42 \\
 &  & RAZOR & \textbf{15.39} & \textbf{2.30} & \textbf{10.11} & \textbf{27.35} & 16.20 & 7.90 & 11.42 & 0.00 & 7.58 & \textbf{10.92} \\
\multirow{-9}{*}{16} & \multirow{-9}{*}{25.73} & \cellcolor[HTML]{EEF4FC}\textbf{\method} & \cellcolor[HTML]{EEF4FC}7.97 & \cellcolor[HTML]{EEF4FC}0.33 & \cellcolor[HTML]{EEF4FC}4.11 & \cellcolor[HTML]{EEF4FC}12.98 & \cellcolor[HTML]{EEF4FC}\textbf{16.51} & \cellcolor[HTML]{EEF4FC}\textbf{14.24} & \cellcolor[HTML]{EEF4FC}5.54 & \cellcolor[HTML]{EEF4FC}0.00 & \cellcolor[HTML]{EEF4FC}6.57 & \cellcolor[HTML]{EEF4FC}7.58 \\
\midrule
 &  & Frequency & 4.75 & 0.00 & 1.33 & 7.79 & 10.07 & 2.78 & 5.22 & 0.00 & 0.51 & 3.60 \\
 &  & Routing mass & 6.36 & 0.33 & 2.56 & 11.23 & 5.73 & 5.38 & 5.15 & 0.00 & 0.00 & 4.08 \\
 &  & EAN & 16.06 & 1.97 & 10.67 & 27.43 & 21.06 & 31.86 & 14.09 & 0.00 & 2.53 & 13.96 \\
 &  & NAEE & 30.72 & 1.64 & 8.00 & 41.67 & 26.36 & 31.68 & 16.57 & 0.00 & 0.00 & 17.41 \\
 &  & REAP & 31.99 & 5.26 & 9.89 & 49.31 & 29.61 & 43.40 & 11.94 & 0.00 & 1.01 & 20.27 \\
 &  & RCS & 22.56 & 3.62 & 6.44 & 42.38 & 19.28 & 34.55 & 6.72 & 0.00 & \textbf{3.03} & 15.40 \\
 &  & RCS-LOO & 27.44 & 3.29 & 9.56 & 48.61 & 21.16 & 37.33 & 9.59 & 0.00 & 1.01 & 17.55 \\
 &  & RAZOR & 27.11 & 2.96 & 10.67 & 51.41 & 22.55 & 38.98 & 11.61 & 0.00 & 1.52 & 18.53 \\
\multirow{-9}{*}{32} & \multirow{-9}{*}{39.23} & \cellcolor[HTML]{EEF4FC}\textbf{\method} & \cellcolor[HTML]{EEF4FC}\textbf{43.78} & \cellcolor[HTML]{EEF4FC}\textbf{8.88} & \cellcolor[HTML]{EEF4FC}\textbf{12.56} & \cellcolor[HTML]{EEF4FC}\textbf{54.96} & \cellcolor[HTML]{EEF4FC}\textbf{44.95} & \cellcolor[HTML]{EEF4FC}\textbf{48.18} & \cellcolor[HTML]{EEF4FC}\textbf{25.05} & \cellcolor[HTML]{EEF4FC}\textbf{0.62} & \cellcolor[HTML]{EEF4FC}0.51 & \cellcolor[HTML]{EEF4FC}\textbf{26.61} \\
\midrule
 &  & Frequency & 5.15 & 0.00 & 2.00 & 6.77 & 6.78 & 7.38 & 4.57 & 0.00 & 1.01 & 3.74 \\
 &  & Routing mass & 12.52 & 0.00 & 4.44 & 25.93 & 14.12 & 12.85 & 7.05 & 0.00 & 0.00 & 8.55 \\
 &  & EAN & 32.46 & 9.21 & 13.56 & 40.86 & 37.02 & 47.31 & 12.07 & 0.00 & 3.03 & 21.72 \\
 &  & NAEE & 56.96 & 33.55 & 22.67 & 64.49 & 63.29 & 54.86 & 35.03 & 0.00 & 0.00 & 36.76 \\
 &  & REAP & 44.04 & 24.01 & 18.22 & 59.12 & 52.78 & 53.13 & 16.37 & 0.00 & \textbf{3.54} & 30.13 \\
 &  & RCS & 40.36 & 8.88 & 16.33 & 60.67 & 42.98 & 48.52 & 12.72 & 0.00 & 2.53 & 25.89 \\
 &  & RCS-LOO & 42.17 & 11.18 & 17.89 & 62.38 & 42.81 & 46.88 & 13.18 & 0.00 & 0.51 & 26.33 \\
 &  & RAZOR & 44.31 & 10.53 & 15.56 & 62.17 & 44.51 & 48.35 & 16.11 & 0.00 & 0.51 & 26.89 \\
\multirow{-9}{*}{48} & \multirow{-9}{*}{52.73} & \cellcolor[HTML]{EEF4FC}\textbf{\method} & \cellcolor[HTML]{EEF4FC}\textbf{60.51} & \cellcolor[HTML]{EEF4FC}\textbf{52.96} & \cellcolor[HTML]{EEF4FC}\textbf{27.78} & \cellcolor[HTML]{EEF4FC}\textbf{68.92} & \cellcolor[HTML]{EEF4FC}\textbf{73.16} & \cellcolor[HTML]{EEF4FC}\textbf{62.93} & \cellcolor[HTML]{EEF4FC}\textbf{40.12} & \cellcolor[HTML]{EEF4FC}\textbf{0.62} & \cellcolor[HTML]{EEF4FC}1.52 & \cellcolor[HTML]{EEF4FC}\textbf{43.17} \\
\midrule
 &  & Frequency & 4.62 & 0.00 & 1.00 & 6.89 & 13.84 & 13.28 & 3.91 & 0.00 & 0.00 & 4.84 \\
 &  & Routing mass & 28.18 & 9.87 & 10.44 & 43.02 & 43.85 & 40.63 & 20.03 & 0.00 & 1.01 & 21.89 \\
 &  & EAN & 47.93 & 24.67 & 22.56 & 62.35 & 55.40 & 51.30 & 19.44 & 0.00 & 11.11 & 32.75 \\
 &  & NAEE & \textbf{69.81} & 61.51 & \textbf{35.33} & \textbf{78.24} & 77.68 & 66.93 & \textbf{50.75} & 0.62 & 8.08 & \textbf{49.88} \\
 &  & REAP & 56.43 & 44.74 & 33.67 & 70.66 & 67.10 & 58.42 & 32.75 & 0.62 & \textbf{19.70} & 42.68 \\
 &  & RCS & 52.48 & 30.59 & 25.33 & 67.25 & 62.18 & 53.73 & 21.46 & 0.62 & 10.10 & 35.97 \\
 &  & RCS-LOO & 54.69 & 27.96 & 26.00 & 69.48 & 64.46 & 57.12 & 23.87 & \textbf{1.25} & 10.10 & 37.21 \\
 &  & RAZOR & 56.56 & 28.62 & 25.56 & 69.87 & 64.75 & 57.12 & 23.68 & \textbf{1.25} & 7.07 & 37.16 \\
\multirow{-9}{*}{64} & \multirow{-9}{*}{66.24} & \cellcolor[HTML]{EEF4FC}\textbf{\method} & \cellcolor[HTML]{EEF4FC}69.14 & \cellcolor[HTML]{EEF4FC}\textbf{63.82} & \cellcolor[HTML]{EEF4FC}33.11 & \cellcolor[HTML]{EEF4FC}77.37 & \cellcolor[HTML]{EEF4FC}\textbf{78.17} & \cellcolor[HTML]{EEF4FC}\textbf{68.49} & \cellcolor[HTML]{EEF4FC}47.23 & \cellcolor[HTML]{EEF4FC}\textbf{1.25} & \cellcolor[HTML]{EEF4FC}5.05 & \cellcolor[HTML]{EEF4FC}49.29 \\
\midrule
 &  & Frequency & 67.00 & 42.43 & 35.33 & 79.86 & 68.28 & 65.19 & 54.40 & 1.25 & 4.04 & 46.42 \\
 &  & Routing mass & 68.94 & 49.67 & 36.67 & 80.67 & 71.69 & 73.26 & 50.68 & 0.00 & 6.06 & 48.63 \\
 &  & EAN & 72.42 & 65.46 & 59.22 & 83.26 & 80.32 & 71.44 & 48.53 & 15.00 & 45.96 & 60.18 \\
 &  & NAEE & 77.18 & 74.01 & 58.56 & 87.60 & 82.10 & 74.22 & 58.58 & 10.00 & 29.80 & 61.34 \\
 &  & REAP & 75.77 & 73.68 & \textbf{63.89} & 86.71 & 82.24 & 73.44 & 53.88 & \textbf{27.50} & \textbf{68.18} & \textbf{67.26} \\
 &  & RCS & 73.90 & 69.08 & 59.44 & 85.63 & 79.93 & 71.53 & 50.42 & 13.75 & 48.48 & 61.35 \\
 &  & RCS-LOO & 73.90 & 66.45 & 58.33 & 85.20 & 81.66 & 71.96 & 50.16 & 15.62 & 41.92 & 60.58 \\
 &  & RAZOR & 74.30 & 65.13 & 59.33 & 84.93 & 80.69 & 71.35 & 49.84 & 14.37 & 44.95 & 60.54 \\
\multirow{-9}{*}{96} & \multirow{-9}{*}{93.25} & \cellcolor[HTML]{EEF4FC}\textbf{\method} & \cellcolor[HTML]{EEF4FC}\textbf{77.31} & \cellcolor[HTML]{EEF4FC}\textbf{78.29} & \cellcolor[HTML]{EEF4FC}62.78 & \cellcolor[HTML]{EEF4FC}\textbf{88.19} & \cellcolor[HTML]{EEF4FC}\textbf{83.11} & \cellcolor[HTML]{EEF4FC}\textbf{77.43} & \cellcolor[HTML]{EEF4FC}\textbf{58.71} & \cellcolor[HTML]{EEF4FC}10.62 & \cellcolor[HTML]{EEF4FC}48.99 & \cellcolor[HTML]{EEF4FC}65.05 \\
\midrule
 &  & Frequency & 74.10 & 49.67 & 49.56 & 87.98 & 72.91 & 71.09 & 56.82 & 1.25 & 7.07 & 52.27 \\
 &  & Routing mass & 73.83 & 59.87 & 53.78 & 88.19 & 75.12 & 74.57 & 55.90 & 3.75 & 8.59 & 54.84 \\
 &  & EAN & 77.91 & 76.32 & 71.67 & 89.60 & 82.78 & 75.52 & 57.08 & 26.88 & 71.21 & 69.88 \\
 &  & NAEE & 79.38 & 75.00 & 72.44 & 90.22 & 83.30 & 75.69 & 59.49 & 25.00 & 62.12 & 69.18 \\
 &  & REAP & 79.25 & 74.34 & 73.78 & 89.72 & 83.35 & 75.09 & 58.84 & \textbf{33.75} & 74.24 & 71.37 \\
 &  & RCS & 74.30 & 75.66 & 74.22 & 90.26 & \textbf{84.17} & 75.78 & 59.23 & 32.50 & \textbf{79.29} & \textbf{71.71} \\
 &  & RCS-LOO & \textbf{80.25} & 73.36 & \textbf{75.22} & \textbf{90.80} & 83.90 & 75.35 & 56.95 & 30.00 & 75.25 & 71.23 \\
 &  & RAZOR & 79.32 & 74.67 & 73.67 & 90.61 & 83.90 & 74.57 & 57.40 & 31.87 & 73.23 & 71.03 \\
\multirow{-9}{*}{128} & \multirow{-9}{*}{120.26} & \cellcolor[HTML]{EEF4FC}\textbf{\method} & \cellcolor[HTML]{EEF4FC}79.18 & \cellcolor[HTML]{EEF4FC}\textbf{78.62} & \cellcolor[HTML]{EEF4FC}71.56 & \cellcolor[HTML]{EEF4FC}89.70 & \cellcolor[HTML]{EEF4FC}84.05 & \cellcolor[HTML]{EEF4FC}\textbf{77.78} & \cellcolor[HTML]{EEF4FC}\textbf{59.69} & \cellcolor[HTML]{EEF4FC}28.75 & \cellcolor[HTML]{EEF4FC}67.17 & \cellcolor[HTML]{EEF4FC}70.72 \\
\midrule
 &  & Frequency & 80.92 & 76.97 & 78.89 & 92.71 & \textbf{85.30} & 76.56 & 59.82 & 24.38 & 60.61 & 70.68 \\
 &  & Routing mass & 80.86 & 77.63 & 77.11 & 92.77 & 84.30 & 77.26 & 60.14 & 28.12 & 64.14 & 71.37 \\
 &  & EAN & 79.72 & 76.64 & 79.56 & 93.06 & 84.38 & 77.26 & 59.23 & \textbf{40.00} & 76.77 & 74.07 \\
 &  & NAEE & \textbf{81.06} & \textbf{79.61} & \textbf{81.00} & 92.96 & 84.96 & 77.00 & 60.73 & 35.62 & 77.27 & 74.47 \\
 &  & REAP & 80.12 & 77.96 & 79.33 & 92.63 & 85.05 & \textbf{77.78} & \textbf{61.90} & 32.50 & 79.80 & 74.12 \\
 &  & RCS & 80.72 & 76.64 & 80.44 & 92.82 & 84.77 & 77.08 & 60.01 & 39.38 & \textbf{80.81} & \textbf{74.74} \\
 &  & RCS-LOO & 80.66 & 75.33 & 80.78 & \textbf{93.42} & 83.75 & 77.69 & 60.53 & 33.75 & 78.28 & 73.80 \\
 &  & RAZOR & \textbf{81.06} & 77.30 & 79.89 & 92.75 & 84.15 & 77.43 & 60.08 & 35.00 & 78.79 & 74.05 \\
\multirow{-9}{*}{192} & \multirow{-9}{*}{174.27} & \cellcolor[HTML]{EEF4FC}\textbf{\method} & \cellcolor[HTML]{EEF4FC}79.92 & \cellcolor[HTML]{EEF4FC}76.97 & \cellcolor[HTML]{EEF4FC}80.89 & \cellcolor[HTML]{EEF4FC}93.25 & \cellcolor[HTML]{EEF4FC}84.47 & \cellcolor[HTML]{EEF4FC}77.60 & \cellcolor[HTML]{EEF4FC}60.93 & \cellcolor[HTML]{EEF4FC}38.12 & \cellcolor[HTML]{EEF4FC}76.26 & \cellcolor[HTML]{EEF4FC}74.27 \\
\specialrule{0.95pt}{2.0pt}{1.0pt}\specialrule{0.35pt}{0pt}{2.0pt}
\textcolor[HTML]{64748B}{256} & \textcolor[HTML]{64748B}{228.29} & \textit{\textcolor[HTML]{64748B}{Full frozen teacher (100\%)}} & \textcolor[HTML]{64748B}{79.92} & \textcolor[HTML]{64748B}{78.62} & \textcolor[HTML]{64748B}{82.67} & \textcolor[HTML]{64748B}{93.96} & \textcolor[HTML]{64748B}{87.43} & \textcolor[HTML]{64748B}{77.60} & \textcolor[HTML]{64748B}{60.93} & \textcolor[HTML]{64748B}{43.12} & \textcolor[HTML]{64748B}{80.81} & \textcolor[HTML]{64748B}{76.12} \\
\bottomrule\end{tabular}
\end{table}

\clearpage
\begin{table}[p]\centering
\caption{\small \textbf{Per-Capacity Training-Free Ordering Results on Qwen3.8-Flash-Next.} Each block compares all ordering methods before recovery at target expert count (\textit{Exp.}) and resident BF16 weight memory (\textit{GiB}), alongside the shared full-capacity teacher. Columns report all nine benchmarks and their unrounded \textit{Mean}, with best compressed-tier scores \textbf{bolded}.}\label{tab:tf-all-q38}
\scriptsize\setlength{\tabcolsep}{5.05pt}\renewcommand{\arraystretch}{0.95}\setlength{\aboverulesep}{1.8pt}\setlength{\belowrulesep}{2.0pt}
\begin{tabular}{@{}ccl*{10}{c}@{}}\toprule
\raisebox{4.2pt}{\textbf{Exp.}} & \raisebox{4.2pt}{\textbf{GiB}} & \raisebox{4.2pt}{\textbf{Ordering Method}} & \raisebox{4.2pt}{\textbf{MMStar}} & \textbf{\shortstack{MathVision\\mini}} & \raisebox{4.2pt}{\textbf{MMMU}} & \textbf{\shortstack{MMBench\\EN}} & \textbf{\shortstack{MathVista\\mini}} & \textbf{\shortstack{ChartX\\QA}} & \textbf{\shortstack{Omni\\Spatial}} & \textbf{\shortstack{Frontier\\Sci.}} & \textbf{\shortstack{GPQA\\Diamond}} & \raisebox{4.2pt}{\textbf{Mean}} \\
\midrule
 &  & Frequency & 0.13 & 0.00 & 0.33 & 0.21 & 0.90 & 0.00 & 0.20 & 0.00 & 0.00 & 0.20 \\
 &  & Routing mass & 0.07 & 0.00 & 0.00 & 0.04 & 0.10 & 0.09 & 0.00 & 0.00 & 0.51 & 0.09 \\
 &  & EAN & 3.48 & 0.99 & 1.33 & 2.95 & \textbf{18.96} & 0.00 & 4.11 & 0.00 & 6.06 & 4.21 \\
 &  & NAEE & 0.60 & 0.00 & 0.22 & 1.41 & 3.92 & 0.87 & 0.52 & 0.00 & 2.53 & 1.12 \\
 &  & REAP & 0.80 & 0.00 & 0.89 & 1.50 & 3.92 & 0.26 & 0.65 & 0.00 & 0.51 & 0.95 \\
 &  & RCS & 3.95 & 1.64 & \textbf{4.33} & \textbf{7.85} & 7.12 & 1.30 & \textbf{5.87} & 0.00 & 7.58 & \textbf{4.41} \\
 &  & RCS-LOO & \textbf{4.82} & 1.32 & 3.44 & 5.65 & 6.05 & 0.26 & 5.15 & 0.00 & 4.04 & 3.41 \\
 &  & RAZOR & 2.74 & \textbf{1.97} & 1.22 & 5.29 & 8.05 & 0.43 & 3.20 & 0.00 & \textbf{8.08} & 3.44 \\
\multirow{-9}{*}{32} & \multirow{-9}{*}{119.37} & \cellcolor[HTML]{EEF4FC}\textbf{\method} & \cellcolor[HTML]{EEF4FC}1.61 & \cellcolor[HTML]{EEF4FC}0.66 & \cellcolor[HTML]{EEF4FC}0.78 & \cellcolor[HTML]{EEF4FC}2.84 & \cellcolor[HTML]{EEF4FC}8.29 & \cellcolor[HTML]{EEF4FC}\textbf{2.00} & \cellcolor[HTML]{EEF4FC}4.96 & \cellcolor[HTML]{EEF4FC}0.00 & \cellcolor[HTML]{EEF4FC}3.54 & \cellcolor[HTML]{EEF4FC}2.74 \\
\midrule
 &  & Frequency & 1.61 & 0.00 & 0.56 & 2.57 & 3.41 & 0.78 & 1.11 & 0.00 & 1.01 & 1.23 \\
 &  & Routing mass & 6.76 & 0.66 & 1.78 & 6.48 & 8.45 & 3.82 & 3.91 & 0.00 & 1.01 & 3.65 \\
 &  & EAN & 10.84 & 0.00 & 6.89 & 18.44 & 9.62 & 7.29 & 7.37 & 0.00 & 1.01 & 6.83 \\
 &  & NAEE & \textbf{38.96} & \textbf{20.07} & \textbf{8.00} & \textbf{41.61} & \textbf{50.96} & \textbf{34.20} & \textbf{20.81} & 0.00 & 0.00 & \textbf{23.84} \\
 &  & REAP & 24.83 & 6.58 & 4.11 & 31.79 & 36.47 & 33.85 & 7.83 & 0.00 & 0.51 & 16.22 \\
 &  & RCS & 16.47 & 3.95 & 3.22 & 18.25 & 26.33 & 23.09 & 3.39 & 0.00 & \textbf{2.02} & 10.75 \\
 &  & RCS-LOO & 17.27 & 2.96 & 2.67 & 21.35 & 29.81 & 23.35 & 4.89 & 0.00 & 1.52 & 11.53 \\
 &  & RAZOR & 17.20 & 4.28 & 6.44 & 17.63 & 30.32 & 32.81 & 11.15 & 0.00 & 1.52 & 13.48 \\
\multirow{-9}{*}{64} & \multirow{-9}{*}{133.44} & \cellcolor[HTML]{EEF4FC}\textbf{\method} & \cellcolor[HTML]{EEF4FC}38.42 & \cellcolor[HTML]{EEF4FC}16.78 & \cellcolor[HTML]{EEF4FC}7.33 & \cellcolor[HTML]{EEF4FC}34.66 & \cellcolor[HTML]{EEF4FC}46.91 & \cellcolor[HTML]{EEF4FC}25.52 & \cellcolor[HTML]{EEF4FC}18.40 & \cellcolor[HTML]{EEF4FC}\textbf{0.62} & \cellcolor[HTML]{EEF4FC}0.00 & \cellcolor[HTML]{EEF4FC}20.96 \\
\midrule
 &  & Frequency & 8.43 & 2.96 & 4.44 & 13.50 & 24.09 & 17.97 & 5.22 & 0.00 & 0.51 & 8.57 \\
 &  & Routing mass & 38.35 & 15.46 & 11.11 & 47.40 & 41.34 & 32.99 & 25.57 & 0.00 & 1.01 & 23.69 \\
 &  & EAN & 25.50 & 9.87 & 8.56 & 36.65 & 33.37 & 36.98 & 8.81 & 0.00 & 1.01 & 17.86 \\
 &  & NAEE & \textbf{66.06} & 61.18 & \textbf{33.78} & \textbf{69.33} & \textbf{77.00} & 64.06 & \textbf{54.01} & 0.00 & 5.56 & \textbf{47.89} \\
 &  & REAP & 52.01 & 38.82 & 19.56 & 57.77 & 65.55 & 64.15 & 28.18 & 0.62 & 3.03 & 36.63 \\
 &  & RCS & 51.41 & 33.88 & 19.22 & 60.82 & 63.87 & \textbf{64.58} & 27.72 & 0.62 & 2.53 & 36.07 \\
 &  & RCS-LOO & 54.28 & 28.29 & 20.56 & 63.66 & 64.41 & 63.37 & 31.57 & 0.00 & 3.54 & 36.63 \\
 &  & RAZOR & 54.48 & 41.45 & 25.22 & 63.35 & 63.73 & 63.54 & 32.29 & 1.25 & \textbf{7.07} & 39.15 \\
\multirow{-9}{*}{96} & \multirow{-9}{*}{147.51} & \cellcolor[HTML]{EEF4FC}\textbf{\method} & \cellcolor[HTML]{EEF4FC}62.78 & \cellcolor[HTML]{EEF4FC}\textbf{66.45} & \cellcolor[HTML]{EEF4FC}27.00 & \cellcolor[HTML]{EEF4FC}63.64 & \cellcolor[HTML]{EEF4FC}73.76 & \cellcolor[HTML]{EEF4FC}61.72 & \cellcolor[HTML]{EEF4FC}52.12 & \cellcolor[HTML]{EEF4FC}\textbf{1.88} & \cellcolor[HTML]{EEF4FC}4.55 & \cellcolor[HTML]{EEF4FC}45.99 \\
\midrule
 &  & Frequency & 53.88 & 26.64 & 20.22 & 62.15 & 60.60 & 51.22 & 42.20 & 0.00 & 1.52 & 35.38 \\
 &  & Routing mass & 62.45 & 50.00 & 28.33 & 69.75 & 73.41 & 58.94 & 51.79 & 0.62 & 1.52 & 44.09 \\
 &  & EAN & 47.32 & 41.12 & 21.33 & 57.83 & 63.14 & 65.63 & 21.98 & 0.00 & 6.06 & 36.05 \\
 &  & NAEE & \textbf{75.97} & \textbf{77.30} & \textbf{50.11} & \textbf{82.58} & \textbf{83.33} & 78.30 & \textbf{64.38} & 4.38 & 18.18 & \textbf{59.39} \\
 &  & REAP & 64.93 & 62.83 & 33.67 & 73.28 & 75.11 & 69.27 & 45.86 & 4.38 & 13.64 & 49.22 \\
 &  & RCS & 69.48 & 64.14 & 36.56 & 76.85 & 77.31 & 74.91 & 52.25 & \textbf{10.00} & 18.69 & 53.35 \\
 &  & RCS-LOO & 70.88 & 66.45 & 39.89 & 79.57 & 79.59 & 77.26 & 54.21 & 4.38 & 19.19 & 54.60 \\
 &  & RAZOR & 65.73 & 63.16 & 36.22 & 76.62 & 74.53 & 69.01 & 40.57 & 6.88 & \textbf{20.71} & 50.38 \\
\multirow{-9}{*}{128} & \multirow{-9}{*}{161.58} & \cellcolor[HTML]{EEF4FC}\textbf{\method} & \cellcolor[HTML]{EEF4FC}73.83 & \cellcolor[HTML]{EEF4FC}\textbf{77.30} & \cellcolor[HTML]{EEF4FC}47.78 & \cellcolor[HTML]{EEF4FC}80.83 & \cellcolor[HTML]{EEF4FC}82.44 & \cellcolor[HTML]{EEF4FC}\textbf{80.82} & \cellcolor[HTML]{EEF4FC}62.88 & \cellcolor[HTML]{EEF4FC}3.75 & \cellcolor[HTML]{EEF4FC}14.65 & \cellcolor[HTML]{EEF4FC}58.25 \\
\midrule
 &  & Frequency & 76.91 & 78.29 & 59.78 & 87.54 & 83.34 & 76.04 & 65.36 & 4.38 & 29.29 & 62.33 \\
 &  & Routing mass & 77.98 & 79.61 & 66.89 & 89.78 & 84.67 & 82.29 & 67.45 & 4.38 & 34.34 & 65.26 \\
 &  & EAN & 68.27 & 72.70 & 46.56 & 77.22 & 78.09 & 72.40 & 46.12 & 16.25 & 43.94 & 57.95 \\
 &  & NAEE & \textbf{80.59} & 82.57 & \textbf{74.22} & 91.18 & 85.22 & 80.21 & 67.78 & 13.75 & \textbf{57.07} & 70.29 \\
 &  & REAP & 78.25 & 79.28 & 70.22 & 90.59 & \textbf{85.24} & 80.21 & 67.38 & 17.50 & 48.48 & 68.57 \\
 &  & RCS & 66.47 & 55.92 & 47.56 & 84.14 & 74.16 & 66.15 & 34.70 & 20.00 & 51.01 & 55.57 \\
 &  & RCS-LOO & 70.88 & 62.50 & 49.22 & 87.04 & 77.35 & 68.14 & 39.79 & 20.62 & 52.02 & 58.62 \\
 &  & RAZOR & 79.79 & 78.62 & 67.44 & 91.30 & 84.41 & 80.73 & 65.43 & \textbf{22.50} & 55.56 & 69.53 \\
\multirow{-9}{*}{192} & \multirow{-9}{*}{189.72} & \cellcolor[HTML]{EEF4FC}\textbf{\method} & \cellcolor[HTML]{EEF4FC}79.85 & \cellcolor[HTML]{EEF4FC}\textbf{83.55} & \cellcolor[HTML]{EEF4FC}70.78 & \cellcolor[HTML]{EEF4FC}\textbf{91.47} & \cellcolor[HTML]{EEF4FC}84.68 & \cellcolor[HTML]{EEF4FC}\textbf{83.77} & \cellcolor[HTML]{EEF4FC}\textbf{69.15} & \cellcolor[HTML]{EEF4FC}14.37 & \cellcolor[HTML]{EEF4FC}56.06 & \cellcolor[HTML]{EEF4FC}\textbf{70.41} \\
\midrule
 &  & Frequency & 80.99 & 81.91 & 76.33 & 93.06 & 85.92 & 80.99 & 68.43 & 22.50 & 62.12 & 72.47 \\
 &  & Routing mass & 81.26 & 83.22 & \textbf{79.89} & 93.36 & 84.92 & 82.12 & 69.47 & 23.75 & 65.66 & 73.74 \\
 &  & EAN & 77.71 & 80.59 & 69.67 & 90.70 & 84.59 & 81.60 & 64.97 & \textbf{31.87} & \textbf{76.26} & 73.11 \\
 &  & NAEE & 80.86 & 82.57 & 79.78 & \textbf{93.90} & \textbf{86.00} & 81.94 & \textbf{71.04} & 25.63 & 71.21 & \textbf{74.77} \\
 &  & REAP & 80.32 & 81.58 & 78.00 & 93.04 & 85.64 & 81.94 & 67.65 & 23.12 & 68.18 & 73.28 \\
 &  & RCS & 74.50 & 76.32 & 66.33 & 90.47 & 82.85 & 76.91 & 53.82 & 28.75 & 68.69 & 68.74 \\
 &  & RCS-LOO & 80.92 & 82.24 & 76.56 & 93.50 & 85.66 & 82.38 & 67.91 & 26.88 & 74.75 & 74.53 \\
 &  & RAZOR & 80.46 & 82.24 & 78.89 & 93.65 & 85.33 & 81.77 & 69.41 & 27.50 & 69.19 & 74.27 \\
\multirow{-9}{*}{256} & \multirow{-9}{*}{217.86} & \cellcolor[HTML]{EEF4FC}\textbf{\method} & \cellcolor[HTML]{EEF4FC}\textbf{81.46} & \cellcolor[HTML]{EEF4FC}\textbf{85.53} & \cellcolor[HTML]{EEF4FC}78.22 & \cellcolor[HTML]{EEF4FC}93.65 & \cellcolor[HTML]{EEF4FC}85.68 & \cellcolor[HTML]{EEF4FC}\textbf{82.55} & \cellcolor[HTML]{EEF4FC}70.25 & \cellcolor[HTML]{EEF4FC}25.00 & \cellcolor[HTML]{EEF4FC}70.20 & \cellcolor[HTML]{EEF4FC}74.73 \\
\midrule
 &  & Frequency & 81.33 & 80.59 & 83.44 & 94.75 & 87.39 & 83.77 & 70.91 & 39.38 & 81.82 & 78.15 \\
 &  & Routing mass & 82.20 & 85.20 & 84.33 & \textbf{94.93} & 87.69 & 81.68 & 70.78 & 40.00 & 80.81 & \textbf{78.62} \\
 &  & EAN & \textbf{82.80} & 84.87 & 83.33 & 94.23 & 86.53 & 82.55 & 69.73 & \textbf{41.88} & 79.80 & 78.41 \\
 &  & NAEE & 81.93 & 83.22 & 85.44 & 94.77 & \textbf{87.72} & 83.33 & 70.38 & 35.62 & 82.83 & 78.36 \\
 &  & REAP & 81.59 & 82.89 & 82.89 & 94.73 & 85.88 & 82.03 & \textbf{71.36} & 40.62 & \textbf{84.34} & 78.48 \\
 &  & RCS & 81.93 & 84.87 & 83.11 & 94.48 & 86.24 & 82.03 & 70.84 & 41.25 & 78.79 & 78.17 \\
 &  & RCS-LOO & 81.53 & 84.54 & 84.33 & 94.60 & 86.50 & 82.99 & 70.38 & 40.00 & 80.30 & 78.35 \\
 &  & RAZOR & 81.73 & \textbf{85.86} & 83.78 & 94.71 & 86.23 & 83.25 & 69.99 & 38.75 & 80.30 & 78.29 \\
\multirow{-9}{*}{384} & \multirow{-9}{*}{274.14} & \cellcolor[HTML]{EEF4FC}\textbf{\method} & \cellcolor[HTML]{EEF4FC}81.59 & \cellcolor[HTML]{EEF4FC}83.22 & \cellcolor[HTML]{EEF4FC}\textbf{85.56} & \cellcolor[HTML]{EEF4FC}\textbf{94.93} & \cellcolor[HTML]{EEF4FC}87.48 & \cellcolor[HTML]{EEF4FC}\textbf{85.85} & \cellcolor[HTML]{EEF4FC}70.06 & \cellcolor[HTML]{EEF4FC}35.62 & \cellcolor[HTML]{EEF4FC}81.82 & \cellcolor[HTML]{EEF4FC}78.46 \\
\specialrule{0.95pt}{2.0pt}{1.0pt}\specialrule{0.35pt}{0pt}{2.0pt}
\textcolor[HTML]{64748B}{512} & \textcolor[HTML]{64748B}{330.42} & \textit{\textcolor[HTML]{64748B}{Full frozen teacher (100\%)}} & \textcolor[HTML]{64748B}{81.59} & \textcolor[HTML]{64748B}{82.57} & \textcolor[HTML]{64748B}{84.33} & \textcolor[HTML]{64748B}{95.10} & \textcolor[HTML]{64748B}{87.77} & \textcolor[HTML]{64748B}{83.42} & \textcolor[HTML]{64748B}{69.02} & \textcolor[HTML]{64748B}{43.75} & \textcolor[HTML]{64748B}{82.83} & \textcolor[HTML]{64748B}{78.93} \\
\bottomrule\end{tabular}
\end{table}

\clearpage
\begin{table}[p]\centering
\caption{\small \textbf{Per-Capacity Training-Free Ordering Results on GLM-5.3-Flash.} Each block compares all ordering methods before recovery at target expert count (\textit{Exp.}) and resident BF16 weight memory (\textit{GiB}), alongside the shared full-capacity teacher. Columns report all nine benchmarks and their unrounded \textit{Mean}, with best compressed-tier scores \textbf{bolded}.}\label{tab:tf-all-glm}
\scriptsize\setlength{\tabcolsep}{5.05pt}\renewcommand{\arraystretch}{0.95}\setlength{\aboverulesep}{1.8pt}\setlength{\belowrulesep}{2.0pt}
\begin{tabular}{@{}ccl*{10}{c}@{}}\toprule
\raisebox{4.2pt}{\textbf{Exp.}} & \raisebox{4.2pt}{\textbf{GiB}} & \raisebox{4.2pt}{\textbf{Ordering Method}} & \raisebox{4.2pt}{\textbf{MMStar}} & \textbf{\shortstack{MathVision\\mini}} & \raisebox{4.2pt}{\textbf{MMMU}} & \textbf{\shortstack{MMBench\\EN}} & \textbf{\shortstack{MathVista\\mini}} & \textbf{\shortstack{ChartX\\QA}} & \textbf{\shortstack{Omni\\Spatial}} & \textbf{\shortstack{Frontier\\Sci.}} & \textbf{\shortstack{GPQA\\Diamond}} & \raisebox{4.2pt}{\textbf{Mean}} \\
\midrule
 &  & Frequency & 2.14 & 0.00 & 1.67 & 3.22 & 12.08 & 0.35 & 3.07 & 0.00 & 2.02 & 2.73 \\
 &  & Routing mass & 2.21 & 0.00 & 1.67 & 3.18 & 10.80 & 1.30 & 3.91 & 0.00 & 7.07 & 3.35 \\
 &  & EAN & 2.28 & 0.33 & 1.89 & 3.68 & 13.29 & 2.17 & 4.76 & 0.00 & 10.61 & 4.33 \\
 &  & NAEE & 2.07 & 0.00 & 1.00 & 2.91 & 8.59 & 1.91 & 2.54 & 0.00 & 4.55 & 2.62 \\
 &  & REAP & 3.75 & 0.00 & \textbf{4.33} & 4.30 & \textbf{23.60} & 4.25 & 5.15 & 0.00 & 7.07 & 5.83 \\
 &  & RCS & \textbf{4.28} & \textbf{1.32} & 3.00 & 4.30 & 22.77 & 4.43 & \textbf{5.68} & 0.00 & \textbf{12.63} & \textbf{6.49} \\
 &  & RCS-LOO & 3.48 & 0.66 & 2.67 & 4.01 & 17.29 & \textbf{6.60} & 3.52 & 0.00 & 8.08 & 5.14 \\
 &  & RAZOR & 3.01 & 0.33 & 2.67 & 4.65 & 22.84 & 4.95 & 5.35 & 0.00 & 7.07 & 5.65 \\
\multirow{-9}{*}{18} & \multirow{-9}{*}{53.02} & \cellcolor[HTML]{EEF4FC}\textbf{\method} & \cellcolor[HTML]{EEF4FC}3.75 & \cellcolor[HTML]{EEF4FC}0.00 & \cellcolor[HTML]{EEF4FC}0.44 & \cellcolor[HTML]{EEF4FC}\textbf{5.27} & \cellcolor[HTML]{EEF4FC}4.83 & \cellcolor[HTML]{EEF4FC}5.30 & \cellcolor[HTML]{EEF4FC}2.02 & \cellcolor[HTML]{EEF4FC}0.00 & \cellcolor[HTML]{EEF4FC}0.00 & \cellcolor[HTML]{EEF4FC}2.40 \\
\midrule
 &  & Frequency & 2.07 & 0.00 & 1.56 & 6.75 & 3.50 & 1.30 & 2.94 & 0.00 & 0.51 & 2.07 \\
 &  & Routing mass & 4.22 & 0.00 & 0.33 & 9.49 & 5.29 & 5.12 & 3.26 & 0.00 & 1.01 & 3.19 \\
 &  & EAN & 9.71 & 2.96 & 5.00 & 13.75 & 19.68 & 43.32 & 7.31 & \textbf{0.62} & 5.56 & 11.99 \\
 &  & NAEE & 10.91 & 3.29 & 2.11 & 17.09 & 17.00 & 23.00 & 2.94 & 0.00 & 0.00 & 8.48 \\
 &  & REAP & 8.17 & 1.97 & 2.78 & 12.27 & 16.35 & 23.96 & 6.46 & \textbf{0.62} & 5.56 & 8.68 \\
 &  & RCS & 17.94 & 5.26 & 6.11 & 21.45 & 28.28 & \textbf{44.44} & 8.68 & 0.00 & 4.04 & 15.13 \\
 &  & RCS-LOO & \textbf{24.10} & 4.28 & \textbf{8.00} & \textbf{26.52} & 32.54 & \textbf{44.44} & \textbf{15.00} & 0.00 & 4.04 & \textbf{17.66} \\
 &  & RAZOR & 18.61 & 3.95 & 6.78 & 25.73 & 34.45 & 38.80 & 14.29 & 0.00 & \textbf{8.59} & 16.80 \\
\multirow{-9}{*}{36} & \multirow{-9}{*}{88.46} & \cellcolor[HTML]{EEF4FC}\textbf{\method} & \cellcolor[HTML]{EEF4FC}21.08 & \cellcolor[HTML]{EEF4FC}\textbf{8.22} & \cellcolor[HTML]{EEF4FC}2.78 & \cellcolor[HTML]{EEF4FC}21.16 & \cellcolor[HTML]{EEF4FC}\textbf{35.66} & \cellcolor[HTML]{EEF4FC}40.80 & \cellcolor[HTML]{EEF4FC}11.55 & \cellcolor[HTML]{EEF4FC}0.00 & \cellcolor[HTML]{EEF4FC}0.00 & \cellcolor[HTML]{EEF4FC}15.69 \\
\midrule
 &  & Frequency & 13.65 & 0.99 & 3.22 & 26.10 & 7.06 & 5.21 & 8.74 & 0.00 & 1.01 & 7.33 \\
 &  & Routing mass & 25.57 & 4.28 & 5.11 & 35.34 & 22.36 & 16.23 & 15.79 & 0.00 & 1.01 & 13.97 \\
 &  & EAN & 27.84 & 15.13 & 14.22 & 32.12 & 44.50 & 64.76 & 15.00 & 0.00 & 6.06 & 24.40 \\
 &  & NAEE & 39.96 & 27.63 & 14.11 & 43.90 & 56.34 & 56.51 & 20.87 & 0.00 & 0.51 & 28.87 \\
 &  & REAP & 39.16 & 31.25 & 13.78 & 42.34 & 52.32 & 61.20 & 21.00 & 0.00 & 6.06 & 29.68 \\
 &  & RCS & 30.52 & 20.72 & 13.22 & 36.40 & 53.32 & 63.54 & 16.57 & \textbf{0.62} & 6.06 & 26.78 \\
 &  & RCS-LOO & 37.28 & 27.96 & 16.22 & 42.38 & 55.69 & 68.49 & 17.81 & \textbf{0.62} & \textbf{8.59} & 30.56 \\
 &  & RAZOR & 36.14 & 28.62 & \textbf{18.56} & 42.75 & 58.06 & \textbf{68.92} & 19.70 & 0.00 & 7.07 & 31.09 \\
\multirow{-9}{*}{54} & \multirow{-9}{*}{123.90} & \cellcolor[HTML]{EEF4FC}\textbf{\method} & \cellcolor[HTML]{EEF4FC}\textbf{44.44} & \cellcolor[HTML]{EEF4FC}\textbf{33.55} & \cellcolor[HTML]{EEF4FC}12.33 & \cellcolor[HTML]{EEF4FC}\textbf{45.56} & \cellcolor[HTML]{EEF4FC}\textbf{61.84} & \cellcolor[HTML]{EEF4FC}62.41 & \cellcolor[HTML]{EEF4FC}\textbf{28.70} & \cellcolor[HTML]{EEF4FC}0.00 & \cellcolor[HTML]{EEF4FC}0.00 & \cellcolor[HTML]{EEF4FC}\textbf{32.09} \\
\midrule
 &  & Frequency & 29.25 & 4.28 & 7.56 & 47.51 & 16.45 & 9.11 & 19.70 & 0.00 & 0.00 & 14.87 \\
 &  & Routing mass & 49.93 & 26.97 & 13.89 & 60.07 & 51.99 & 44.97 & 32.29 & 0.00 & 0.51 & 31.18 \\
 &  & EAN & 55.96 & 52.96 & 32.00 & 63.60 & 71.46 & \textbf{76.74} & 31.83 & 2.50 & \textbf{18.69} & 45.08 \\
 &  & NAEE & \textbf{58.97} & 53.62 & 28.33 & 64.62 & 73.23 & 71.35 & \textbf{41.75} & 0.00 & 2.02 & 43.77 \\
 &  & REAP & 57.63 & 55.59 & 34.22 & 64.08 & 74.23 & 73.96 & 36.27 & 1.88 & 12.12 & 45.55 \\
 &  & RCS & 52.81 & 46.05 & 28.89 & 59.82 & 72.09 & 74.57 & 27.79 & 0.62 & 10.61 & 41.47 \\
 &  & RCS-LOO & 57.50 & 53.62 & 34.11 & 62.46 & 72.12 & 75.00 & 31.25 & 2.50 & 14.65 & 44.80 \\
 &  & RAZOR & 57.97 & 56.58 & \textbf{35.78} & \textbf{66.32} & 74.15 & 75.17 & 35.16 & \textbf{4.38} & 18.18 & \textbf{47.08} \\
\multirow{-9}{*}{72} & \multirow{-9}{*}{159.35} & \cellcolor[HTML]{EEF4FC}\textbf{\method} & \cellcolor[HTML]{EEF4FC}58.10 & \cellcolor[HTML]{EEF4FC}\textbf{60.86} & \cellcolor[HTML]{EEF4FC}23.11 & \cellcolor[HTML]{EEF4FC}65.18 & \cellcolor[HTML]{EEF4FC}\textbf{74.73} & \cellcolor[HTML]{EEF4FC}73.35 & \cellcolor[HTML]{EEF4FC}41.29 & \cellcolor[HTML]{EEF4FC}1.25 & \cellcolor[HTML]{EEF4FC}1.52 & \cellcolor[HTML]{EEF4FC}44.38 \\
\midrule
 &  & Frequency & 53.61 & 16.78 & 23.67 & 74.94 & 35.12 & 21.09 & 35.36 & 0.00 & 1.01 & 29.06 \\
 &  & Routing mass & 70.48 & 60.86 & 38.89 & 80.48 & 74.94 & 70.23 & 51.60 & 1.25 & 9.60 & 50.92 \\
 &  & EAN & 69.61 & \textbf{73.03} & 49.00 & 75.96 & 80.61 & 81.42 & 48.66 & 4.38 & 31.82 & 57.17 \\
 &  & NAEE & 72.76 & 69.74 & 54.44 & 84.22 & 81.65 & 80.03 & 55.06 & 9.38 & 34.34 & 60.18 \\
 &  & REAP & 70.75 & 70.07 & 48.44 & 74.85 & 81.06 & 80.56 & 51.53 & 13.12 & 44.44 & 59.43 \\
 &  & RCS & 70.68 & 68.75 & 51.00 & 77.60 & 80.77 & 81.86 & 50.62 & 12.50 & \textbf{46.97} & 60.08 \\
 &  & RCS-LOO & 70.68 & 68.75 & 53.89 & 79.51 & 81.15 & \textbf{83.25} & 52.97 & 13.75 & 45.45 & 61.04 \\
 &  & RAZOR & 72.09 & 69.74 & 53.89 & 78.99 & 80.86 & 82.47 & 51.73 & \textbf{16.88} & 42.42 & 61.01 \\
\multirow{-9}{*}{108} & \multirow{-9}{*}{230.23} & \cellcolor[HTML]{EEF4FC}\textbf{\method} & \cellcolor[HTML]{EEF4FC}\textbf{75.57} & \cellcolor[HTML]{EEF4FC}70.39 & \cellcolor[HTML]{EEF4FC}\textbf{56.56} & \cellcolor[HTML]{EEF4FC}\textbf{85.22} & \cellcolor[HTML]{EEF4FC}\textbf{83.81} & \cellcolor[HTML]{EEF4FC}81.94 & \cellcolor[HTML]{EEF4FC}\textbf{56.23} & \cellcolor[HTML]{EEF4FC}13.12 & \cellcolor[HTML]{EEF4FC}39.90 & \cellcolor[HTML]{EEF4FC}\textbf{62.53} \\
\midrule
 &  & Frequency & 63.92 & 21.38 & 38.22 & 84.53 & 57.49 & 41.58 & 45.27 & 0.62 & 4.55 & 39.73 \\
 &  & Routing mass & \textbf{78.18} & 70.72 & 64.56 & \textbf{91.15} & 82.65 & 79.25 & 56.82 & 11.88 & 41.92 & 64.13 \\
 &  & EAN & 76.77 & 74.01 & 66.67 & 87.44 & 83.01 & 82.73 & 59.17 & \textbf{35.00} & 73.74 & 70.95 \\
 &  & NAEE & 77.24 & 74.67 & 69.67 & 90.53 & 83.35 & 82.99 & \textbf{60.08} & 28.12 & 69.19 & 70.65 \\
 &  & REAP & 76.04 & 72.70 & 66.00 & 86.57 & 83.18 & 82.20 & 57.66 & 27.50 & 72.73 & 69.40 \\
 &  & RCS & 75.97 & \textbf{75.66} & 65.56 & 86.96 & 83.30 & 82.90 & 57.60 & 29.38 & 72.22 & 69.95 \\
 &  & RCS-LOO & 77.44 & 72.70 & \textbf{70.89} & 88.04 & 83.06 & 82.55 & 57.99 & 30.00 & \textbf{76.26} & 70.99 \\
 &  & RAZOR & 76.51 & 72.04 & 67.56 & 87.73 & 82.97 & \textbf{83.59} & 58.06 & 25.00 & 75.25 & 69.86 \\
\multirow{-9}{*}{144} & \multirow{-9}{*}{301.12} & \cellcolor[HTML]{EEF4FC}\textbf{\method} & \cellcolor[HTML]{EEF4FC}77.98 & \cellcolor[HTML]{EEF4FC}75.00 & \cellcolor[HTML]{EEF4FC}69.78 & \cellcolor[HTML]{EEF4FC}90.45 & \cellcolor[HTML]{EEF4FC}\textbf{84.19} & \cellcolor[HTML]{EEF4FC}83.16 & \cellcolor[HTML]{EEF4FC}59.69 & \cellcolor[HTML]{EEF4FC}33.12 & \cellcolor[HTML]{EEF4FC}74.24 & \cellcolor[HTML]{EEF4FC}\textbf{71.96} \\
\midrule
 &  & Frequency & 80.12 & 72.04 & 79.11 & 94.17 & 86.10 & 82.81 & 62.43 & 26.25 & 73.74 & 72.97 \\
 &  & Routing mass & 79.85 & 77.96 & 79.78 & 94.12 & 85.76 & 82.03 & 60.73 & 28.12 & 74.75 & 73.68 \\
 &  & EAN & \textbf{81.26} & 76.97 & 82.22 & 93.58 & 85.31 & \textbf{83.94} & 62.95 & 43.12 & 83.33 & 76.97 \\
 &  & NAEE & 80.79 & 75.99 & 80.44 & \textbf{94.35} & \textbf{86.61} & 83.42 & 62.88 & 38.12 & 83.84 & 76.27 \\
 &  & REAP & 79.38 & \textbf{78.29} & 80.11 & 93.48 & 84.81 & 82.03 & 62.43 & \textbf{45.00} & 82.83 & 76.48 \\
 &  & RCS & 79.79 & 77.96 & 81.22 & 93.81 & 84.94 & 82.99 & 62.30 & \textbf{45.00} & \textbf{84.34} & 76.93 \\
 &  & RCS-LOO & \textbf{81.26} & \textbf{78.29} & 82.00 & 93.54 & 85.20 & 83.51 & 62.69 & 42.50 & 83.84 & 76.98 \\
 &  & RAZOR & 79.65 & 77.96 & \textbf{82.44} & 93.79 & 85.52 & 83.07 & \textbf{64.51} & 44.38 & 82.32 & \textbf{77.07} \\
\multirow{-9}{*}{216} & \multirow{-9}{*}{442.89} & \cellcolor[HTML]{EEF4FC}\textbf{\method} & \cellcolor[HTML]{EEF4FC}80.79 & \cellcolor[HTML]{EEF4FC}77.63 & \cellcolor[HTML]{EEF4FC}82.00 & \cellcolor[HTML]{EEF4FC}\textbf{94.35} & \cellcolor[HTML]{EEF4FC}85.81 & \cellcolor[HTML]{EEF4FC}82.29 & \cellcolor[HTML]{EEF4FC}61.77 & \cellcolor[HTML]{EEF4FC}40.00 & \cellcolor[HTML]{EEF4FC}\textbf{84.34} & \cellcolor[HTML]{EEF4FC}76.56 \\
\specialrule{0.95pt}{2.0pt}{1.0pt}\specialrule{0.35pt}{0pt}{2.0pt}
\textcolor[HTML]{64748B}{288} & \textcolor[HTML]{64748B}{584.67} & \textit{\textcolor[HTML]{64748B}{Full frozen teacher (100\%)}} & \textcolor[HTML]{64748B}{81.59} & \textcolor[HTML]{64748B}{76.32} & \textcolor[HTML]{64748B}{79.89} & \textcolor[HTML]{64748B}{94.31} & \textcolor[HTML]{64748B}{89.45} & \textcolor[HTML]{64748B}{82.81} & \textcolor[HTML]{64748B}{63.14} & \textcolor[HTML]{64748B}{38.75} & \textcolor[HTML]{64748B}{82.32} & \textcolor[HTML]{64748B}{76.51} \\
\bottomrule\end{tabular}
\end{table}

\clearpage
\begin{table}[p]\centering
\caption{\small \textbf{Per-Capacity Training-Free Ordering Results on DeepSeek-V4.1-Flash.} Each block compares ordering methods at a target expert count (\textit{Exp.}) before recovery (Table~\ref{tab:ds41-tf-summary}). Resident BF16 weight memory (\textit{GiB}) excludes auxiliary multi-token prediction weights (Appendix~\ref{app:resident-weight-memory}). All methods share the $384$-expert teacher. Best compressed-tier scores are \textbf{bolded}.}\label{tab:tf-all-ds41}
\scriptsize\setlength{\tabcolsep}{5.05pt}\renewcommand{\arraystretch}{0.95}\setlength{\aboverulesep}{1.8pt}\setlength{\belowrulesep}{2.0pt}
\begin{tabular}{@{}ccl*{10}{c}@{}}\toprule
\raisebox{4.2pt}{\textbf{Exp.}} & \raisebox{4.2pt}{\textbf{GiB}} & \raisebox{4.2pt}{\textbf{Ordering Method}} & \raisebox{4.2pt}{\textbf{MMStar}} & \textbf{\shortstack{MathVision\\mini}} & \raisebox{4.2pt}{\textbf{MMMU}} & \textbf{\shortstack{MMBench\\EN}} & \textbf{\shortstack{MathVista\\mini}} & \textbf{\shortstack{ChartX\\QA}} & \textbf{\shortstack{Omni\\Spatial}} & \textbf{\shortstack{Frontier\\Sci.}} & \textbf{\shortstack{GPQA\\Diamond}} & \raisebox{4.2pt}{\textbf{Mean}} \\
\midrule
 &  & Frequency & 6.83 & 0.00 & 1.56 & 13.27 & 3.52 & 1.39 & 6.59 & 0.00 & \textbf{3.54} & 4.08  \\
 &  & Routing mass & 11.31 & 0.33 & 2.67 & 17.07 & 4.44 & 2.52 & 6.72 & 0.00 & 2.02 & 5.23  \\
 &  & EAN & 5.69 & 0.33 & 3.56 & 8.93 & 6.08 & 6.16 & 5.74 & 0.00 & \textbf{3.54} & 4.45  \\
 &  & NAEE & 17.60 & 0.33 & 4.44 & 27.06 & 21.24 & 17.97 & 10.76 & 0.00 & 0.00 & 11.04  \\
 &  & REAP & 4.89 & 0.00 & 1.78 & 9.01 & 10.54 & 6.60 & 3.07 & 0.00 & 0.51 & 4.04  \\
 &  & RCS & 3.21 & 0.33 & 0.67 & 4.63 & 4.19 & 1.39 & 1.89 & 0.00 & 2.53 & 2.09  \\
 &  & RCS-LOO & 6.09 & 0.00 & 2.67 & 13.31 & 13.64 & 10.33 & 3.78 & \textbf{0.62} & 2.02 & 5.83  \\
 &  & RAZOR & 3.21 & 0.33 & 2.11 & 9.01 & 2.45 & 2.34 & 2.15 & 0.00 & 0.51 & 2.46  \\
\multirow{-9}{*}{24} & \multirow{-9}{*}{215.58} & \cellcolor[HTML]{EEF4FC}\textbf{\method} & \cellcolor[HTML]{EEF4FC}\textbf{29.65} & \cellcolor[HTML]{EEF4FC}\textbf{5.26} & \cellcolor[HTML]{EEF4FC}\textbf{10.11} & \cellcolor[HTML]{EEF4FC}\textbf{46.45} & \cellcolor[HTML]{EEF4FC}\textbf{27.20} & \cellcolor[HTML]{EEF4FC}\textbf{28.91} & \cellcolor[HTML]{EEF4FC}\textbf{14.42} & \cellcolor[HTML]{EEF4FC}0.00 & \cellcolor[HTML]{EEF4FC}0.00 & \cellcolor[HTML]{EEF4FC}\textbf{18.00}  \\
\midrule
 &  & Frequency & 27.91 & 1.32 & 10.00 & 45.45 & 26.63 & 16.75 & 20.35 & 0.00 & 0.51 & 16.55  \\
 &  & Routing mass & 37.75 & 13.16 & 13.11 & 50.17 & 36.52 & 26.48 & 24.85 & 1.25 & 1.01 & 22.70  \\
 &  & EAN & 12.12 & 0.66 & 2.67 & 19.81 & 11.05 & 13.63 & 5.61 & 0.00 & 0.51 & 7.34  \\
 &  & NAEE & 59.24 & 46.05 & 32.89 & 69.39 & \textbf{67.88} & 61.72 & 42.73 & 1.25 & 2.53 & 42.63  \\
 &  & REAP & 27.44 & 8.22 & 7.89 & 43.06 & 37.67 & 30.99 & 13.70 & 0.00 & 0.51 & 18.83  \\
 &  & RCS & 21.49 & 2.63 & 6.78 & 40.28 & 33.11 & 33.59 & 14.02 & 0.00 & 1.52 & 17.05  \\
 &  & RCS-LOO & 29.59 & 3.95 & 8.22 & 50.58 & 33.64 & 38.19 & 16.83 & 0.00 & 1.01 & 20.22  \\
 &  & RAZOR & 29.05 & 4.61 & 8.67 & 45.20 & 37.20 & 38.02 & 13.37 & 0.00 & 0.00 & 19.57  \\
\multirow{-9}{*}{48} & \multirow{-9}{*}{232.40} & \cellcolor[HTML]{EEF4FC}\textbf{\method} & \cellcolor[HTML]{EEF4FC}\textbf{64.26} & \cellcolor[HTML]{EEF4FC}\textbf{59.21} & \cellcolor[HTML]{EEF4FC}\textbf{40.11} & \cellcolor[HTML]{EEF4FC}\textbf{72.32} & \cellcolor[HTML]{EEF4FC}67.85 & \cellcolor[HTML]{EEF4FC}\textbf{64.76} & \cellcolor[HTML]{EEF4FC}\textbf{50.82} & \cellcolor[HTML]{EEF4FC}\textbf{1.88} & \cellcolor[HTML]{EEF4FC}\textbf{8.08} & \cellcolor[HTML]{EEF4FC}\textbf{47.70}  \\
\midrule
 &  & Frequency & 66.27 & 54.61 & 39.67 & 79.82 & 61.17 & 53.82 & 51.79 & 5.00 & 13.13 & 47.25  \\
 &  & Routing mass & 68.14 & 60.53 & 41.00 & 82.23 & 67.73 & 59.98 & 56.56 & \textbf{6.25} & 15.15 & 50.84  \\
 &  & EAN & 27.84 & 15.79 & 10.89 & 45.51 & 36.05 & 44.18 & 13.31 & 0.00 & 2.53 & 21.79  \\
 &  & NAEE & \textbf{74.77} & 70.07 & \textbf{59.89} & 84.88 & 76.89 & 72.31 & 59.88 & \textbf{6.25} & 22.73 & 58.63  \\
 &  & REAP & 60.71 & 56.58 & 32.44 & 74.71 & 70.96 & 68.40 & 41.81 & 1.88 & 7.58 & 46.12  \\
 &  & RCS & 50.47 & 46.05 & 26.44 & 67.71 & 69.08 & 68.23 & 34.12 & 0.00 & 3.54 & 40.63  \\
 &  & RCS-LOO & 62.52 & 59.54 & 29.89 & 78.22 & 71.93 & 67.62 & 38.81 & 3.75 & 5.05 & 46.37  \\
 &  & RAZOR & 62.52 & 54.93 & 39.33 & 82.00 & 73.43 & 68.92 & 44.10 & 0.62 & 7.07 & 48.10  \\
\multirow{-9}{*}{72} & \multirow{-9}{*}{249.22} & \cellcolor[HTML]{EEF4FC}\textbf{\method} & \cellcolor[HTML]{EEF4FC}73.63 & \cellcolor[HTML]{EEF4FC}\textbf{71.71} & \cellcolor[HTML]{EEF4FC}57.78 & \cellcolor[HTML]{EEF4FC}\textbf{85.20} & \cellcolor[HTML]{EEF4FC}\textbf{77.02} & \cellcolor[HTML]{EEF4FC}\textbf{73.87} & \cellcolor[HTML]{EEF4FC}\textbf{60.93} & \cellcolor[HTML]{EEF4FC}\textbf{6.25} & \cellcolor[HTML]{EEF4FC}\textbf{24.75} & \cellcolor[HTML]{EEF4FC}\textbf{59.01}  \\
\midrule
 &  & Frequency & 72.16 & 65.46 & 57.78 & 86.79 & 73.88 & 67.36 & 61.45 & 15.00 & 30.81 & 58.97  \\
 &  & Routing mass & 74.90 & 68.75 & 62.11 & 87.85 & 76.51 & 70.66 & 62.30 & 19.38 & 42.42 & 62.76  \\
 &  & EAN & 58.37 & 41.12 & 32.44 & 73.03 & 67.73 & 69.18 & 40.97 & 0.62 & 11.62 & 43.90  \\
 &  & NAEE & \textbf{77.98} & 73.03 & \textbf{69.56} & 88.64 & 80.50 & \textbf{75.61} & \textbf{64.32} & 23.12 & 53.54 & 67.37  \\
 &  & REAP & 66.53 & 65.13 & 51.67 & 82.64 & 76.14 & 68.23 & 44.81 & 11.25 & 25.25 & 54.63  \\
 &  & RCS & 70.08 & 67.76 & 50.78 & 82.39 & 76.56 & 72.92 & 52.45 & 9.38 & 28.79 & 56.79  \\
 &  & RCS-LOO & 68.47 & 66.78 & 51.00 & 83.35 & 78.93 & 75.00 & 50.62 & 11.25 & 22.22 & 56.40  \\
 &  & RAZOR & 74.56 & 67.76 & 53.67 & 87.79 & 76.75 & 72.22 & 54.53 & 15.00 & 28.79 & 59.01  \\
\multirow{-9}{*}{96} & \multirow{-9}{*}{266.03} & \cellcolor[HTML]{EEF4FC}\textbf{\method} & \cellcolor[HTML]{EEF4FC}77.78 & \cellcolor[HTML]{EEF4FC}\textbf{75.66} & \cellcolor[HTML]{EEF4FC}68.89 & \cellcolor[HTML]{EEF4FC}\textbf{89.29} & \cellcolor[HTML]{EEF4FC}\textbf{81.08} & \cellcolor[HTML]{EEF4FC}75.17 & \cellcolor[HTML]{EEF4FC}63.67 & \cellcolor[HTML]{EEF4FC}\textbf{26.25} & \cellcolor[HTML]{EEF4FC}\textbf{56.57} & \cellcolor[HTML]{EEF4FC}\textbf{68.26}  \\
\midrule
 &  & Frequency & 78.85 & 73.68 & 74.89 & 92.05 & 80.06 & 74.57 & \textbf{65.43} & 41.25 & 75.76 & 72.95  \\
 &  & Routing mass & 78.58 & \textbf{74.67} & 75.78 & \textbf{92.30} & 80.92 & 77.43 & 64.97 & 40.62 & 78.79 & 73.78  \\
 &  & EAN & 75.17 & 71.05 & 67.56 & 88.33 & 79.62 & 74.48 & 60.73 & 20.62 & 48.99 & 65.17  \\
 &  & NAEE & \textbf{80.12} & 73.03 & \textbf{79.56} & 92.25 & \textbf{82.50} & \textbf{79.77} & 64.97 & \textbf{46.88} & 81.31 & \textbf{75.60}  \\
 &  & REAP & 77.78 & 72.37 & 75.11 & 91.38 & 80.83 & 75.00 & 62.23 & 34.38 & 61.11 & 70.02  \\
 &  & RCS & 76.57 & 74.01 & 74.11 & 90.39 & 80.54 & 74.57 & 63.01 & 36.25 & 61.62 & 70.12  \\
 &  & RCS-LOO & 77.51 & 73.36 & 74.67 & 91.22 & 81.26 & 74.57 & 60.86 & 35.00 & 66.16 & 70.51  \\
 &  & RAZOR & 77.51 & 73.68 & 76.89 & 90.61 & 81.36 & 76.13 & 60.99 & 40.00 & 66.67 & 71.54  \\
\multirow{-9}{*}{144} & \multirow{-9}{*}{299.67} & \cellcolor[HTML]{EEF4FC}\textbf{\method} & \cellcolor[HTML]{EEF4FC}78.98 & \cellcolor[HTML]{EEF4FC}73.03 & \cellcolor[HTML]{EEF4FC}78.22 & \cellcolor[HTML]{EEF4FC}92.03 & \cellcolor[HTML]{EEF4FC}82.01 & \cellcolor[HTML]{EEF4FC}79.17 & \cellcolor[HTML]{EEF4FC}63.34 & \cellcolor[HTML]{EEF4FC}43.75 & \cellcolor[HTML]{EEF4FC}\textbf{83.33} & \cellcolor[HTML]{EEF4FC}74.87  \\
\midrule
 &  & Frequency & 79.72 & 75.66 & 78.22 & 92.61 & 82.75 & 77.86 & \textbf{65.43} & 43.12 & 85.35 & 75.64  \\
 &  & Routing mass & 80.05 & 74.67 & 80.22 & 92.75 & 81.89 & \textbf{78.65} & \textbf{65.43} & 46.88 & 83.84 & 76.04  \\
 &  & EAN & \textbf{80.39} & \textbf{77.96} & 81.33 & 92.69 & 82.37 & 78.04 & 64.71 & 38.75 & 72.73 & 74.33  \\
 &  & NAEE & 78.92 & 76.64 & 82.11 & 92.82 & 82.72 & 78.21 & 64.12 & 50.00 & \textbf{88.38} & \textbf{77.10}  \\
 &  & REAP & 80.05 & 72.70 & 81.11 & 92.94 & 80.93 & 76.22 & 64.38 & 47.50 & 76.26 & 74.68  \\
 &  & RCS & 80.32 & 73.36 & 81.56 & 93.09 & 82.15 & 77.26 & 64.71 & 44.38 & 81.31 & 75.35  \\
 &  & RCS-LOO & 79.45 & 75.00 & 82.33 & 92.86 & \textbf{83.09} & 77.78 & 63.54 & 46.88 & 81.31 & 75.80  \\
 &  & RAZOR & 79.38 & \textbf{77.96} & \textbf{82.67} & \textbf{93.13} & 81.67 & 76.65 & 63.47 & 47.50 & 83.84 & 76.25  \\
\multirow{-9}{*}{192} & \multirow{-9}{*}{333.31} & \cellcolor[HTML]{EEF4FC}\textbf{\method} & \cellcolor[HTML]{EEF4FC}\textbf{80.39} & \cellcolor[HTML]{EEF4FC}76.32 & \cellcolor[HTML]{EEF4FC}81.78 & \cellcolor[HTML]{EEF4FC}92.94 & \cellcolor[HTML]{EEF4FC}81.90 & \cellcolor[HTML]{EEF4FC}78.39 & \cellcolor[HTML]{EEF4FC}63.99 & \cellcolor[HTML]{EEF4FC}\textbf{50.62} & \cellcolor[HTML]{EEF4FC}86.87 & \cellcolor[HTML]{EEF4FC}77.02  \\
\midrule
 &  & Frequency & \textbf{80.99} & 76.32 & 84.89 & \textbf{93.52} & 82.79 & 78.65 & 66.47 & \textbf{53.12} & 86.87 & 78.18  \\
 &  & Routing mass & 79.72 & 76.32 & 83.78 & 92.88 & 83.37 & \textbf{79.69} & 65.62 & 50.00 & 86.87 & 77.58  \\
 &  & EAN & 80.72 & 75.66 & 83.33 & 92.96 & 83.60 & 79.60 & 65.95 & 50.00 & 87.88 & 77.75  \\
 &  & NAEE & 79.92 & 76.64 & 84.11 & 93.15 & 83.59 & 78.56 & 64.91 & 51.88 & 87.37 & 77.79  \\
 &  & REAP & 79.59 & 75.33 & 84.89 & 92.73 & 84.14 & 79.34 & 65.95 & 51.25 & 90.40 & 78.18  \\
 &  & RCS & 79.92 & 77.96 & 85.22 & 93.11 & \textbf{84.56} & 78.04 & 65.82 & 52.50 & 88.89 & 78.45  \\
 &  & RCS-LOO & 80.19 & 75.99 & 84.78 & 93.11 & 83.39 & 79.25 & \textbf{67.32} & 49.38 & 90.40 & 78.20  \\
 &  & RAZOR & 80.59 & \textbf{79.28} & \textbf{86.44} & 92.94 & 84.06 & 78.99 & 66.99 & 49.38 & \textbf{91.41} & \textbf{78.90}  \\
\multirow{-9}{*}{288} & \multirow{-9}{*}{400.58} & \cellcolor[HTML]{EEF4FC}\textbf{\method} & \cellcolor[HTML]{EEF4FC}80.25 & \cellcolor[HTML]{EEF4FC}74.67 & \cellcolor[HTML]{EEF4FC}84.78 & \cellcolor[HTML]{EEF4FC}92.71 & \cellcolor[HTML]{EEF4FC}84.13 & \cellcolor[HTML]{EEF4FC}77.52 & \cellcolor[HTML]{EEF4FC}65.95 & \cellcolor[HTML]{EEF4FC}51.25 & \cellcolor[HTML]{EEF4FC}86.87 & \cellcolor[HTML]{EEF4FC}77.57  \\
\specialrule{0.95pt}{2.0pt}{1.0pt}\specialrule{0.35pt}{0pt}{2.0pt}
\textcolor[HTML]{64748B}{384} & \textcolor[HTML]{64748B}{467.85} & \textit{\textcolor[HTML]{64748B}{Full frozen teacher (100\%)}} & \textcolor[HTML]{64748B}{79.99} & \textcolor[HTML]{64748B}{77.63} & \textcolor[HTML]{64748B}{85.67} & \textcolor[HTML]{64748B}{93.04} & \textcolor[HTML]{64748B}{84.79} & \textcolor[HTML]{64748B}{78.73} & \textcolor[HTML]{64748B}{64.38} & \textcolor[HTML]{64748B}{51.88} & \textcolor[HTML]{64748B}{87.37} & \textcolor[HTML]{64748B}{78.16} \\
\bottomrule\end{tabular}
\end{table}

\clearpage

\FloatBarrier
\section{Complete Stage-2 Recovery Results}
\label{app:extended-recovery}\label{app:offline-matrices}
We evaluate each of the seven backbones in Tables~\ref{tab:main-primary} and~\ref{tab:extended-recovery} at eight budgets after 125 updates.
At each budget, we average scores across the nine benchmarks in Appendix~\ref{app:eval}.

\subsection{Recovery Curves and Cross-Backbone Analysis}
\label{app:recovery-analysis}

\paragraph{Gains from recovery.}
Stage~2 improves the mean score over Stage~1 by $12.9$ points when we average equally over the seven backbones and eight budgets (Sec.~\ref{sec:exp-recovery}).
For each backbone, the largest gain occurs at $1/16$ or $1/8$ capacity.
On DeepSeek-V4.1-Flash, for example, the score at 24 experts rises by $20.61$ points ($18.00$ to $38.61$), compared with a gain of $4.48$ points averaged over all eight budgets.

\paragraph{Width slicing.}
Across the seven backbones, \method\ improves the eight-budget mean by $10.08$ to $35.74$ points over Star Elastic and MoSE.
On Qwen3-VL-30B and Qwen3.5-35B, \method\ outperforms both baselines at all seven compressed budgets (Tables~\ref{tab:supp-baseline-vl} and~\ref{tab:supp-baseline-q35}).
On Qwen3.5-35B-A3B, \method\ and MoSE obtain similar scores at full capacity ($73.97$ \vs $74.31$).
At half capacity ($35.4$\,GiB), \method\ scores $70.97$, compared with $54.61$ for MoSE and $51.16$ for Star Elastic.
At $1/16$ capacity, the gap between \method\ and MoSE widens to $28.79$ points ($41.72$ \vs $12.93$).

\medskip
\noindent\begin{minipage}{\linewidth}
\captionsetup{type=figure}
\centering
\includegraphics[width=\linewidth]{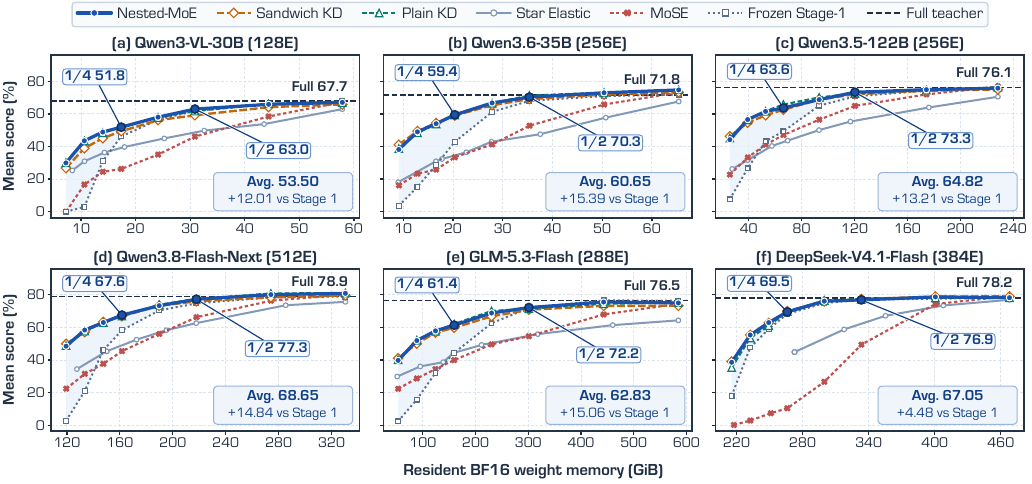}
\caption{\small \textbf{Accuracy--memory curves for six additional multimodal MoE backbones.} Figure~\ref{fig:teaser}(b) shows Qwen3.5-35B-A3B. Each curve plots the nine-benchmark mean against resident BF16 weight memory at eight target budgets. Budgets that share an export overlap in the plot but count separately in the mean. Dashed horizontal lines mark the frozen teachers. Callouts show \method\ scores at $1/4$ and $1/2$ capacity. Insets give its eight-budget mean and the gain over frozen Stage~1.}\label{fig:supp-recovery-curves}
\end{minipage}\par

\paragraph{Memory targets.}
On Qwen3.8-Flash-Next, Star Elastic exports the same checkpoint for the 64- and 96-expert budgets, exceeding the smaller target by $12.5\%$ (Fig.~\ref{fig:supp-recovery-curves}(d), Table~\ref{tab:ext-rec-q38}).
On DeepSeek-V4.1-Flash, Star Elastic exports a single $272.66$\,GiB checkpoint for the four smallest budgets (24 to 96 experts, Fig.~\ref{fig:supp-recovery-curves}(f), Table~\ref{tab:ext-rec-ds41}).
This exceeds the 24-expert target of $215.58$\,GiB by $26.5\%$.
At the 96-expert budget, \method\ scores $69.52$ \vs $44.87$ for Star Elastic.

\paragraph{Sandwich KD.}
When both methods start from the same Stage~1 ordering and train for 125 updates, \method\ achieves a higher eight-budget mean than Sandwich KD on six of the seven backbones (Tables~\ref{tab:main-primary} and~\ref{tab:extended-recovery}).
The gains range from $0.23$ points on Qwen3.6-35B-A3B to $2.85$ points on Qwen3-VL-30B-A3B-Thinking.
On DeepSeek-V4.1-Flash, the two methods obtain similar means ($67.05$ for \method\ and $67.33$ for Sandwich KD).

\newpage
\subsection{Per-Capacity Recovery Tables}
Tables~\ref{tab:supp-baseline-vl} to~\ref{tab:ext-rec-ds41} provide the complete per-capacity, nine-benchmark Stage-2 recovery matrices across all seven backbones, ordered identically to Fig.~\ref{fig:frozen-six-pareto} and Appendix~\ref{app:six-backbone-tf}. Each table marks the target expert count, resident BF16 weight memory, and any budgets where Star Elastic collapses onto an oversized checkpoint.

\begingroup
\setlength{\intextsep}{12pt plus 2pt minus 2pt}
\begin{table}[H]\centering
\caption{\small \textbf{Per-Capacity Recovery Baselines on Qwen3-VL-30B-A3B-Thinking.} We match baselines by resident BF16 weight memory (GiB). See Fig.~\ref{fig:supp-recovery-curves}(a) for curves, Table~\ref{tab:main-primary} for means, Table~\ref{tab:supp-baseline-fidelity} for empty-answer rates, and Table~\ref{tab:offline-full-vl} for Plain KD. At $8$ experts, all $12{,}034$ MoSE responses lack a final answer ($0.00$). Best scores are in \textbf{bold}.}\label{tab:supp-baseline-vl}
\footnotesize\setlength{\tabcolsep}{3.9pt}\renewcommand{\arraystretch}{1.15}\setlength{\aboverulesep}{2.0pt}\setlength{\belowrulesep}{2.2pt}
\begin{tabular}{clc*{10}{c}}\toprule
\raisebox{4.2pt}{\textbf{Exp.}} & \raisebox{4.2pt}{\textbf{Method}} & \raisebox{4.2pt}{\textbf{GiB}} & \raisebox{4.2pt}{\textbf{MMStar}} & \textbf{\shortstack{MathVision\\mini}} & \raisebox{4.2pt}{\textbf{MMMU}} & \textbf{\shortstack{MMBench\\EN}} & \textbf{\shortstack{MathVista\\mini}} & \textbf{\shortstack{ChartX\\QA}} & \textbf{\shortstack{Omni\\Spatial}} & \textbf{\shortstack{Frontier\\Sci.}} & \textbf{\shortstack{GPQA\\Diamond}} & \raisebox{4.2pt}{\textbf{Mean}} \\
\midrule
 & Star Elastic & 8.40 & 36.01 & 9.54 & 22.78 & 60.44 & 29.13 & 25.17 & 28.18 & 0.00 & 16.67 & 25.32 \\
 & MoSE & 7.25 & 0.00 & 0.00 & 0.00 & 0.00 & 0.00 & 0.00 & 0.00 & 0.00 & 0.00 & 0.00 \\
 & Sandwich KD & 7.23 & 39.89 & 11.18 & 20.56 & 60.07 & \textbf{39.55} & \textbf{35.42} & 24.01 & 0.00 & 10.10 & 26.75 \\
\multirow{-4}{*}{8} & \cellcolor[HTML]{DCEBFA}\textbf{\method} & \cellcolor[HTML]{DCEBFA}7.23 & \cellcolor[HTML]{DCEBFA}\textbf{42.37} & \cellcolor[HTML]{DCEBFA}\textbf{12.17} & \cellcolor[HTML]{DCEBFA}\textbf{27.11} & \cellcolor[HTML]{DCEBFA}\textbf{62.00} & \cellcolor[HTML]{DCEBFA}38.16 & \cellcolor[HTML]{DCEBFA}33.85 & \cellcolor[HTML]{DCEBFA}\textbf{32.88} & \cellcolor[HTML]{DCEBFA}0.00 & \cellcolor[HTML]{DCEBFA}\textbf{20.71} & \cellcolor[HTML]{DCEBFA}\textbf{29.92} \\
\midrule
 & Star Elastic & 10.63 & 44.18 & 9.21 & 26.56 & 68.77 & 41.09 & 39.58 & 35.03 & 0.00 & 14.14 & 30.95 \\
 & MoSE & 10.62 & 21.95 & 7.24 & 17.78 & 33.89 & 18.29 & 14.41 & 26.03 & 0.00 & 10.61 & 16.69 \\
 & Sandwich KD & 10.60 & 55.22 & 30.59 & 28.89 & 71.74 & 61.76 & \textbf{53.47} & 38.36 & \textbf{0.62} & 9.60 & 38.92 \\
\multirow{-4}{*}{16} & \cellcolor[HTML]{DCEBFA}\textbf{\method} & \cellcolor[HTML]{DCEBFA}10.60 & \cellcolor[HTML]{DCEBFA}\textbf{57.03} & \cellcolor[HTML]{DCEBFA}\textbf{43.42} & \cellcolor[HTML]{DCEBFA}\textbf{38.33} & \cellcolor[HTML]{DCEBFA}\textbf{73.01} & \cellcolor[HTML]{DCEBFA}\textbf{64.00} & \cellcolor[HTML]{DCEBFA}53.39 & \cellcolor[HTML]{DCEBFA}\textbf{38.94} & \cellcolor[HTML]{DCEBFA}\textbf{0.62} & \cellcolor[HTML]{DCEBFA}\textbf{22.73} & \cellcolor[HTML]{DCEBFA}\textbf{43.50} \\
\midrule
 & Star Elastic & 14.29 & 51.27 & 16.12 & 32.44 & 73.69 & 53.62 & 46.53 & 35.23 & 0.62 & 17.17 & 36.30 \\
 & MoSE & 14.00 & 35.34 & 3.95 & 26.78 & 62.25 & 26.26 & 24.91 & 29.48 & 0.00 & 11.11 & 24.45 \\
 & Sandwich KD & 13.98 & 61.18 & 40.79 & 34.78 & 77.91 & 70.68 & 60.07 & 41.55 & \textbf{1.88} & 16.67 & 45.06 \\
\multirow{-4}{*}{24} & \cellcolor[HTML]{DCEBFA}\textbf{\method} & \cellcolor[HTML]{DCEBFA}13.98 & \cellcolor[HTML]{DCEBFA}\textbf{63.99} & \cellcolor[HTML]{DCEBFA}\textbf{50.33} & \cellcolor[HTML]{DCEBFA}\textbf{44.33} & \cellcolor[HTML]{DCEBFA}\textbf{78.38} & \cellcolor[HTML]{DCEBFA}\textbf{70.96} & \cellcolor[HTML]{DCEBFA}\textbf{60.24} & \cellcolor[HTML]{DCEBFA}\textbf{41.94} & \cellcolor[HTML]{DCEBFA}\textbf{1.88} & \cellcolor[HTML]{DCEBFA}\textbf{27.78} & \cellcolor[HTML]{DCEBFA}\textbf{48.87} \\
\midrule
 & Star Elastic & 17.95 & 55.82 & 21.71 & 35.67 & 76.14 & 60.61 & 50.00 & 40.31 & 1.25 & 15.66 & 39.69 \\
 & MoSE & 17.37 & 38.35 & 7.89 & 21.11 & 69.19 & 28.38 & 32.64 & 28.25 & 0.62 & 9.60 & 26.23 \\
 & Sandwich KD & 17.36 & 65.86 & \textbf{53.62} & 42.67 & 80.98 & \textbf{75.35} & 62.15 & \textbf{43.97} & 1.88 & 17.68 & 49.35 \\
\multirow{-4}{*}{32} & \cellcolor[HTML]{DCEBFA}\textbf{\method} & \cellcolor[HTML]{DCEBFA}17.36 & \cellcolor[HTML]{DCEBFA}\textbf{66.13} & \cellcolor[HTML]{DCEBFA}\textbf{53.62} & \cellcolor[HTML]{DCEBFA}\textbf{48.00} & \cellcolor[HTML]{DCEBFA}\textbf{81.29} & \cellcolor[HTML]{DCEBFA}74.36 & \cellcolor[HTML]{DCEBFA}\textbf{62.50} & \cellcolor[HTML]{DCEBFA}43.77 & \cellcolor[HTML]{DCEBFA}\textbf{3.12} & \cellcolor[HTML]{DCEBFA}\textbf{33.84} & \cellcolor[HTML]{DCEBFA}\textbf{51.85} \\
\midrule
 & Star Elastic & 25.26 & 60.24 & 30.59 & 45.44 & 81.31 & 68.31 & 56.16 & 42.14 & 0.62 & 19.70 & 44.95 \\
 & MoSE & 24.12 & 51.67 & 8.55 & 31.78 & 78.92 & 51.26 & 46.18 & 37.64 & 1.25 & 8.08 & 35.04 \\
 & Sandwich KD & 24.11 & 70.01 & 56.25 & 53.22 & \textbf{86.79} & 77.64 & \textbf{65.89} & 45.27 & 6.25 & 43.94 & 56.14 \\
\multirow{-4}{*}{48} & \cellcolor[HTML]{DCEBFA}\textbf{\method} & \cellcolor[HTML]{DCEBFA}24.11 & \cellcolor[HTML]{DCEBFA}\textbf{70.62} & \cellcolor[HTML]{DCEBFA}\textbf{60.53} & \cellcolor[HTML]{DCEBFA}\textbf{59.00} & \cellcolor[HTML]{DCEBFA}\textbf{86.79} & \cellcolor[HTML]{DCEBFA}\textbf{77.85} & \cellcolor[HTML]{DCEBFA}65.28 & \cellcolor[HTML]{DCEBFA}\textbf{46.44} & \cellcolor[HTML]{DCEBFA}\textbf{10.00} & \cellcolor[HTML]{DCEBFA}\textbf{45.45} & \cellcolor[HTML]{DCEBFA}\textbf{58.00} \\
\midrule
 & Star Elastic & 32.57 & 63.72 & 40.46 & 50.44 & 84.66 & 72.58 & 60.16 & 45.99 & 1.25 & 28.28 & 49.73 \\
 & MoSE & 30.87 & 60.37 & 30.92 & 50.00 & 84.63 & 66.09 & 53.65 & 42.79 & 2.50 & 23.74 & 46.08 \\
 & Sandwich KD & 30.86 & 71.35 & 55.26 & 63.00 & 89.35 & 78.81 & 66.32 & 48.79 & 11.25 & 47.98 & 59.12 \\
\multirow{-4}{*}{64} & \cellcolor[HTML]{DCEBFA}\textbf{\method} & \cellcolor[HTML]{DCEBFA}30.86 & \cellcolor[HTML]{DCEBFA}\textbf{72.29} & \cellcolor[HTML]{DCEBFA}\textbf{61.51} & \cellcolor[HTML]{DCEBFA}\textbf{69.00} & \cellcolor[HTML]{DCEBFA}\textbf{89.47} & \cellcolor[HTML]{DCEBFA}\textbf{79.00} & \cellcolor[HTML]{DCEBFA}\textbf{67.36} & \cellcolor[HTML]{DCEBFA}\textbf{48.99} & \cellcolor[HTML]{DCEBFA}\textbf{17.50} & \cellcolor[HTML]{DCEBFA}\textbf{61.62} & \cellcolor[HTML]{DCEBFA}\textbf{62.97} \\
\midrule
 & Star Elastic & 43.54 & 68.41 & 40.13 & 59.78 & 88.06 & 74.92 & 60.94 & 47.75 & 3.75 & 39.90 & 53.74 \\
 & MoSE & 44.37 & 70.08 & 50.99 & 66.11 & 90.03 & 76.58 & 63.80 & 47.29 & 8.75 & 52.02 & 58.41 \\
 & Sandwich KD & 44.37 & 73.76 & 57.57 & 70.33 & 91.09 & \textbf{80.10} & 67.36 & 49.77 & 18.12 & 69.19 & 64.14 \\
\multirow{-4}{*}{96} & \cellcolor[HTML]{DCEBFA}\textbf{\method} & \cellcolor[HTML]{DCEBFA}44.37 & \cellcolor[HTML]{DCEBFA}\textbf{73.90} & \cellcolor[HTML]{DCEBFA}\textbf{60.86} & \cellcolor[HTML]{DCEBFA}\textbf{72.56} & \cellcolor[HTML]{DCEBFA}\textbf{91.38} & \cellcolor[HTML]{DCEBFA}80.02 & \cellcolor[HTML]{DCEBFA}\textbf{69.10} & \cellcolor[HTML]{DCEBFA}\textbf{49.84} & \cellcolor[HTML]{DCEBFA}\textbf{24.38} & \cellcolor[HTML]{DCEBFA}\textbf{70.71} & \cellcolor[HTML]{DCEBFA}\textbf{65.86} \\
\midrule
 & Star Elastic & 57.87 & 72.29 & 57.89 & 71.89 & 90.82 & 79.38 & 67.80 & 47.95 & 18.75 & 59.60 & 62.93 \\
 & MoSE & 57.87 & \textbf{74.16} & 60.53 & 74.78 & \textbf{92.03} & \textbf{80.64} & \textbf{68.14} & 50.49 & \textbf{30.63} & \textbf{73.74} & \textbf{67.24} \\
 & Sandwich KD & 57.87 & 73.83 & 57.89 & 74.33 & 91.88 & 79.75 & 67.45 & 51.01 & 28.12 & 67.68 & 65.77 \\
\multirow{-4}{*}{128} & \cellcolor[HTML]{DCEBFA}\textbf{\method} & \cellcolor[HTML]{DCEBFA}57.87 & \cellcolor[HTML]{DCEBFA}73.09 & \cellcolor[HTML]{DCEBFA}\textbf{63.16} & \cellcolor[HTML]{DCEBFA}\textbf{75.44} & \cellcolor[HTML]{DCEBFA}91.67 & \cellcolor[HTML]{DCEBFA}\textbf{80.64} & \cellcolor[HTML]{DCEBFA}67.45 & \cellcolor[HTML]{DCEBFA}\textbf{51.60} & \cellcolor[HTML]{DCEBFA}26.88 & \cellcolor[HTML]{DCEBFA}\textbf{73.74} & \cellcolor[HTML]{DCEBFA}67.07 \\
\bottomrule\end{tabular}
\end{table}

\endgroup
\clearpage

\begin{table}[H]\centering
\caption{\small \textbf{Per-Capacity Recovery Baselines on Qwen3.5-35B-A3B.} We match baselines by resident BF16 weight memory (GiB). See Fig.~\ref{fig:teaser}(b) for curves, Table~\ref{tab:main-primary} for means, Table~\ref{tab:supp-baseline-fidelity} for empty-answer rates, and Table~\ref{tab:offline-full-q35} for Plain KD. Best scores are in \textbf{bold}.}\label{tab:supp-baseline-q35}
\scriptsize\setlength{\tabcolsep}{4.3pt}\renewcommand{\arraystretch}{0.92}\setlength{\aboverulesep}{1.2pt}\setlength{\belowrulesep}{1.3pt}
\begin{tabular}{clc*{10}{c}}\toprule
\raisebox{4.2pt}{\textbf{Exp.}} & \raisebox{4.2pt}{\textbf{Method}} & \raisebox{4.2pt}{\textbf{GiB}} & \raisebox{4.2pt}{\textbf{MMStar}} & \textbf{\shortstack{MathVision\\mini}} & \raisebox{4.2pt}{\textbf{MMMU}} & \textbf{\shortstack{MMBench\\EN}} & \textbf{\shortstack{MathVista\\mini}} & \textbf{\shortstack{ChartX\\QA}} & \textbf{\shortstack{Omni\\Spatial}} & \textbf{\shortstack{Frontier\\Sci.}} & \textbf{\shortstack{GPQA\\Diamond}} & \raisebox{4.2pt}{\textbf{Mean}} \\
\midrule
 & Star Elastic & 8.98 & 26.31 & 0.99 & 12.56 & 52.80 & 28.87 & 38.45 & 21.07 & 0.00 & 10.61 & 21.29 \\
 & MoSE & 9.14 & 17.60 & 1.32 & 9.33 & 31.48 & 19.26 & 21.88 & 9.92 & 0.00 & 5.56 & 12.93 \\
 & Sandwich KD & 9.11 & \textbf{59.91} & 22.37 & \textbf{32.44} & 75.48 & \textbf{69.79} & \textbf{60.42} & \textbf{43.57} & 0.00 & \textbf{12.63} & \textbf{41.85} \\
\multirow{-4}{*}{16} & \cellcolor[HTML]{DCEBFA}\textbf{\method} & \cellcolor[HTML]{DCEBFA}9.11 & \cellcolor[HTML]{DCEBFA}58.70 & \cellcolor[HTML]{DCEBFA}\textbf{34.21} & \cellcolor[HTML]{DCEBFA}31.56 & \cellcolor[HTML]{DCEBFA}\textbf{75.64} & \cellcolor[HTML]{DCEBFA}65.84 & \cellcolor[HTML]{DCEBFA}56.42 & \cellcolor[HTML]{DCEBFA}40.44 & \cellcolor[HTML]{DCEBFA}0.00 & \cellcolor[HTML]{DCEBFA}\textbf{12.63} & \cellcolor[HTML]{DCEBFA}41.72 \\
\midrule
 & Star Elastic & 14.15 & 44.31 & 2.63 & 21.56 & 70.35 & 44.76 & 45.57 & 27.72 & 0.00 & 8.59 & 29.50 \\
 & MoSE & 12.89 & 34.61 & 1.64 & 17.44 & 53.51 & 33.80 & 35.85 & 23.09 & 0.00 & 7.58 & 23.06 \\
 & Sandwich KD & 12.86 & 65.53 & 51.97 & 41.44 & 79.51 & 76.86 & 67.45 & 50.03 & 1.25 & 15.15 & 49.91 \\
\multirow{-4}{*}{32} & \cellcolor[HTML]{DCEBFA}\textbf{\method} & \cellcolor[HTML]{DCEBFA}12.86 & \cellcolor[HTML]{DCEBFA}\textbf{65.80} & \cellcolor[HTML]{DCEBFA}\textbf{58.88} & \cellcolor[HTML]{DCEBFA}\textbf{44.44} & \cellcolor[HTML]{DCEBFA}\textbf{80.61} & \cellcolor[HTML]{DCEBFA}\textbf{77.05} & \cellcolor[HTML]{DCEBFA}\textbf{69.01} & \cellcolor[HTML]{DCEBFA}\textbf{51.99} & \cellcolor[HTML]{DCEBFA}\textbf{1.88} & \cellcolor[HTML]{DCEBFA}\textbf{24.24} & \cellcolor[HTML]{DCEBFA}\textbf{52.66} \\
\midrule
 & Star Elastic & 17.79 & 52.54 & 9.54 & 27.11 & 75.69 & 56.64 & 55.30 & 30.92 & 0.00 & 7.58 & 35.03 \\
 & MoSE & 16.64 & 45.11 & 2.63 & 23.89 & 66.88 & 42.81 & 47.48 & 31.12 & 0.00 & 7.58 & 29.72 \\
 & Sandwich KD & 16.61 & 69.75 & 62.17 & 46.44 & 84.47 & 78.69 & 70.57 & 53.75 & 4.38 & \textbf{24.24} & 54.94 \\
\multirow{-4}{*}{48} & \cellcolor[HTML]{DCEBFA}\textbf{\method} & \cellcolor[HTML]{DCEBFA}16.61 & \cellcolor[HTML]{DCEBFA}\textbf{72.42} & \cellcolor[HTML]{DCEBFA}\textbf{63.16} & \cellcolor[HTML]{DCEBFA}\textbf{50.22} & \cellcolor[HTML]{DCEBFA}\textbf{84.82} & \cellcolor[HTML]{DCEBFA}\textbf{80.61} & \cellcolor[HTML]{DCEBFA}\textbf{70.92} & \cellcolor[HTML]{DCEBFA}\textbf{53.95} & \cellcolor[HTML]{DCEBFA}\textbf{6.88} & \cellcolor[HTML]{DCEBFA}23.74 & \cellcolor[HTML]{DCEBFA}\textbf{56.30} \\
\midrule
 & Star Elastic & 22.70 & 52.88 & 9.54 & 27.78 & 75.93 & 63.02 & 57.47 & 36.79 & 0.00 & 7.58 & 36.78 \\
 & MoSE & 20.39 & 53.48 & 8.22 & 32.78 & 74.34 & 53.19 & 53.47 & 40.05 & 1.25 & 14.14 & 36.77 \\
 & Sandwich KD & 20.36 & 72.42 & 62.17 & 54.78 & 86.42 & \textbf{80.93} & 72.31 & 54.66 & 8.12 & \textbf{40.40} & 59.14 \\
\multirow{-4}{*}{64} & \cellcolor[HTML]{DCEBFA}\textbf{\method} & \cellcolor[HTML]{DCEBFA}20.36 & \cellcolor[HTML]{DCEBFA}\textbf{74.43} & \cellcolor[HTML]{DCEBFA}\textbf{70.07} & \cellcolor[HTML]{DCEBFA}\textbf{57.22} & \cellcolor[HTML]{DCEBFA}\textbf{86.71} & \cellcolor[HTML]{DCEBFA}80.60 & \cellcolor[HTML]{DCEBFA}\textbf{73.44} & \cellcolor[HTML]{DCEBFA}\textbf{55.64} & \cellcolor[HTML]{DCEBFA}\textbf{9.38} & \cellcolor[HTML]{DCEBFA}37.88 & \cellcolor[HTML]{DCEBFA}\textbf{60.60} \\
\midrule
 & Star Elastic & 27.75 & 61.31 & 22.70 & 36.11 & 82.43 & 66.75 & 62.50 & 40.64 & 0.62 & 9.60 & 42.52 \\
 & MoSE & 27.89 & 64.19 & 30.59 & 45.00 & 83.53 & 64.86 & 60.33 & 41.88 & 1.25 & 18.69 & 45.59 \\
 & Sandwich KD & 27.87 & 75.37 & 66.12 & 66.33 & 89.10 & 81.72 & 72.66 & 56.10 & \textbf{26.88} & 60.10 & 66.04 \\
\multirow{-4}{*}{96} & \cellcolor[HTML]{DCEBFA}\textbf{\method} & \cellcolor[HTML]{DCEBFA}27.87 & \cellcolor[HTML]{DCEBFA}\textbf{77.31} & \cellcolor[HTML]{DCEBFA}\textbf{72.37} & \cellcolor[HTML]{DCEBFA}\textbf{67.78} & \cellcolor[HTML]{DCEBFA}\textbf{89.45} & \cellcolor[HTML]{DCEBFA}\textbf{82.47} & \cellcolor[HTML]{DCEBFA}\textbf{74.05} & \cellcolor[HTML]{DCEBFA}\textbf{56.95} & \cellcolor[HTML]{DCEBFA}26.25 & \cellcolor[HTML]{DCEBFA}\textbf{66.16} & \cellcolor[HTML]{DCEBFA}\textbf{68.09} \\
\midrule
 & Star Elastic & 37.56 & 67.27 & 40.13 & 50.78 & 84.41 & 74.55 & 66.23 & 48.08 & 3.75 & 25.25 & 51.16 \\
 & MoSE & 35.39 & 68.67 & 43.42 & 58.44 & 88.93 & 73.76 & 66.23 & 50.10 & 8.12 & 33.84 & 54.61 \\
 & Sandwich KD & 35.37 & 77.24 & 65.13 & 70.78 & 91.18 & 82.85 & 73.35 & 57.08 & \textbf{35.00} & 74.24 & 69.65 \\
\multirow{-4}{*}{128} & \cellcolor[HTML]{DCEBFA}\textbf{\method} & \cellcolor[HTML]{DCEBFA}35.37 & \cellcolor[HTML]{DCEBFA}\textbf{78.98} & \cellcolor[HTML]{DCEBFA}\textbf{70.72} & \cellcolor[HTML]{DCEBFA}\textbf{71.67} & \cellcolor[HTML]{DCEBFA}\textbf{91.74} & \cellcolor[HTML]{DCEBFA}\textbf{83.09} & \cellcolor[HTML]{DCEBFA}\textbf{73.70} & \cellcolor[HTML]{DCEBFA}\textbf{59.10} & \cellcolor[HTML]{DCEBFA}32.50 & \cellcolor[HTML]{DCEBFA}\textbf{77.27} & \cellcolor[HTML]{DCEBFA}\textbf{70.97} \\
\midrule
 & Star Elastic & 50.73 & 70.35 & 51.97 & 65.67 & 86.86 & 77.29 & 70.23 & 52.90 & 8.75 & 42.93 & 58.55 \\
 & MoSE & 50.39 & 76.57 & 61.84 & 72.67 & 91.55 & 80.22 & 72.57 & 53.56 & 26.88 & 69.19 & 67.23 \\
 & Sandwich KD & 50.38 & \textbf{78.05} & \textbf{73.03} & 78.44 & \textbf{92.67} & \textbf{83.69} & 74.13 & 58.06 & \textbf{41.25} & 79.80 & 73.23 \\
\multirow{-4}{*}{192} & \cellcolor[HTML]{DCEBFA}\textbf{\method} & \cellcolor[HTML]{DCEBFA}50.38 & \cellcolor[HTML]{DCEBFA}\textbf{78.05} & \cellcolor[HTML]{DCEBFA}72.04 & \cellcolor[HTML]{DCEBFA}\textbf{78.78} & \cellcolor[HTML]{DCEBFA}\textbf{92.67} & \cellcolor[HTML]{DCEBFA}83.18 & \cellcolor[HTML]{DCEBFA}\textbf{75.00} & \cellcolor[HTML]{DCEBFA}\textbf{59.17} & \cellcolor[HTML]{DCEBFA}38.12 & \cellcolor[HTML]{DCEBFA}\textbf{83.84} & \cellcolor[HTML]{DCEBFA}\textbf{73.43} \\
\midrule
 & Star Elastic & 65.39 & 75.77 & 63.49 & 75.33 & 89.47 & 81.83 & 72.92 & 55.90 & 31.25 & 61.62 & 67.51 \\
 & MoSE & 65.39 & 78.65 & 71.38 & 78.89 & 92.82 & \textbf{85.47} & \textbf{75.61} & \textbf{58.38} & \textbf{43.75} & 83.84 & \textbf{74.31} \\
 & Sandwich KD & 65.39 & \textbf{78.85} & 66.78 & 79.00 & 92.71 & 84.99 & 75.09 & 57.01 & 41.88 & \textbf{84.34} & 73.40 \\
\multirow{-4}{*}{256} & \cellcolor[HTML]{DCEBFA}\textbf{\method} & \cellcolor[HTML]{DCEBFA}65.39 & \cellcolor[HTML]{DCEBFA}78.58 & \cellcolor[HTML]{DCEBFA}\textbf{71.71} & \cellcolor[HTML]{DCEBFA}\textbf{79.44} & \cellcolor[HTML]{DCEBFA}\textbf{93.09} & \cellcolor[HTML]{DCEBFA}85.37 & \cellcolor[HTML]{DCEBFA}75.09 & \cellcolor[HTML]{DCEBFA}57.27 & \cellcolor[HTML]{DCEBFA}41.88 & \cellcolor[HTML]{DCEBFA}83.33 & \cellcolor[HTML]{DCEBFA}73.97 \\
\bottomrule\end{tabular}
\end{table}

\begin{table}[H]\centering
\caption{\small \textbf{Per-Capacity Stage-2 Recovery Results on Qwen3.6-35B-A3B.} Each block compares external baselines and \method\ at target expert count (\textit{Exp.}) and BF16 memory (\textit{GiB}), expanding Table~\ref{tab:extended-recovery}. Best memory-matched scores are \textbf{bolded}.}\label{tab:ext-rec-q36}
\scriptsize\setlength{\tabcolsep}{4.3pt}\renewcommand{\arraystretch}{0.92}\setlength{\aboverulesep}{1.2pt}\setlength{\belowrulesep}{1.3pt}
\begin{tabular}{ccl*{10}{c}}\toprule
\raisebox{4.2pt}{\textbf{Exp.}} & \raisebox{4.2pt}{\textbf{GiB}} & \raisebox{4.2pt}{\textbf{Method}} & \raisebox{4.2pt}{\textbf{MMStar}} & \textbf{\shortstack{MathVision\\mini}} & \raisebox{4.2pt}{\textbf{MMMU}} & \textbf{\shortstack{MMBench\\EN}} & \textbf{\shortstack{MathVista\\mini}} & \textbf{\shortstack{ChartX\\QA}} & \textbf{\shortstack{Omni\\Spatial}} & \textbf{\shortstack{Frontier\\Sci.}} & \textbf{\shortstack{GPQA\\Diamond}} & \raisebox{4.2pt}{\textbf{Mean}} \\
\midrule
 &  & Star Elastic & 24.90 & 0.33 & 10.89 & 47.30 & 24.38 & 34.20 & 14.22 & 0.00 & 6.57 & 18.09 \\
 &  & MoSE & 25.03 & 0.99 & 12.44 & 42.69 & 20.39 & 25.26 & 15.00 & 0.00 & 3.54 & 16.15 \\
 &  & Sandwich KD & \textbf{59.71} & 21.05 & \textbf{30.78} & \textbf{76.41} & \textbf{68.80} & \textbf{58.94} & \textbf{42.66} & \textbf{0.62} & \textbf{10.61} & \textbf{41.06} \\
\multirow{-4}{*}{16} & \multirow{-4}{*}{9.11} & \cellcolor[HTML]{DCEBFA}\textbf{\method} & \cellcolor[HTML]{DCEBFA}55.49 & \cellcolor[HTML]{DCEBFA}\textbf{22.70} & \cellcolor[HTML]{DCEBFA}28.11 & \cellcolor[HTML]{DCEBFA}74.38 & \cellcolor[HTML]{DCEBFA}63.06 & \cellcolor[HTML]{DCEBFA}54.34 & \cellcolor[HTML]{DCEBFA}37.25 & \cellcolor[HTML]{DCEBFA}0.00 & \cellcolor[HTML]{DCEBFA}8.08 & \cellcolor[HTML]{DCEBFA}38.16 \\
\midrule
 &  & Star Elastic & 48.06 & 4.28 & 22.00 & 74.34 & 51.39 & 48.78 & 26.68 & 0.00 & 2.53 & 30.89 \\
 &  & MoSE & 37.95 & 0.66 & 19.44 & 56.62 & 32.47 & 34.81 & 22.50 & 0.62 & 5.05 & 23.35 \\
 &  & Sandwich KD & \textbf{65.66} & \textbf{51.97} & \textbf{38.44} & \textbf{80.81} & \textbf{75.59} & 67.45 & \textbf{49.18} & 0.62 & 15.15 & \textbf{49.43} \\
\multirow{-4}{*}{32} & \multirow{-4}{*}{12.86} & \cellcolor[HTML]{DCEBFA}\textbf{\method} & \cellcolor[HTML]{DCEBFA}63.99 & \cellcolor[HTML]{DCEBFA}50.33 & \cellcolor[HTML]{DCEBFA}37.22 & \cellcolor[HTML]{DCEBFA}80.23 & \cellcolor[HTML]{DCEBFA}75.23 & \cellcolor[HTML]{DCEBFA}\textbf{68.32} & \cellcolor[HTML]{DCEBFA}47.68 & \cellcolor[HTML]{DCEBFA}\textbf{1.25} & \cellcolor[HTML]{DCEBFA}\textbf{16.67} & \cellcolor[HTML]{DCEBFA}48.99 \\
\midrule
 &  & Star Elastic & 51.00 & 5.26 & 23.56 & 74.65 & 54.62 & 49.57 & 26.68 & 0.00 & 5.56 & 32.32 \\
 &  & MoSE & 38.49 & 0.33 & 21.67 & 64.00 & 37.24 & 44.44 & 23.35 & 0.62 & 2.53 & 25.85 \\
 &  & Sandwich KD & \textbf{71.15} & 59.54 & \textbf{48.33} & \textbf{84.30} & 79.18 & \textbf{72.40} & \textbf{53.56} & 3.12 & 18.18 & \textbf{54.42} \\
\multirow{-4}{*}{48} & \multirow{-4}{*}{16.61} & \cellcolor[HTML]{DCEBFA}\textbf{\method} & \cellcolor[HTML]{DCEBFA}68.21 & \cellcolor[HTML]{DCEBFA}\textbf{61.18} & \cellcolor[HTML]{DCEBFA}45.89 & \cellcolor[HTML]{DCEBFA}82.93 & \cellcolor[HTML]{DCEBFA}\textbf{79.50} & \cellcolor[HTML]{DCEBFA}71.53 & \cellcolor[HTML]{DCEBFA}50.82 & \cellcolor[HTML]{DCEBFA}\textbf{5.62} & \cellcolor[HTML]{DCEBFA}\textbf{20.20} & \cellcolor[HTML]{DCEBFA}53.99 \\
\midrule
 &  & Star Elastic & 56.69 & 10.86 & 29.33 & 79.13 & 58.89 & 54.69 & 34.18 & 0.00 & 4.55 & 36.48 \\
 &  & MoSE & 49.73 & 3.95 & 28.11 & 76.56 & 50.07 & 52.34 & 32.75 & 0.62 & 6.57 & 33.41 \\
 &  & Sandwich KD & \textbf{73.90} & 61.18 & 55.67 & \textbf{87.60} & 80.00 & \textbf{72.40} & \textbf{54.79} & \textbf{9.38} & \textbf{35.86} & 58.97 \\
\multirow{-4}{*}{64} & \multirow{-4}{*}{20.36} & \cellcolor[HTML]{DCEBFA}\textbf{\method} & \cellcolor[HTML]{DCEBFA}72.42 & \cellcolor[HTML]{DCEBFA}\textbf{66.12} & \cellcolor[HTML]{DCEBFA}\textbf{56.67} & \cellcolor[HTML]{DCEBFA}86.46 & \cellcolor[HTML]{DCEBFA}\textbf{80.80} & \cellcolor[HTML]{DCEBFA}72.31 & \cellcolor[HTML]{DCEBFA}\textbf{54.79} & \cellcolor[HTML]{DCEBFA}\textbf{9.38} & \cellcolor[HTML]{DCEBFA}\textbf{35.86} & \cellcolor[HTML]{DCEBFA}\textbf{59.42} \\
\midrule
 &  & Star Elastic & 62.32 & 23.36 & 36.44 & 83.51 & 68.39 & 61.20 & 42.14 & 0.62 & 8.08 & 42.90 \\
 &  & MoSE & 57.97 & 19.74 & 42.11 & 83.37 & 62.03 & 56.08 & 35.81 & 1.25 & 13.13 & 41.28 \\
 &  & Sandwich KD & 75.84 & 63.16 & 62.89 & 90.07 & 82.09 & \textbf{74.48} & 56.75 & \textbf{26.25} & 56.57 & 65.34 \\
\multirow{-4}{*}{96} & \multirow{-4}{*}{27.87} & \cellcolor[HTML]{DCEBFA}\textbf{\method} & \cellcolor[HTML]{DCEBFA}\textbf{76.64} & \cellcolor[HTML]{DCEBFA}\textbf{70.07} & \cellcolor[HTML]{DCEBFA}\textbf{65.00} & \cellcolor[HTML]{DCEBFA}\textbf{90.66} & \cellcolor[HTML]{DCEBFA}\textbf{82.46} & \cellcolor[HTML]{DCEBFA}73.78 & \cellcolor[HTML]{DCEBFA}\textbf{57.01} & \cellcolor[HTML]{DCEBFA}23.75 & \cellcolor[HTML]{DCEBFA}\textbf{61.11} & \cellcolor[HTML]{DCEBFA}\textbf{66.72} \\
\midrule
 &  & Star Elastic & 66.40 & 26.97 & 49.67 & 84.74 & 72.00 & 64.50 & 44.55 & 1.88 & 17.17 & 47.54 \\
 &  & MoSE & 65.86 & 39.80 & 57.89 & 87.19 & 72.70 & 66.23 & 46.77 & 5.00 & 33.33 & 52.75 \\
 &  & Sandwich KD & 77.38 & 66.12 & \textbf{72.78} & 92.03 & 82.54 & 73.70 & \textbf{57.08} & \textbf{29.38} & 70.71 & 69.08 \\
\multirow{-4}{*}{128} & \multirow{-4}{*}{35.37} & \cellcolor[HTML]{DCEBFA}\textbf{\method} & \cellcolor[HTML]{DCEBFA}\textbf{77.91} & \cellcolor[HTML]{DCEBFA}\textbf{72.04} & \cellcolor[HTML]{DCEBFA}72.44 & \cellcolor[HTML]{DCEBFA}\textbf{92.34} & \cellcolor[HTML]{DCEBFA}\textbf{83.01} & \cellcolor[HTML]{DCEBFA}\textbf{74.39} & \cellcolor[HTML]{DCEBFA}55.97 & \cellcolor[HTML]{DCEBFA}28.75 & \cellcolor[HTML]{DCEBFA}\textbf{75.76} & \cellcolor[HTML]{DCEBFA}\textbf{70.29} \\
\midrule
 &  & Star Elastic & 71.62 & 52.96 & 64.00 & 88.58 & 76.27 & 67.62 & 51.01 & 6.88 & 40.40 & 57.70 \\
 &  & MoSE & 75.03 & 61.51 & 72.11 & 91.32 & 81.01 & 71.18 & 54.27 & 22.50 & 62.63 & 65.73 \\
 &  & Sandwich KD & 78.05 & 64.80 & \textbf{79.33} & 92.92 & \textbf{84.07} & 74.22 & \textbf{58.51} & 35.62 & 79.29 & 71.87 \\
\multirow{-4}{*}{192} & \multirow{-4}{*}{50.38} & \cellcolor[HTML]{DCEBFA}\textbf{\method} & \cellcolor[HTML]{DCEBFA}\textbf{78.78} & \cellcolor[HTML]{DCEBFA}\textbf{69.08} & \cellcolor[HTML]{DCEBFA}77.56 & \cellcolor[HTML]{DCEBFA}\textbf{93.17} & \cellcolor[HTML]{DCEBFA}83.80 & \cellcolor[HTML]{DCEBFA}\textbf{74.48} & \cellcolor[HTML]{DCEBFA}57.80 & \cellcolor[HTML]{DCEBFA}\textbf{40.00} & \cellcolor[HTML]{DCEBFA}\textbf{81.82} & \cellcolor[HTML]{DCEBFA}\textbf{72.94} \\
\midrule
 &  & Star Elastic & 75.64 & 61.51 & 75.89 & 91.90 & 81.22 & 70.92 & 55.45 & 31.25 & 64.65 & 67.60 \\
 &  & MoSE & \textbf{78.65} & 69.74 & 80.56 & 93.02 & 85.11 & \textbf{75.78} & 57.40 & 36.88 & 81.82 & 73.22 \\
 &  & Sandwich KD & 78.11 & 70.72 & 80.00 & 93.23 & 84.31 & 73.96 & \textbf{57.73} & 39.38 & 81.31 & 73.19 \\
\multirow{-4}{*}{256} & \multirow{-4}{*}{65.39} & \cellcolor[HTML]{DCEBFA}\textbf{\method} & \cellcolor[HTML]{DCEBFA}\textbf{78.65} & \cellcolor[HTML]{DCEBFA}\textbf{73.68} & \cellcolor[HTML]{DCEBFA}\textbf{81.00} & \cellcolor[HTML]{DCEBFA}\textbf{93.56} & \cellcolor[HTML]{DCEBFA}\textbf{85.66} & \cellcolor[HTML]{DCEBFA}75.69 & \cellcolor[HTML]{DCEBFA}57.66 & \cellcolor[HTML]{DCEBFA}\textbf{43.12} & \cellcolor[HTML]{DCEBFA}\textbf{83.33} & \cellcolor[HTML]{DCEBFA}\textbf{74.71} \\
\bottomrule\end{tabular}
\end{table}

\clearpage

\begin{table}[p]\centering
\caption{\small \textbf{Per-Capacity Stage-2 Recovery Results on Qwen3.5-122B-A10B.} Each block compares external recovery baselines and \method\ at target expert count (\textit{Exp.}) and resident BF16 weight memory (\textit{GiB}), expanding Table~\ref{tab:extended-recovery}. Best memory-matched results at each capacity are \textbf{bolded}.}\label{tab:ext-rec-q122}
\footnotesize\setlength{\tabcolsep}{3.9pt}\renewcommand{\arraystretch}{1.15}\setlength{\aboverulesep}{2.0pt}\setlength{\belowrulesep}{2.2pt}
\begin{tabular}{ccl*{10}{c}}\toprule
\raisebox{4.2pt}{\textbf{Exp.}} & \raisebox{4.2pt}{\textbf{GiB}} & \raisebox{4.2pt}{\textbf{Method}} & \raisebox{4.2pt}{\textbf{MMStar}} & \textbf{\shortstack{MathVision\\mini}} & \raisebox{4.2pt}{\textbf{MMMU}} & \textbf{\shortstack{MMBench\\EN}} & \textbf{\shortstack{MathVista\\mini}} & \textbf{\shortstack{ChartX\\QA}} & \textbf{\shortstack{Omni\\Spatial}} & \textbf{\shortstack{Frontier\\Sci.}} & \textbf{\shortstack{GPQA\\Diamond}} & \raisebox{4.2pt}{\textbf{Mean}} \\
\midrule
 &  & Star Elastic & 40.76 & 0.33 & 19.22 & 65.51 & 39.22 & 40.89 & 22.18 & 0.00 & 7.58 & 26.19 \\
 &  & MoSE & 37.68 & 2.96 & 17.56 & 62.50 & 26.51 & 34.90 & 17.55 & 0.00 & 5.05 & 22.74 \\
 &  & Sandwich KD & \textbf{62.58} & \textbf{34.21} & \textbf{39.00} & \textbf{79.44} & \textbf{72.97} & \textbf{66.06} & \textbf{45.73} & \textbf{1.88} & \textbf{14.65} & \textbf{46.28} \\
\multirow{-4}{*}{16} & \multirow{-4}{*}{25.73} & \cellcolor[HTML]{DCEBFA}\textbf{\method} & \cellcolor[HTML]{DCEBFA}60.84 & \cellcolor[HTML]{DCEBFA}31.58 & \cellcolor[HTML]{DCEBFA}35.44 & \cellcolor[HTML]{DCEBFA}78.51 & \cellcolor[HTML]{DCEBFA}72.64 & \cellcolor[HTML]{DCEBFA}62.93 & \cellcolor[HTML]{DCEBFA}43.90 & \cellcolor[HTML]{DCEBFA}0.00 & \cellcolor[HTML]{DCEBFA}11.62 & \cellcolor[HTML]{DCEBFA}44.16 \\
\midrule
 &  & Star Elastic & 49.80 & 3.62 & 21.89 & 71.86 & 52.21 & 49.13 & 30.33 & 0.00 & 6.06 & 31.66 \\
 &  & MoSE & 50.13 & 7.89 & 31.56 & 78.22 & 42.15 & 47.66 & 32.68 & 0.00 & 9.09 & 33.26 \\
 &  & Sandwich KD & 68.41 & 61.84 & 49.44 & 85.28 & 78.97 & 67.97 & 51.08 & 3.12 & \textbf{25.25} & 54.60 \\
\multirow{-4}{*}{32} & \multirow{-4}{*}{39.23} & \cellcolor[HTML]{DCEBFA}\textbf{\method} & \cellcolor[HTML]{DCEBFA}\textbf{71.69} & \cellcolor[HTML]{DCEBFA}\textbf{66.12} & \cellcolor[HTML]{DCEBFA}\textbf{53.00} & \cellcolor[HTML]{DCEBFA}\textbf{86.03} & \cellcolor[HTML]{DCEBFA}\textbf{79.34} & \cellcolor[HTML]{DCEBFA}\textbf{68.49} & \cellcolor[HTML]{DCEBFA}\textbf{53.82} & \cellcolor[HTML]{DCEBFA}\textbf{5.62} & \cellcolor[HTML]{DCEBFA}24.75 & \cellcolor[HTML]{DCEBFA}\textbf{56.54} \\
\midrule
 &  & Star Elastic & 57.97 & 19.41 & 32.67 & 79.07 & 66.35 & 58.42 & 37.77 & 0.00 & 11.11 & 40.31 \\
 &  & MoSE & 60.37 & 17.43 & 42.78 & 84.14 & 55.98 & 55.30 & 42.20 & 0.00 & 12.12 & 41.15 \\
 &  & Sandwich KD & 73.23 & 64.47 & 54.89 & 87.62 & \textbf{81.03} & 70.31 & 54.27 & 7.50 & 38.89 & 59.14 \\
\multirow{-4}{*}{48} & \multirow{-4}{*}{52.73} & \cellcolor[HTML]{DCEBFA}\textbf{\method} & \cellcolor[HTML]{DCEBFA}\textbf{75.90} & \cellcolor[HTML]{DCEBFA}\textbf{69.41} & \cellcolor[HTML]{DCEBFA}\textbf{60.33} & \cellcolor[HTML]{DCEBFA}\textbf{88.93} & \cellcolor[HTML]{DCEBFA}80.69 & \cellcolor[HTML]{DCEBFA}\textbf{71.18} & \cellcolor[HTML]{DCEBFA}\textbf{55.58} & \cellcolor[HTML]{DCEBFA}\textbf{11.25} & \cellcolor[HTML]{DCEBFA}\textbf{40.40} & \cellcolor[HTML]{DCEBFA}\textbf{61.52} \\
\midrule
 &  & Star Elastic & 60.64 & 27.96 & 35.89 & 80.69 & 69.37 & 61.46 & 40.05 & 1.25 & 15.15 & 43.61 \\
 &  & MoSE & 66.53 & 32.24 & 47.89 & 87.42 & 65.02 & 61.46 & 45.66 & 0.62 & 16.67 & 47.06 \\
 &  & Sandwich KD & 73.96 & 67.76 & 60.89 & 89.62 & 81.86 & 73.09 & 55.58 & \textbf{12.50} & \textbf{47.98} & 62.58 \\
\multirow{-4}{*}{64} & \multirow{-4}{*}{66.24} & \cellcolor[HTML]{DCEBFA}\textbf{\method} & \cellcolor[HTML]{DCEBFA}\textbf{76.64} & \cellcolor[HTML]{DCEBFA}\textbf{71.71} & \cellcolor[HTML]{DCEBFA}\textbf{63.56} & \cellcolor[HTML]{DCEBFA}\textbf{89.99} & \cellcolor[HTML]{DCEBFA}\textbf{81.96} & \cellcolor[HTML]{DCEBFA}\textbf{73.44} & \cellcolor[HTML]{DCEBFA}\textbf{56.69} & \cellcolor[HTML]{DCEBFA}11.25 & \cellcolor[HTML]{DCEBFA}47.47 & \cellcolor[HTML]{DCEBFA}\textbf{63.63} \\
\midrule
 &  & Star Elastic & 66.27 & 40.13 & 48.78 & 84.51 & 74.57 & 65.10 & 45.53 & 1.25 & 24.24 & 50.04 \\
 &  & MoSE & 71.29 & 50.99 & 61.11 & 89.93 & 74.52 & 67.71 & 50.62 & 5.00 & 36.87 & 56.45 \\
 &  & Sandwich KD & 77.38 & 69.08 & 71.33 & 91.26 & 82.56 & \textbf{75.52} & \textbf{57.86} & \textbf{25.00} & \textbf{69.19} & \textbf{68.80} \\
\multirow{-4}{*}{96} & \multirow{-4}{*}{93.25} & \cellcolor[HTML]{DCEBFA}\textbf{\method} & \cellcolor[HTML]{DCEBFA}\textbf{78.51} & \cellcolor[HTML]{DCEBFA}\textbf{72.70} & \cellcolor[HTML]{DCEBFA}\textbf{71.44} & \cellcolor[HTML]{DCEBFA}\textbf{91.30} & \cellcolor[HTML]{DCEBFA}\textbf{84.01} & \cellcolor[HTML]{DCEBFA}75.43 & \cellcolor[HTML]{DCEBFA}57.53 & \cellcolor[HTML]{DCEBFA}21.25 & \cellcolor[HTML]{DCEBFA}66.67 & \cellcolor[HTML]{DCEBFA}68.76 \\
\midrule
 &  & Star Elastic & 70.28 & 50.00 & 56.78 & 87.11 & 75.95 & 67.27 & 48.40 & 5.00 & 36.87 & 55.30 \\
 &  & MoSE & 76.17 & 58.22 & 72.11 & 91.72 & 80.24 & 71.88 & 54.21 & 15.00 & 64.65 & 64.91 \\
 &  & Sandwich KD & \textbf{78.31} & 72.70 & 74.11 & \textbf{92.23} & 83.47 & 75.52 & 57.47 & 37.50 & \textbf{77.27} & 72.07 \\
\multirow{-4}{*}{128} & \multirow{-4}{*}{120.26} & \cellcolor[HTML]{DCEBFA}\textbf{\method} & \cellcolor[HTML]{DCEBFA}78.25 & \cellcolor[HTML]{DCEBFA}\textbf{77.30} & \cellcolor[HTML]{DCEBFA}\textbf{77.44} & \cellcolor[HTML]{DCEBFA}91.88 & \cellcolor[HTML]{DCEBFA}\textbf{84.06} & \cellcolor[HTML]{DCEBFA}\textbf{75.95} & \cellcolor[HTML]{DCEBFA}\textbf{59.23} & \cellcolor[HTML]{DCEBFA}\textbf{38.12} & \cellcolor[HTML]{DCEBFA}\textbf{77.27} & \cellcolor[HTML]{DCEBFA}\textbf{73.28} \\
\midrule
 &  & Star Elastic & 72.62 & 54.61 & 71.78 & 90.53 & 80.52 & 70.92 & 51.66 & 20.62 & 62.12 & 63.93 \\
 &  & MoSE & 79.38 & 70.72 & 77.89 & \textbf{93.02} & 83.15 & 74.57 & 55.77 & 33.12 & 79.80 & 71.94 \\
 &  & Sandwich KD & 78.38 & 73.36 & 78.56 & 92.92 & 83.50 & \textbf{76.56} & \textbf{59.03} & 41.25 & 83.84 & 74.16 \\
\multirow{-4}{*}{192} & \multirow{-4}{*}{174.27} & \cellcolor[HTML]{DCEBFA}\textbf{\method} & \cellcolor[HTML]{DCEBFA}\textbf{80.12} & \cellcolor[HTML]{DCEBFA}\textbf{74.34} & \cellcolor[HTML]{DCEBFA}\textbf{80.33} & \cellcolor[HTML]{DCEBFA}92.73 & \cellcolor[HTML]{DCEBFA}\textbf{84.38} & \cellcolor[HTML]{DCEBFA}75.43 & \cellcolor[HTML]{DCEBFA}58.64 & \cellcolor[HTML]{DCEBFA}\textbf{42.50} & \cellcolor[HTML]{DCEBFA}\textbf{85.35} & \cellcolor[HTML]{DCEBFA}\textbf{74.87} \\
\midrule
 &  & Star Elastic & 76.10 & 67.43 & 78.67 & 92.11 & 83.98 & 72.92 & 55.19 & 36.88 & 71.21 & 70.50 \\
 &  & MoSE & \textbf{79.72} & \textbf{76.64} & \textbf{83.11} & \textbf{93.98} & \textbf{87.03} & 75.78 & \textbf{61.58} & \textbf{47.50} & 85.86 & \textbf{76.80} \\
 &  & Sandwich KD & 77.58 & 73.03 & 79.67 & 93.17 & 85.92 & \textbf{76.22} & 59.43 & 44.38 & 85.86 & 75.03 \\
\multirow{-4}{*}{256} & \multirow{-4}{*}{228.29} & \cellcolor[HTML]{DCEBFA}\textbf{\method} & \cellcolor[HTML]{DCEBFA}79.45 & \cellcolor[HTML]{DCEBFA}75.99 & \cellcolor[HTML]{DCEBFA}81.11 & \cellcolor[HTML]{DCEBFA}93.56 & \cellcolor[HTML]{DCEBFA}86.20 & \cellcolor[HTML]{DCEBFA}76.04 & \cellcolor[HTML]{DCEBFA}59.36 & \cellcolor[HTML]{DCEBFA}43.75 & \cellcolor[HTML]{DCEBFA}\textbf{86.36} & \cellcolor[HTML]{DCEBFA}75.76 \\
\bottomrule\end{tabular}
\end{table}

\clearpage

\begin{table}[H]\centering
\caption{\small \textbf{Per-Capacity Stage-2 Recovery Results on Qwen3.8-Flash-Next.} Each block compares external baselines and \method\ at target expert count (\textit{Exp.}) and BF16 memory (\textit{GiB}), expanding Table~\ref{tab:extended-recovery}. The amber row ($\ast$) marks Star Elastic at $64$ experts collapsing onto its $96$-expert checkpoint ($150.07\,\mathrm{GiB}$, $+12.5\%$ memory). Best memory-matched results at each capacity are \textbf{bolded}.}\label{tab:ext-rec-q38}
\scriptsize\setlength{\tabcolsep}{4.3pt}\renewcommand{\arraystretch}{0.90}\setlength{\aboverulesep}{1.1pt}\setlength{\belowrulesep}{1.2pt}
\begin{tabular}{ccl*{10}{c}}\toprule
\raisebox{4.2pt}{\textbf{Exp.}} & \raisebox{4.2pt}{\textbf{GiB}} & \raisebox{4.2pt}{\textbf{Method}} & \raisebox{4.2pt}{\textbf{MMStar}} & \textbf{\shortstack{MathVision\\mini}} & \raisebox{4.2pt}{\textbf{MMMU}} & \textbf{\shortstack{MMBench\\EN}} & \textbf{\shortstack{MathVista\\mini}} & \textbf{\shortstack{ChartX\\QA}} & \textbf{\shortstack{Omni\\Spatial}} & \textbf{\shortstack{Frontier\\Sci.}} & \textbf{\shortstack{GPQA\\Diamond}} & \raisebox{4.2pt}{\textbf{Mean}} \\
\midrule
 &  & Star Elastic & 52.68 & 7.24 & 27.56 & 76.39 & 50.12 & 51.56 & 37.70 & 0.62 & 6.06 & 34.44 \\
 &  & MoSE & 29.85 & 0.33 & 19.56 & 50.56 & 27.06 & 33.59 & 26.48 & 0.00 & 14.65 & 22.45 \\
 &  & Sandwich KD & \textbf{68.27} & \textbf{45.72} & \textbf{42.44} & 79.19 & \textbf{74.25} & 65.10 & \textbf{53.69} & \textbf{1.88} & \textbf{19.19} & \textbf{49.97} \\
\multirow{-4}{*}{32} & \multirow{-4}{*}{119.37} & \cellcolor[HTML]{DCEBFA}\textbf{\method} & \cellcolor[HTML]{DCEBFA}65.53 & \cellcolor[HTML]{DCEBFA}44.08 & \cellcolor[HTML]{DCEBFA}38.67 & \cellcolor[HTML]{DCEBFA}\textbf{79.75} & \cellcolor[HTML]{DCEBFA}72.95 & \cellcolor[HTML]{DCEBFA}\textbf{66.23} & \cellcolor[HTML]{DCEBFA}52.12 & \cellcolor[HTML]{DCEBFA}0.00 & \cellcolor[HTML]{DCEBFA}17.17 & \cellcolor[HTML]{DCEBFA}48.50 \\
\midrule
 &  & \cellcolor[HTML]{FEF6EA}\textcolor[HTML]{9A3412}{Star Elastic$^\ast$} & \cellcolor[HTML]{FEF6EA}\textcolor[HTML]{78350F}{\textit{66.20}} & \cellcolor[HTML]{FEF6EA}\textcolor[HTML]{78350F}{\textit{25.99}} & \cellcolor[HTML]{FEF6EA}\textcolor[HTML]{78350F}{\textit{39.89}} & \cellcolor[HTML]{FEF6EA}\textcolor[HTML]{78350F}{\textit{82.41}} & \cellcolor[HTML]{FEF6EA}\textcolor[HTML]{78350F}{\textit{68.85}} & \cellcolor[HTML]{FEF6EA}\textcolor[HTML]{78350F}{\textit{62.50}} & \cellcolor[HTML]{FEF6EA}\textcolor[HTML]{78350F}{\textit{47.75}} & \cellcolor[HTML]{FEF6EA}\textcolor[HTML]{78350F}{\textit{1.25}} & \cellcolor[HTML]{FEF6EA}\textcolor[HTML]{78350F}{\textit{13.64}} & \cellcolor[HTML]{FEF6EA}\textcolor[HTML]{78350F}{\textit{45.39}} \\
 &  & MoSE & 46.99 & 1.32 & 28.44 & 74.44 & 40.26 & 43.84 & 31.77 & 0.00 & 16.67 & 31.52 \\
 &  & Sandwich KD & 73.43 & 68.09 & \textbf{50.33} & \textbf{85.01} & \textbf{81.71} & 73.18 & 61.25 & 1.88 & 19.19 & 57.12 \\
\multirow{-4}{*}{64} & \multirow{-4}{*}{133.44} & \cellcolor[HTML]{DCEBFA}\textbf{\method} & \cellcolor[HTML]{DCEBFA}\textbf{74.70} & \cellcolor[HTML]{DCEBFA}\textbf{71.38} & \cellcolor[HTML]{DCEBFA}49.78 & \cellcolor[HTML]{DCEBFA}84.80 & \cellcolor[HTML]{DCEBFA}81.60 & \cellcolor[HTML]{DCEBFA}\textbf{76.13} & \cellcolor[HTML]{DCEBFA}\textbf{62.49} & \cellcolor[HTML]{DCEBFA}\textbf{3.12} & \cellcolor[HTML]{DCEBFA}\textbf{21.72} & \cellcolor[HTML]{DCEBFA}\textbf{58.41} \\
\midrule
 &  & Star Elastic & 66.20 & 25.99 & 39.89 & 82.41 & 68.85 & 62.50 & 47.75 & 1.25 & 13.64 & 45.39 \\
 &  & MoSE & 54.48 & 5.26 & 35.33 & 81.46 & 50.80 & 53.99 & 40.38 & 0.62 & 17.17 & 37.72 \\
 &  & Sandwich KD & \textbf{78.11} & 77.30 & \textbf{61.11} & 88.93 & 82.75 & \textbf{78.56} & 65.36 & \textbf{6.25} & \textbf{32.32} & \textbf{63.41} \\
\multirow{-4}{*}{96} & \multirow{-4}{*}{147.51} & \cellcolor[HTML]{DCEBFA}\textbf{\method} & \cellcolor[HTML]{DCEBFA}76.77 & \cellcolor[HTML]{DCEBFA}\textbf{78.95} & \cellcolor[HTML]{DCEBFA}60.22 & \cellcolor[HTML]{DCEBFA}\textbf{89.53} & \cellcolor[HTML]{DCEBFA}\textbf{83.62} & \cellcolor[HTML]{DCEBFA}78.13 & \cellcolor[HTML]{DCEBFA}\textbf{66.08} & \cellcolor[HTML]{DCEBFA}5.62 & \cellcolor[HTML]{DCEBFA}28.28 & \cellcolor[HTML]{DCEBFA}63.02 \\
\midrule
 &  & Star Elastic & 70.48 & 47.70 & 49.44 & 86.54 & 76.04 & 69.18 & 53.03 & 1.88 & 18.18 & 52.50 \\
 &  & MoSE & 64.73 & 12.50 & 49.78 & 85.36 & 60.19 & 61.89 & 47.88 & 0.62 & 26.26 & 45.47 \\
 &  & Sandwich KD & \textbf{78.92} & 78.95 & \textbf{67.89} & 90.72 & 83.88 & 79.51 & 66.60 & 10.00 & \textbf{45.45} & 66.88 \\
\multirow{-4}{*}{128} & \multirow{-4}{*}{161.58} & \cellcolor[HTML]{DCEBFA}\textbf{\method} & \cellcolor[HTML]{DCEBFA}77.78 & \cellcolor[HTML]{DCEBFA}\textbf{83.55} & \cellcolor[HTML]{DCEBFA}65.22 & \cellcolor[HTML]{DCEBFA}\textbf{90.99} & \cellcolor[HTML]{DCEBFA}\textbf{84.64} & \cellcolor[HTML]{DCEBFA}\textbf{80.73} & \cellcolor[HTML]{DCEBFA}\textbf{68.62} & \cellcolor[HTML]{DCEBFA}\textbf{11.25} & \cellcolor[HTML]{DCEBFA}\textbf{45.45} & \cellcolor[HTML]{DCEBFA}\textbf{67.58} \\
\midrule
 &  & Star Elastic & 73.49 & 56.91 & 60.44 & 88.48 & 79.37 & 72.48 & 56.88 & 4.38 & 32.32 & 58.31 \\
 &  & MoSE & 71.82 & 48.36 & 59.78 & 89.87 & 75.20 & 70.14 & 53.49 & 3.12 & 32.32 & 56.01 \\
 &  & Sandwich KD & \textbf{80.19} & 80.59 & \textbf{76.00} & 92.40 & 84.81 & 79.25 & 65.69 & 30.00 & \textbf{70.71} & 73.29 \\
\multirow{-4}{*}{192} & \multirow{-4}{*}{189.72} & \cellcolor[HTML]{DCEBFA}\textbf{\method} & \cellcolor[HTML]{DCEBFA}79.45 & \cellcolor[HTML]{DCEBFA}\textbf{81.91} & \cellcolor[HTML]{DCEBFA}74.56 & \cellcolor[HTML]{DCEBFA}\textbf{92.57} & \cellcolor[HTML]{DCEBFA}\textbf{85.13} & \cellcolor[HTML]{DCEBFA}\textbf{80.90} & \cellcolor[HTML]{DCEBFA}\textbf{68.30} & \cellcolor[HTML]{DCEBFA}\textbf{30.63} & \cellcolor[HTML]{DCEBFA}66.67 & \cellcolor[HTML]{DCEBFA}\textbf{73.34} \\
\midrule
 &  & Star Elastic & 76.10 & 64.80 & 67.67 & 90.07 & 80.92 & 74.22 & 60.27 & 8.75 & 40.91 & 62.64 \\
 &  & MoSE & 74.97 & 66.45 & 69.89 & 92.07 & 80.11 & 75.09 & 60.86 & 13.75 & 63.13 & 66.26 \\
 &  & Sandwich KD & \textbf{81.26} & 82.57 & 79.78 & 93.31 & 84.88 & 80.90 & 67.19 & 38.12 & 76.26 & 76.03 \\
\multirow{-4}{*}{256} & \multirow{-4}{*}{217.86} & \cellcolor[HTML]{DCEBFA}\textbf{\method} & \cellcolor[HTML]{DCEBFA}80.39 & \cellcolor[HTML]{DCEBFA}\textbf{82.89} & \cellcolor[HTML]{DCEBFA}\textbf{80.78} & \cellcolor[HTML]{DCEBFA}\textbf{93.67} & \cellcolor[HTML]{DCEBFA}\textbf{85.35} & \cellcolor[HTML]{DCEBFA}\textbf{82.03} & \cellcolor[HTML]{DCEBFA}\textbf{71.10} & \cellcolor[HTML]{DCEBFA}\textbf{40.62} & \cellcolor[HTML]{DCEBFA}\textbf{78.79} & \cellcolor[HTML]{DCEBFA}\textbf{77.29} \\
\midrule
 &  & Star Elastic & 79.05 & 78.29 & 77.00 & 91.82 & 84.81 & 78.30 & 64.71 & 33.75 & 74.75 & 73.61 \\
 &  & MoSE & 79.32 & 81.25 & 80.44 & 93.90 & 84.55 & 78.82 & 65.75 & 40.00 & 83.33 & 76.37 \\
 &  & Sandwich KD & 81.33 & 79.93 & 83.22 & 93.85 & 86.91 & 80.82 & 67.58 & 46.25 & 85.86 & 78.42 \\
\multirow{-4}{*}{384} & \multirow{-4}{*}{274.14} & \cellcolor[HTML]{DCEBFA}\textbf{\method} & \cellcolor[HTML]{DCEBFA}\textbf{81.66} & \cellcolor[HTML]{DCEBFA}\textbf{83.88} & \cellcolor[HTML]{DCEBFA}\textbf{85.22} & \cellcolor[HTML]{DCEBFA}\textbf{94.29} & \cellcolor[HTML]{DCEBFA}\textbf{87.18} & \cellcolor[HTML]{DCEBFA}\textbf{81.51} & \cellcolor[HTML]{DCEBFA}\textbf{68.88} & \cellcolor[HTML]{DCEBFA}\textbf{48.75} & \cellcolor[HTML]{DCEBFA}\textbf{89.90} & \cellcolor[HTML]{DCEBFA}\textbf{80.14} \\
\midrule
 &  & Star Elastic & 80.99 & 76.97 & 79.33 & 92.59 & 85.61 & 78.47 & 64.32 & 43.12 & 79.80 & 75.69 \\
 &  & MoSE & \textbf{81.79} & 82.24 & 84.22 & \textbf{94.93} & 87.58 & 82.47 & \textbf{70.71} & 47.50 & \textbf{89.90} & 80.15 \\
 &  & Sandwich KD & \textbf{81.79} & \textbf{82.57} & 84.33 & 94.12 & 86.84 & 80.99 & 67.97 & 53.12 & 85.35 & 79.68 \\
\multirow{-4}{*}{512} & \multirow{-4}{*}{330.42} & \cellcolor[HTML]{DCEBFA}\textbf{\method} & \cellcolor[HTML]{DCEBFA}81.12 & \cellcolor[HTML]{DCEBFA}81.58 & \cellcolor[HTML]{DCEBFA}\textbf{85.00} & \cellcolor[HTML]{DCEBFA}94.85 & \cellcolor[HTML]{DCEBFA}\textbf{87.69} & \cellcolor[HTML]{DCEBFA}\textbf{82.81} & \cellcolor[HTML]{DCEBFA}69.60 & \cellcolor[HTML]{DCEBFA}\textbf{55.62} & \cellcolor[HTML]{DCEBFA}\textbf{89.90} & \cellcolor[HTML]{DCEBFA}\textbf{80.91} \\
\bottomrule\end{tabular}
\end{table}

\begin{table}[H]\centering
\caption{\small \textbf{Per-Capacity Stage-2 Recovery Results on GLM-5.3-Flash.} Each block compares external baselines and \method\ at target expert count (\textit{Exp.}) and BF16 memory (\textit{GiB}), expanding Table~\ref{tab:extended-recovery}. Best memory-matched scores are \textbf{bolded}.}\label{tab:ext-rec-glm}
\scriptsize\setlength{\tabcolsep}{4.3pt}\renewcommand{\arraystretch}{0.90}\setlength{\aboverulesep}{1.1pt}\setlength{\belowrulesep}{1.2pt}
\begin{tabular}{ccl*{10}{c}}\toprule
\raisebox{4.2pt}{\textbf{Exp.}} & \raisebox{4.2pt}{\textbf{GiB}} & \raisebox{4.2pt}{\textbf{Method}} & \raisebox{4.2pt}{\textbf{MMStar}} & \textbf{\shortstack{MathVision\\mini}} & \raisebox{4.2pt}{\textbf{MMMU}} & \textbf{\shortstack{MMBench\\EN}} & \textbf{\shortstack{MathVista\\mini}} & \textbf{\shortstack{ChartX\\QA}} & \textbf{\shortstack{Omni\\Spatial}} & \textbf{\shortstack{Frontier\\Sci.}} & \textbf{\shortstack{GPQA\\Diamond}} & \raisebox{4.2pt}{\textbf{Mean}} \\
\midrule
 &  & Star Elastic & 43.04 & 1.64 & 23.33 & 70.78 & 40.36 & 46.70 & 28.25 & 0.00 & 14.65 & 29.86 \\
 &  & MoSE & 30.19 & 0.33 & 22.00 & 50.00 & 27.81 & 30.21 & 25.51 & \textbf{0.62} & 14.65 & 22.37 \\
 &  & Sandwich KD & 54.55 & \textbf{16.12} & 33.89 & 74.69 & \textbf{63.72} & \textbf{59.72} & \textbf{42.34} & 0.00 & \textbf{24.75} & \textbf{41.09} \\
\multirow{-4}{*}{18} & \multirow{-4}{*}{53.02} & \cellcolor[HTML]{DCEBFA}\textbf{\method} & \cellcolor[HTML]{DCEBFA}\textbf{58.43} & \cellcolor[HTML]{DCEBFA}13.49 & \cellcolor[HTML]{DCEBFA}\textbf{34.11} & \cellcolor[HTML]{DCEBFA}\textbf{75.66} & \cellcolor[HTML]{DCEBFA}63.07 & \cellcolor[HTML]{DCEBFA}59.20 & \cellcolor[HTML]{DCEBFA}\textbf{42.34} & \cellcolor[HTML]{DCEBFA}0.00 & \cellcolor[HTML]{DCEBFA}11.62 & \cellcolor[HTML]{DCEBFA}39.77 \\
\midrule
 &  & Star Elastic & 54.22 & 3.29 & 30.56 & 79.24 & 52.67 & 56.08 & 35.29 & 1.25 & 12.12 & 36.08 \\
 &  & MoSE & 41.83 & 2.30 & 26.67 & 65.14 & 37.80 & 42.27 & 29.62 & 0.62 & 12.12 & 28.71 \\
 &  & Sandwich KD & 66.87 & 33.22 & 45.44 & 84.05 & \textbf{77.04} & \textbf{72.83} & 49.77 & \textbf{1.88} & \textbf{19.70} & 50.09 \\
\multirow{-4}{*}{36} & \multirow{-4}{*}{88.46} & \cellcolor[HTML]{DCEBFA}\textbf{\method} & \cellcolor[HTML]{DCEBFA}\textbf{70.82} & \cellcolor[HTML]{DCEBFA}\textbf{46.05} & \cellcolor[HTML]{DCEBFA}\textbf{45.78} & \cellcolor[HTML]{DCEBFA}\textbf{86.59} & \cellcolor[HTML]{DCEBFA}76.93 & \cellcolor[HTML]{DCEBFA}72.57 & \cellcolor[HTML]{DCEBFA}\textbf{52.97} & \cellcolor[HTML]{DCEBFA}0.62 & \cellcolor[HTML]{DCEBFA}15.15 & \cellcolor[HTML]{DCEBFA}\textbf{51.94} \\
\midrule
 &  & Star Elastic & 58.23 & 4.93 & 30.78 & 83.18 & 61.04 & 59.72 & 37.70 & 0.00 & 12.63 & 38.69 \\
 &  & MoSE & 48.86 & 4.93 & 30.00 & 76.02 & 46.50 & 53.47 & 33.53 & 0.00 & 16.67 & 34.44 \\
 &  & Sandwich KD & 73.90 & 46.05 & 56.22 & 89.49 & 79.54 & \textbf{79.17} & 52.19 & \textbf{3.75} & \textbf{31.31} & 56.85 \\
\multirow{-4}{*}{54} & \multirow{-4}{*}{123.90} & \cellcolor[HTML]{DCEBFA}\textbf{\method} & \cellcolor[HTML]{DCEBFA}\textbf{76.17} & \cellcolor[HTML]{DCEBFA}\textbf{58.22} & \cellcolor[HTML]{DCEBFA}\textbf{57.22} & \cellcolor[HTML]{DCEBFA}\textbf{90.49} & \cellcolor[HTML]{DCEBFA}\textbf{80.69} & \cellcolor[HTML]{DCEBFA}77.86 & \cellcolor[HTML]{DCEBFA}\textbf{54.34} & \cellcolor[HTML]{DCEBFA}\textbf{3.75} & \cellcolor[HTML]{DCEBFA}22.22 & \cellcolor[HTML]{DCEBFA}\textbf{57.89} \\
\midrule
 &  & Star Elastic & 65.13 & 13.82 & 41.56 & 86.96 & 68.41 & 68.40 & 44.16 & 0.00 & 10.61 & 44.34 \\
 &  & MoSE & 56.96 & 12.50 & 39.22 & 82.81 & 54.04 & 57.73 & 41.42 & 0.00 & 15.15 & 39.98 \\
 &  & Sandwich KD & 75.97 & 43.42 & 62.44 & 91.22 & 81.74 & \textbf{80.64} & 55.64 & 6.88 & \textbf{40.40} & 59.82 \\
\multirow{-4}{*}{72} & \multirow{-4}{*}{159.35} & \cellcolor[HTML]{DCEBFA}\textbf{\method} & \cellcolor[HTML]{DCEBFA}\textbf{76.57} & \cellcolor[HTML]{DCEBFA}\textbf{62.17} & \cellcolor[HTML]{DCEBFA}\textbf{62.89} & \cellcolor[HTML]{DCEBFA}\textbf{91.47} & \cellcolor[HTML]{DCEBFA}\textbf{82.23} & \cellcolor[HTML]{DCEBFA}78.30 & \cellcolor[HTML]{DCEBFA}\textbf{56.75} & \cellcolor[HTML]{DCEBFA}\textbf{8.75} & \cellcolor[HTML]{DCEBFA}33.33 & \cellcolor[HTML]{DCEBFA}\textbf{61.38} \\
\midrule
 &  & Star Elastic & 70.35 & 22.37 & 51.44 & 89.39 & 74.08 & 70.40 & 49.71 & 0.00 & 15.66 & 49.27 \\
 &  & MoSE & 68.14 & 28.95 & 53.78 & 89.39 & 67.67 & 68.84 & 46.44 & 1.88 & 21.21 & 49.59 \\
 &  & Sandwich KD & 77.91 & 49.67 & 71.33 & 92.15 & \textbf{83.40} & \textbf{81.94} & 57.47 & \textbf{22.50} & \textbf{65.15} & 66.84 \\
\multirow{-4}{*}{108} & \multirow{-4}{*}{230.23} & \cellcolor[HTML]{DCEBFA}\textbf{\method} & \cellcolor[HTML]{DCEBFA}\textbf{78.45} & \cellcolor[HTML]{DCEBFA}\textbf{67.76} & \cellcolor[HTML]{DCEBFA}\textbf{71.44} & \cellcolor[HTML]{DCEBFA}\textbf{92.90} & \cellcolor[HTML]{DCEBFA}82.63 & \cellcolor[HTML]{DCEBFA}80.90 & \cellcolor[HTML]{DCEBFA}\textbf{59.82} & \cellcolor[HTML]{DCEBFA}20.62 & \cellcolor[HTML]{DCEBFA}\textbf{65.15} & \cellcolor[HTML]{DCEBFA}\textbf{68.85} \\
\midrule
 &  & Star Elastic & 74.23 & 38.82 & 63.44 & 91.67 & 78.57 & 72.74 & 53.75 & 1.88 & 27.78 & 55.88 \\
 &  & MoSE & 71.55 & 38.49 & 60.78 & 91.53 & 74.72 & 72.92 & 49.90 & 1.25 & 30.30 & 54.60 \\
 &  & Sandwich KD & 78.65 & 57.24 & 76.11 & 93.17 & 83.93 & \textbf{82.47} & \textbf{61.58} & \textbf{31.88} & 72.73 & 70.86 \\
\multirow{-4}{*}{144} & \multirow{-4}{*}{301.12} & \cellcolor[HTML]{DCEBFA}\textbf{\method} & \cellcolor[HTML]{DCEBFA}\textbf{79.85} & \cellcolor[HTML]{DCEBFA}\textbf{74.01} & \cellcolor[HTML]{DCEBFA}\textbf{76.67} & \cellcolor[HTML]{DCEBFA}\textbf{93.73} & \cellcolor[HTML]{DCEBFA}\textbf{84.13} & \cellcolor[HTML]{DCEBFA}81.77 & \cellcolor[HTML]{DCEBFA}60.80 & \cellcolor[HTML]{DCEBFA}25.00 & \cellcolor[HTML]{DCEBFA}\textbf{73.74} & \cellcolor[HTML]{DCEBFA}\textbf{72.19} \\
\midrule
 &  & Star Elastic & 75.17 & 48.36 & 69.89 & 91.96 & 82.36 & 73.70 & 53.62 & 8.12 & 49.49 & 61.41 \\
 &  & MoSE & 78.05 & 54.28 & 76.22 & 93.85 & 82.52 & 77.95 & 58.71 & 22.50 & 67.68 & 67.97 \\
 &  & Sandwich KD & 78.31 & 56.25 & 79.78 & 93.87 & 86.22 & \textbf{82.73} & 60.93 & \textbf{38.12} & 82.83 & 73.23 \\
\multirow{-4}{*}{216} & \multirow{-4}{*}{442.89} & \cellcolor[HTML]{DCEBFA}\textbf{\method} & \cellcolor[HTML]{DCEBFA}\textbf{80.46} & \cellcolor[HTML]{DCEBFA}\textbf{70.72} & \cellcolor[HTML]{DCEBFA}\textbf{82.56} & \cellcolor[HTML]{DCEBFA}\textbf{94.14} & \cellcolor[HTML]{DCEBFA}\textbf{86.63} & \cellcolor[HTML]{DCEBFA}82.64 & \cellcolor[HTML]{DCEBFA}\textbf{61.12} & \cellcolor[HTML]{DCEBFA}\textbf{38.12} & \cellcolor[HTML]{DCEBFA}\textbf{83.84} & \cellcolor[HTML]{DCEBFA}\textbf{75.58} \\
\midrule
 &  & Star Elastic & 77.18 & 41.12 & 74.67 & 92.28 & 85.18 & 76.22 & 56.36 & 20.00 & 56.06 & 64.34 \\
 &  & MoSE & \textbf{80.25} & 66.45 & 82.56 & \textbf{94.68} & 87.67 & 80.64 & \textbf{61.77} & 36.88 & 79.29 & 74.47 \\
 &  & Sandwich KD & 79.99 & 52.96 & 82.00 & 93.79 & 87.64 & 81.08 & 59.82 & \textbf{39.38} & \textbf{82.83} & 73.28 \\
\multirow{-4}{*}{288} & \multirow{-4}{*}{584.67} & \cellcolor[HTML]{DCEBFA}\textbf{\method} & \cellcolor[HTML]{DCEBFA}79.45 & \cellcolor[HTML]{DCEBFA}\textbf{69.74} & \cellcolor[HTML]{DCEBFA}\textbf{83.44} & \cellcolor[HTML]{DCEBFA}94.56 & \cellcolor[HTML]{DCEBFA}\textbf{87.89} & \cellcolor[HTML]{DCEBFA}\textbf{82.20} & \cellcolor[HTML]{DCEBFA}61.12 & \cellcolor[HTML]{DCEBFA}37.50 & \cellcolor[HTML]{DCEBFA}79.29 & \cellcolor[HTML]{DCEBFA}\textbf{75.02} \\
\bottomrule\end{tabular}
\end{table}

\clearpage

\begin{table}[p]\centering
\caption{\small \textbf{Per-Capacity Stage-2 Recovery Results on DeepSeek-V4.1-Flash.} We break down Table~\ref{tab:extended-recovery} by budget. BF16 weights (GiB) exclude auxiliary multi-token prediction weights (Appendix~\ref{app:resident-weight-memory}). For 24, 48, and 72 experts (amber, $\ast$), Star Elastic reuses its 96-expert checkpoint ($272.66$\,GiB), $26.5\%$ over the 24-expert budget. Best memory-matched scores are \textbf{bolded}.}\label{tab:ext-rec-ds41}
\footnotesize\setlength{\tabcolsep}{3.9pt}\renewcommand{\arraystretch}{1.15}\setlength{\aboverulesep}{2.0pt}\setlength{\belowrulesep}{2.2pt}
\begin{tabular}{ccl*{10}{c}}\toprule
\raisebox{4.2pt}{\textbf{Exp.}} & \raisebox{4.2pt}{\textbf{GiB}} & \raisebox{4.2pt}{\textbf{Method}} & \raisebox{4.2pt}{\textbf{MMStar}} & \textbf{\shortstack{MathVision\\mini}} & \raisebox{4.2pt}{\textbf{MMMU}} & \textbf{\shortstack{MMBench\\EN}} & \textbf{\shortstack{MathVista\\mini}} & \textbf{\shortstack{ChartX\\QA}} & \textbf{\shortstack{Omni\\Spatial}} & \textbf{\shortstack{Frontier\\Sci.}} & \textbf{\shortstack{GPQA\\Diamond}} & \raisebox{4.2pt}{\textbf{Mean}} \\
\midrule
 &  & \cellcolor[HTML]{FEF6EA}\textcolor[HTML]{9A3412}{Star Elastic$^\ast$} & \cellcolor[HTML]{FEF6EA}\textcolor[HTML]{78350F}{\textit{63.25}} & \cellcolor[HTML]{FEF6EA}\textcolor[HTML]{78350F}{\textit{27.30}} & \cellcolor[HTML]{FEF6EA}\textcolor[HTML]{78350F}{\textit{40.11}} & \cellcolor[HTML]{FEF6EA}\textcolor[HTML]{78350F}{\textit{84.05}} & \cellcolor[HTML]{FEF6EA}\textcolor[HTML]{78350F}{\textit{68.05}} & \cellcolor[HTML]{FEF6EA}\textcolor[HTML]{78350F}{\textit{59.03}} & \cellcolor[HTML]{FEF6EA}\textcolor[HTML]{78350F}{\textit{44.62}} & \cellcolor[HTML]{FEF6EA}\textcolor[HTML]{78350F}{\textit{1.25}} & \cellcolor[HTML]{FEF6EA}\textcolor[HTML]{78350F}{\textit{16.16}} & \cellcolor[HTML]{FEF6EA}\textcolor[HTML]{78350F}{\textit{44.87}} \\
 &  & MoSE & 0.13 & 0.00 & 0.44 & 0.27 & 0.28 & 0.00 & 0.46 & 0.00 & 0.00 & 0.18 \\
 &  & Sandwich KD & 57.76 & \textbf{33.22} & \textbf{32.11} & \textbf{74.27} & 55.44 & 51.82 & 42.47 & 0.00 & \textbf{4.55} & \textbf{39.07} \\
\multirow{-4}{*}{24} & \multirow{-4}{*}{215.58} & \cellcolor[HTML]{DCEBFA}\textbf{\method} & \cellcolor[HTML]{DCEBFA}\textbf{58.30} & \cellcolor[HTML]{DCEBFA}29.93 & \cellcolor[HTML]{DCEBFA}30.11 & \cellcolor[HTML]{DCEBFA}72.59 & \cellcolor[HTML]{DCEBFA}\textbf{56.58} & \cellcolor[HTML]{DCEBFA}\textbf{52.78} & \cellcolor[HTML]{DCEBFA}\textbf{42.99} & \cellcolor[HTML]{DCEBFA}\textbf{0.62} & \cellcolor[HTML]{DCEBFA}3.54 & \cellcolor[HTML]{DCEBFA}38.61 \\
\midrule
 &  & \cellcolor[HTML]{FEF6EA}\textcolor[HTML]{9A3412}{Star Elastic$^\ast$} & \cellcolor[HTML]{FEF6EA}\textcolor[HTML]{78350F}{\textit{63.25}} & \cellcolor[HTML]{FEF6EA}\textcolor[HTML]{78350F}{\textit{27.30}} & \cellcolor[HTML]{FEF6EA}\textcolor[HTML]{78350F}{\textit{40.11}} & \cellcolor[HTML]{FEF6EA}\textcolor[HTML]{78350F}{\textit{84.05}} & \cellcolor[HTML]{FEF6EA}\textcolor[HTML]{78350F}{\textit{68.05}} & \cellcolor[HTML]{FEF6EA}\textcolor[HTML]{78350F}{\textit{59.03}} & \cellcolor[HTML]{FEF6EA}\textcolor[HTML]{78350F}{\textit{44.62}} & \cellcolor[HTML]{FEF6EA}\textcolor[HTML]{78350F}{\textit{1.25}} & \cellcolor[HTML]{FEF6EA}\textcolor[HTML]{78350F}{\textit{16.16}} & \cellcolor[HTML]{FEF6EA}\textcolor[HTML]{78350F}{\textit{44.87}} \\
 &  & MoSE & 5.29 & 0.00 & 1.89 & 9.74 & 3.90 & 2.52 & 2.61 & 0.00 & 0.00 & 2.88 \\
 &  & Sandwich KD & 71.08 & 66.45 & \textbf{51.67} & \textbf{83.20} & \textbf{74.82} & \textbf{70.14} & 58.64 & 2.50 & \textbf{20.20} & \textbf{55.41} \\
\multirow{-4}{*}{48} & \multirow{-4}{*}{232.40} & \cellcolor[HTML]{DCEBFA}\textbf{\method} & \cellcolor[HTML]{DCEBFA}\textbf{71.42} & \cellcolor[HTML]{DCEBFA}\textbf{69.08} & \cellcolor[HTML]{DCEBFA}48.56 & \cellcolor[HTML]{DCEBFA}83.01 & \cellcolor[HTML]{DCEBFA}74.51 & \cellcolor[HTML]{DCEBFA}69.70 & \cellcolor[HTML]{DCEBFA}\textbf{60.40} & \cellcolor[HTML]{DCEBFA}\textbf{4.38} & \cellcolor[HTML]{DCEBFA}17.17 & \cellcolor[HTML]{DCEBFA}55.36 \\
\midrule
 &  & \cellcolor[HTML]{FEF6EA}\textcolor[HTML]{9A3412}{Star Elastic$^\ast$} & \cellcolor[HTML]{FEF6EA}\textcolor[HTML]{78350F}{\textit{63.25}} & \cellcolor[HTML]{FEF6EA}\textcolor[HTML]{78350F}{\textit{27.30}} & \cellcolor[HTML]{FEF6EA}\textcolor[HTML]{78350F}{\textit{40.11}} & \cellcolor[HTML]{FEF6EA}\textcolor[HTML]{78350F}{\textit{84.05}} & \cellcolor[HTML]{FEF6EA}\textcolor[HTML]{78350F}{\textit{68.05}} & \cellcolor[HTML]{FEF6EA}\textcolor[HTML]{78350F}{\textit{59.03}} & \cellcolor[HTML]{FEF6EA}\textcolor[HTML]{78350F}{\textit{44.62}} & \cellcolor[HTML]{FEF6EA}\textcolor[HTML]{78350F}{\textit{1.25}} & \cellcolor[HTML]{FEF6EA}\textcolor[HTML]{78350F}{\textit{16.16}} & \cellcolor[HTML]{FEF6EA}\textcolor[HTML]{78350F}{\textit{44.87}} \\
 &  & MoSE & 11.31 & 0.00 & 2.67 & 27.95 & 8.50 & 11.20 & 4.24 & 0.00 & 0.51 & 7.37 \\
 &  & Sandwich KD & \textbf{75.97} & \textbf{73.36} & \textbf{65.78} & \textbf{88.12} & \textbf{78.56} & \textbf{74.83} & \textbf{62.17} & 10.63 & 35.86 & 62.81 \\
\multirow{-4}{*}{72} & \multirow{-4}{*}{249.22} & \cellcolor[HTML]{DCEBFA}\textbf{\method} & \cellcolor[HTML]{DCEBFA}75.57 & \cellcolor[HTML]{DCEBFA}72.37 & \cellcolor[HTML]{DCEBFA}65.22 & \cellcolor[HTML]{DCEBFA}87.33 & \cellcolor[HTML]{DCEBFA}78.53 & \cellcolor[HTML]{DCEBFA}73.87 & \cellcolor[HTML]{DCEBFA}\textbf{62.17} & \cellcolor[HTML]{DCEBFA}\textbf{11.88} & \cellcolor[HTML]{DCEBFA}\textbf{39.90} & \cellcolor[HTML]{DCEBFA}\textbf{62.98} \\
\midrule
 &  & Star Elastic & 63.25 & 27.30 & 40.11 & 84.05 & 68.05 & 59.03 & 44.62 & 1.25 & 16.16 & 44.87 \\
 &  & MoSE & 15.66 & 0.00 & 4.78 & 39.58 & 12.68 & 17.19 & 3.13 & 0.00 & 0.51 & 10.39 \\
 &  & Sandwich KD & \textbf{79.18} & \textbf{73.36} & \textbf{74.11} & \textbf{90.82} & 81.10 & \textbf{77.00} & 63.01 & \textbf{33.13} & 58.08 & \textbf{69.98} \\
\multirow{-4}{*}{96} & \multirow{-4}{*}{266.03} & \cellcolor[HTML]{DCEBFA}\textbf{\method} & \cellcolor[HTML]{DCEBFA}78.05 & \cellcolor[HTML]{DCEBFA}72.37 & \cellcolor[HTML]{DCEBFA}73.67 & \cellcolor[HTML]{DCEBFA}90.30 & \cellcolor[HTML]{DCEBFA}\textbf{81.49} & \cellcolor[HTML]{DCEBFA}76.04 & \cellcolor[HTML]{DCEBFA}\textbf{64.38} & \cellcolor[HTML]{DCEBFA}26.25 & \cellcolor[HTML]{DCEBFA}\textbf{63.13} & \cellcolor[HTML]{DCEBFA}69.52 \\
\midrule
 &  & Star Elastic & 74.97 & 56.25 & 64.00 & 89.97 & 78.76 & 70.75 & 53.56 & 6.88 & 33.84 & 58.77 \\
 &  & MoSE & 36.21 & 6.58 & 19.00 & 75.85 & 40.56 & 48.09 & 11.87 & 0.00 & 1.52 & 26.63 \\
 &  & Sandwich KD & \textbf{80.39} & 75.33 & 79.78 & \textbf{92.88} & \textbf{82.65} & \textbf{78.56} & 64.51 & \textbf{47.50} & 82.32 & 75.99 \\
\multirow{-4}{*}{144} & \multirow{-4}{*}{299.67} & \cellcolor[HTML]{DCEBFA}\textbf{\method} & \cellcolor[HTML]{DCEBFA}78.65 & \cellcolor[HTML]{DCEBFA}\textbf{76.64} & \cellcolor[HTML]{DCEBFA}\textbf{80.22} & \cellcolor[HTML]{DCEBFA}92.65 & \cellcolor[HTML]{DCEBFA}82.64 & \cellcolor[HTML]{DCEBFA}78.47 & \cellcolor[HTML]{DCEBFA}\textbf{64.64} & \cellcolor[HTML]{DCEBFA}45.63 & \cellcolor[HTML]{DCEBFA}\textbf{85.35} & \cellcolor[HTML]{DCEBFA}\textbf{76.10} \\
\midrule
 &  & Star Elastic & 77.18 & 66.78 & 75.33 & 91.47 & 81.32 & 72.22 & 58.38 & 17.50 & 64.14 & 67.15 \\
 &  & MoSE & 64.06 & 43.09 & 52.33 & 87.67 & 65.69 & 61.37 & 39.79 & 3.75 & 27.27 & 49.45 \\
 &  & Sandwich KD & \textbf{80.92} & \textbf{76.64} & \textbf{82.89} & \textbf{93.11} & 82.32 & 78.30 & \textbf{64.97} & \textbf{51.25} & \textbf{86.36} & \textbf{77.42} \\
\multirow{-4}{*}{192} & \multirow{-4}{*}{333.31} & \cellcolor[HTML]{DCEBFA}\textbf{\method} & \cellcolor[HTML]{DCEBFA}79.99 & \cellcolor[HTML]{DCEBFA}75.66 & \cellcolor[HTML]{DCEBFA}82.00 & \cellcolor[HTML]{DCEBFA}92.90 & \cellcolor[HTML]{DCEBFA}\textbf{82.63} & \cellcolor[HTML]{DCEBFA}\textbf{78.91} & \cellcolor[HTML]{DCEBFA}64.51 & \cellcolor[HTML]{DCEBFA}50.00 & \cellcolor[HTML]{DCEBFA}85.35 & \cellcolor[HTML]{DCEBFA}76.88 \\
\midrule
 &  & Star Elastic & 78.85 & 67.76 & 82.11 & 92.46 & 81.94 & 76.39 & 62.62 & 40.62 & 78.28 & 73.45 \\
 &  & MoSE & 78.51 & 70.72 & 81.11 & 92.86 & 81.41 & 73.18 & 62.56 & 46.25 & 82.32 & 74.32 \\
 &  & Sandwich KD & \textbf{80.99} & \textbf{81.25} & 85.44 & \textbf{93.27} & 84.11 & 78.39 & \textbf{67.38} & \textbf{51.25} & \textbf{88.38} & \textbf{78.94} \\
\multirow{-4}{*}{288} & \multirow{-4}{*}{400.58} & \cellcolor[HTML]{DCEBFA}\textbf{\method} & \cellcolor[HTML]{DCEBFA}80.12 & \cellcolor[HTML]{DCEBFA}78.62 & \cellcolor[HTML]{DCEBFA}\textbf{85.89} & \cellcolor[HTML]{DCEBFA}93.25 & \cellcolor[HTML]{DCEBFA}\textbf{85.22} & \cellcolor[HTML]{DCEBFA}\textbf{80.30} & \cellcolor[HTML]{DCEBFA}66.08 & \cellcolor[HTML]{DCEBFA}50.62 & \cellcolor[HTML]{DCEBFA}\textbf{88.38} & \cellcolor[HTML]{DCEBFA}78.72 \\
\midrule
 &  & Star Elastic & 79.99 & 77.30 & 82.78 & 93.19 & 83.81 & 77.52 & 63.54 & 47.50 & 86.87 & 76.94 \\
 &  & MoSE & 80.12 & 76.32 & 85.00 & \textbf{93.25} & 85.73 & 79.43 & 66.01 & \textbf{56.25} & \textbf{91.41} & \textbf{79.28} \\
 &  & Sandwich KD & \textbf{80.52} & \textbf{77.63} & 85.78 & \textbf{93.25} & \textbf{85.94} & \textbf{79.69} & 66.34 & 55.00 & 87.37 & 79.06 \\
\multirow{-4}{*}{384} & \multirow{-4}{*}{467.85} & \cellcolor[HTML]{DCEBFA}\textbf{\method} & \cellcolor[HTML]{DCEBFA}80.46 & \cellcolor[HTML]{DCEBFA}76.97 & \cellcolor[HTML]{DCEBFA}\textbf{86.44} & \cellcolor[HTML]{DCEBFA}92.96 & \cellcolor[HTML]{DCEBFA}84.04 & \cellcolor[HTML]{DCEBFA}79.17 & \cellcolor[HTML]{DCEBFA}\textbf{67.25} & \cellcolor[HTML]{DCEBFA}50.62 & \cellcolor[HTML]{DCEBFA}86.36 & \cellcolor[HTML]{DCEBFA}78.25 \\
\bottomrule\end{tabular}
\end{table}

\FloatBarrier
\section{Per-Capacity Ablation Tables}
\label{app:ablation-tables}
We report scores for each expert budget on the nine benchmarks used in Sec.~\ref{sec:ablations}.
Section~\ref{app:percap-design} presents the Stage~1 ordering ablations after recovery on Qwen3.5-35B-A3B (Table~\ref{tab:focused-ordering}).
Section~\ref{app:percap-masking} compares Stage~2 joint distillation and selective masking variants on Qwen3-VL-30B-A3B-Thinking and Qwen3.5-35B-A3B (Table~\ref{tab:focused-decoupling}).

\subsection{Effect of Ordering Components After Recovery}
\label{app:percap-design}
Table~\ref{tab:supp-design-q35} breaks down the \textit{Recovered} rows of Table~\ref{tab:focused-ordering} by expert budget on Qwen3.5-35B-A3B.
Removing input recalibration lowers the eight-budget mean by $0.68$ points ($62.22$ to $61.54$).
The ending-position retention constraint improves the nine-benchmark mean at all eight budgets, with the largest gains at $96$ experts ($+2.41$ points) and $64$ experts ($+2.09$ points).
Averaged across budgets, the score rises from $61.07$ to $62.22$ ($+1.15$ points).

\begin{table}[H]\centering
\caption{\small \textbf{Effect of Stage-1 ordering components after recovery on Qwen3.5-35B-A3B.} Each block compares three two-budget verified-masking runs over 125 updates: without the Stage-1 ending-position retention constraint (\textit{w/o ending}), without input recalibration (\textit{w/o recalib.}), and full \method, across all eight budgets and their average (\textit{Avg.}), expanding the recovered stage of Table~\ref{tab:focused-ordering}. Best scores per block are \textbf{bolded}.}\label{tab:supp-design-q35}
\footnotesize\setlength{\tabcolsep}{4.5pt}\renewcommand{\arraystretch}{1.12}\setlength{\aboverulesep}{2.0pt}\setlength{\belowrulesep}{2.2pt}
\begin{tabular}{cl*{10}{c}}\toprule
\raisebox{4.2pt}{\textbf{Exp.}} & \raisebox{4.2pt}{\textbf{Variant}} & \raisebox{4.2pt}{\textbf{MMStar}} & \textbf{\shortstack{MathVision\\mini}} & \raisebox{4.2pt}{\textbf{MMMU}} & \textbf{\shortstack{MMBench\\EN}} & \textbf{\shortstack{MathVista\\mini}} & \textbf{\shortstack{ChartX\\QA}} & \textbf{\shortstack{Omni\\Spatial}} & \textbf{\shortstack{Frontier\\Sci.}} & \textbf{\shortstack{GPQA\\Diamond}} & \raisebox{4.2pt}{\textbf{Mean}} \\
\midrule
 & w/o ending & 55.15 & 30.26 & 29.44 & 71.35 & \textbf{67.37} & \textbf{59.38} & 40.31 & \textbf{0.62} & \textbf{12.63} & 40.72 \\
 & w/o recalib. & \textbf{58.84} & 25.66 & \textbf{31.56} & 72.74 & 64.77 & 57.38 & \textbf{41.10} & 0.00 & 10.10 & 40.24 \\
\multirow{-3}{*}{16} & \cellcolor[HTML]{DCEBFA}\textbf{\method} & \cellcolor[HTML]{DCEBFA}58.70 & \cellcolor[HTML]{DCEBFA}\textbf{34.21} & \cellcolor[HTML]{DCEBFA}\textbf{31.56} & \cellcolor[HTML]{DCEBFA}\textbf{75.64} & \cellcolor[HTML]{DCEBFA}65.84 & \cellcolor[HTML]{DCEBFA}56.42 & \cellcolor[HTML]{DCEBFA}40.44 & \cellcolor[HTML]{DCEBFA}0.00 & \cellcolor[HTML]{DCEBFA}\textbf{12.63} & \cellcolor[HTML]{DCEBFA}\textbf{41.72} \\
\midrule
 & w/o ending & \textbf{66.27} & 56.58 & 41.44 & 78.86 & 76.71 & \textbf{69.79} & 50.75 & 1.25 & 18.18 & 51.09 \\
 & w/o recalib. & 65.73 & 55.92 & 39.78 & 80.05 & 75.77 & 66.84 & 49.64 & \textbf{2.50} & 18.69 & 50.55 \\
\multirow{-3}{*}{32} & \cellcolor[HTML]{DCEBFA}\textbf{\method} & \cellcolor[HTML]{DCEBFA}65.80 & \cellcolor[HTML]{DCEBFA}\textbf{58.88} & \cellcolor[HTML]{DCEBFA}\textbf{44.44} & \cellcolor[HTML]{DCEBFA}\textbf{80.61} & \cellcolor[HTML]{DCEBFA}\textbf{77.05} & \cellcolor[HTML]{DCEBFA}69.01 & \cellcolor[HTML]{DCEBFA}\textbf{51.99} & \cellcolor[HTML]{DCEBFA}1.88 & \cellcolor[HTML]{DCEBFA}\textbf{24.24} & \cellcolor[HTML]{DCEBFA}\textbf{52.66} \\
\midrule
 & w/o ending & 72.09 & \textbf{63.16} & 49.56 & 84.66 & \textbf{80.80} & \textbf{72.14} & 53.42 & 3.75 & 19.70 & 55.48 \\
 & w/o recalib. & 72.16 & 62.50 & 48.11 & 84.07 & 79.18 & 69.88 & 53.23 & 3.75 & 23.23 & 55.12 \\
\multirow{-3}{*}{48} & \cellcolor[HTML]{DCEBFA}\textbf{\method} & \cellcolor[HTML]{DCEBFA}\textbf{72.42} & \cellcolor[HTML]{DCEBFA}\textbf{63.16} & \cellcolor[HTML]{DCEBFA}\textbf{50.22} & \cellcolor[HTML]{DCEBFA}\textbf{84.82} & \cellcolor[HTML]{DCEBFA}80.61 & \cellcolor[HTML]{DCEBFA}70.92 & \cellcolor[HTML]{DCEBFA}\textbf{53.95} & \cellcolor[HTML]{DCEBFA}\textbf{6.88} & \cellcolor[HTML]{DCEBFA}\textbf{23.74} & \cellcolor[HTML]{DCEBFA}\textbf{56.30} \\
\midrule
 & w/o ending & 73.69 & 62.83 & 56.33 & 86.40 & 80.08 & 71.53 & 55.32 & 10.62 & 29.80 & 58.51 \\
 & w/o recalib. & 73.49 & 65.46 & 55.78 & 86.07 & \textbf{80.96} & 72.57 & \textbf{55.71} & \textbf{13.75} & \textbf{38.89} & 60.30 \\
\multirow{-3}{*}{64} & \cellcolor[HTML]{DCEBFA}\textbf{\method} & \cellcolor[HTML]{DCEBFA}\textbf{74.43} & \cellcolor[HTML]{DCEBFA}\textbf{70.07} & \cellcolor[HTML]{DCEBFA}\textbf{57.22} & \cellcolor[HTML]{DCEBFA}\textbf{86.71} & \cellcolor[HTML]{DCEBFA}80.60 & \cellcolor[HTML]{DCEBFA}\textbf{73.44} & \cellcolor[HTML]{DCEBFA}55.64 & \cellcolor[HTML]{DCEBFA}9.38 & \cellcolor[HTML]{DCEBFA}37.88 & \cellcolor[HTML]{DCEBFA}\textbf{60.60} \\
\midrule
 & w/o ending & 75.90 & 69.08 & 64.00 & \textbf{89.87} & \textbf{82.84} & 73.96 & 57.93 & 22.50 & 55.05 & 65.68 \\
 & w/o recalib. & 77.24 & 70.39 & 65.67 & 89.35 & 81.78 & \textbf{74.91} & \textbf{58.64} & 25.00 & 64.65 & 67.51 \\
\multirow{-3}{*}{96} & \cellcolor[HTML]{DCEBFA}\textbf{\method} & \cellcolor[HTML]{DCEBFA}\textbf{77.31} & \cellcolor[HTML]{DCEBFA}\textbf{72.37} & \cellcolor[HTML]{DCEBFA}\textbf{67.78} & \cellcolor[HTML]{DCEBFA}89.45 & \cellcolor[HTML]{DCEBFA}82.47 & \cellcolor[HTML]{DCEBFA}74.05 & \cellcolor[HTML]{DCEBFA}56.95 & \cellcolor[HTML]{DCEBFA}\textbf{26.25} & \cellcolor[HTML]{DCEBFA}\textbf{66.16} & \cellcolor[HTML]{DCEBFA}\textbf{68.09} \\
\midrule
 & w/o ending & 77.24 & 71.38 & 71.56 & 91.40 & \textbf{83.43} & \textbf{75.78} & 57.73 & 27.50 & 75.25 & 70.14 \\
 & w/o recalib. & 77.84 & \textbf{72.70} & \textbf{72.56} & \textbf{92.01} & 82.35 & 74.31 & 58.25 & \textbf{36.88} & 75.76 & \textbf{71.41} \\
\multirow{-3}{*}{128} & \cellcolor[HTML]{DCEBFA}\textbf{\method} & \cellcolor[HTML]{DCEBFA}\textbf{78.98} & \cellcolor[HTML]{DCEBFA}70.72 & \cellcolor[HTML]{DCEBFA}71.67 & \cellcolor[HTML]{DCEBFA}91.74 & \cellcolor[HTML]{DCEBFA}83.09 & \cellcolor[HTML]{DCEBFA}73.70 & \cellcolor[HTML]{DCEBFA}\textbf{59.10} & \cellcolor[HTML]{DCEBFA}32.50 & \cellcolor[HTML]{DCEBFA}\textbf{77.27} & \cellcolor[HTML]{DCEBFA}70.97 \\
\midrule
 & w/o ending & 78.31 & \textbf{73.68} & 77.67 & 92.48 & 84.31 & 75.35 & 57.80 & \textbf{39.38} & 79.29 & 73.14 \\
 & w/o recalib. & \textbf{78.38} & 70.39 & 77.44 & 92.59 & \textbf{84.33} & \textbf{75.61} & 58.19 & 38.12 & 81.82 & 72.99 \\
\multirow{-3}{*}{192} & \cellcolor[HTML]{DCEBFA}\textbf{\method} & \cellcolor[HTML]{DCEBFA}78.05 & \cellcolor[HTML]{DCEBFA}72.04 & \cellcolor[HTML]{DCEBFA}\textbf{78.78} & \cellcolor[HTML]{DCEBFA}\textbf{92.67} & \cellcolor[HTML]{DCEBFA}83.18 & \cellcolor[HTML]{DCEBFA}75.00 & \cellcolor[HTML]{DCEBFA}\textbf{59.17} & \cellcolor[HTML]{DCEBFA}38.12 & \cellcolor[HTML]{DCEBFA}\textbf{83.84} & \cellcolor[HTML]{DCEBFA}\textbf{73.43} \\
\midrule
 & w/o ending & 78.38 & 70.39 & 79.22 & 92.77 & \textbf{85.71} & \textbf{75.78} & 58.71 & \textbf{41.88} & 81.31 & 73.79 \\
 & w/o recalib. & \textbf{78.98} & \textbf{74.01} & \textbf{79.44} & \textbf{93.09} & 85.27 & 74.74 & \textbf{59.88} & 40.62 & 81.82 & \textbf{74.21} \\
\multirow{-3}{*}{256} & \cellcolor[HTML]{DCEBFA}\textbf{\method} & \cellcolor[HTML]{DCEBFA}78.58 & \cellcolor[HTML]{DCEBFA}71.71 & \cellcolor[HTML]{DCEBFA}\textbf{79.44} & \cellcolor[HTML]{DCEBFA}\textbf{93.09} & \cellcolor[HTML]{DCEBFA}85.37 & \cellcolor[HTML]{DCEBFA}75.09 & \cellcolor[HTML]{DCEBFA}57.27 & \cellcolor[HTML]{DCEBFA}\textbf{41.88} & \cellcolor[HTML]{DCEBFA}\textbf{83.33} & \cellcolor[HTML]{DCEBFA}73.97 \\
\multicolumn{1}{c}{} & \multicolumn{11}{@{}l@{}}{\rule[-1.6pt]{0pt}{6.6pt}\kern\cmidrulekern\leaders\hbox to 5.0pt{\hss\textcolor[HTML]{334155}{\rule[1.9pt]{3.0pt}{0.75pt}}\hss}\hskip 0pt plus 1filll\kern\cmidrulekern} \\
 & w/o ending & 72.13 & 62.17 & 58.65 & 85.97 & \textbf{80.16} & \textbf{71.71} & 54.00 & 18.44 & 46.40 & 61.07 \\
 & w/o recalib. & 72.83 & 62.13 & 58.79 & 86.24 & 79.30 & 70.78 & \textbf{54.33} & \textbf{20.08} & 49.37 & 61.54 \\
\multirow{-3}{*}{\textbf{\textit{Avg.}}} & \cellcolor[HTML]{DCEBFA}\textbf{\method} & \cellcolor[HTML]{DCEBFA}\textbf{73.03} & \cellcolor[HTML]{DCEBFA}\textbf{64.14} & \cellcolor[HTML]{DCEBFA}\textbf{60.14} & \cellcolor[HTML]{DCEBFA}\textbf{86.84} & \cellcolor[HTML]{DCEBFA}79.78 & \cellcolor[HTML]{DCEBFA}70.95 & \cellcolor[HTML]{DCEBFA}54.31 & \cellcolor[HTML]{DCEBFA}19.61 & \cellcolor[HTML]{DCEBFA}\textbf{51.14} & \cellcolor[HTML]{DCEBFA}\textbf{62.22} \\
\bottomrule\end{tabular}
\end{table}

\clearpage

\subsection{Joint Distillation and Selective Masking}
\label{app:percap-masking}
Tables~\ref{tab:offline-full-vl} and~\ref{tab:offline-full-q35} expand Table~\ref{tab:focused-decoupling} across all eight capacities, comparing \textit{Single-budget KD} and the four two-budget masking rules. Compared with \method, \textit{Single-budget KD} omits two-budget sampling and verification and scores $0.66$ and $0.60$ points lower on the two backbones. Among all five Stage-2 settings, \textit{Verified} (\method) achieves the highest eight-capacity mean on both models. On Qwen3.5-35B-A3B, \textit{Verified} outperforms unprotected \textit{None} (Plain KD) at every capacity, and the 256-expert model surpasses the original frozen teacher (73.97 \vs 73.11). The largest improvements appear at compressed capacities, including $+2.04$ points at 32 experts (with GPQA-Diamond increasing from 16.16 to 24.24) and $+1.60$ points at 48 experts. On Qwen3-VL-30B-A3B-Thinking, \textit{Verified} also achieves the highest overall mean (53.50 \vs 53.34 for \textit{None}), with a peak gain of $+1.28$ points at 64 experts.

\begin{table}[H]\centering
\caption{\small \textbf{Per-capacity Stage-2 joint distillation and selective masking ablations on Qwen3-VL-30B-A3B-Thinking.} Each block compares \textit{Single-budget KD} against four two-budget masking rules over 125 updates: \textit{None} (Plain KD), \textit{All} (unconditional), \textit{Random} (count-matched), and \textit{Verified} (\method), across all eight capacities and their average (\textit{Avg.}), expanding Table~\ref{tab:focused-decoupling}. Figure~\ref{fig:supp-recovery-curves}(a) plots Plain KD and \method. Best scores per block are \textbf{bolded}.}\label{tab:offline-full-vl}
\scriptsize\setlength{\tabcolsep}{4.0pt}\renewcommand{\arraystretch}{0.94}\setlength{\aboverulesep}{1.3pt}\setlength{\belowrulesep}{1.4pt}
\begin{tabular}{cl*{10}{c}}\toprule
\raisebox{4.2pt}{\textbf{Exp.}} & \raisebox{4.2pt}{\textbf{Stage-2 Setting}} & \raisebox{4.2pt}{\textbf{MMStar}} & \textbf{\shortstack{MathVision\\mini}} & \raisebox{4.2pt}{\textbf{MMMU}} & \textbf{\shortstack{MMBench\\EN}} & \textbf{\shortstack{MathVista\\mini}} & \textbf{\shortstack{ChartX\\QA}} & \textbf{\shortstack{Omni\\Spatial}} & \textbf{\shortstack{Frontier\\Sci.}} & \textbf{\shortstack{GPQA\\Diamond}} & \raisebox{4.2pt}{\textbf{Mean}} \\
\midrule
 & \textcolor[HTML]{64748B}{Single-budget KD} & 42.70 & 15.13 & 25.33 & 59.90 & 34.95 & 31.34 & 30.07 & 0.00 & 16.67 & 28.45 \\
 & None {\scriptsize\textcolor[HTML]{64748B}{(Plain KD)}} & \textbf{43.24} & \textbf{16.12} & 24.44 & 62.13 & 37.12 & 33.51 & 32.42 & 0.00 & \textbf{21.72} & \textbf{30.08} \\
 & All {\scriptsize\textcolor[HTML]{64748B}{(unconditional)}} & 42.24 & 14.47 & 26.22 & 61.42 & \textbf{38.56} & 33.33 & 32.49 & 0.00 & 20.20 & 29.88 \\
 & Random {\scriptsize\textcolor[HTML]{64748B}{(count-matched)}} & 42.17 & 9.87 & 25.44 & \textbf{62.31} & 38.21 & \textbf{34.72} & 31.51 & 0.00 & 17.68 & 29.10 \\
\multirow{-5}{*}{8} & \cellcolor[HTML]{DCEBFA}\textbf{Verified (\method)} & \cellcolor[HTML]{DCEBFA}42.37 & \cellcolor[HTML]{DCEBFA}12.17 & \cellcolor[HTML]{DCEBFA}\textbf{27.11} & \cellcolor[HTML]{DCEBFA}62.00 & \cellcolor[HTML]{DCEBFA}38.16 & \cellcolor[HTML]{DCEBFA}33.85 & \cellcolor[HTML]{DCEBFA}\textbf{32.88} & \cellcolor[HTML]{DCEBFA}0.00 & \cellcolor[HTML]{DCEBFA}20.71 & \cellcolor[HTML]{DCEBFA}29.92 \\
\midrule
 & \textcolor[HTML]{64748B}{Single-budget KD} & 57.63 & 38.49 & 35.44 & 72.43 & 63.46 & 51.30 & 39.07 & \textbf{0.62} & 24.75 & 42.58 \\
 & None {\scriptsize\textcolor[HTML]{64748B}{(Plain KD)}} & 58.10 & 37.50 & \textbf{39.11} & 72.49 & 64.43 & 53.73 & 39.27 & \textbf{0.62} & \textbf{25.25} & 43.39 \\
 & All {\scriptsize\textcolor[HTML]{64748B}{(unconditional)}} & 55.22 & 42.43 & 35.67 & \textbf{73.34} & 64.28 & \textbf{54.17} & 39.14 & \textbf{0.62} & 24.24 & 43.23 \\
 & Random {\scriptsize\textcolor[HTML]{64748B}{(count-matched)}} & \textbf{58.37} & 40.46 & 33.44 & 72.90 & \textbf{64.75} & 52.17 & \textbf{40.57} & 0.00 & 21.21 & 42.65 \\
\multirow{-5}{*}{16} & \cellcolor[HTML]{DCEBFA}\textbf{Verified (\method)} & \cellcolor[HTML]{DCEBFA}57.03 & \cellcolor[HTML]{DCEBFA}\textbf{43.42} & \cellcolor[HTML]{DCEBFA}38.33 & \cellcolor[HTML]{DCEBFA}73.01 & \cellcolor[HTML]{DCEBFA}64.00 & \cellcolor[HTML]{DCEBFA}53.39 & \cellcolor[HTML]{DCEBFA}38.94 & \cellcolor[HTML]{DCEBFA}\textbf{0.62} & \cellcolor[HTML]{DCEBFA}22.73 & \cellcolor[HTML]{DCEBFA}\textbf{43.50} \\
\midrule
 & \textcolor[HTML]{64748B}{Single-budget KD} & 61.85 & 49.01 & 42.89 & 77.57 & \textbf{72.03} & \textbf{61.20} & 43.18 & 3.12 & 25.25 & 48.46 \\
 & None {\scriptsize\textcolor[HTML]{64748B}{(Plain KD)}} & 62.45 & 51.32 & 42.67 & 78.30 & 71.77 & 59.29 & 42.86 & 0.62 & 26.77 & 48.45 \\
 & All {\scriptsize\textcolor[HTML]{64748B}{(unconditional)}} & 62.99 & \textbf{52.63} & \textbf{45.78} & 78.72 & 71.12 & 59.20 & \textbf{44.16} & \textbf{3.75} & 20.71 & 48.78 \\
 & Random {\scriptsize\textcolor[HTML]{64748B}{(count-matched)}} & 62.78 & 49.01 & 44.22 & \textbf{79.19} & 71.88 & 59.55 & 42.47 & 1.88 & 24.75 & 48.41 \\
\multirow{-5}{*}{24} & \cellcolor[HTML]{DCEBFA}\textbf{Verified (\method)} & \cellcolor[HTML]{DCEBFA}\textbf{63.99} & \cellcolor[HTML]{DCEBFA}50.33 & \cellcolor[HTML]{DCEBFA}44.33 & \cellcolor[HTML]{DCEBFA}78.38 & \cellcolor[HTML]{DCEBFA}70.96 & \cellcolor[HTML]{DCEBFA}60.24 & \cellcolor[HTML]{DCEBFA}41.94 & \cellcolor[HTML]{DCEBFA}1.88 & \cellcolor[HTML]{DCEBFA}\textbf{27.78} & \cellcolor[HTML]{DCEBFA}\textbf{48.87} \\
\midrule
 & \textcolor[HTML]{64748B}{Single-budget KD} & 66.47 & 56.25 & 49.33 & 81.06 & 74.26 & 62.50 & 44.88 & \textbf{5.62} & 26.26 & 51.85 \\
 & None {\scriptsize\textcolor[HTML]{64748B}{(Plain KD)}} & 66.73 & 55.59 & 46.89 & 81.37 & \textbf{75.08} & 62.15 & 44.23 & 5.00 & 32.32 & 52.15 \\
 & All {\scriptsize\textcolor[HTML]{64748B}{(unconditional)}} & 67.20 & 53.95 & 46.67 & \textbf{81.96} & 75.03 & \textbf{63.45} & 44.23 & 1.88 & 27.78 & 51.35 \\
 & Random {\scriptsize\textcolor[HTML]{64748B}{(count-matched)}} & \textbf{67.54} & \textbf{60.20} & \textbf{50.78} & 81.50 & 74.25 & 63.28 & \textbf{45.86} & 3.75 & 28.79 & \textbf{52.88} \\
\multirow{-5}{*}{32} & \cellcolor[HTML]{DCEBFA}\textbf{Verified (\method)} & \cellcolor[HTML]{DCEBFA}66.13 & \cellcolor[HTML]{DCEBFA}53.62 & \cellcolor[HTML]{DCEBFA}48.00 & \cellcolor[HTML]{DCEBFA}81.29 & \cellcolor[HTML]{DCEBFA}74.36 & \cellcolor[HTML]{DCEBFA}62.50 & \cellcolor[HTML]{DCEBFA}43.77 & \cellcolor[HTML]{DCEBFA}3.12 & \cellcolor[HTML]{DCEBFA}\textbf{33.84} & \cellcolor[HTML]{DCEBFA}51.85 \\
\midrule
 & \textcolor[HTML]{64748B}{Single-budget KD} & \textbf{71.15} & 58.55 & 55.67 & 86.50 & 77.72 & 65.02 & 46.44 & \textbf{11.25} & 48.48 & 57.86 \\
 & None {\scriptsize\textcolor[HTML]{64748B}{(Plain KD)}} & 70.48 & 55.92 & 57.89 & 86.59 & 77.41 & \textbf{66.15} & 46.12 & 10.00 & \textbf{50.00} & 57.84 \\
 & All {\scriptsize\textcolor[HTML]{64748B}{(unconditional)}} & 70.15 & 60.20 & 58.33 & 86.65 & \textbf{79.10} & 65.36 & \textbf{46.71} & \textbf{11.25} & 49.49 & \textbf{58.58} \\
 & Random {\scriptsize\textcolor[HTML]{64748B}{(count-matched)}} & 70.55 & 57.57 & \textbf{59.44} & \textbf{87.08} & 78.29 & 65.71 & 46.25 & 10.00 & \textbf{50.00} & 58.32 \\
\multirow{-5}{*}{48} & \cellcolor[HTML]{DCEBFA}\textbf{Verified (\method)} & \cellcolor[HTML]{DCEBFA}70.62 & \cellcolor[HTML]{DCEBFA}\textbf{60.53} & \cellcolor[HTML]{DCEBFA}59.00 & \cellcolor[HTML]{DCEBFA}86.79 & \cellcolor[HTML]{DCEBFA}77.85 & \cellcolor[HTML]{DCEBFA}65.28 & \cellcolor[HTML]{DCEBFA}46.44 & \cellcolor[HTML]{DCEBFA}10.00 & \cellcolor[HTML]{DCEBFA}45.45 & \cellcolor[HTML]{DCEBFA}58.00 \\
\midrule
 & \textcolor[HTML]{64748B}{Single-budget KD} & 72.22 & 60.53 & 66.33 & 89.64 & 79.07 & 66.15 & 48.60 & 14.37 & 55.56 & 61.39 \\
 & None {\scriptsize\textcolor[HTML]{64748B}{(Plain KD)}} & 71.95 & 61.84 & 66.56 & 89.85 & \textbf{79.16} & \textbf{67.97} & 47.75 & 15.62 & 54.55 & 61.69 \\
 & All {\scriptsize\textcolor[HTML]{64748B}{(unconditional)}} & \textbf{73.76} & 60.86 & 66.00 & 89.35 & 78.91 & 67.01 & 48.01 & 15.00 & 55.05 & 61.55 \\
 & Random {\scriptsize\textcolor[HTML]{64748B}{(count-matched)}} & 72.22 & \textbf{62.17} & 66.11 & \textbf{89.87} & 78.48 & 67.01 & 48.92 & \textbf{18.12} & 56.06 & 62.11 \\
\multirow{-5}{*}{64} & \cellcolor[HTML]{DCEBFA}\textbf{Verified (\method)} & \cellcolor[HTML]{DCEBFA}72.29 & \cellcolor[HTML]{DCEBFA}61.51 & \cellcolor[HTML]{DCEBFA}\textbf{69.00} & \cellcolor[HTML]{DCEBFA}89.47 & \cellcolor[HTML]{DCEBFA}79.00 & \cellcolor[HTML]{DCEBFA}67.36 & \cellcolor[HTML]{DCEBFA}\textbf{48.99} & \cellcolor[HTML]{DCEBFA}17.50 & \cellcolor[HTML]{DCEBFA}\textbf{61.62} & \cellcolor[HTML]{DCEBFA}\textbf{62.97} \\
\midrule
 & \textcolor[HTML]{64748B}{Single-budget KD} & 74.03 & 60.53 & 71.67 & 91.32 & 79.64 & 66.58 & 49.32 & 26.88 & 69.70 & 65.52 \\
 & None {\scriptsize\textcolor[HTML]{64748B}{(Plain KD)}} & 73.96 & \textbf{63.16} & \textbf{74.11} & 90.97 & 79.99 & 68.75 & 49.84 & \textbf{28.12} & 66.67 & \textbf{66.17} \\
 & All {\scriptsize\textcolor[HTML]{64748B}{(unconditional)}} & \textbf{74.23} & 62.50 & 73.56 & \textbf{91.47} & 79.78 & 67.80 & \textbf{50.36} & 22.50 & 69.19 & 65.71 \\
 & Random {\scriptsize\textcolor[HTML]{64748B}{(count-matched)}} & 73.76 & 60.53 & 72.67 & 91.07 & \textbf{80.73} & 66.67 & 49.84 & 23.75 & 66.16 & 65.02 \\
\multirow{-5}{*}{96} & \cellcolor[HTML]{DCEBFA}\textbf{Verified (\method)} & \cellcolor[HTML]{DCEBFA}73.90 & \cellcolor[HTML]{DCEBFA}60.86 & \cellcolor[HTML]{DCEBFA}72.56 & \cellcolor[HTML]{DCEBFA}91.38 & \cellcolor[HTML]{DCEBFA}80.02 & \cellcolor[HTML]{DCEBFA}\textbf{69.10} & \cellcolor[HTML]{DCEBFA}49.84 & \cellcolor[HTML]{DCEBFA}24.38 & \cellcolor[HTML]{DCEBFA}\textbf{70.71} & \cellcolor[HTML]{DCEBFA}65.86 \\
\midrule
 & \textcolor[HTML]{64748B}{Single-budget KD} & 72.89 & 62.83 & 74.44 & \textbf{91.96} & 81.41 & 67.27 & 49.32 & 25.62 & 73.74 & 66.61 \\
 & None {\scriptsize\textcolor[HTML]{64748B}{(Plain KD)}} & 74.43 & 59.87 & 73.67 & 91.61 & \textbf{81.64} & 67.62 & 49.45 & 30.00 & \textbf{74.24} & 66.95 \\
 & All {\scriptsize\textcolor[HTML]{64748B}{(unconditional)}} & \textbf{74.90} & 61.51 & \textbf{76.44} & 91.59 & 81.04 & \textbf{69.10} & 50.36 & \textbf{32.50} & 73.74 & \textbf{67.91} \\
 & Random {\scriptsize\textcolor[HTML]{64748B}{(count-matched)}} & 73.63 & 62.50 & 76.11 & 91.76 & 80.68 & 67.53 & 50.42 & 30.63 & 73.74 & 67.44 \\
\multirow{-5}{*}{128} & \cellcolor[HTML]{DCEBFA}\textbf{Verified (\method)} & \cellcolor[HTML]{DCEBFA}73.09 & \cellcolor[HTML]{DCEBFA}\textbf{63.16} & \cellcolor[HTML]{DCEBFA}75.44 & \cellcolor[HTML]{DCEBFA}91.67 & \cellcolor[HTML]{DCEBFA}80.64 & \cellcolor[HTML]{DCEBFA}67.45 & \cellcolor[HTML]{DCEBFA}\textbf{51.60} & \cellcolor[HTML]{DCEBFA}26.88 & \cellcolor[HTML]{DCEBFA}73.74 & \cellcolor[HTML]{DCEBFA}67.07 \\
\multicolumn{1}{c}{} & \multicolumn{11}{@{}l@{}}{\rule[-1.6pt]{0pt}{6.6pt}\kern\cmidrulekern\leaders\hbox to 5.0pt{\hss\textcolor[HTML]{334155}{\rule[1.9pt]{3.0pt}{0.75pt}}\hss}\hskip 0pt plus 1filll\kern\cmidrulekern} \\
 & \textcolor[HTML]{64748B}{Single-budget KD} & 64.87 & 50.16 & 52.64 & 81.30 & 70.32 & 58.92 & 43.86 & 10.94 & 42.55 & 52.84 \\
 & None {\scriptsize\textcolor[HTML]{64748B}{(Plain KD)}} & \textbf{65.17} & 50.16 & 53.17 & 81.66 & 70.82 & 59.90 & 43.99 & \textbf{11.25} & 43.94 & 53.34 \\
 & All {\scriptsize\textcolor[HTML]{64748B}{(unconditional)}} & 65.09 & \textbf{51.07} & 53.58 & 81.81 & \textbf{70.98} & \textbf{59.93} & 44.43 & 10.94 & 42.55 & 53.37 \\
 & Random {\scriptsize\textcolor[HTML]{64748B}{(count-matched)}} & 65.13 & 50.29 & 53.53 & \textbf{81.96} & 70.91 & 59.58 & \textbf{44.48} & 11.02 & 42.30 & 53.24 \\
\multirow{-5}{*}{\textbf{\textit{Avg.}}} & \cellcolor[HTML]{DCEBFA}\textbf{Verified (\method)} & \cellcolor[HTML]{DCEBFA}64.93 & \cellcolor[HTML]{DCEBFA}50.70 & \cellcolor[HTML]{DCEBFA}\textbf{54.22} & \cellcolor[HTML]{DCEBFA}81.75 & \cellcolor[HTML]{DCEBFA}70.62 & \cellcolor[HTML]{DCEBFA}59.90 & \cellcolor[HTML]{DCEBFA}44.30 & \cellcolor[HTML]{DCEBFA}10.55 & \cellcolor[HTML]{DCEBFA}\textbf{44.57} & \cellcolor[HTML]{DCEBFA}\textbf{53.50} \\
\bottomrule\end{tabular}
\end{table}

\clearpage

\begin{table}[p]\centering
\caption{\small \textbf{Per-capacity Stage-2 joint distillation and selective masking ablations on Qwen3.5-35B-A3B.} Each block compares \textit{Single-budget KD} against four two-budget masking rules over 125 updates: \textit{None} (Plain KD), \textit{All} (unconditional), \textit{Random} (count-matched), and \textit{Verified} (\method), across all eight capacities and their average (\textit{Avg.}), expanding Table~\ref{tab:focused-decoupling}. Best scores per block are \textbf{bolded}.}\label{tab:offline-full-q35}
\scriptsize\setlength{\tabcolsep}{4.0pt}\renewcommand{\arraystretch}{1.04}\setlength{\aboverulesep}{1.6pt}\setlength{\belowrulesep}{1.8pt}
\begin{tabular}{cl*{10}{c}}\toprule
\raisebox{4.2pt}{\textbf{Exp.}} & \raisebox{4.2pt}{\textbf{Stage-2 Setting}} & \raisebox{4.2pt}{\textbf{MMStar}} & \textbf{\shortstack{MathVision\\mini}} & \raisebox{4.2pt}{\textbf{MMMU}} & \textbf{\shortstack{MMBench\\EN}} & \textbf{\shortstack{MathVista\\mini}} & \textbf{\shortstack{ChartX\\QA}} & \textbf{\shortstack{Omni\\Spatial}} & \textbf{\shortstack{Frontier\\Sci.}} & \textbf{\shortstack{GPQA\\Diamond}} & \raisebox{4.2pt}{\textbf{Mean}} \\
\midrule
 & \textcolor[HTML]{64748B}{Single-budget KD} & 55.82 & 27.96 & 30.67 & 72.13 & 65.07 & \textbf{57.64} & 41.03 & 0.00 & 8.08 & 39.82 \\
 & None {\scriptsize\textcolor[HTML]{64748B}{(Plain KD)}} & 56.09 & 33.22 & 31.44 & 73.59 & \textbf{66.41} & 57.38 & 39.20 & \textbf{1.25} & 10.10 & 40.97 \\
 & All {\scriptsize\textcolor[HTML]{64748B}{(unconditional)}} & 57.43 & 30.59 & \textbf{33.89} & 73.98 & 66.38 & 56.86 & \textbf{41.81} & 0.00 & \textbf{12.63} & 41.51 \\
 & Random {\scriptsize\textcolor[HTML]{64748B}{(count-matched)}} & \textbf{59.04} & 31.25 & 31.00 & 74.25 & 66.40 & 57.47 & 41.49 & 0.00 & 11.62 & 41.39 \\
\multirow{-5}{*}{16} & \cellcolor[HTML]{DCEBFA}\textbf{Verified (\method)} & \cellcolor[HTML]{DCEBFA}58.70 & \cellcolor[HTML]{DCEBFA}\textbf{34.21} & \cellcolor[HTML]{DCEBFA}31.56 & \cellcolor[HTML]{DCEBFA}\textbf{75.64} & \cellcolor[HTML]{DCEBFA}65.84 & \cellcolor[HTML]{DCEBFA}56.42 & \cellcolor[HTML]{DCEBFA}40.44 & \cellcolor[HTML]{DCEBFA}0.00 & \cellcolor[HTML]{DCEBFA}\textbf{12.63} & \cellcolor[HTML]{DCEBFA}\textbf{41.72} \\
\midrule
 & \textcolor[HTML]{64748B}{Single-budget KD} & 65.93 & 56.25 & 42.67 & 79.84 & 76.79 & 66.93 & 49.84 & 1.25 & 23.74 & 51.47 \\
 & None {\scriptsize\textcolor[HTML]{64748B}{(Plain KD)}} & 67.07 & 56.58 & 40.56 & 79.71 & 75.51 & 67.36 & 50.75 & \textbf{1.88} & 16.16 & 50.62 \\
 & All {\scriptsize\textcolor[HTML]{64748B}{(unconditional)}} & 66.67 & 57.89 & 41.78 & 79.94 & 76.05 & 67.53 & 50.42 & 1.25 & 21.72 & 51.47 \\
 & Random {\scriptsize\textcolor[HTML]{64748B}{(count-matched)}} & \textbf{68.41} & 58.55 & 42.11 & \textbf{80.90} & 76.98 & 67.36 & 51.21 & 0.62 & 21.21 & 51.93 \\
\multirow{-5}{*}{32} & \cellcolor[HTML]{DCEBFA}\textbf{Verified (\method)} & \cellcolor[HTML]{DCEBFA}65.80 & \cellcolor[HTML]{DCEBFA}\textbf{58.88} & \cellcolor[HTML]{DCEBFA}\textbf{44.44} & \cellcolor[HTML]{DCEBFA}80.61 & \cellcolor[HTML]{DCEBFA}\textbf{77.05} & \cellcolor[HTML]{DCEBFA}\textbf{69.01} & \cellcolor[HTML]{DCEBFA}\textbf{51.99} & \cellcolor[HTML]{DCEBFA}\textbf{1.88} & \cellcolor[HTML]{DCEBFA}\textbf{24.24} & \cellcolor[HTML]{DCEBFA}\textbf{52.66} \\
\midrule
 & \textcolor[HTML]{64748B}{Single-budget KD} & 70.55 & 64.47 & 50.67 & 84.01 & 79.43 & \textbf{71.70} & 53.88 & 4.38 & 24.24 & 55.93 \\
 & None {\scriptsize\textcolor[HTML]{64748B}{(Plain KD)}} & 71.69 & 57.89 & 50.00 & 84.09 & 78.95 & 69.97 & 53.23 & 3.75 & 22.73 & 54.70 \\
 & All {\scriptsize\textcolor[HTML]{64748B}{(unconditional)}} & 71.08 & \textbf{65.13} & 51.11 & 84.78 & 79.37 & 71.01 & 52.38 & 6.25 & 24.75 & 56.21 \\
 & Random {\scriptsize\textcolor[HTML]{64748B}{(count-matched)}} & 71.49 & 61.18 & \textbf{52.33} & 84.63 & 78.36 & 71.44 & \textbf{54.99} & \textbf{6.88} & \textbf{25.25} & 56.28 \\
\multirow{-5}{*}{48} & \cellcolor[HTML]{DCEBFA}\textbf{Verified (\method)} & \cellcolor[HTML]{DCEBFA}\textbf{72.42} & \cellcolor[HTML]{DCEBFA}63.16 & \cellcolor[HTML]{DCEBFA}50.22 & \cellcolor[HTML]{DCEBFA}\textbf{84.82} & \cellcolor[HTML]{DCEBFA}\textbf{80.61} & \cellcolor[HTML]{DCEBFA}70.92 & \cellcolor[HTML]{DCEBFA}53.95 & \cellcolor[HTML]{DCEBFA}\textbf{6.88} & \cellcolor[HTML]{DCEBFA}23.74 & \cellcolor[HTML]{DCEBFA}\textbf{56.30} \\
\midrule
 & \textcolor[HTML]{64748B}{Single-budget KD} & 74.36 & 65.79 & 55.89 & 86.44 & 80.41 & 72.74 & \textbf{56.62} & 7.50 & 41.41 & 60.13 \\
 & None {\scriptsize\textcolor[HTML]{64748B}{(Plain KD)}} & 73.16 & 66.12 & 55.33 & 85.92 & 80.50 & 71.88 & 54.99 & 10.00 & 40.91 & 59.87 \\
 & All {\scriptsize\textcolor[HTML]{64748B}{(unconditional)}} & 74.43 & 64.80 & 56.67 & 86.54 & 80.58 & 72.05 & 54.47 & 8.75 & \textbf{42.42} & 60.08 \\
 & Random {\scriptsize\textcolor[HTML]{64748B}{(count-matched)}} & \textbf{75.50} & 66.12 & \textbf{58.22} & 86.40 & 80.22 & \textbf{73.87} & 54.73 & \textbf{10.62} & 40.91 & \textbf{60.73} \\
\multirow{-5}{*}{64} & \cellcolor[HTML]{DCEBFA}\textbf{Verified (\method)} & \cellcolor[HTML]{DCEBFA}74.43 & \cellcolor[HTML]{DCEBFA}\textbf{70.07} & \cellcolor[HTML]{DCEBFA}57.22 & \cellcolor[HTML]{DCEBFA}\textbf{86.71} & \cellcolor[HTML]{DCEBFA}\textbf{80.60} & \cellcolor[HTML]{DCEBFA}73.44 & \cellcolor[HTML]{DCEBFA}55.64 & \cellcolor[HTML]{DCEBFA}9.38 & \cellcolor[HTML]{DCEBFA}37.88 & \cellcolor[HTML]{DCEBFA}60.60 \\
\midrule
 & \textcolor[HTML]{64748B}{Single-budget KD} & 76.97 & 69.74 & 68.11 & 89.64 & 82.36 & 74.57 & 56.82 & 25.62 & 66.16 & 67.78 \\
 & None {\scriptsize\textcolor[HTML]{64748B}{(Plain KD)}} & 77.24 & 71.38 & 68.00 & 90.07 & 82.42 & 74.13 & \textbf{57.86} & 25.00 & 60.61 & 67.41 \\
 & All {\scriptsize\textcolor[HTML]{64748B}{(unconditional)}} & 75.70 & 71.38 & 67.00 & \textbf{90.16} & \textbf{83.27} & \textbf{75.00} & 56.75 & 25.62 & 63.13 & 67.56 \\
 & Random {\scriptsize\textcolor[HTML]{64748B}{(count-matched)}} & \textbf{77.31} & 69.41 & \textbf{68.89} & 89.26 & 82.85 & 74.48 & 56.82 & 25.62 & \textbf{66.67} & 67.92 \\
\multirow{-5}{*}{96} & \cellcolor[HTML]{DCEBFA}\textbf{Verified (\method)} & \cellcolor[HTML]{DCEBFA}\textbf{77.31} & \cellcolor[HTML]{DCEBFA}\textbf{72.37} & \cellcolor[HTML]{DCEBFA}67.78 & \cellcolor[HTML]{DCEBFA}89.45 & \cellcolor[HTML]{DCEBFA}82.47 & \cellcolor[HTML]{DCEBFA}74.05 & \cellcolor[HTML]{DCEBFA}56.95 & \cellcolor[HTML]{DCEBFA}\textbf{26.25} & \cellcolor[HTML]{DCEBFA}66.16 & \cellcolor[HTML]{DCEBFA}\textbf{68.09} \\
\midrule
 & \textcolor[HTML]{64748B}{Single-budget KD} & 77.58 & 66.45 & 71.78 & \textbf{92.44} & 83.22 & \textbf{75.09} & 58.25 & 30.63 & 77.27 & 70.30 \\
 & None {\scriptsize\textcolor[HTML]{64748B}{(Plain KD)}} & 77.44 & \textbf{73.36} & 70.89 & 91.92 & 82.77 & 74.91 & 58.90 & 32.50 & 74.24 & 70.77 \\
 & All {\scriptsize\textcolor[HTML]{64748B}{(unconditional)}} & 77.51 & 71.05 & 72.56 & 91.80 & \textbf{83.62} & 73.52 & 57.53 & 33.12 & \textbf{82.83} & \textbf{71.51} \\
 & Random {\scriptsize\textcolor[HTML]{64748B}{(count-matched)}} & 77.91 & 72.37 & \textbf{73.56} & 91.65 & 82.51 & \textbf{75.09} & 58.38 & \textbf{33.75} & 75.25 & 71.16 \\
\multirow{-5}{*}{128} & \cellcolor[HTML]{DCEBFA}\textbf{Verified (\method)} & \cellcolor[HTML]{DCEBFA}\textbf{78.98} & \cellcolor[HTML]{DCEBFA}70.72 & \cellcolor[HTML]{DCEBFA}71.67 & \cellcolor[HTML]{DCEBFA}91.74 & \cellcolor[HTML]{DCEBFA}83.09 & \cellcolor[HTML]{DCEBFA}73.70 & \cellcolor[HTML]{DCEBFA}\textbf{59.10} & \cellcolor[HTML]{DCEBFA}32.50 & \cellcolor[HTML]{DCEBFA}77.27 & \cellcolor[HTML]{DCEBFA}70.97 \\
\midrule
 & \textcolor[HTML]{64748B}{Single-budget KD} & 78.38 & 71.38 & 78.89 & \textbf{92.92} & 84.06 & \textbf{76.13} & \textbf{60.47} & 38.75 & 79.80 & 73.42 \\
 & None {\scriptsize\textcolor[HTML]{64748B}{(Plain KD)}} & \textbf{78.51} & 70.39 & 77.56 & 92.88 & \textbf{84.46} & 74.91 & 60.01 & \textbf{40.00} & 80.30 & 73.23 \\
 & All {\scriptsize\textcolor[HTML]{64748B}{(unconditional)}} & 78.18 & \textbf{72.37} & \textbf{79.44} & 92.82 & 83.39 & 75.69 & 57.73 & 38.75 & 82.83 & \textbf{73.47} \\
 & Random {\scriptsize\textcolor[HTML]{64748B}{(count-matched)}} & 77.64 & 71.38 & 77.56 & 92.67 & 84.03 & 75.17 & 57.27 & 38.75 & 80.81 & 72.81 \\
\multirow{-5}{*}{192} & \cellcolor[HTML]{DCEBFA}\textbf{Verified (\method)} & \cellcolor[HTML]{DCEBFA}78.05 & \cellcolor[HTML]{DCEBFA}72.04 & \cellcolor[HTML]{DCEBFA}78.78 & \cellcolor[HTML]{DCEBFA}92.67 & \cellcolor[HTML]{DCEBFA}83.18 & \cellcolor[HTML]{DCEBFA}75.00 & \cellcolor[HTML]{DCEBFA}59.17 & \cellcolor[HTML]{DCEBFA}38.12 & \cellcolor[HTML]{DCEBFA}\textbf{83.84} & \cellcolor[HTML]{DCEBFA}73.43 \\
\midrule
 & \textcolor[HTML]{64748B}{Single-budget KD} & \textbf{79.85} & \textbf{74.01} & \textbf{80.78} & 93.06 & \textbf{85.77} & \textbf{75.61} & \textbf{59.95} & 40.00 & 78.28 & \textbf{74.15} \\
 & None {\scriptsize\textcolor[HTML]{64748B}{(Plain KD)}} & 79.45 & 70.72 & 79.89 & 92.92 & 84.91 & 75.09 & 57.80 & 37.50 & 81.82 & 73.34 \\
 & All {\scriptsize\textcolor[HTML]{64748B}{(unconditional)}} & 78.65 & 72.04 & 80.22 & 93.00 & 84.45 & 75.09 & 57.99 & 40.62 & 81.31 & 73.71 \\
 & Random {\scriptsize\textcolor[HTML]{64748B}{(count-matched)}} & 79.65 & 73.03 & 79.00 & 92.79 & 85.44 & 74.65 & 57.80 & 40.00 & 82.32 & 73.85 \\
\multirow{-5}{*}{256} & \cellcolor[HTML]{DCEBFA}\textbf{Verified (\method)} & \cellcolor[HTML]{DCEBFA}78.58 & \cellcolor[HTML]{DCEBFA}71.71 & \cellcolor[HTML]{DCEBFA}79.44 & \cellcolor[HTML]{DCEBFA}\textbf{93.09} & \cellcolor[HTML]{DCEBFA}85.37 & \cellcolor[HTML]{DCEBFA}75.09 & \cellcolor[HTML]{DCEBFA}57.27 & \cellcolor[HTML]{DCEBFA}\textbf{41.88} & \cellcolor[HTML]{DCEBFA}\textbf{83.33} & \cellcolor[HTML]{DCEBFA}73.97 \\
\multicolumn{1}{c}{} & \multicolumn{11}{@{}l@{}}{\rule[-1.6pt]{0pt}{6.6pt}\kern\cmidrulekern\leaders\hbox to 5.0pt{\hss\textcolor[HTML]{334155}{\rule[1.9pt]{3.0pt}{0.75pt}}\hss}\hskip 0pt plus 1filll\kern\cmidrulekern} \\
 & \textcolor[HTML]{64748B}{Single-budget KD} & 72.43 & 62.01 & 59.93 & 86.31 & 79.64 & \textbf{71.30} & \textbf{54.61} & 18.52 & 49.87 & 61.62 \\
 & None {\scriptsize\textcolor[HTML]{64748B}{(Plain KD)}} & 72.58 & 62.46 & 59.21 & 86.39 & 79.49 & 70.70 & 54.09 & 18.98 & 48.36 & 61.36 \\
 & All {\scriptsize\textcolor[HTML]{64748B}{(unconditional)}} & 72.46 & 63.16 & \textbf{60.33} & 86.63 & 79.64 & 70.84 & 53.64 & 19.30 & \textbf{51.45} & 61.94 \\
 & Random {\scriptsize\textcolor[HTML]{64748B}{(count-matched)}} & \textbf{73.37} & 62.91 & \textbf{60.33} & 86.57 & 79.60 & 71.19 & 54.09 & 19.53 & 50.51 & 62.01 \\
\multirow{-5}{*}{\textbf{\textit{Avg.}}} & \cellcolor[HTML]{DCEBFA}\textbf{Verified (\method)} & \cellcolor[HTML]{DCEBFA}73.03 & \cellcolor[HTML]{DCEBFA}\textbf{64.14} & \cellcolor[HTML]{DCEBFA}60.14 & \cellcolor[HTML]{DCEBFA}\textbf{86.84} & \cellcolor[HTML]{DCEBFA}\textbf{79.78} & \cellcolor[HTML]{DCEBFA}70.95 & \cellcolor[HTML]{DCEBFA}54.31 & \cellcolor[HTML]{DCEBFA}\textbf{19.61} & \cellcolor[HTML]{DCEBFA}51.14 & \cellcolor[HTML]{DCEBFA}\textbf{62.22} \\
\bottomrule\end{tabular}
\end{table}

\else
\makeatletter
\newcommand{\bindsupp}[2]{%
  \immediate\write\@auxout{\string\expandafter\string\gdef\string\csname\space appendixonly@#1\string\endcsname{}}%
  \protected@write\@auxout{}{\string\newlabel{#1}{{#2}{\thepage}{#2}{#1}{}}}}
\bindsupp{app:offline}{A}
\bindsupp{app:ordering-details}{A.1}
\bindsupp{app:gradient-masking}{A.4}
\bindsupp{app:training-cost}{A.5}
\bindsupp{app:training-data}{B}
\bindsupp{app:d16-curation}{B.1}
\bindsupp{app:eval}{B.2}
\bindsupp{app:baseline-protocols}{B.3}
\bindsupp{app:dynamics-cases}{C}
\bindsupp{app:stage1-ablation}{C.1}
\bindsupp{app:closure-diagnostics}{C.2}
\bindsupp{app:baseline-closure}{C.3}
\bindsupp{app:gate-telemetry}{C.4}
\bindsupp{app:six-backbone-tf}{D}
\bindsupp{app:extended-recovery}{E}
\bindsupp{app:offline-matrices}{E}
\bindsupp{app:ablation-tables}{F}
\bindsupp{tab:training-free-benchmark-summary}{S11}
\bindsupp{tab:tf-all-vl}{S12}
\bindsupp{tab:supp-baseline-vl}{S19}
\bindsupp{tab:supp-baseline-q35}{S20}
\bindsupp{tab:ds41-tf-summary}{S11}
\makeatother
\fi
\end{document}